\documentclass{article}

 \usepackage[dblblindworkshop, final]{neurips_2026}
\workshoptitle{ML4Molecules}

\usepackage[utf8]{inputenc} 
\usepackage[T1]{fontenc}    
\usepackage{hyperref}       
\usepackage{url}            
\usepackage{booktabs}       
\usepackage{graphicx}       
\usepackage{amsmath}        
\usepackage{amsfonts}       
\usepackage{amsthm}         
\usepackage{nicefrac}       
\usepackage{microtype}      
\usepackage{xcolor}         
\usepackage{todonotes}
\usepackage{algorithm}      
\usepackage{algpseudocode}  
\usepackage{chngcntr}
\usepackage{pifont}
\usepackage{float}
\usepackage{fancyvrb}
\usepackage[most]{tcolorbox} 
\usepackage{placeins}       

\newtcolorbox{callout}[1]{
  enhanced,
  colback=orange!8,
  colframe=orange!85!black,
  boxrule=0pt,
  leftrule=3pt,
  arc=0pt,
  left=8pt, right=8pt, top=5pt, bottom=5pt,
  fonttitle=\bfseries,
  coltitle=orange!55!black,
  title={#1},
  attach title to upper,
  after title={\par\smallskip},
  before skip=8pt, after skip=8pt,
}

\definecolor{codebg}{RGB}{248,248,250}
\definecolor{codeframe}{RGB}{200,200,210}
\definecolor{codekw}{RGB}{0,92,170}
\definecolor{codecomment}{RGB}{110,120,130}
\definecolor{codestr}{RGB}{163,21,21}
\lstdefinestyle{pycode}{
  language=Python,
  basicstyle=\ttfamily\footnotesize,
  keywordstyle=\color{codekw}\bfseries,
  commentstyle=\color{codecomment}\itshape,
  stringstyle=\color{codestr},
  columns=fixed, basewidth=0.5em, keepspaces=true,  
  aboveskip=0pt, belowskip=0pt,
  showstringspaces=false, upquote=true,
  deletekeywords={float}, deletekeywords=[2]{float}, morekeywords={None},
  emph={torch,fpsketch}, emphstyle=\color{codekw},
}
\newtcblisting{pycode}{
  enhanced, listing only,
  listing options={style=pycode},
  colback=codebg, colframe=codeframe,
  boxrule=0.4pt, arc=2pt,
  left=6pt, right=6pt, top=2pt, bottom=2pt,
  before skip=6pt, after skip=6pt,
}

\newif\ifmarkai
\markaitrue
\ifmarkai
  \newtcolorbox{aiwritten}[1][]{
    enhanced, blanker, breakable,
    grow to left by=8pt, left=8pt,  
    borderline west={2pt}{0pt}{violet},
    before upper={{\sffamily\scriptsize\color{violet}[AI-written]}\space},
    parbox=false,                   
    #1
  }
\else
  \newenvironment{aiwritten}[1][]{}{}
\fi

\newcommand{\Tdot}{T_{\text{dot}}}
\newcommand{\That}{\hat{T}}
\newcommand{\Tfold}{T_{\mathrm{fold}}}
\newcommand{\E}{\mathbb{E}}
\newcommand{\Var}{\operatorname{Var}}
\newcommand{\Cov}{\operatorname{Cov}}
\newcommand{\1}{\mathbf{1}}

\newcommand{\res}[1]{\ifcsname res:#1\endcsname\csname res:#1\endcsname\else\textbf{\textcolor{red}{??#1}}\fi}
\IfFileExists{experiments/tables/numbers.tex}{
\expandafter\def\csname res:acc-ecfp4-binary-foldtmm-1024-bias\endcsname{0.019}
\expandafter\def\csname res:acc-ecfp4-binary-foldtmm-1024-offsetsd\endcsname{0.0014}
\expandafter\def\csname res:acc-ecfp4-binary-foldtmm-1024-over-fpsketch\endcsname{1.3}
\expandafter\def\csname res:acc-ecfp4-binary-foldtmm-1024-q001\endcsname{\ensuremath{-}0.0099}
\expandafter\def\csname res:acc-ecfp4-binary-foldtmm-1024-q999\endcsname{0.083}
\expandafter\def\csname res:acc-ecfp4-binary-foldtmm-1024-q9999abs\endcsname{0.10}
\expandafter\def\csname res:acc-ecfp4-binary-foldtmm-1024-rmse\endcsname{0.024}
\expandafter\def\csname res:acc-ecfp4-binary-foldtmm-1024-rmsesqrtd\endcsname{0.77}
\expandafter\def\csname res:acc-ecfp4-binary-foldtmm-1024-spec\endcsname{0.17}
\expandafter\def\csname res:acc-ecfp4-binary-foldtmm-1024-specaff\endcsname{0.044}
\expandafter\def\csname res:acc-ecfp4-binary-foldtmm-128-bias\endcsname{0.15}
\expandafter\def\csname res:acc-ecfp4-binary-foldtmm-128-offsetsd\endcsname{0.0028}
\expandafter\def\csname res:acc-ecfp4-binary-foldtmm-128-over-fpsketch\endcsname{3.1}
\expandafter\def\csname res:acc-ecfp4-binary-foldtmm-128-q001\endcsname{0.025}
\expandafter\def\csname res:acc-ecfp4-binary-foldtmm-128-q999\endcsname{0.31}
\expandafter\def\csname res:acc-ecfp4-binary-foldtmm-128-q9999abs\endcsname{0.35}
\expandafter\def\csname res:acc-ecfp4-binary-foldtmm-128-rmse\endcsname{0.16}
\expandafter\def\csname res:acc-ecfp4-binary-foldtmm-128-rmsesqrtd\endcsname{1.8}
\expandafter\def\csname res:acc-ecfp4-binary-foldtmm-128-spec\endcsname{1.3}
\expandafter\def\csname res:acc-ecfp4-binary-foldtmm-128-specaff\endcsname{0.17}
\expandafter\def\csname res:acc-ecfp4-binary-foldtmm-2048-bias\endcsname{0.0094}
\expandafter\def\csname res:acc-ecfp4-binary-foldtmm-2048-offsetsd\endcsname{0.00060}
\expandafter\def\csname res:acc-ecfp4-binary-foldtmm-2048-over-fpsketch\endcsname{1.1}
\expandafter\def\csname res:acc-ecfp4-binary-foldtmm-2048-q001\endcsname{\ensuremath{-}0.0086}
\expandafter\def\csname res:acc-ecfp4-binary-foldtmm-2048-q999\endcsname{0.059}
\expandafter\def\csname res:acc-ecfp4-binary-foldtmm-2048-q9999abs\endcsname{0.074}
\expandafter\def\csname res:acc-ecfp4-binary-foldtmm-2048-rmse\endcsname{0.014}
\expandafter\def\csname res:acc-ecfp4-binary-foldtmm-2048-rmsesqrtd\endcsname{0.65}
\expandafter\def\csname res:acc-ecfp4-binary-foldtmm-2048-spec\endcsname{0.091}
\expandafter\def\csname res:acc-ecfp4-binary-foldtmm-2048-specaff\endcsname{0.030}
\expandafter\def\csname res:acc-ecfp4-binary-foldtmm-256-bias\endcsname{0.076}
\expandafter\def\csname res:acc-ecfp4-binary-foldtmm-256-offsetsd\endcsname{0.0029}
\expandafter\def\csname res:acc-ecfp4-binary-foldtmm-256-over-fpsketch\endcsname{2.3}
\expandafter\def\csname res:acc-ecfp4-binary-foldtmm-256-q001\endcsname{\ensuremath{-}0.0023}
\expandafter\def\csname res:acc-ecfp4-binary-foldtmm-256-q999\endcsname{0.19}
\expandafter\def\csname res:acc-ecfp4-binary-foldtmm-256-q9999abs\endcsname{0.22}
\expandafter\def\csname res:acc-ecfp4-binary-foldtmm-256-rmse\endcsname{0.082}
\expandafter\def\csname res:acc-ecfp4-binary-foldtmm-256-rmsesqrtd\endcsname{1.3}
\expandafter\def\csname res:acc-ecfp4-binary-foldtmm-256-spec\endcsname{0.67}
\expandafter\def\csname res:acc-ecfp4-binary-foldtmm-256-specaff\endcsname{0.10}
\expandafter\def\csname res:acc-ecfp4-binary-foldtmm-4096-bias\endcsname{0.0046}
\expandafter\def\csname res:acc-ecfp4-binary-foldtmm-4096-offsetsd\endcsname{0.00056}
\expandafter\def\csname res:acc-ecfp4-binary-foldtmm-4096-over-fpsketch\endcsname{1.0}
\expandafter\def\csname res:acc-ecfp4-binary-foldtmm-4096-q001\endcsname{\ensuremath{-}0.0059}
\expandafter\def\csname res:acc-ecfp4-binary-foldtmm-4096-q999\endcsname{0.044}
\expandafter\def\csname res:acc-ecfp4-binary-foldtmm-4096-q9999abs\endcsname{0.056}
\expandafter\def\csname res:acc-ecfp4-binary-foldtmm-4096-rmse\endcsname{0.0089}
\expandafter\def\csname res:acc-ecfp4-binary-foldtmm-4096-rmsesqrtd\endcsname{0.57}
\expandafter\def\csname res:acc-ecfp4-binary-foldtmm-4096-spec\endcsname{0.048}
\expandafter\def\csname res:acc-ecfp4-binary-foldtmm-4096-specaff\endcsname{0.022}
\expandafter\def\csname res:acc-ecfp4-binary-foldtmm-512-bias\endcsname{0.037}
\expandafter\def\csname res:acc-ecfp4-binary-foldtmm-512-offsetsd\endcsname{0.0021}
\expandafter\def\csname res:acc-ecfp4-binary-foldtmm-512-over-fpsketch\endcsname{1.7}
\expandafter\def\csname res:acc-ecfp4-binary-foldtmm-512-q001\endcsname{\ensuremath{-}0.0092}
\expandafter\def\csname res:acc-ecfp4-binary-foldtmm-512-q999\endcsname{0.12}
\expandafter\def\csname res:acc-ecfp4-binary-foldtmm-512-q9999abs\endcsname{0.15}
\expandafter\def\csname res:acc-ecfp4-binary-foldtmm-512-rmse\endcsname{0.043}
\expandafter\def\csname res:acc-ecfp4-binary-foldtmm-512-rmsesqrtd\endcsname{0.98}
\expandafter\def\csname res:acc-ecfp4-binary-foldtmm-512-spec\endcsname{0.34}
\expandafter\def\csname res:acc-ecfp4-binary-foldtmm-512-specaff\endcsname{0.066}
\expandafter\def\csname res:acc-ecfp4-binary-foldtmm-8192-bias\endcsname{0.0022}
\expandafter\def\csname res:acc-ecfp4-binary-foldtmm-8192-offsetsd\endcsname{0.00016}
\expandafter\def\csname res:acc-ecfp4-binary-foldtmm-8192-over-fpsketch\endcsname{0.9}
\expandafter\def\csname res:acc-ecfp4-binary-foldtmm-8192-q001\endcsname{\ensuremath{-}0.0018}
\expandafter\def\csname res:acc-ecfp4-binary-foldtmm-8192-q999\endcsname{0.032}
\expandafter\def\csname res:acc-ecfp4-binary-foldtmm-8192-q9999abs\endcsname{0.043}
\expandafter\def\csname res:acc-ecfp4-binary-foldtmm-8192-rmse\endcsname{0.0057}
\expandafter\def\csname res:acc-ecfp4-binary-foldtmm-8192-rmsesqrtd\endcsname{0.51}
\expandafter\def\csname res:acc-ecfp4-binary-foldtmm-8192-spec\endcsname{0.026}
\expandafter\def\csname res:acc-ecfp4-binary-foldtmm-8192-specaff\endcsname{0.014}
\expandafter\def\csname res:acc-ecfp4-binary-foldtmm-beats-fpsketch-from\endcsname{4096}
\expandafter\def\csname res:acc-ecfp4-binary-fpsketch-1024-bias\endcsname{\ensuremath{-}0.0015}
\expandafter\def\csname res:acc-ecfp4-binary-fpsketch-1024-offsetsd\endcsname{0.0043}
\expandafter\def\csname res:acc-ecfp4-binary-fpsketch-1024-over-fpsketch\endcsname{1.0}
\expandafter\def\csname res:acc-ecfp4-binary-fpsketch-1024-q001\endcsname{\ensuremath{-}0.055}
\expandafter\def\csname res:acc-ecfp4-binary-fpsketch-1024-q999\endcsname{0.055}
\expandafter\def\csname res:acc-ecfp4-binary-fpsketch-1024-q9999abs\endcsname{0.072}
\expandafter\def\csname res:acc-ecfp4-binary-fpsketch-1024-rmse\endcsname{0.018}
\expandafter\def\csname res:acc-ecfp4-binary-fpsketch-1024-rmsesqrtd\endcsname{0.58}
\expandafter\def\csname res:acc-ecfp4-binary-fpsketch-1024-spec\endcsname{0.076}
\expandafter\def\csname res:acc-ecfp4-binary-fpsketch-1024-specaff\endcsname{0.058}
\expandafter\def\csname res:acc-ecfp4-binary-fpsketch-128-bias\endcsname{0.00039}
\expandafter\def\csname res:acc-ecfp4-binary-fpsketch-128-offsetsd\endcsname{0.013}
\expandafter\def\csname res:acc-ecfp4-binary-fpsketch-128-over-fpsketch\endcsname{1.0}
\expandafter\def\csname res:acc-ecfp4-binary-fpsketch-128-q001\endcsname{\ensuremath{-}0.14}
\expandafter\def\csname res:acc-ecfp4-binary-fpsketch-128-q999\endcsname{0.17}
\expandafter\def\csname res:acc-ecfp4-binary-fpsketch-128-q9999abs\endcsname{0.21}
\expandafter\def\csname res:acc-ecfp4-binary-fpsketch-128-rmse\endcsname{0.052}
\expandafter\def\csname res:acc-ecfp4-binary-fpsketch-128-rmsesqrtd\endcsname{0.58}
\expandafter\def\csname res:acc-ecfp4-binary-fpsketch-128-spec\endcsname{0.21}
\expandafter\def\csname res:acc-ecfp4-binary-fpsketch-128-specaff\endcsname{0.17}
\expandafter\def\csname res:acc-ecfp4-binary-fpsketch-2048-bias\endcsname{\ensuremath{-}0.00065}
\expandafter\def\csname res:acc-ecfp4-binary-fpsketch-2048-offsetsd\endcsname{0.0025}
\expandafter\def\csname res:acc-ecfp4-binary-fpsketch-2048-over-fpsketch\endcsname{1.0}
\expandafter\def\csname res:acc-ecfp4-binary-fpsketch-2048-q001\endcsname{\ensuremath{-}0.040}
\expandafter\def\csname res:acc-ecfp4-binary-fpsketch-2048-q999\endcsname{0.040}
\expandafter\def\csname res:acc-ecfp4-binary-fpsketch-2048-q9999abs\endcsname{0.052}
\expandafter\def\csname res:acc-ecfp4-binary-fpsketch-2048-rmse\endcsname{0.013}
\expandafter\def\csname res:acc-ecfp4-binary-fpsketch-2048-rmsesqrtd\endcsname{0.58}
\expandafter\def\csname res:acc-ecfp4-binary-fpsketch-2048-spec\endcsname{0.051}
\expandafter\def\csname res:acc-ecfp4-binary-fpsketch-2048-specaff\endcsname{0.042}
\expandafter\def\csname res:acc-ecfp4-binary-fpsketch-256-bias\endcsname{0.0016}
\expandafter\def\csname res:acc-ecfp4-binary-fpsketch-256-offsetsd\endcsname{0.0068}
\expandafter\def\csname res:acc-ecfp4-binary-fpsketch-256-over-fpsketch\endcsname{1.0}
\expandafter\def\csname res:acc-ecfp4-binary-fpsketch-256-q001\endcsname{\ensuremath{-}0.10}
\expandafter\def\csname res:acc-ecfp4-binary-fpsketch-256-q999\endcsname{0.12}
\expandafter\def\csname res:acc-ecfp4-binary-fpsketch-256-q9999abs\endcsname{0.14}
\expandafter\def\csname res:acc-ecfp4-binary-fpsketch-256-rmse\endcsname{0.036}
\expandafter\def\csname res:acc-ecfp4-binary-fpsketch-256-rmsesqrtd\endcsname{0.58}
\expandafter\def\csname res:acc-ecfp4-binary-fpsketch-256-spec\endcsname{0.14}
\expandafter\def\csname res:acc-ecfp4-binary-fpsketch-256-specaff\endcsname{0.12}
\expandafter\def\csname res:acc-ecfp4-binary-fpsketch-4096-bias\endcsname{\ensuremath{-}0.000068}
\expandafter\def\csname res:acc-ecfp4-binary-fpsketch-4096-offsetsd\endcsname{0.0026}
\expandafter\def\csname res:acc-ecfp4-binary-fpsketch-4096-over-fpsketch\endcsname{1.0}
\expandafter\def\csname res:acc-ecfp4-binary-fpsketch-4096-q001\endcsname{\ensuremath{-}0.028}
\expandafter\def\csname res:acc-ecfp4-binary-fpsketch-4096-q999\endcsname{0.029}
\expandafter\def\csname res:acc-ecfp4-binary-fpsketch-4096-q9999abs\endcsname{0.038}
\expandafter\def\csname res:acc-ecfp4-binary-fpsketch-4096-rmse\endcsname{0.0093}
\expandafter\def\csname res:acc-ecfp4-binary-fpsketch-4096-rmsesqrtd\endcsname{0.60}
\expandafter\def\csname res:acc-ecfp4-binary-fpsketch-4096-spec\endcsname{0.041}
\expandafter\def\csname res:acc-ecfp4-binary-fpsketch-4096-specaff\endcsname{0.030}
\expandafter\def\csname res:acc-ecfp4-binary-fpsketch-512-bias\endcsname{\ensuremath{-}0.00043}
\expandafter\def\csname res:acc-ecfp4-binary-fpsketch-512-offsetsd\endcsname{0.0054}
\expandafter\def\csname res:acc-ecfp4-binary-fpsketch-512-over-fpsketch\endcsname{1.0}
\expandafter\def\csname res:acc-ecfp4-binary-fpsketch-512-q001\endcsname{\ensuremath{-}0.075}
\expandafter\def\csname res:acc-ecfp4-binary-fpsketch-512-q999\endcsname{0.080}
\expandafter\def\csname res:acc-ecfp4-binary-fpsketch-512-q9999abs\endcsname{0.10}
\expandafter\def\csname res:acc-ecfp4-binary-fpsketch-512-rmse\endcsname{0.025}
\expandafter\def\csname res:acc-ecfp4-binary-fpsketch-512-rmsesqrtd\endcsname{0.58}
\expandafter\def\csname res:acc-ecfp4-binary-fpsketch-512-spec\endcsname{0.097}
\expandafter\def\csname res:acc-ecfp4-binary-fpsketch-512-specaff\endcsname{0.083}
\expandafter\def\csname res:acc-ecfp4-binary-fpsketch-8192-bias\endcsname{\ensuremath{-}0.00037}
\expandafter\def\csname res:acc-ecfp4-binary-fpsketch-8192-offsetsd\endcsname{0.0017}
\expandafter\def\csname res:acc-ecfp4-binary-fpsketch-8192-over-fpsketch\endcsname{1.0}
\expandafter\def\csname res:acc-ecfp4-binary-fpsketch-8192-q001\endcsname{\ensuremath{-}0.021}
\expandafter\def\csname res:acc-ecfp4-binary-fpsketch-8192-q999\endcsname{0.021}
\expandafter\def\csname res:acc-ecfp4-binary-fpsketch-8192-q9999abs\endcsname{0.028}
\expandafter\def\csname res:acc-ecfp4-binary-fpsketch-8192-rmse\endcsname{0.0065}
\expandafter\def\csname res:acc-ecfp4-binary-fpsketch-8192-rmsesqrtd\endcsname{0.59}
\expandafter\def\csname res:acc-ecfp4-binary-fpsketch-8192-spec\endcsname{0.027}
\expandafter\def\csname res:acc-ecfp4-binary-fpsketch-8192-specaff\endcsname{0.021}
\expandafter\def\csname res:acc-ecfp4-binary-fpsketch-maxabsbias\endcsname{0.0016}
\expandafter\def\csname res:acc-ecfp4-binary-fpsketch-over-minhash-max\endcsname{2.0}
\expandafter\def\csname res:acc-ecfp4-binary-fpsketch-over-minhash-min\endcsname{1.9}
\expandafter\def\csname res:acc-ecfp4-binary-fpsketch-rmsesqrtd-max\endcsname{0.60}
\expandafter\def\csname res:acc-ecfp4-binary-fpsketch-rmsesqrtd-min\endcsname{0.58}
\expandafter\def\csname res:acc-ecfp4-binary-fpsketchm1-1024-bias\endcsname{0.000080}
\expandafter\def\csname res:acc-ecfp4-binary-fpsketchm1-1024-offsetsd\endcsname{0.0048}
\expandafter\def\csname res:acc-ecfp4-binary-fpsketchm1-1024-over-fpsketch\endcsname{1.0}
\expandafter\def\csname res:acc-ecfp4-binary-fpsketchm1-1024-q001\endcsname{\ensuremath{-}0.059}
\expandafter\def\csname res:acc-ecfp4-binary-fpsketchm1-1024-q999\endcsname{0.063}
\expandafter\def\csname res:acc-ecfp4-binary-fpsketchm1-1024-q9999abs\endcsname{0.084}
\expandafter\def\csname res:acc-ecfp4-binary-fpsketchm1-1024-rmse\endcsname{0.018}
\expandafter\def\csname res:acc-ecfp4-binary-fpsketchm1-1024-rmsesqrtd\endcsname{0.59}
\expandafter\def\csname res:acc-ecfp4-binary-fpsketchm1-1024-spec\endcsname{0.078}
\expandafter\def\csname res:acc-ecfp4-binary-fpsketchm1-1024-specaff\endcsname{0.061}
\expandafter\def\csname res:acc-ecfp4-binary-fpsketchm1-128-bias\endcsname{0.0011}
\expandafter\def\csname res:acc-ecfp4-binary-fpsketchm1-128-offsetsd\endcsname{0.0055}
\expandafter\def\csname res:acc-ecfp4-binary-fpsketchm1-128-over-fpsketch\endcsname{1.0}
\expandafter\def\csname res:acc-ecfp4-binary-fpsketchm1-128-q001\endcsname{\ensuremath{-}0.14}
\expandafter\def\csname res:acc-ecfp4-binary-fpsketchm1-128-q999\endcsname{0.17}
\expandafter\def\csname res:acc-ecfp4-binary-fpsketchm1-128-q9999abs\endcsname{0.21}
\expandafter\def\csname res:acc-ecfp4-binary-fpsketchm1-128-rmse\endcsname{0.050}
\expandafter\def\csname res:acc-ecfp4-binary-fpsketchm1-128-rmsesqrtd\endcsname{0.57}
\expandafter\def\csname res:acc-ecfp4-binary-fpsketchm1-128-spec\endcsname{0.19}
\expandafter\def\csname res:acc-ecfp4-binary-fpsketchm1-128-specaff\endcsname{0.18}
\expandafter\def\csname res:acc-ecfp4-binary-fpsketchm1-2048-bias\endcsname{\ensuremath{-}0.000077}
\expandafter\def\csname res:acc-ecfp4-binary-fpsketchm1-2048-offsetsd\endcsname{0.0017}
\expandafter\def\csname res:acc-ecfp4-binary-fpsketchm1-2048-over-fpsketch\endcsname{1.0}
\expandafter\def\csname res:acc-ecfp4-binary-fpsketchm1-2048-q001\endcsname{\ensuremath{-}0.045}
\expandafter\def\csname res:acc-ecfp4-binary-fpsketchm1-2048-q999\endcsname{0.046}
\expandafter\def\csname res:acc-ecfp4-binary-fpsketchm1-2048-q9999abs\endcsname{0.063}
\expandafter\def\csname res:acc-ecfp4-binary-fpsketchm1-2048-rmse\endcsname{0.013}
\expandafter\def\csname res:acc-ecfp4-binary-fpsketchm1-2048-rmsesqrtd\endcsname{0.57}
\expandafter\def\csname res:acc-ecfp4-binary-fpsketchm1-2048-spec\endcsname{0.046}
\expandafter\def\csname res:acc-ecfp4-binary-fpsketchm1-2048-specaff\endcsname{0.041}
\expandafter\def\csname res:acc-ecfp4-binary-fpsketchm1-256-bias\endcsname{\ensuremath{-}0.0018}
\expandafter\def\csname res:acc-ecfp4-binary-fpsketchm1-256-offsetsd\endcsname{0.0076}
\expandafter\def\csname res:acc-ecfp4-binary-fpsketchm1-256-over-fpsketch\endcsname{1.0}
\expandafter\def\csname res:acc-ecfp4-binary-fpsketchm1-256-q001\endcsname{\ensuremath{-}0.11}
\expandafter\def\csname res:acc-ecfp4-binary-fpsketchm1-256-q999\endcsname{0.12}
\expandafter\def\csname res:acc-ecfp4-binary-fpsketchm1-256-q9999abs\endcsname{0.15}
\expandafter\def\csname res:acc-ecfp4-binary-fpsketchm1-256-rmse\endcsname{0.036}
\expandafter\def\csname res:acc-ecfp4-binary-fpsketchm1-256-rmsesqrtd\endcsname{0.57}
\expandafter\def\csname res:acc-ecfp4-binary-fpsketchm1-256-spec\endcsname{0.14}
\expandafter\def\csname res:acc-ecfp4-binary-fpsketchm1-256-specaff\endcsname{0.12}
\expandafter\def\csname res:acc-ecfp4-binary-fpsketchm1-4096-bias\endcsname{\ensuremath{-}0.00012}
\expandafter\def\csname res:acc-ecfp4-binary-fpsketchm1-4096-offsetsd\endcsname{0.0014}
\expandafter\def\csname res:acc-ecfp4-binary-fpsketchm1-4096-over-fpsketch\endcsname{1.0}
\expandafter\def\csname res:acc-ecfp4-binary-fpsketchm1-4096-q001\endcsname{\ensuremath{-}0.035}
\expandafter\def\csname res:acc-ecfp4-binary-fpsketchm1-4096-q999\endcsname{0.036}
\expandafter\def\csname res:acc-ecfp4-binary-fpsketchm1-4096-q9999abs\endcsname{0.051}
\expandafter\def\csname res:acc-ecfp4-binary-fpsketchm1-4096-rmse\endcsname{0.0091}
\expandafter\def\csname res:acc-ecfp4-binary-fpsketchm1-4096-rmsesqrtd\endcsname{0.58}
\expandafter\def\csname res:acc-ecfp4-binary-fpsketchm1-4096-spec\endcsname{0.036}
\expandafter\def\csname res:acc-ecfp4-binary-fpsketchm1-4096-specaff\endcsname{0.031}
\expandafter\def\csname res:acc-ecfp4-binary-fpsketchm1-512-bias\endcsname{\ensuremath{-}0.000049}
\expandafter\def\csname res:acc-ecfp4-binary-fpsketchm1-512-offsetsd\endcsname{0.0053}
\expandafter\def\csname res:acc-ecfp4-binary-fpsketchm1-512-over-fpsketch\endcsname{1.0}
\expandafter\def\csname res:acc-ecfp4-binary-fpsketchm1-512-q001\endcsname{\ensuremath{-}0.079}
\expandafter\def\csname res:acc-ecfp4-binary-fpsketchm1-512-q999\endcsname{0.086}
\expandafter\def\csname res:acc-ecfp4-binary-fpsketchm1-512-q9999abs\endcsname{0.11}
\expandafter\def\csname res:acc-ecfp4-binary-fpsketchm1-512-rmse\endcsname{0.026}
\expandafter\def\csname res:acc-ecfp4-binary-fpsketchm1-512-rmsesqrtd\endcsname{0.58}
\expandafter\def\csname res:acc-ecfp4-binary-fpsketchm1-512-spec\endcsname{0.10}
\expandafter\def\csname res:acc-ecfp4-binary-fpsketchm1-512-specaff\endcsname{0.087}
\expandafter\def\csname res:acc-ecfp4-binary-fpsketchm1-8192-bias\endcsname{\ensuremath{-}0.00033}
\expandafter\def\csname res:acc-ecfp4-binary-fpsketchm1-8192-offsetsd\endcsname{0.0010}
\expandafter\def\csname res:acc-ecfp4-binary-fpsketchm1-8192-over-fpsketch\endcsname{1.0}
\expandafter\def\csname res:acc-ecfp4-binary-fpsketchm1-8192-q001\endcsname{\ensuremath{-}0.029}
\expandafter\def\csname res:acc-ecfp4-binary-fpsketchm1-8192-q999\endcsname{0.029}
\expandafter\def\csname res:acc-ecfp4-binary-fpsketchm1-8192-q9999abs\endcsname{0.042}
\expandafter\def\csname res:acc-ecfp4-binary-fpsketchm1-8192-rmse\endcsname{0.0067}
\expandafter\def\csname res:acc-ecfp4-binary-fpsketchm1-8192-rmsesqrtd\endcsname{0.61}
\expandafter\def\csname res:acc-ecfp4-binary-fpsketchm1-8192-spec\endcsname{0.028}
\expandafter\def\csname res:acc-ecfp4-binary-fpsketchm1-8192-specaff\endcsname{0.024}
\expandafter\def\csname res:acc-ecfp4-binary-fpsketchm16-1024-bias\endcsname{0.0018}
\expandafter\def\csname res:acc-ecfp4-binary-fpsketchm16-1024-offsetsd\endcsname{0.0033}
\expandafter\def\csname res:acc-ecfp4-binary-fpsketchm16-1024-over-fpsketch\endcsname{1.0}
\expandafter\def\csname res:acc-ecfp4-binary-fpsketchm16-1024-q001\endcsname{\ensuremath{-}0.052}
\expandafter\def\csname res:acc-ecfp4-binary-fpsketchm16-1024-q999\endcsname{0.059}
\expandafter\def\csname res:acc-ecfp4-binary-fpsketchm16-1024-q9999abs\endcsname{0.072}
\expandafter\def\csname res:acc-ecfp4-binary-fpsketchm16-1024-rmse\endcsname{0.018}
\expandafter\def\csname res:acc-ecfp4-binary-fpsketchm16-1024-rmsesqrtd\endcsname{0.58}
\expandafter\def\csname res:acc-ecfp4-binary-fpsketchm16-1024-spec\endcsname{0.075}
\expandafter\def\csname res:acc-ecfp4-binary-fpsketchm16-1024-specaff\endcsname{0.061}
\expandafter\def\csname res:acc-ecfp4-binary-fpsketchm16-128-bias\endcsname{0.0040}
\expandafter\def\csname res:acc-ecfp4-binary-fpsketchm16-128-offsetsd\endcsname{0.012}
\expandafter\def\csname res:acc-ecfp4-binary-fpsketchm16-128-over-fpsketch\endcsname{1.0}
\expandafter\def\csname res:acc-ecfp4-binary-fpsketchm16-128-q001\endcsname{\ensuremath{-}0.14}
\expandafter\def\csname res:acc-ecfp4-binary-fpsketchm16-128-q999\endcsname{0.17}
\expandafter\def\csname res:acc-ecfp4-binary-fpsketchm16-128-q9999abs\endcsname{0.21}
\expandafter\def\csname res:acc-ecfp4-binary-fpsketchm16-128-rmse\endcsname{0.052}
\expandafter\def\csname res:acc-ecfp4-binary-fpsketchm16-128-rmsesqrtd\endcsname{0.59}
\expandafter\def\csname res:acc-ecfp4-binary-fpsketchm16-128-spec\endcsname{0.22}
\expandafter\def\csname res:acc-ecfp4-binary-fpsketchm16-128-specaff\endcsname{0.18}
\expandafter\def\csname res:acc-ecfp4-binary-fpsketchm16-2048-bias\endcsname{0.00093}
\expandafter\def\csname res:acc-ecfp4-binary-fpsketchm16-2048-offsetsd\endcsname{0.0015}
\expandafter\def\csname res:acc-ecfp4-binary-fpsketchm16-2048-over-fpsketch\endcsname{1.0}
\expandafter\def\csname res:acc-ecfp4-binary-fpsketchm16-2048-q001\endcsname{\ensuremath{-}0.037}
\expandafter\def\csname res:acc-ecfp4-binary-fpsketchm16-2048-q999\endcsname{0.041}
\expandafter\def\csname res:acc-ecfp4-binary-fpsketchm16-2048-q9999abs\endcsname{0.050}
\expandafter\def\csname res:acc-ecfp4-binary-fpsketchm16-2048-rmse\endcsname{0.013}
\expandafter\def\csname res:acc-ecfp4-binary-fpsketchm16-2048-rmsesqrtd\endcsname{0.57}
\expandafter\def\csname res:acc-ecfp4-binary-fpsketchm16-2048-spec\endcsname{0.048}
\expandafter\def\csname res:acc-ecfp4-binary-fpsketchm16-2048-specaff\endcsname{0.041}
\expandafter\def\csname res:acc-ecfp4-binary-fpsketchm16-256-bias\endcsname{0.0037}
\expandafter\def\csname res:acc-ecfp4-binary-fpsketchm16-256-offsetsd\endcsname{0.0076}
\expandafter\def\csname res:acc-ecfp4-binary-fpsketchm16-256-over-fpsketch\endcsname{1.0}
\expandafter\def\csname res:acc-ecfp4-binary-fpsketchm16-256-q001\endcsname{\ensuremath{-}0.100}
\expandafter\def\csname res:acc-ecfp4-binary-fpsketchm16-256-q999\endcsname{0.12}
\expandafter\def\csname res:acc-ecfp4-binary-fpsketchm16-256-q9999abs\endcsname{0.15}
\expandafter\def\csname res:acc-ecfp4-binary-fpsketchm16-256-rmse\endcsname{0.036}
\expandafter\def\csname res:acc-ecfp4-binary-fpsketchm16-256-rmsesqrtd\endcsname{0.58}
\expandafter\def\csname res:acc-ecfp4-binary-fpsketchm16-256-spec\endcsname{0.15}
\expandafter\def\csname res:acc-ecfp4-binary-fpsketchm16-256-specaff\endcsname{0.12}
\expandafter\def\csname res:acc-ecfp4-binary-fpsketchm16-4096-bias\endcsname{0.00036}
\expandafter\def\csname res:acc-ecfp4-binary-fpsketchm16-4096-offsetsd\endcsname{0.0017}
\expandafter\def\csname res:acc-ecfp4-binary-fpsketchm16-4096-over-fpsketch\endcsname{1.0}
\expandafter\def\csname res:acc-ecfp4-binary-fpsketchm16-4096-q001\endcsname{\ensuremath{-}0.027}
\expandafter\def\csname res:acc-ecfp4-binary-fpsketchm16-4096-q999\endcsname{0.028}
\expandafter\def\csname res:acc-ecfp4-binary-fpsketchm16-4096-q9999abs\endcsname{0.035}
\expandafter\def\csname res:acc-ecfp4-binary-fpsketchm16-4096-rmse\endcsname{0.0090}
\expandafter\def\csname res:acc-ecfp4-binary-fpsketchm16-4096-rmsesqrtd\endcsname{0.57}
\expandafter\def\csname res:acc-ecfp4-binary-fpsketchm16-4096-spec\endcsname{0.034}
\expandafter\def\csname res:acc-ecfp4-binary-fpsketchm16-4096-specaff\endcsname{0.029}
\expandafter\def\csname res:acc-ecfp4-binary-fpsketchm16-512-bias\endcsname{0.0020}
\expandafter\def\csname res:acc-ecfp4-binary-fpsketchm16-512-offsetsd\endcsname{0.0053}
\expandafter\def\csname res:acc-ecfp4-binary-fpsketchm16-512-over-fpsketch\endcsname{1.0}
\expandafter\def\csname res:acc-ecfp4-binary-fpsketchm16-512-q001\endcsname{\ensuremath{-}0.073}
\expandafter\def\csname res:acc-ecfp4-binary-fpsketchm16-512-q999\endcsname{0.083}
\expandafter\def\csname res:acc-ecfp4-binary-fpsketchm16-512-q9999abs\endcsname{0.10}
\expandafter\def\csname res:acc-ecfp4-binary-fpsketchm16-512-rmse\endcsname{0.026}
\expandafter\def\csname res:acc-ecfp4-binary-fpsketchm16-512-rmsesqrtd\endcsname{0.58}
\expandafter\def\csname res:acc-ecfp4-binary-fpsketchm16-512-spec\endcsname{0.10}
\expandafter\def\csname res:acc-ecfp4-binary-fpsketchm16-512-specaff\endcsname{0.086}
\expandafter\def\csname res:acc-ecfp4-binary-fpsketchm16-8192-bias\endcsname{\ensuremath{-}0.00017}
\expandafter\def\csname res:acc-ecfp4-binary-fpsketchm16-8192-offsetsd\endcsname{0.0011}
\expandafter\def\csname res:acc-ecfp4-binary-fpsketchm16-8192-over-fpsketch\endcsname{1.0}
\expandafter\def\csname res:acc-ecfp4-binary-fpsketchm16-8192-q001\endcsname{\ensuremath{-}0.020}
\expandafter\def\csname res:acc-ecfp4-binary-fpsketchm16-8192-q999\endcsname{0.020}
\expandafter\def\csname res:acc-ecfp4-binary-fpsketchm16-8192-q9999abs\endcsname{0.025}
\expandafter\def\csname res:acc-ecfp4-binary-fpsketchm16-8192-rmse\endcsname{0.0064}
\expandafter\def\csname res:acc-ecfp4-binary-fpsketchm16-8192-rmsesqrtd\endcsname{0.57}
\expandafter\def\csname res:acc-ecfp4-binary-fpsketchm16-8192-spec\endcsname{0.025}
\expandafter\def\csname res:acc-ecfp4-binary-fpsketchm16-8192-specaff\endcsname{0.020}
\expandafter\def\csname res:acc-ecfp4-binary-fpsketchm2-1024-bias\endcsname{\ensuremath{-}0.00070}
\expandafter\def\csname res:acc-ecfp4-binary-fpsketchm2-1024-offsetsd\endcsname{0.0037}
\expandafter\def\csname res:acc-ecfp4-binary-fpsketchm2-1024-over-fpsketch\endcsname{1.0}
\expandafter\def\csname res:acc-ecfp4-binary-fpsketchm2-1024-q001\endcsname{\ensuremath{-}0.056}
\expandafter\def\csname res:acc-ecfp4-binary-fpsketchm2-1024-q999\endcsname{0.058}
\expandafter\def\csname res:acc-ecfp4-binary-fpsketchm2-1024-q9999abs\endcsname{0.075}
\expandafter\def\csname res:acc-ecfp4-binary-fpsketchm2-1024-rmse\endcsname{0.018}
\expandafter\def\csname res:acc-ecfp4-binary-fpsketchm2-1024-rmsesqrtd\endcsname{0.58}
\expandafter\def\csname res:acc-ecfp4-binary-fpsketchm2-1024-spec\endcsname{0.074}
\expandafter\def\csname res:acc-ecfp4-binary-fpsketchm2-1024-specaff\endcsname{0.060}
\expandafter\def\csname res:acc-ecfp4-binary-fpsketchm2-128-bias\endcsname{0.0017}
\expandafter\def\csname res:acc-ecfp4-binary-fpsketchm2-128-offsetsd\endcsname{0.012}
\expandafter\def\csname res:acc-ecfp4-binary-fpsketchm2-128-over-fpsketch\endcsname{1.0}
\expandafter\def\csname res:acc-ecfp4-binary-fpsketchm2-128-q001\endcsname{\ensuremath{-}0.14}
\expandafter\def\csname res:acc-ecfp4-binary-fpsketchm2-128-q999\endcsname{0.17}
\expandafter\def\csname res:acc-ecfp4-binary-fpsketchm2-128-q9999abs\endcsname{0.21}
\expandafter\def\csname res:acc-ecfp4-binary-fpsketchm2-128-rmse\endcsname{0.051}
\expandafter\def\csname res:acc-ecfp4-binary-fpsketchm2-128-rmsesqrtd\endcsname{0.58}
\expandafter\def\csname res:acc-ecfp4-binary-fpsketchm2-128-spec\endcsname{0.22}
\expandafter\def\csname res:acc-ecfp4-binary-fpsketchm2-128-specaff\endcsname{0.18}
\expandafter\def\csname res:acc-ecfp4-binary-fpsketchm2-2048-bias\endcsname{\ensuremath{-}0.00021}
\expandafter\def\csname res:acc-ecfp4-binary-fpsketchm2-2048-offsetsd\endcsname{0.0039}
\expandafter\def\csname res:acc-ecfp4-binary-fpsketchm2-2048-over-fpsketch\endcsname{1.0}
\expandafter\def\csname res:acc-ecfp4-binary-fpsketchm2-2048-q001\endcsname{\ensuremath{-}0.041}
\expandafter\def\csname res:acc-ecfp4-binary-fpsketchm2-2048-q999\endcsname{0.042}
\expandafter\def\csname res:acc-ecfp4-binary-fpsketchm2-2048-q9999abs\endcsname{0.056}
\expandafter\def\csname res:acc-ecfp4-binary-fpsketchm2-2048-rmse\endcsname{0.013}
\expandafter\def\csname res:acc-ecfp4-binary-fpsketchm2-2048-rmsesqrtd\endcsname{0.59}
\expandafter\def\csname res:acc-ecfp4-binary-fpsketchm2-2048-spec\endcsname{0.057}
\expandafter\def\csname res:acc-ecfp4-binary-fpsketchm2-2048-specaff\endcsname{0.043}
\expandafter\def\csname res:acc-ecfp4-binary-fpsketchm2-256-bias\endcsname{\ensuremath{-}0.00040}
\expandafter\def\csname res:acc-ecfp4-binary-fpsketchm2-256-offsetsd\endcsname{0.0052}
\expandafter\def\csname res:acc-ecfp4-binary-fpsketchm2-256-over-fpsketch\endcsname{1.0}
\expandafter\def\csname res:acc-ecfp4-binary-fpsketchm2-256-q001\endcsname{\ensuremath{-}0.11}
\expandafter\def\csname res:acc-ecfp4-binary-fpsketchm2-256-q999\endcsname{0.12}
\expandafter\def\csname res:acc-ecfp4-binary-fpsketchm2-256-q9999abs\endcsname{0.14}
\expandafter\def\csname res:acc-ecfp4-binary-fpsketchm2-256-rmse\endcsname{0.036}
\expandafter\def\csname res:acc-ecfp4-binary-fpsketchm2-256-rmsesqrtd\endcsname{0.57}
\expandafter\def\csname res:acc-ecfp4-binary-fpsketchm2-256-spec\endcsname{0.14}
\expandafter\def\csname res:acc-ecfp4-binary-fpsketchm2-256-specaff\endcsname{0.12}
\expandafter\def\csname res:acc-ecfp4-binary-fpsketchm2-4096-bias\endcsname{\ensuremath{-}0.00084}
\expandafter\def\csname res:acc-ecfp4-binary-fpsketchm2-4096-offsetsd\endcsname{0.0026}
\expandafter\def\csname res:acc-ecfp4-binary-fpsketchm2-4096-over-fpsketch\endcsname{1.0}
\expandafter\def\csname res:acc-ecfp4-binary-fpsketchm2-4096-q001\endcsname{\ensuremath{-}0.031}
\expandafter\def\csname res:acc-ecfp4-binary-fpsketchm2-4096-q999\endcsname{0.030}
\expandafter\def\csname res:acc-ecfp4-binary-fpsketchm2-4096-q9999abs\endcsname{0.041}
\expandafter\def\csname res:acc-ecfp4-binary-fpsketchm2-4096-rmse\endcsname{0.0092}
\expandafter\def\csname res:acc-ecfp4-binary-fpsketchm2-4096-rmsesqrtd\endcsname{0.59}
\expandafter\def\csname res:acc-ecfp4-binary-fpsketchm2-4096-spec\endcsname{0.039}
\expandafter\def\csname res:acc-ecfp4-binary-fpsketchm2-4096-specaff\endcsname{0.029}
\expandafter\def\csname res:acc-ecfp4-binary-fpsketchm2-512-bias\endcsname{\ensuremath{-}0.0019}
\expandafter\def\csname res:acc-ecfp4-binary-fpsketchm2-512-offsetsd\endcsname{0.0064}
\expandafter\def\csname res:acc-ecfp4-binary-fpsketchm2-512-over-fpsketch\endcsname{1.0}
\expandafter\def\csname res:acc-ecfp4-binary-fpsketchm2-512-q001\endcsname{\ensuremath{-}0.077}
\expandafter\def\csname res:acc-ecfp4-binary-fpsketchm2-512-q999\endcsname{0.079}
\expandafter\def\csname res:acc-ecfp4-binary-fpsketchm2-512-q9999abs\endcsname{0.10}
\expandafter\def\csname res:acc-ecfp4-binary-fpsketchm2-512-rmse\endcsname{0.025}
\expandafter\def\csname res:acc-ecfp4-binary-fpsketchm2-512-rmsesqrtd\endcsname{0.58}
\expandafter\def\csname res:acc-ecfp4-binary-fpsketchm2-512-spec\endcsname{0.10}
\expandafter\def\csname res:acc-ecfp4-binary-fpsketchm2-512-specaff\endcsname{0.081}
\expandafter\def\csname res:acc-ecfp4-binary-fpsketchm2-8192-bias\endcsname{\ensuremath{-}0.00017}
\expandafter\def\csname res:acc-ecfp4-binary-fpsketchm2-8192-offsetsd\endcsname{0.0018}
\expandafter\def\csname res:acc-ecfp4-binary-fpsketchm2-8192-over-fpsketch\endcsname{1.0}
\expandafter\def\csname res:acc-ecfp4-binary-fpsketchm2-8192-q001\endcsname{\ensuremath{-}0.023}
\expandafter\def\csname res:acc-ecfp4-binary-fpsketchm2-8192-q999\endcsname{0.023}
\expandafter\def\csname res:acc-ecfp4-binary-fpsketchm2-8192-q9999abs\endcsname{0.032}
\expandafter\def\csname res:acc-ecfp4-binary-fpsketchm2-8192-rmse\endcsname{0.0066}
\expandafter\def\csname res:acc-ecfp4-binary-fpsketchm2-8192-rmsesqrtd\endcsname{0.60}
\expandafter\def\csname res:acc-ecfp4-binary-fpsketchm2-8192-spec\endcsname{0.029}
\expandafter\def\csname res:acc-ecfp4-binary-fpsketchm2-8192-specaff\endcsname{0.022}
\expandafter\def\csname res:acc-ecfp4-binary-fpsketchm8-1024-bias\endcsname{\ensuremath{-}0.00018}
\expandafter\def\csname res:acc-ecfp4-binary-fpsketchm8-1024-offsetsd\endcsname{0.0040}
\expandafter\def\csname res:acc-ecfp4-binary-fpsketchm8-1024-over-fpsketch\endcsname{1.0}
\expandafter\def\csname res:acc-ecfp4-binary-fpsketchm8-1024-q001\endcsname{\ensuremath{-}0.054}
\expandafter\def\csname res:acc-ecfp4-binary-fpsketchm8-1024-q999\endcsname{0.056}
\expandafter\def\csname res:acc-ecfp4-binary-fpsketchm8-1024-q9999abs\endcsname{0.072}
\expandafter\def\csname res:acc-ecfp4-binary-fpsketchm8-1024-rmse\endcsname{0.018}
\expandafter\def\csname res:acc-ecfp4-binary-fpsketchm8-1024-rmsesqrtd\endcsname{0.58}
\expandafter\def\csname res:acc-ecfp4-binary-fpsketchm8-1024-spec\endcsname{0.075}
\expandafter\def\csname res:acc-ecfp4-binary-fpsketchm8-1024-specaff\endcsname{0.059}
\expandafter\def\csname res:acc-ecfp4-binary-fpsketchm8-128-bias\endcsname{0.00052}
\expandafter\def\csname res:acc-ecfp4-binary-fpsketchm8-128-offsetsd\endcsname{0.0092}
\expandafter\def\csname res:acc-ecfp4-binary-fpsketchm8-128-over-fpsketch\endcsname{1.0}
\expandafter\def\csname res:acc-ecfp4-binary-fpsketchm8-128-q001\endcsname{\ensuremath{-}0.14}
\expandafter\def\csname res:acc-ecfp4-binary-fpsketchm8-128-q999\endcsname{0.17}
\expandafter\def\csname res:acc-ecfp4-binary-fpsketchm8-128-q9999abs\endcsname{0.20}
\expandafter\def\csname res:acc-ecfp4-binary-fpsketchm8-128-rmse\endcsname{0.051}
\expandafter\def\csname res:acc-ecfp4-binary-fpsketchm8-128-rmsesqrtd\endcsname{0.58}
\expandafter\def\csname res:acc-ecfp4-binary-fpsketchm8-128-spec\endcsname{0.19}
\expandafter\def\csname res:acc-ecfp4-binary-fpsketchm8-128-specaff\endcsname{0.18}
\expandafter\def\csname res:acc-ecfp4-binary-fpsketchm8-2048-bias\endcsname{\ensuremath{-}0.0011}
\expandafter\def\csname res:acc-ecfp4-binary-fpsketchm8-2048-offsetsd\endcsname{0.0035}
\expandafter\def\csname res:acc-ecfp4-binary-fpsketchm8-2048-over-fpsketch\endcsname{1.0}
\expandafter\def\csname res:acc-ecfp4-binary-fpsketchm8-2048-q001\endcsname{\ensuremath{-}0.040}
\expandafter\def\csname res:acc-ecfp4-binary-fpsketchm8-2048-q999\endcsname{0.039}
\expandafter\def\csname res:acc-ecfp4-binary-fpsketchm8-2048-q9999abs\endcsname{0.051}
\expandafter\def\csname res:acc-ecfp4-binary-fpsketchm8-2048-rmse\endcsname{0.013}
\expandafter\def\csname res:acc-ecfp4-binary-fpsketchm8-2048-rmsesqrtd\endcsname{0.59}
\expandafter\def\csname res:acc-ecfp4-binary-fpsketchm8-2048-spec\endcsname{0.056}
\expandafter\def\csname res:acc-ecfp4-binary-fpsketchm8-2048-specaff\endcsname{0.041}
\expandafter\def\csname res:acc-ecfp4-binary-fpsketchm8-256-bias\endcsname{\ensuremath{-}0.00022}
\expandafter\def\csname res:acc-ecfp4-binary-fpsketchm8-256-offsetsd\endcsname{0.0087}
\expandafter\def\csname res:acc-ecfp4-binary-fpsketchm8-256-over-fpsketch\endcsname{1.0}
\expandafter\def\csname res:acc-ecfp4-binary-fpsketchm8-256-q001\endcsname{\ensuremath{-}0.10}
\expandafter\def\csname res:acc-ecfp4-binary-fpsketchm8-256-q999\endcsname{0.12}
\expandafter\def\csname res:acc-ecfp4-binary-fpsketchm8-256-q9999abs\endcsname{0.14}
\expandafter\def\csname res:acc-ecfp4-binary-fpsketchm8-256-rmse\endcsname{0.036}
\expandafter\def\csname res:acc-ecfp4-binary-fpsketchm8-256-rmsesqrtd\endcsname{0.58}
\expandafter\def\csname res:acc-ecfp4-binary-fpsketchm8-256-spec\endcsname{0.15}
\expandafter\def\csname res:acc-ecfp4-binary-fpsketchm8-256-specaff\endcsname{0.12}
\expandafter\def\csname res:acc-ecfp4-binary-fpsketchm8-4096-bias\endcsname{\ensuremath{-}0.00070}
\expandafter\def\csname res:acc-ecfp4-binary-fpsketchm8-4096-offsetsd\endcsname{0.0032}
\expandafter\def\csname res:acc-ecfp4-binary-fpsketchm8-4096-over-fpsketch\endcsname{1.0}
\expandafter\def\csname res:acc-ecfp4-binary-fpsketchm8-4096-q001\endcsname{\ensuremath{-}0.028}
\expandafter\def\csname res:acc-ecfp4-binary-fpsketchm8-4096-q999\endcsname{0.028}
\expandafter\def\csname res:acc-ecfp4-binary-fpsketchm8-4096-q9999abs\endcsname{0.037}
\expandafter\def\csname res:acc-ecfp4-binary-fpsketchm8-4096-rmse\endcsname{0.0094}
\expandafter\def\csname res:acc-ecfp4-binary-fpsketchm8-4096-rmsesqrtd\endcsname{0.60}
\expandafter\def\csname res:acc-ecfp4-binary-fpsketchm8-4096-spec\endcsname{0.043}
\expandafter\def\csname res:acc-ecfp4-binary-fpsketchm8-4096-specaff\endcsname{0.029}
\expandafter\def\csname res:acc-ecfp4-binary-fpsketchm8-512-bias\endcsname{0.00078}
\expandafter\def\csname res:acc-ecfp4-binary-fpsketchm8-512-offsetsd\endcsname{0.0052}
\expandafter\def\csname res:acc-ecfp4-binary-fpsketchm8-512-over-fpsketch\endcsname{1.0}
\expandafter\def\csname res:acc-ecfp4-binary-fpsketchm8-512-q001\endcsname{\ensuremath{-}0.074}
\expandafter\def\csname res:acc-ecfp4-binary-fpsketchm8-512-q999\endcsname{0.082}
\expandafter\def\csname res:acc-ecfp4-binary-fpsketchm8-512-q9999abs\endcsname{0.10}
\expandafter\def\csname res:acc-ecfp4-binary-fpsketchm8-512-rmse\endcsname{0.026}
\expandafter\def\csname res:acc-ecfp4-binary-fpsketchm8-512-rmsesqrtd\endcsname{0.58}
\expandafter\def\csname res:acc-ecfp4-binary-fpsketchm8-512-spec\endcsname{0.10}
\expandafter\def\csname res:acc-ecfp4-binary-fpsketchm8-512-specaff\endcsname{0.084}
\expandafter\def\csname res:acc-ecfp4-binary-fpsketchm8-8192-bias\endcsname{0.00044}
\expandafter\def\csname res:acc-ecfp4-binary-fpsketchm8-8192-offsetsd\endcsname{0.0031}
\expandafter\def\csname res:acc-ecfp4-binary-fpsketchm8-8192-over-fpsketch\endcsname{1.1}
\expandafter\def\csname res:acc-ecfp4-binary-fpsketchm8-8192-q001\endcsname{\ensuremath{-}0.019}
\expandafter\def\csname res:acc-ecfp4-binary-fpsketchm8-8192-q999\endcsname{0.021}
\expandafter\def\csname res:acc-ecfp4-binary-fpsketchm8-8192-q9999abs\endcsname{0.027}
\expandafter\def\csname res:acc-ecfp4-binary-fpsketchm8-8192-rmse\endcsname{0.0069}
\expandafter\def\csname res:acc-ecfp4-binary-fpsketchm8-8192-rmsesqrtd\endcsname{0.63}
\expandafter\def\csname res:acc-ecfp4-binary-fpsketchm8-8192-spec\endcsname{0.034}
\expandafter\def\csname res:acc-ecfp4-binary-fpsketchm8-8192-specaff\endcsname{0.021}
\expandafter\def\csname res:acc-ecfp4-binary-minhash-1024-bias\endcsname{\ensuremath{-}0.0017}
\expandafter\def\csname res:acc-ecfp4-binary-minhash-1024-offsetsd\endcsname{0.0035}
\expandafter\def\csname res:acc-ecfp4-binary-minhash-1024-over-fpsketch\endcsname{0.5}
\expandafter\def\csname res:acc-ecfp4-binary-minhash-1024-q001\endcsname{\ensuremath{-}0.030}
\expandafter\def\csname res:acc-ecfp4-binary-minhash-1024-q999\endcsname{0.027}
\expandafter\def\csname res:acc-ecfp4-binary-minhash-1024-q9999abs\endcsname{0.040}
\expandafter\def\csname res:acc-ecfp4-binary-minhash-1024-rmse\endcsname{0.0093}
\expandafter\def\csname res:acc-ecfp4-binary-minhash-1024-rmsesqrtd\endcsname{0.30}
\expandafter\def\csname res:acc-ecfp4-binary-minhash-1024-spec\endcsname{0.053}
\expandafter\def\csname res:acc-ecfp4-binary-minhash-1024-specaff\endcsname{0.036}
\expandafter\def\csname res:acc-ecfp4-binary-minhash-128-bias\endcsname{0.0028}
\expandafter\def\csname res:acc-ecfp4-binary-minhash-128-offsetsd\endcsname{0.011}
\expandafter\def\csname res:acc-ecfp4-binary-minhash-128-over-fpsketch\endcsname{0.5}
\expandafter\def\csname res:acc-ecfp4-binary-minhash-128-q001\endcsname{\ensuremath{-}0.075}
\expandafter\def\csname res:acc-ecfp4-binary-minhash-128-q999\endcsname{0.089}
\expandafter\def\csname res:acc-ecfp4-binary-minhash-128-q9999abs\endcsname{0.12}
\expandafter\def\csname res:acc-ecfp4-binary-minhash-128-rmse\endcsname{0.027}
\expandafter\def\csname res:acc-ecfp4-binary-minhash-128-rmsesqrtd\endcsname{0.31}
\expandafter\def\csname res:acc-ecfp4-binary-minhash-128-spec\endcsname{0.15}
\expandafter\def\csname res:acc-ecfp4-binary-minhash-128-specaff\endcsname{0.11}
\expandafter\def\csname res:acc-ecfp4-binary-minhash-2048-bias\endcsname{\ensuremath{-}0.00069}
\expandafter\def\csname res:acc-ecfp4-binary-minhash-2048-offsetsd\endcsname{0.0019}
\expandafter\def\csname res:acc-ecfp4-binary-minhash-2048-over-fpsketch\endcsname{0.5}
\expandafter\def\csname res:acc-ecfp4-binary-minhash-2048-q001\endcsname{\ensuremath{-}0.021}
\expandafter\def\csname res:acc-ecfp4-binary-minhash-2048-q999\endcsname{0.020}
\expandafter\def\csname res:acc-ecfp4-binary-minhash-2048-q9999abs\endcsname{0.028}
\expandafter\def\csname res:acc-ecfp4-binary-minhash-2048-rmse\endcsname{0.0065}
\expandafter\def\csname res:acc-ecfp4-binary-minhash-2048-rmsesqrtd\endcsname{0.29}
\expandafter\def\csname res:acc-ecfp4-binary-minhash-2048-spec\endcsname{0.035}
\expandafter\def\csname res:acc-ecfp4-binary-minhash-2048-specaff\endcsname{0.027}
\expandafter\def\csname res:acc-ecfp4-binary-minhash-256-bias\endcsname{0.0017}
\expandafter\def\csname res:acc-ecfp4-binary-minhash-256-offsetsd\endcsname{0.0074}
\expandafter\def\csname res:acc-ecfp4-binary-minhash-256-over-fpsketch\endcsname{0.5}
\expandafter\def\csname res:acc-ecfp4-binary-minhash-256-q001\endcsname{\ensuremath{-}0.054}
\expandafter\def\csname res:acc-ecfp4-binary-minhash-256-q999\endcsname{0.062}
\expandafter\def\csname res:acc-ecfp4-binary-minhash-256-q9999abs\endcsname{0.081}
\expandafter\def\csname res:acc-ecfp4-binary-minhash-256-rmse\endcsname{0.019}
\expandafter\def\csname res:acc-ecfp4-binary-minhash-256-rmsesqrtd\endcsname{0.31}
\expandafter\def\csname res:acc-ecfp4-binary-minhash-256-spec\endcsname{0.11}
\expandafter\def\csname res:acc-ecfp4-binary-minhash-256-specaff\endcsname{0.079}
\expandafter\def\csname res:acc-ecfp4-binary-minhash-4096-bias\endcsname{0.00057}
\expandafter\def\csname res:acc-ecfp4-binary-minhash-4096-offsetsd\endcsname{0.0020}
\expandafter\def\csname res:acc-ecfp4-binary-minhash-4096-over-fpsketch\endcsname{0.5}
\expandafter\def\csname res:acc-ecfp4-binary-minhash-4096-q001\endcsname{\ensuremath{-}0.014}
\expandafter\def\csname res:acc-ecfp4-binary-minhash-4096-q999\endcsname{0.015}
\expandafter\def\csname res:acc-ecfp4-binary-minhash-4096-q9999abs\endcsname{0.020}
\expandafter\def\csname res:acc-ecfp4-binary-minhash-4096-rmse\endcsname{0.0047}
\expandafter\def\csname res:acc-ecfp4-binary-minhash-4096-rmsesqrtd\endcsname{0.30}
\expandafter\def\csname res:acc-ecfp4-binary-minhash-4096-spec\endcsname{0.026}
\expandafter\def\csname res:acc-ecfp4-binary-minhash-4096-specaff\endcsname{0.018}
\expandafter\def\csname res:acc-ecfp4-binary-minhash-512-bias\endcsname{\ensuremath{-}0.00099}
\expandafter\def\csname res:acc-ecfp4-binary-minhash-512-offsetsd\endcsname{0.0053}
\expandafter\def\csname res:acc-ecfp4-binary-minhash-512-over-fpsketch\endcsname{0.5}
\expandafter\def\csname res:acc-ecfp4-binary-minhash-512-q001\endcsname{\ensuremath{-}0.041}
\expandafter\def\csname res:acc-ecfp4-binary-minhash-512-q999\endcsname{0.040}
\expandafter\def\csname res:acc-ecfp4-binary-minhash-512-q9999abs\endcsname{0.057}
\expandafter\def\csname res:acc-ecfp4-binary-minhash-512-rmse\endcsname{0.013}
\expandafter\def\csname res:acc-ecfp4-binary-minhash-512-rmsesqrtd\endcsname{0.30}
\expandafter\def\csname res:acc-ecfp4-binary-minhash-512-spec\endcsname{0.076}
\expandafter\def\csname res:acc-ecfp4-binary-minhash-512-specaff\endcsname{0.052}
\expandafter\def\csname res:acc-ecfp4-binary-minhash-8192-bias\endcsname{0.00077}
\expandafter\def\csname res:acc-ecfp4-binary-minhash-8192-offsetsd\endcsname{0.0013}
\expandafter\def\csname res:acc-ecfp4-binary-minhash-8192-over-fpsketch\endcsname{0.5}
\expandafter\def\csname res:acc-ecfp4-binary-minhash-8192-q001\endcsname{\ensuremath{-}0.0095}
\expandafter\def\csname res:acc-ecfp4-binary-minhash-8192-q999\endcsname{0.011}
\expandafter\def\csname res:acc-ecfp4-binary-minhash-8192-q9999abs\endcsname{0.014}
\expandafter\def\csname res:acc-ecfp4-binary-minhash-8192-rmse\endcsname{0.0034}
\expandafter\def\csname res:acc-ecfp4-binary-minhash-8192-rmsesqrtd\endcsname{0.31}
\expandafter\def\csname res:acc-ecfp4-binary-minhash-8192-spec\endcsname{0.020}
\expandafter\def\csname res:acc-ecfp4-binary-minhash-8192-specaff\endcsname{0.013}
\expandafter\def\csname res:acc-ecfp4-binary-sb-1024-bias\endcsname{\ensuremath{-}0.00072}
\expandafter\def\csname res:acc-ecfp4-binary-sb-1024-offsetsd\endcsname{0.0015}
\expandafter\def\csname res:acc-ecfp4-binary-sb-1024-over-fpsketch\endcsname{0.9}
\expandafter\def\csname res:acc-ecfp4-binary-sb-1024-q001\endcsname{\ensuremath{-}0.030}
\expandafter\def\csname res:acc-ecfp4-binary-sb-1024-q999\endcsname{0.065}
\expandafter\def\csname res:acc-ecfp4-binary-sb-1024-q9999abs\endcsname{0.084}
\expandafter\def\csname res:acc-ecfp4-binary-sb-1024-rmse\endcsname{0.016}
\expandafter\def\csname res:acc-ecfp4-binary-sb-1024-rmsesqrtd\endcsname{0.50}
\expandafter\def\csname res:acc-ecfp4-binary-sb-1024-spec\endcsname{0.046}
\expandafter\def\csname res:acc-ecfp4-binary-sb-1024-specaff\endcsname{0.042}
\expandafter\def\csname res:acc-ecfp4-binary-sb-128-bias\endcsname{0.0015}
\expandafter\def\csname res:acc-ecfp4-binary-sb-128-offsetsd\endcsname{0.0034}
\expandafter\def\csname res:acc-ecfp4-binary-sb-128-over-fpsketch\endcsname{1.0}
\expandafter\def\csname res:acc-ecfp4-binary-sb-128-q001\endcsname{\ensuremath{-}0.13}
\expandafter\def\csname res:acc-ecfp4-binary-sb-128-q999\endcsname{0.19}
\expandafter\def\csname res:acc-ecfp4-binary-sb-128-q9999abs\endcsname{0.23}
\expandafter\def\csname res:acc-ecfp4-binary-sb-128-rmse\endcsname{0.052}
\expandafter\def\csname res:acc-ecfp4-binary-sb-128-rmsesqrtd\endcsname{0.58}
\expandafter\def\csname res:acc-ecfp4-binary-sb-128-spec\endcsname{0.15}
\expandafter\def\csname res:acc-ecfp4-binary-sb-128-specaff\endcsname{0.14}
\expandafter\def\csname res:acc-ecfp4-binary-sb-2048-bias\endcsname{\ensuremath{-}0.00020}
\expandafter\def\csname res:acc-ecfp4-binary-sb-2048-offsetsd\endcsname{0.00061}
\expandafter\def\csname res:acc-ecfp4-binary-sb-2048-over-fpsketch\endcsname{0.9}
\expandafter\def\csname res:acc-ecfp4-binary-sb-2048-q001\endcsname{\ensuremath{-}0.019}
\expandafter\def\csname res:acc-ecfp4-binary-sb-2048-q999\endcsname{0.050}
\expandafter\def\csname res:acc-ecfp4-binary-sb-2048-q9999abs\endcsname{0.065}
\expandafter\def\csname res:acc-ecfp4-binary-sb-2048-rmse\endcsname{0.011}
\expandafter\def\csname res:acc-ecfp4-binary-sb-2048-rmsesqrtd\endcsname{0.50}
\expandafter\def\csname res:acc-ecfp4-binary-sb-2048-spec\endcsname{0.031}
\expandafter\def\csname res:acc-ecfp4-binary-sb-2048-specaff\endcsname{0.030}
\expandafter\def\csname res:acc-ecfp4-binary-sb-256-bias\endcsname{\ensuremath{-}0.0010}
\expandafter\def\csname res:acc-ecfp4-binary-sb-256-offsetsd\endcsname{0.0031}
\expandafter\def\csname res:acc-ecfp4-binary-sb-256-over-fpsketch\endcsname{0.9}
\expandafter\def\csname res:acc-ecfp4-binary-sb-256-q001\endcsname{\ensuremath{-}0.083}
\expandafter\def\csname res:acc-ecfp4-binary-sb-256-q999\endcsname{0.12}
\expandafter\def\csname res:acc-ecfp4-binary-sb-256-q9999abs\endcsname{0.16}
\expandafter\def\csname res:acc-ecfp4-binary-sb-256-rmse\endcsname{0.034}
\expandafter\def\csname res:acc-ecfp4-binary-sb-256-rmsesqrtd\endcsname{0.54}
\expandafter\def\csname res:acc-ecfp4-binary-sb-256-spec\endcsname{0.097}
\expandafter\def\csname res:acc-ecfp4-binary-sb-256-specaff\endcsname{0.090}
\expandafter\def\csname res:acc-ecfp4-binary-sb-4096-bias\endcsname{\ensuremath{-}0.00019}
\expandafter\def\csname res:acc-ecfp4-binary-sb-4096-offsetsd\endcsname{0.00057}
\expandafter\def\csname res:acc-ecfp4-binary-sb-4096-over-fpsketch\endcsname{0.8}
\expandafter\def\csname res:acc-ecfp4-binary-sb-4096-q001\endcsname{\ensuremath{-}0.011}
\expandafter\def\csname res:acc-ecfp4-binary-sb-4096-q999\endcsname{0.039}
\expandafter\def\csname res:acc-ecfp4-binary-sb-4096-q9999abs\endcsname{0.051}
\expandafter\def\csname res:acc-ecfp4-binary-sb-4096-rmse\endcsname{0.0077}
\expandafter\def\csname res:acc-ecfp4-binary-sb-4096-rmsesqrtd\endcsname{0.49}
\expandafter\def\csname res:acc-ecfp4-binary-sb-4096-spec\endcsname{0.023}
\expandafter\def\csname res:acc-ecfp4-binary-sb-4096-specaff\endcsname{0.021}
\expandafter\def\csname res:acc-ecfp4-binary-sb-512-bias\endcsname{\ensuremath{-}0.0012}
\expandafter\def\csname res:acc-ecfp4-binary-sb-512-offsetsd\endcsname{0.0020}
\expandafter\def\csname res:acc-ecfp4-binary-sb-512-over-fpsketch\endcsname{0.9}
\expandafter\def\csname res:acc-ecfp4-binary-sb-512-q001\endcsname{\ensuremath{-}0.050}
\expandafter\def\csname res:acc-ecfp4-binary-sb-512-q999\endcsname{0.088}
\expandafter\def\csname res:acc-ecfp4-binary-sb-512-q9999abs\endcsname{0.11}
\expandafter\def\csname res:acc-ecfp4-binary-sb-512-rmse\endcsname{0.023}
\expandafter\def\csname res:acc-ecfp4-binary-sb-512-rmsesqrtd\endcsname{0.52}
\expandafter\def\csname res:acc-ecfp4-binary-sb-512-spec\endcsname{0.069}
\expandafter\def\csname res:acc-ecfp4-binary-sb-512-specaff\endcsname{0.062}
\expandafter\def\csname res:acc-ecfp4-binary-sb-8192-bias\endcsname{\ensuremath{-}0.00020}
\expandafter\def\csname res:acc-ecfp4-binary-sb-8192-offsetsd\endcsname{0.00016}
\expandafter\def\csname res:acc-ecfp4-binary-sb-8192-over-fpsketch\endcsname{0.8}
\expandafter\def\csname res:acc-ecfp4-binary-sb-8192-q001\endcsname{\ensuremath{-}0.0049}
\expandafter\def\csname res:acc-ecfp4-binary-sb-8192-q999\endcsname{0.030}
\expandafter\def\csname res:acc-ecfp4-binary-sb-8192-q9999abs\endcsname{0.041}
\expandafter\def\csname res:acc-ecfp4-binary-sb-8192-rmse\endcsname{0.0052}
\expandafter\def\csname res:acc-ecfp4-binary-sb-8192-rmsesqrtd\endcsname{0.47}
\expandafter\def\csname res:acc-ecfp4-binary-sb-8192-spec\endcsname{0.014}
\expandafter\def\csname res:acc-ecfp4-binary-sb-8192-specaff\endcsname{0.014}
\expandafter\def\csname res:acc-ecfp4-binary-sbnoclip-1024-bias\endcsname{\ensuremath{-}0.00073}
\expandafter\def\csname res:acc-ecfp4-binary-sbnoclip-1024-offsetsd\endcsname{0.0015}
\expandafter\def\csname res:acc-ecfp4-binary-sbnoclip-1024-over-fpsketch\endcsname{0.9}
\expandafter\def\csname res:acc-ecfp4-binary-sbnoclip-1024-q001\endcsname{\ensuremath{-}0.030}
\expandafter\def\csname res:acc-ecfp4-binary-sbnoclip-1024-q999\endcsname{0.065}
\expandafter\def\csname res:acc-ecfp4-binary-sbnoclip-1024-q9999abs\endcsname{0.084}
\expandafter\def\csname res:acc-ecfp4-binary-sbnoclip-1024-rmse\endcsname{0.016}
\expandafter\def\csname res:acc-ecfp4-binary-sbnoclip-1024-rmsesqrtd\endcsname{0.51}
\expandafter\def\csname res:acc-ecfp4-binary-sbnoclip-1024-spec\endcsname{0.046}
\expandafter\def\csname res:acc-ecfp4-binary-sbnoclip-1024-specaff\endcsname{0.042}
\expandafter\def\csname res:acc-ecfp4-binary-sbnoclip-128-bias\endcsname{0.00059}
\expandafter\def\csname res:acc-ecfp4-binary-sbnoclip-128-offsetsd\endcsname{0.0035}
\expandafter\def\csname res:acc-ecfp4-binary-sbnoclip-128-over-fpsketch\endcsname{1.0}
\expandafter\def\csname res:acc-ecfp4-binary-sbnoclip-128-q001\endcsname{\ensuremath{-}0.14}
\expandafter\def\csname res:acc-ecfp4-binary-sbnoclip-128-q999\endcsname{0.19}
\expandafter\def\csname res:acc-ecfp4-binary-sbnoclip-128-q9999abs\endcsname{0.23}
\expandafter\def\csname res:acc-ecfp4-binary-sbnoclip-128-rmse\endcsname{0.053}
\expandafter\def\csname res:acc-ecfp4-binary-sbnoclip-128-rmsesqrtd\endcsname{0.60}
\expandafter\def\csname res:acc-ecfp4-binary-sbnoclip-128-spec\endcsname{0.15}
\expandafter\def\csname res:acc-ecfp4-binary-sbnoclip-128-specaff\endcsname{0.14}
\expandafter\def\csname res:acc-ecfp4-binary-sbnoclip-2048-bias\endcsname{\ensuremath{-}0.00021}
\expandafter\def\csname res:acc-ecfp4-binary-sbnoclip-2048-offsetsd\endcsname{0.00061}
\expandafter\def\csname res:acc-ecfp4-binary-sbnoclip-2048-over-fpsketch\endcsname{0.9}
\expandafter\def\csname res:acc-ecfp4-binary-sbnoclip-2048-q001\endcsname{\ensuremath{-}0.019}
\expandafter\def\csname res:acc-ecfp4-binary-sbnoclip-2048-q999\endcsname{0.050}
\expandafter\def\csname res:acc-ecfp4-binary-sbnoclip-2048-q9999abs\endcsname{0.065}
\expandafter\def\csname res:acc-ecfp4-binary-sbnoclip-2048-rmse\endcsname{0.011}
\expandafter\def\csname res:acc-ecfp4-binary-sbnoclip-2048-rmsesqrtd\endcsname{0.50}
\expandafter\def\csname res:acc-ecfp4-binary-sbnoclip-2048-spec\endcsname{0.031}
\expandafter\def\csname res:acc-ecfp4-binary-sbnoclip-2048-specaff\endcsname{0.030}
\expandafter\def\csname res:acc-ecfp4-binary-sbnoclip-256-bias\endcsname{\ensuremath{-}0.0012}
\expandafter\def\csname res:acc-ecfp4-binary-sbnoclip-256-offsetsd\endcsname{0.0032}
\expandafter\def\csname res:acc-ecfp4-binary-sbnoclip-256-over-fpsketch\endcsname{0.9}
\expandafter\def\csname res:acc-ecfp4-binary-sbnoclip-256-q001\endcsname{\ensuremath{-}0.085}
\expandafter\def\csname res:acc-ecfp4-binary-sbnoclip-256-q999\endcsname{0.12}
\expandafter\def\csname res:acc-ecfp4-binary-sbnoclip-256-q9999abs\endcsname{0.16}
\expandafter\def\csname res:acc-ecfp4-binary-sbnoclip-256-rmse\endcsname{0.034}
\expandafter\def\csname res:acc-ecfp4-binary-sbnoclip-256-rmsesqrtd\endcsname{0.55}
\expandafter\def\csname res:acc-ecfp4-binary-sbnoclip-256-spec\endcsname{0.097}
\expandafter\def\csname res:acc-ecfp4-binary-sbnoclip-256-specaff\endcsname{0.090}
\expandafter\def\csname res:acc-ecfp4-binary-sbnoclip-4096-bias\endcsname{\ensuremath{-}0.00020}
\expandafter\def\csname res:acc-ecfp4-binary-sbnoclip-4096-offsetsd\endcsname{0.00057}
\expandafter\def\csname res:acc-ecfp4-binary-sbnoclip-4096-over-fpsketch\endcsname{0.8}
\expandafter\def\csname res:acc-ecfp4-binary-sbnoclip-4096-q001\endcsname{\ensuremath{-}0.011}
\expandafter\def\csname res:acc-ecfp4-binary-sbnoclip-4096-q999\endcsname{0.039}
\expandafter\def\csname res:acc-ecfp4-binary-sbnoclip-4096-q9999abs\endcsname{0.051}
\expandafter\def\csname res:acc-ecfp4-binary-sbnoclip-4096-rmse\endcsname{0.0077}
\expandafter\def\csname res:acc-ecfp4-binary-sbnoclip-4096-rmsesqrtd\endcsname{0.49}
\expandafter\def\csname res:acc-ecfp4-binary-sbnoclip-4096-spec\endcsname{0.023}
\expandafter\def\csname res:acc-ecfp4-binary-sbnoclip-4096-specaff\endcsname{0.021}
\expandafter\def\csname res:acc-ecfp4-binary-sbnoclip-512-bias\endcsname{\ensuremath{-}0.0012}
\expandafter\def\csname res:acc-ecfp4-binary-sbnoclip-512-offsetsd\endcsname{0.0020}
\expandafter\def\csname res:acc-ecfp4-binary-sbnoclip-512-over-fpsketch\endcsname{0.9}
\expandafter\def\csname res:acc-ecfp4-binary-sbnoclip-512-q001\endcsname{\ensuremath{-}0.050}
\expandafter\def\csname res:acc-ecfp4-binary-sbnoclip-512-q999\endcsname{0.088}
\expandafter\def\csname res:acc-ecfp4-binary-sbnoclip-512-q9999abs\endcsname{0.11}
\expandafter\def\csname res:acc-ecfp4-binary-sbnoclip-512-rmse\endcsname{0.023}
\expandafter\def\csname res:acc-ecfp4-binary-sbnoclip-512-rmsesqrtd\endcsname{0.52}
\expandafter\def\csname res:acc-ecfp4-binary-sbnoclip-512-spec\endcsname{0.069}
\expandafter\def\csname res:acc-ecfp4-binary-sbnoclip-512-specaff\endcsname{0.062}
\expandafter\def\csname res:acc-ecfp4-binary-sbnoclip-8192-bias\endcsname{\ensuremath{-}0.00020}
\expandafter\def\csname res:acc-ecfp4-binary-sbnoclip-8192-offsetsd\endcsname{0.00016}
\expandafter\def\csname res:acc-ecfp4-binary-sbnoclip-8192-over-fpsketch\endcsname{0.8}
\expandafter\def\csname res:acc-ecfp4-binary-sbnoclip-8192-q001\endcsname{\ensuremath{-}0.0049}
\expandafter\def\csname res:acc-ecfp4-binary-sbnoclip-8192-q999\endcsname{0.030}
\expandafter\def\csname res:acc-ecfp4-binary-sbnoclip-8192-q9999abs\endcsname{0.041}
\expandafter\def\csname res:acc-ecfp4-binary-sbnoclip-8192-rmse\endcsname{0.0052}
\expandafter\def\csname res:acc-ecfp4-binary-sbnoclip-8192-rmsesqrtd\endcsname{0.47}
\expandafter\def\csname res:acc-ecfp4-binary-sbnoclip-8192-spec\endcsname{0.014}
\expandafter\def\csname res:acc-ecfp4-binary-sbnoclip-8192-specaff\endcsname{0.014}
\expandafter\def\csname res:acc-ecfp4-binary-sortslicetmm-1024-bias\endcsname{0.050}
\expandafter\def\csname res:acc-ecfp4-binary-sortslicetmm-1024-over-fpsketch\endcsname{3.0}
\expandafter\def\csname res:acc-ecfp4-binary-sortslicetmm-1024-q001\endcsname{0}
\expandafter\def\csname res:acc-ecfp4-binary-sortslicetmm-1024-q999\endcsname{0.15}
\expandafter\def\csname res:acc-ecfp4-binary-sortslicetmm-1024-q9999abs\endcsname{0.19}
\expandafter\def\csname res:acc-ecfp4-binary-sortslicetmm-1024-rmse\endcsname{0.054}
\expandafter\def\csname res:acc-ecfp4-binary-sortslicetmm-1024-rmsesqrtd\endcsname{1.7}
\expandafter\def\csname res:acc-ecfp4-binary-sortslicetmm-1024-spec\endcsname{0.45}
\expandafter\def\csname res:acc-ecfp4-binary-sortslicetmm-1024-specaff\endcsname{0.081}
\expandafter\def\csname res:acc-ecfp4-binary-sortslicetmm-128-bias\endcsname{0.15}
\expandafter\def\csname res:acc-ecfp4-binary-sortslicetmm-128-over-fpsketch\endcsname{3.1}
\expandafter\def\csname res:acc-ecfp4-binary-sortslicetmm-128-q001\endcsname{0}
\expandafter\def\csname res:acc-ecfp4-binary-sortslicetmm-128-q999\endcsname{0.37}
\expandafter\def\csname res:acc-ecfp4-binary-sortslicetmm-128-q9999abs\endcsname{0.43}
\expandafter\def\csname res:acc-ecfp4-binary-sortslicetmm-128-rmse\endcsname{0.16}
\expandafter\def\csname res:acc-ecfp4-binary-sortslicetmm-128-rmsesqrtd\endcsname{1.8}
\expandafter\def\csname res:acc-ecfp4-binary-sortslicetmm-128-spec\endcsname{1.3}
\expandafter\def\csname res:acc-ecfp4-binary-sortslicetmm-128-specaff\endcsname{0.16}
\expandafter\def\csname res:acc-ecfp4-binary-sortslicetmm-2048-bias\endcsname{0.035}
\expandafter\def\csname res:acc-ecfp4-binary-sortslicetmm-2048-over-fpsketch\endcsname{3.0}
\expandafter\def\csname res:acc-ecfp4-binary-sortslicetmm-2048-q001\endcsname{0}
\expandafter\def\csname res:acc-ecfp4-binary-sortslicetmm-2048-q999\endcsname{0.12}
\expandafter\def\csname res:acc-ecfp4-binary-sortslicetmm-2048-q9999abs\endcsname{0.15}
\expandafter\def\csname res:acc-ecfp4-binary-sortslicetmm-2048-rmse\endcsname{0.038}
\expandafter\def\csname res:acc-ecfp4-binary-sortslicetmm-2048-rmsesqrtd\endcsname{1.7}
\expandafter\def\csname res:acc-ecfp4-binary-sortslicetmm-2048-spec\endcsname{0.32}
\expandafter\def\csname res:acc-ecfp4-binary-sortslicetmm-2048-specaff\endcsname{0.071}
\expandafter\def\csname res:acc-ecfp4-binary-sortslicetmm-256-bias\endcsname{0.10}
\expandafter\def\csname res:acc-ecfp4-binary-sortslicetmm-256-over-fpsketch\endcsname{3.0}
\expandafter\def\csname res:acc-ecfp4-binary-sortslicetmm-256-q001\endcsname{0}
\expandafter\def\csname res:acc-ecfp4-binary-sortslicetmm-256-q999\endcsname{0.27}
\expandafter\def\csname res:acc-ecfp4-binary-sortslicetmm-256-q9999abs\endcsname{0.33}
\expandafter\def\csname res:acc-ecfp4-binary-sortslicetmm-256-rmse\endcsname{0.11}
\expandafter\def\csname res:acc-ecfp4-binary-sortslicetmm-256-rmsesqrtd\endcsname{1.7}
\expandafter\def\csname res:acc-ecfp4-binary-sortslicetmm-256-spec\endcsname{0.91}
\expandafter\def\csname res:acc-ecfp4-binary-sortslicetmm-256-specaff\endcsname{0.12}
\expandafter\def\csname res:acc-ecfp4-binary-sortslicetmm-4096-bias\endcsname{0.024}
\expandafter\def\csname res:acc-ecfp4-binary-sortslicetmm-4096-over-fpsketch\endcsname{2.9}
\expandafter\def\csname res:acc-ecfp4-binary-sortslicetmm-4096-q001\endcsname{0}
\expandafter\def\csname res:acc-ecfp4-binary-sortslicetmm-4096-q999\endcsname{0.090}
\expandafter\def\csname res:acc-ecfp4-binary-sortslicetmm-4096-q9999abs\endcsname{0.12}
\expandafter\def\csname res:acc-ecfp4-binary-sortslicetmm-4096-rmse\endcsname{0.027}
\expandafter\def\csname res:acc-ecfp4-binary-sortslicetmm-4096-rmsesqrtd\endcsname{1.7}
\expandafter\def\csname res:acc-ecfp4-binary-sortslicetmm-4096-spec\endcsname{0.22}
\expandafter\def\csname res:acc-ecfp4-binary-sortslicetmm-4096-specaff\endcsname{0.061}
\expandafter\def\csname res:acc-ecfp4-binary-sortslicetmm-512-bias\endcsname{0.071}
\expandafter\def\csname res:acc-ecfp4-binary-sortslicetmm-512-over-fpsketch\endcsname{3.0}
\expandafter\def\csname res:acc-ecfp4-binary-sortslicetmm-512-q001\endcsname{0}
\expandafter\def\csname res:acc-ecfp4-binary-sortslicetmm-512-q999\endcsname{0.20}
\expandafter\def\csname res:acc-ecfp4-binary-sortslicetmm-512-q9999abs\endcsname{0.25}
\expandafter\def\csname res:acc-ecfp4-binary-sortslicetmm-512-rmse\endcsname{0.077}
\expandafter\def\csname res:acc-ecfp4-binary-sortslicetmm-512-rmsesqrtd\endcsname{1.7}
\expandafter\def\csname res:acc-ecfp4-binary-sortslicetmm-512-spec\endcsname{0.64}
\expandafter\def\csname res:acc-ecfp4-binary-sortslicetmm-512-specaff\endcsname{0.099}
\expandafter\def\csname res:acc-ecfp4-binary-sortslicetmm-8192-bias\endcsname{0.016}
\expandafter\def\csname res:acc-ecfp4-binary-sortslicetmm-8192-over-fpsketch\endcsname{2.9}
\expandafter\def\csname res:acc-ecfp4-binary-sortslicetmm-8192-q001\endcsname{\ensuremath{-}0.0000000017}
\expandafter\def\csname res:acc-ecfp4-binary-sortslicetmm-8192-q999\endcsname{0.070}
\expandafter\def\csname res:acc-ecfp4-binary-sortslicetmm-8192-q9999abs\endcsname{0.096}
\expandafter\def\csname res:acc-ecfp4-binary-sortslicetmm-8192-rmse\endcsname{0.019}
\expandafter\def\csname res:acc-ecfp4-binary-sortslicetmm-8192-rmsesqrtd\endcsname{1.7}
\expandafter\def\csname res:acc-ecfp4-binary-sortslicetmm-8192-spec\endcsname{0.16}
\expandafter\def\csname res:acc-ecfp4-binary-sortslicetmm-8192-specaff\endcsname{0.051}
\expandafter\def\csname res:acc-ecfp4-binary-trf-1024-bias\endcsname{\ensuremath{-}0.0024}
\expandafter\def\csname res:acc-ecfp4-binary-trf-1024-offsetsd\endcsname{0.0037}
\expandafter\def\csname res:acc-ecfp4-binary-trf-1024-over-fpsketch\endcsname{1.7}
\expandafter\def\csname res:acc-ecfp4-binary-trf-1024-q001\endcsname{\ensuremath{-}0.097}
\expandafter\def\csname res:acc-ecfp4-binary-trf-1024-q999\endcsname{0.092}
\expandafter\def\csname res:acc-ecfp4-binary-trf-1024-q9999abs\endcsname{0.12}
\expandafter\def\csname res:acc-ecfp4-binary-trf-1024-rmse\endcsname{0.031}
\expandafter\def\csname res:acc-ecfp4-binary-trf-1024-rmsesqrtd\endcsname{0.99}
\expandafter\def\csname res:acc-ecfp4-binary-trf-1024-spec\endcsname{0.092}
\expandafter\def\csname res:acc-ecfp4-binary-trf-1024-specaff\endcsname{0.077}
\expandafter\def\csname res:acc-ecfp4-binary-trf-128-bias\endcsname{0.0027}
\expandafter\def\csname res:acc-ecfp4-binary-trf-128-offsetsd\endcsname{0.015}
\expandafter\def\csname res:acc-ecfp4-binary-trf-128-over-fpsketch\endcsname{1.7}
\expandafter\def\csname res:acc-ecfp4-binary-trf-128-q001\endcsname{\ensuremath{-}0.27}
\expandafter\def\csname res:acc-ecfp4-binary-trf-128-q999\endcsname{0.27}
\expandafter\def\csname res:acc-ecfp4-binary-trf-128-q9999abs\endcsname{0.34}
\expandafter\def\csname res:acc-ecfp4-binary-trf-128-rmse\endcsname{0.088}
\expandafter\def\csname res:acc-ecfp4-binary-trf-128-rmsesqrtd\endcsname{0.99}
\expandafter\def\csname res:acc-ecfp4-binary-trf-128-spec\endcsname{0.28}
\expandafter\def\csname res:acc-ecfp4-binary-trf-128-specaff\endcsname{0.24}
\expandafter\def\csname res:acc-ecfp4-binary-trf-2048-bias\endcsname{\ensuremath{-}0.0012}
\expandafter\def\csname res:acc-ecfp4-binary-trf-2048-offsetsd\endcsname{0.0028}
\expandafter\def\csname res:acc-ecfp4-binary-trf-2048-over-fpsketch\endcsname{1.7}
\expandafter\def\csname res:acc-ecfp4-binary-trf-2048-q001\endcsname{\ensuremath{-}0.068}
\expandafter\def\csname res:acc-ecfp4-binary-trf-2048-q999\endcsname{0.066}
\expandafter\def\csname res:acc-ecfp4-binary-trf-2048-q9999abs\endcsname{0.085}
\expandafter\def\csname res:acc-ecfp4-binary-trf-2048-rmse\endcsname{0.022}
\expandafter\def\csname res:acc-ecfp4-binary-trf-2048-rmsesqrtd\endcsname{0.99}
\expandafter\def\csname res:acc-ecfp4-binary-trf-2048-spec\endcsname{0.065}
\expandafter\def\csname res:acc-ecfp4-binary-trf-2048-specaff\endcsname{0.055}
\expandafter\def\csname res:acc-ecfp4-binary-trf-256-bias\endcsname{0.0021}
\expandafter\def\csname res:acc-ecfp4-binary-trf-256-offsetsd\endcsname{0.0067}
\expandafter\def\csname res:acc-ecfp4-binary-trf-256-over-fpsketch\endcsname{1.7}
\expandafter\def\csname res:acc-ecfp4-binary-trf-256-q001\endcsname{\ensuremath{-}0.19}
\expandafter\def\csname res:acc-ecfp4-binary-trf-256-q999\endcsname{0.19}
\expandafter\def\csname res:acc-ecfp4-binary-trf-256-q9999abs\endcsname{0.24}
\expandafter\def\csname res:acc-ecfp4-binary-trf-256-rmse\endcsname{0.062}
\expandafter\def\csname res:acc-ecfp4-binary-trf-256-rmsesqrtd\endcsname{0.99}
\expandafter\def\csname res:acc-ecfp4-binary-trf-256-spec\endcsname{0.18}
\expandafter\def\csname res:acc-ecfp4-binary-trf-256-specaff\endcsname{0.16}
\expandafter\def\csname res:acc-ecfp4-binary-trf-4096-bias\endcsname{0.00042}
\expandafter\def\csname res:acc-ecfp4-binary-trf-4096-offsetsd\endcsname{0.0030}
\expandafter\def\csname res:acc-ecfp4-binary-trf-4096-over-fpsketch\endcsname{1.7}
\expandafter\def\csname res:acc-ecfp4-binary-trf-4096-q001\endcsname{\ensuremath{-}0.047}
\expandafter\def\csname res:acc-ecfp4-binary-trf-4096-q999\endcsname{0.048}
\expandafter\def\csname res:acc-ecfp4-binary-trf-4096-q9999abs\endcsname{0.060}
\expandafter\def\csname res:acc-ecfp4-binary-trf-4096-rmse\endcsname{0.016}
\expandafter\def\csname res:acc-ecfp4-binary-trf-4096-rmsesqrtd\endcsname{1.00}
\expandafter\def\csname res:acc-ecfp4-binary-trf-4096-spec\endcsname{0.050}
\expandafter\def\csname res:acc-ecfp4-binary-trf-4096-specaff\endcsname{0.038}
\expandafter\def\csname res:acc-ecfp4-binary-trf-512-bias\endcsname{\ensuremath{-}0.0020}
\expandafter\def\csname res:acc-ecfp4-binary-trf-512-offsetsd\endcsname{0.0052}
\expandafter\def\csname res:acc-ecfp4-binary-trf-512-over-fpsketch\endcsname{1.7}
\expandafter\def\csname res:acc-ecfp4-binary-trf-512-q001\endcsname{\ensuremath{-}0.14}
\expandafter\def\csname res:acc-ecfp4-binary-trf-512-q999\endcsname{0.13}
\expandafter\def\csname res:acc-ecfp4-binary-trf-512-q9999abs\endcsname{0.17}
\expandafter\def\csname res:acc-ecfp4-binary-trf-512-rmse\endcsname{0.044}
\expandafter\def\csname res:acc-ecfp4-binary-trf-512-rmsesqrtd\endcsname{0.99}
\expandafter\def\csname res:acc-ecfp4-binary-trf-512-spec\endcsname{0.13}
\expandafter\def\csname res:acc-ecfp4-binary-trf-512-specaff\endcsname{0.11}
\expandafter\def\csname res:acc-ecfp4-binary-trf-8192-bias\endcsname{0.00055}
\expandafter\def\csname res:acc-ecfp4-binary-trf-8192-offsetsd\endcsname{0.0017}
\expandafter\def\csname res:acc-ecfp4-binary-trf-8192-over-fpsketch\endcsname{1.7}
\expandafter\def\csname res:acc-ecfp4-binary-trf-8192-q001\endcsname{\ensuremath{-}0.033}
\expandafter\def\csname res:acc-ecfp4-binary-trf-8192-q999\endcsname{0.034}
\expandafter\def\csname res:acc-ecfp4-binary-trf-8192-q9999abs\endcsname{0.043}
\expandafter\def\csname res:acc-ecfp4-binary-trf-8192-rmse\endcsname{0.011}
\expandafter\def\csname res:acc-ecfp4-binary-trf-8192-rmsesqrtd\endcsname{0.99}
\expandafter\def\csname res:acc-ecfp4-binary-trf-8192-spec\endcsname{0.035}
\expandafter\def\csname res:acc-ecfp4-binary-trf-8192-specaff\endcsname{0.027}
\expandafter\def\csname res:acc-ecfp4-count-foldtdot-1024-bias\endcsname{0.17}
\expandafter\def\csname res:acc-ecfp4-count-foldtdot-1024-offsetsd\endcsname{0.018}
\expandafter\def\csname res:acc-ecfp4-count-foldtdot-1024-over-fpsketch\endcsname{10}
\expandafter\def\csname res:acc-ecfp4-count-foldtdot-1024-q001\endcsname{\ensuremath{-}0.024}
\expandafter\def\csname res:acc-ecfp4-count-foldtdot-1024-q999\endcsname{0.41}
\expandafter\def\csname res:acc-ecfp4-count-foldtdot-1024-q9999abs\endcsname{0.44}
\expandafter\def\csname res:acc-ecfp4-count-foldtdot-1024-rmse\endcsname{0.19}
\expandafter\def\csname res:acc-ecfp4-count-foldtdot-1024-rmsesqrtd\endcsname{6.2}
\expandafter\def\csname res:acc-ecfp4-count-foldtdot-1024-spec\endcsname{1.2}
\expandafter\def\csname res:acc-ecfp4-count-foldtdot-1024-specaff\endcsname{0.24}
\expandafter\def\csname res:acc-ecfp4-count-foldtdot-128-bias\endcsname{0.24}
\expandafter\def\csname res:acc-ecfp4-count-foldtdot-128-offsetsd\endcsname{0.020}
\expandafter\def\csname res:acc-ecfp4-count-foldtdot-128-over-fpsketch\endcsname{4.9}
\expandafter\def\csname res:acc-ecfp4-count-foldtdot-128-q001\endcsname{0.0091}
\expandafter\def\csname res:acc-ecfp4-count-foldtdot-128-q999\endcsname{0.48}
\expandafter\def\csname res:acc-ecfp4-count-foldtdot-128-q9999abs\endcsname{0.51}
\expandafter\def\csname res:acc-ecfp4-count-foldtdot-128-rmse\endcsname{0.26}
\expandafter\def\csname res:acc-ecfp4-count-foldtdot-128-rmsesqrtd\endcsname{2.9}
\expandafter\def\csname res:acc-ecfp4-count-foldtdot-128-spec\endcsname{1.7}
\expandafter\def\csname res:acc-ecfp4-count-foldtdot-128-specaff\endcsname{0.25}
\expandafter\def\csname res:acc-ecfp4-count-foldtdot-2048-bias\endcsname{0.16}
\expandafter\def\csname res:acc-ecfp4-count-foldtdot-2048-offsetsd\endcsname{0.0033}
\expandafter\def\csname res:acc-ecfp4-count-foldtdot-2048-over-fpsketch\endcsname{14}
\expandafter\def\csname res:acc-ecfp4-count-foldtdot-2048-q001\endcsname{\ensuremath{-}0.028}
\expandafter\def\csname res:acc-ecfp4-count-foldtdot-2048-q999\endcsname{0.40}
\expandafter\def\csname res:acc-ecfp4-count-foldtdot-2048-q9999abs\endcsname{0.43}
\expandafter\def\csname res:acc-ecfp4-count-foldtdot-2048-rmse\endcsname{0.18}
\expandafter\def\csname res:acc-ecfp4-count-foldtdot-2048-rmsesqrtd\endcsname{8.4}
\expandafter\def\csname res:acc-ecfp4-count-foldtdot-2048-spec\endcsname{1.2}
\expandafter\def\csname res:acc-ecfp4-count-foldtdot-2048-specaff\endcsname{0.23}
\expandafter\def\csname res:acc-ecfp4-count-foldtdot-256-bias\endcsname{0.21}
\expandafter\def\csname res:acc-ecfp4-count-foldtdot-256-offsetsd\endcsname{0.021}
\expandafter\def\csname res:acc-ecfp4-count-foldtdot-256-over-fpsketch\endcsname{6.1}
\expandafter\def\csname res:acc-ecfp4-count-foldtdot-256-q001\endcsname{\ensuremath{-}0.0086}
\expandafter\def\csname res:acc-ecfp4-count-foldtdot-256-q999\endcsname{0.45}
\expandafter\def\csname res:acc-ecfp4-count-foldtdot-256-q9999abs\endcsname{0.48}
\expandafter\def\csname res:acc-ecfp4-count-foldtdot-256-rmse\endcsname{0.23}
\expandafter\def\csname res:acc-ecfp4-count-foldtdot-256-rmsesqrtd\endcsname{3.6}
\expandafter\def\csname res:acc-ecfp4-count-foldtdot-256-spec\endcsname{1.5}
\expandafter\def\csname res:acc-ecfp4-count-foldtdot-256-specaff\endcsname{0.24}
\expandafter\def\csname res:acc-ecfp4-count-foldtdot-4096-bias\endcsname{0.16}
\expandafter\def\csname res:acc-ecfp4-count-foldtdot-4096-offsetsd\endcsname{0.0035}
\expandafter\def\csname res:acc-ecfp4-count-foldtdot-4096-over-fpsketch\endcsname{19}
\expandafter\def\csname res:acc-ecfp4-count-foldtdot-4096-q001\endcsname{\ensuremath{-}0.029}
\expandafter\def\csname res:acc-ecfp4-count-foldtdot-4096-q999\endcsname{0.40}
\expandafter\def\csname res:acc-ecfp4-count-foldtdot-4096-q9999abs\endcsname{0.43}
\expandafter\def\csname res:acc-ecfp4-count-foldtdot-4096-rmse\endcsname{0.18}
\expandafter\def\csname res:acc-ecfp4-count-foldtdot-4096-rmsesqrtd\endcsname{12}
\expandafter\def\csname res:acc-ecfp4-count-foldtdot-4096-spec\endcsname{1.2}
\expandafter\def\csname res:acc-ecfp4-count-foldtdot-4096-specaff\endcsname{0.23}
\expandafter\def\csname res:acc-ecfp4-count-foldtdot-512-bias\endcsname{0.19}
\expandafter\def\csname res:acc-ecfp4-count-foldtdot-512-offsetsd\endcsname{0.021}
\expandafter\def\csname res:acc-ecfp4-count-foldtdot-512-over-fpsketch\endcsname{7.7}
\expandafter\def\csname res:acc-ecfp4-count-foldtdot-512-q001\endcsname{\ensuremath{-}0.018}
\expandafter\def\csname res:acc-ecfp4-count-foldtdot-512-q999\endcsname{0.43}
\expandafter\def\csname res:acc-ecfp4-count-foldtdot-512-q9999abs\endcsname{0.46}
\expandafter\def\csname res:acc-ecfp4-count-foldtdot-512-rmse\endcsname{0.21}
\expandafter\def\csname res:acc-ecfp4-count-foldtdot-512-rmsesqrtd\endcsname{4.7}
\expandafter\def\csname res:acc-ecfp4-count-foldtdot-512-spec\endcsname{1.3}
\expandafter\def\csname res:acc-ecfp4-count-foldtdot-512-specaff\endcsname{0.24}
\expandafter\def\csname res:acc-ecfp4-count-foldtdot-8192-bias\endcsname{0.16}
\expandafter\def\csname res:acc-ecfp4-count-foldtdot-8192-offsetsd\endcsname{0.00013}
\expandafter\def\csname res:acc-ecfp4-count-foldtdot-8192-over-fpsketch\endcsname{27}
\expandafter\def\csname res:acc-ecfp4-count-foldtdot-8192-q001\endcsname{\ensuremath{-}0.029}
\expandafter\def\csname res:acc-ecfp4-count-foldtdot-8192-q999\endcsname{0.40}
\expandafter\def\csname res:acc-ecfp4-count-foldtdot-8192-q9999abs\endcsname{0.43}
\expandafter\def\csname res:acc-ecfp4-count-foldtdot-8192-rmse\endcsname{0.18}
\expandafter\def\csname res:acc-ecfp4-count-foldtdot-8192-rmsesqrtd\endcsname{16}
\expandafter\def\csname res:acc-ecfp4-count-foldtdot-8192-spec\endcsname{1.1}
\expandafter\def\csname res:acc-ecfp4-count-foldtdot-8192-specaff\endcsname{0.23}
\expandafter\def\csname res:acc-ecfp4-count-foldtmm-1024-bias\endcsname{0.015}
\expandafter\def\csname res:acc-ecfp4-count-foldtmm-1024-offsetsd\endcsname{0.0031}
\expandafter\def\csname res:acc-ecfp4-count-foldtmm-1024-over-fpsketch\endcsname{1.1}
\expandafter\def\csname res:acc-ecfp4-count-foldtmm-1024-q001\endcsname{\ensuremath{-}0.000000012}
\expandafter\def\csname res:acc-ecfp4-count-foldtmm-1024-q999\endcsname{0.069}
\expandafter\def\csname res:acc-ecfp4-count-foldtmm-1024-q9999abs\endcsname{0.084}
\expandafter\def\csname res:acc-ecfp4-count-foldtmm-1024-rmse\endcsname{0.020}
\expandafter\def\csname res:acc-ecfp4-count-foldtmm-1024-rmsesqrtd\endcsname{0.65}
\expandafter\def\csname res:acc-ecfp4-count-foldtmm-1024-spec\endcsname{0.11}
\expandafter\def\csname res:acc-ecfp4-count-foldtmm-1024-specaff\endcsname{0.031}
\expandafter\def\csname res:acc-ecfp4-count-foldtmm-128-bias\endcsname{0.10}
\expandafter\def\csname res:acc-ecfp4-count-foldtmm-128-offsetsd\endcsname{0.0047}
\expandafter\def\csname res:acc-ecfp4-count-foldtmm-128-over-fpsketch\endcsname{2.1}
\expandafter\def\csname res:acc-ecfp4-count-foldtmm-128-q001\endcsname{0.013}
\expandafter\def\csname res:acc-ecfp4-count-foldtmm-128-q999\endcsname{0.22}
\expandafter\def\csname res:acc-ecfp4-count-foldtmm-128-q9999abs\endcsname{0.25}
\expandafter\def\csname res:acc-ecfp4-count-foldtmm-128-rmse\endcsname{0.11}
\expandafter\def\csname res:acc-ecfp4-count-foldtmm-128-rmsesqrtd\endcsname{1.2}
\expandafter\def\csname res:acc-ecfp4-count-foldtmm-128-spec\endcsname{0.70}
\expandafter\def\csname res:acc-ecfp4-count-foldtmm-128-specaff\endcsname{0.095}
\expandafter\def\csname res:acc-ecfp4-count-foldtmm-2048-bias\endcsname{0.0074}
\expandafter\def\csname res:acc-ecfp4-count-foldtmm-2048-offsetsd\endcsname{0.00093}
\expandafter\def\csname res:acc-ecfp4-count-foldtmm-2048-over-fpsketch\endcsname{0.9}
\expandafter\def\csname res:acc-ecfp4-count-foldtmm-2048-q001\endcsname{\ensuremath{-}0.000000013}
\expandafter\def\csname res:acc-ecfp4-count-foldtmm-2048-q999\endcsname{0.048}
\expandafter\def\csname res:acc-ecfp4-count-foldtmm-2048-q9999abs\endcsname{0.060}
\expandafter\def\csname res:acc-ecfp4-count-foldtmm-2048-rmse\endcsname{0.012}
\expandafter\def\csname res:acc-ecfp4-count-foldtmm-2048-rmsesqrtd\endcsname{0.52}
\expandafter\def\csname res:acc-ecfp4-count-foldtmm-2048-spec\endcsname{0.055}
\expandafter\def\csname res:acc-ecfp4-count-foldtmm-2048-specaff\endcsname{0.020}
\expandafter\def\csname res:acc-ecfp4-count-foldtmm-256-bias\endcsname{0.057}
\expandafter\def\csname res:acc-ecfp4-count-foldtmm-256-offsetsd\endcsname{0.0049}
\expandafter\def\csname res:acc-ecfp4-count-foldtmm-256-over-fpsketch\endcsname{1.7}
\expandafter\def\csname res:acc-ecfp4-count-foldtmm-256-q001\endcsname{\ensuremath{-}0.0000000041}
\expandafter\def\csname res:acc-ecfp4-count-foldtmm-256-q999\endcsname{0.15}
\expandafter\def\csname res:acc-ecfp4-count-foldtmm-256-q9999abs\endcsname{0.17}
\expandafter\def\csname res:acc-ecfp4-count-foldtmm-256-rmse\endcsname{0.062}
\expandafter\def\csname res:acc-ecfp4-count-foldtmm-256-rmsesqrtd\endcsname{1.00}
\expandafter\def\csname res:acc-ecfp4-count-foldtmm-256-spec\endcsname{0.38}
\expandafter\def\csname res:acc-ecfp4-count-foldtmm-256-specaff\endcsname{0.064}
\expandafter\def\csname res:acc-ecfp4-count-foldtmm-4096-bias\endcsname{0.0037}
\expandafter\def\csname res:acc-ecfp4-count-foldtmm-4096-offsetsd\endcsname{0.00097}
\expandafter\def\csname res:acc-ecfp4-count-foldtmm-4096-over-fpsketch\endcsname{0.7}
\expandafter\def\csname res:acc-ecfp4-count-foldtmm-4096-q001\endcsname{\ensuremath{-}0.000000013}
\expandafter\def\csname res:acc-ecfp4-count-foldtmm-4096-q999\endcsname{0.037}
\expandafter\def\csname res:acc-ecfp4-count-foldtmm-4096-q9999abs\endcsname{0.047}
\expandafter\def\csname res:acc-ecfp4-count-foldtmm-4096-rmse\endcsname{0.0074}
\expandafter\def\csname res:acc-ecfp4-count-foldtmm-4096-rmsesqrtd\endcsname{0.47}
\expandafter\def\csname res:acc-ecfp4-count-foldtmm-4096-spec\endcsname{0.030}
\expandafter\def\csname res:acc-ecfp4-count-foldtmm-4096-specaff\endcsname{0.015}
\expandafter\def\csname res:acc-ecfp4-count-foldtmm-512-bias\endcsname{0.030}
\expandafter\def\csname res:acc-ecfp4-count-foldtmm-512-offsetsd\endcsname{0.0038}
\expandafter\def\csname res:acc-ecfp4-count-foldtmm-512-over-fpsketch\endcsname{1.3}
\expandafter\def\csname res:acc-ecfp4-count-foldtmm-512-q001\endcsname{\ensuremath{-}0.0000000080}
\expandafter\def\csname res:acc-ecfp4-count-foldtmm-512-q999\endcsname{0.10}
\expandafter\def\csname res:acc-ecfp4-count-foldtmm-512-q9999abs\endcsname{0.12}
\expandafter\def\csname res:acc-ecfp4-count-foldtmm-512-rmse\endcsname{0.035}
\expandafter\def\csname res:acc-ecfp4-count-foldtmm-512-rmsesqrtd\endcsname{0.79}
\expandafter\def\csname res:acc-ecfp4-count-foldtmm-512-spec\endcsname{0.21}
\expandafter\def\csname res:acc-ecfp4-count-foldtmm-512-specaff\endcsname{0.043}
\expandafter\def\csname res:acc-ecfp4-count-foldtmm-8192-bias\endcsname{0.0016}
\expandafter\def\csname res:acc-ecfp4-count-foldtmm-8192-offsetsd\endcsname{0.00013}
\expandafter\def\csname res:acc-ecfp4-count-foldtmm-8192-over-fpsketch\endcsname{0.7}
\expandafter\def\csname res:acc-ecfp4-count-foldtmm-8192-q001\endcsname{\ensuremath{-}0.000000013}
\expandafter\def\csname res:acc-ecfp4-count-foldtmm-8192-q999\endcsname{0.026}
\expandafter\def\csname res:acc-ecfp4-count-foldtmm-8192-q9999abs\endcsname{0.035}
\expandafter\def\csname res:acc-ecfp4-count-foldtmm-8192-rmse\endcsname{0.0044}
\expandafter\def\csname res:acc-ecfp4-count-foldtmm-8192-rmsesqrtd\endcsname{0.40}
\expandafter\def\csname res:acc-ecfp4-count-foldtmm-8192-spec\endcsname{0.015}
\expandafter\def\csname res:acc-ecfp4-count-foldtmm-8192-specaff\endcsname{0.0086}
\expandafter\def\csname res:acc-ecfp4-count-foldtmm-beats-fpsketch-from\endcsname{2048}
\expandafter\def\csname res:acc-ecfp4-count-fpsketch-1024-bias\endcsname{0.00079}
\expandafter\def\csname res:acc-ecfp4-count-fpsketch-1024-offsetsd\endcsname{0.0067}
\expandafter\def\csname res:acc-ecfp4-count-fpsketch-1024-over-fpsketch\endcsname{1.0}
\expandafter\def\csname res:acc-ecfp4-count-fpsketch-1024-q001\endcsname{\ensuremath{-}0.055}
\expandafter\def\csname res:acc-ecfp4-count-fpsketch-1024-q999\endcsname{0.059}
\expandafter\def\csname res:acc-ecfp4-count-fpsketch-1024-q9999abs\endcsname{0.075}
\expandafter\def\csname res:acc-ecfp4-count-fpsketch-1024-rmse\endcsname{0.019}
\expandafter\def\csname res:acc-ecfp4-count-fpsketch-1024-rmsesqrtd\endcsname{0.62}
\expandafter\def\csname res:acc-ecfp4-count-fpsketch-1024-spec\endcsname{0.070}
\expandafter\def\csname res:acc-ecfp4-count-fpsketch-1024-specaff\endcsname{0.050}
\expandafter\def\csname res:acc-ecfp4-count-fpsketch-128-bias\endcsname{0.0021}
\expandafter\def\csname res:acc-ecfp4-count-fpsketch-128-offsetsd\endcsname{0.014}
\expandafter\def\csname res:acc-ecfp4-count-fpsketch-128-over-fpsketch\endcsname{1.0}
\expandafter\def\csname res:acc-ecfp4-count-fpsketch-128-q001\endcsname{\ensuremath{-}0.15}
\expandafter\def\csname res:acc-ecfp4-count-fpsketch-128-q999\endcsname{0.17}
\expandafter\def\csname res:acc-ecfp4-count-fpsketch-128-q9999abs\endcsname{0.21}
\expandafter\def\csname res:acc-ecfp4-count-fpsketch-128-rmse\endcsname{0.052}
\expandafter\def\csname res:acc-ecfp4-count-fpsketch-128-rmsesqrtd\endcsname{0.59}
\expandafter\def\csname res:acc-ecfp4-count-fpsketch-128-spec\endcsname{0.18}
\expandafter\def\csname res:acc-ecfp4-count-fpsketch-128-specaff\endcsname{0.14}
\expandafter\def\csname res:acc-ecfp4-count-fpsketch-2048-bias\endcsname{0.00099}
\expandafter\def\csname res:acc-ecfp4-count-fpsketch-2048-offsetsd\endcsname{0.0038}
\expandafter\def\csname res:acc-ecfp4-count-fpsketch-2048-over-fpsketch\endcsname{1.0}
\expandafter\def\csname res:acc-ecfp4-count-fpsketch-2048-q001\endcsname{\ensuremath{-}0.038}
\expandafter\def\csname res:acc-ecfp4-count-fpsketch-2048-q999\endcsname{0.042}
\expandafter\def\csname res:acc-ecfp4-count-fpsketch-2048-q9999abs\endcsname{0.053}
\expandafter\def\csname res:acc-ecfp4-count-fpsketch-2048-rmse\endcsname{0.013}
\expandafter\def\csname res:acc-ecfp4-count-fpsketch-2048-rmsesqrtd\endcsname{0.60}
\expandafter\def\csname res:acc-ecfp4-count-fpsketch-2048-spec\endcsname{0.047}
\expandafter\def\csname res:acc-ecfp4-count-fpsketch-2048-specaff\endcsname{0.035}
\expandafter\def\csname res:acc-ecfp4-count-fpsketch-256-bias\endcsname{0.0025}
\expandafter\def\csname res:acc-ecfp4-count-fpsketch-256-offsetsd\endcsname{0.0087}
\expandafter\def\csname res:acc-ecfp4-count-fpsketch-256-over-fpsketch\endcsname{1.0}
\expandafter\def\csname res:acc-ecfp4-count-fpsketch-256-q001\endcsname{\ensuremath{-}0.10}
\expandafter\def\csname res:acc-ecfp4-count-fpsketch-256-q999\endcsname{0.12}
\expandafter\def\csname res:acc-ecfp4-count-fpsketch-256-q9999abs\endcsname{0.15}
\expandafter\def\csname res:acc-ecfp4-count-fpsketch-256-rmse\endcsname{0.037}
\expandafter\def\csname res:acc-ecfp4-count-fpsketch-256-rmsesqrtd\endcsname{0.59}
\expandafter\def\csname res:acc-ecfp4-count-fpsketch-256-spec\endcsname{0.12}
\expandafter\def\csname res:acc-ecfp4-count-fpsketch-256-specaff\endcsname{0.099}
\expandafter\def\csname res:acc-ecfp4-count-fpsketch-4096-bias\endcsname{0.00058}
\expandafter\def\csname res:acc-ecfp4-count-fpsketch-4096-offsetsd\endcsname{0.0039}
\expandafter\def\csname res:acc-ecfp4-count-fpsketch-4096-over-fpsketch\endcsname{1.0}
\expandafter\def\csname res:acc-ecfp4-count-fpsketch-4096-q001\endcsname{\ensuremath{-}0.028}
\expandafter\def\csname res:acc-ecfp4-count-fpsketch-4096-q999\endcsname{0.030}
\expandafter\def\csname res:acc-ecfp4-count-fpsketch-4096-q9999abs\endcsname{0.039}
\expandafter\def\csname res:acc-ecfp4-count-fpsketch-4096-rmse\endcsname{0.0098}
\expandafter\def\csname res:acc-ecfp4-count-fpsketch-4096-rmsesqrtd\endcsname{0.63}
\expandafter\def\csname res:acc-ecfp4-count-fpsketch-4096-spec\endcsname{0.039}
\expandafter\def\csname res:acc-ecfp4-count-fpsketch-4096-specaff\endcsname{0.025}
\expandafter\def\csname res:acc-ecfp4-count-fpsketch-512-bias\endcsname{0.00020}
\expandafter\def\csname res:acc-ecfp4-count-fpsketch-512-offsetsd\endcsname{0.0087}
\expandafter\def\csname res:acc-ecfp4-count-fpsketch-512-over-fpsketch\endcsname{1.0}
\expandafter\def\csname res:acc-ecfp4-count-fpsketch-512-q001\endcsname{\ensuremath{-}0.077}
\expandafter\def\csname res:acc-ecfp4-count-fpsketch-512-q999\endcsname{0.082}
\expandafter\def\csname res:acc-ecfp4-count-fpsketch-512-q9999abs\endcsname{0.10}
\expandafter\def\csname res:acc-ecfp4-count-fpsketch-512-rmse\endcsname{0.027}
\expandafter\def\csname res:acc-ecfp4-count-fpsketch-512-rmsesqrtd\endcsname{0.61}
\expandafter\def\csname res:acc-ecfp4-count-fpsketch-512-spec\endcsname{0.094}
\expandafter\def\csname res:acc-ecfp4-count-fpsketch-512-specaff\endcsname{0.069}
\expandafter\def\csname res:acc-ecfp4-count-fpsketch-8192-bias\endcsname{0.00030}
\expandafter\def\csname res:acc-ecfp4-count-fpsketch-8192-offsetsd\endcsname{0.0024}
\expandafter\def\csname res:acc-ecfp4-count-fpsketch-8192-over-fpsketch\endcsname{1.0}
\expandafter\def\csname res:acc-ecfp4-count-fpsketch-8192-q001\endcsname{\ensuremath{-}0.020}
\expandafter\def\csname res:acc-ecfp4-count-fpsketch-8192-q999\endcsname{0.021}
\expandafter\def\csname res:acc-ecfp4-count-fpsketch-8192-q9999abs\endcsname{0.027}
\expandafter\def\csname res:acc-ecfp4-count-fpsketch-8192-rmse\endcsname{0.0068}
\expandafter\def\csname res:acc-ecfp4-count-fpsketch-8192-rmsesqrtd\endcsname{0.61}
\expandafter\def\csname res:acc-ecfp4-count-fpsketch-8192-spec\endcsname{0.025}
\expandafter\def\csname res:acc-ecfp4-count-fpsketch-8192-specaff\endcsname{0.017}
\expandafter\def\csname res:acc-ecfp4-count-fpsketch-maxabsbias\endcsname{0.0025}
\expandafter\def\csname res:acc-ecfp4-count-fpsketch-over-minhash-max\endcsname{1.9}
\expandafter\def\csname res:acc-ecfp4-count-fpsketch-over-minhash-min\endcsname{1.7}
\expandafter\def\csname res:acc-ecfp4-count-fpsketch-rmsesqrtd-max\endcsname{0.63}
\expandafter\def\csname res:acc-ecfp4-count-fpsketch-rmsesqrtd-min\endcsname{0.59}
\expandafter\def\csname res:acc-ecfp4-count-fpsketchm1-1024-bias\endcsname{0.00090}
\expandafter\def\csname res:acc-ecfp4-count-fpsketchm1-1024-offsetsd\endcsname{0.0063}
\expandafter\def\csname res:acc-ecfp4-count-fpsketchm1-1024-over-fpsketch\endcsname{1.0}
\expandafter\def\csname res:acc-ecfp4-count-fpsketchm1-1024-q001\endcsname{\ensuremath{-}0.057}
\expandafter\def\csname res:acc-ecfp4-count-fpsketchm1-1024-q999\endcsname{0.062}
\expandafter\def\csname res:acc-ecfp4-count-fpsketchm1-1024-q9999abs\endcsname{0.082}
\expandafter\def\csname res:acc-ecfp4-count-fpsketchm1-1024-rmse\endcsname{0.019}
\expandafter\def\csname res:acc-ecfp4-count-fpsketchm1-1024-rmsesqrtd\endcsname{0.61}
\expandafter\def\csname res:acc-ecfp4-count-fpsketchm1-1024-spec\endcsname{0.072}
\expandafter\def\csname res:acc-ecfp4-count-fpsketchm1-1024-specaff\endcsname{0.051}
\expandafter\def\csname res:acc-ecfp4-count-fpsketchm1-128-bias\endcsname{\ensuremath{-}0.00060}
\expandafter\def\csname res:acc-ecfp4-count-fpsketchm1-128-offsetsd\endcsname{0.016}
\expandafter\def\csname res:acc-ecfp4-count-fpsketchm1-128-over-fpsketch\endcsname{1.0}
\expandafter\def\csname res:acc-ecfp4-count-fpsketchm1-128-q001\endcsname{\ensuremath{-}0.15}
\expandafter\def\csname res:acc-ecfp4-count-fpsketchm1-128-q999\endcsname{0.17}
\expandafter\def\csname res:acc-ecfp4-count-fpsketchm1-128-q9999abs\endcsname{0.21}
\expandafter\def\csname res:acc-ecfp4-count-fpsketchm1-128-rmse\endcsname{0.053}
\expandafter\def\csname res:acc-ecfp4-count-fpsketchm1-128-rmsesqrtd\endcsname{0.60}
\expandafter\def\csname res:acc-ecfp4-count-fpsketchm1-128-spec\endcsname{0.19}
\expandafter\def\csname res:acc-ecfp4-count-fpsketchm1-128-specaff\endcsname{0.14}
\expandafter\def\csname res:acc-ecfp4-count-fpsketchm1-2048-bias\endcsname{0.00040}
\expandafter\def\csname res:acc-ecfp4-count-fpsketchm1-2048-offsetsd\endcsname{0.0025}
\expandafter\def\csname res:acc-ecfp4-count-fpsketchm1-2048-over-fpsketch\endcsname{1.0}
\expandafter\def\csname res:acc-ecfp4-count-fpsketchm1-2048-q001\endcsname{\ensuremath{-}0.042}
\expandafter\def\csname res:acc-ecfp4-count-fpsketchm1-2048-q999\endcsname{0.045}
\expandafter\def\csname res:acc-ecfp4-count-fpsketchm1-2048-q9999abs\endcsname{0.059}
\expandafter\def\csname res:acc-ecfp4-count-fpsketchm1-2048-rmse\endcsname{0.013}
\expandafter\def\csname res:acc-ecfp4-count-fpsketchm1-2048-rmsesqrtd\endcsname{0.59}
\expandafter\def\csname res:acc-ecfp4-count-fpsketchm1-2048-spec\endcsname{0.042}
\expandafter\def\csname res:acc-ecfp4-count-fpsketchm1-2048-specaff\endcsname{0.035}
\expandafter\def\csname res:acc-ecfp4-count-fpsketchm1-256-bias\endcsname{\ensuremath{-}0.00016}
\expandafter\def\csname res:acc-ecfp4-count-fpsketchm1-256-offsetsd\endcsname{0.014}
\expandafter\def\csname res:acc-ecfp4-count-fpsketchm1-256-over-fpsketch\endcsname{1.0}
\expandafter\def\csname res:acc-ecfp4-count-fpsketchm1-256-q001\endcsname{\ensuremath{-}0.11}
\expandafter\def\csname res:acc-ecfp4-count-fpsketchm1-256-q999\endcsname{0.12}
\expandafter\def\csname res:acc-ecfp4-count-fpsketchm1-256-q9999abs\endcsname{0.15}
\expandafter\def\csname res:acc-ecfp4-count-fpsketchm1-256-rmse\endcsname{0.038}
\expandafter\def\csname res:acc-ecfp4-count-fpsketchm1-256-rmsesqrtd\endcsname{0.61}
\expandafter\def\csname res:acc-ecfp4-count-fpsketchm1-256-spec\endcsname{0.14}
\expandafter\def\csname res:acc-ecfp4-count-fpsketchm1-256-specaff\endcsname{0.100}
\expandafter\def\csname res:acc-ecfp4-count-fpsketchm1-4096-bias\endcsname{0.00023}
\expandafter\def\csname res:acc-ecfp4-count-fpsketchm1-4096-offsetsd\endcsname{0.0021}
\expandafter\def\csname res:acc-ecfp4-count-fpsketchm1-4096-over-fpsketch\endcsname{0.9}
\expandafter\def\csname res:acc-ecfp4-count-fpsketchm1-4096-q001\endcsname{\ensuremath{-}0.032}
\expandafter\def\csname res:acc-ecfp4-count-fpsketchm1-4096-q999\endcsname{0.034}
\expandafter\def\csname res:acc-ecfp4-count-fpsketchm1-4096-q9999abs\endcsname{0.046}
\expandafter\def\csname res:acc-ecfp4-count-fpsketchm1-4096-rmse\endcsname{0.0092}
\expandafter\def\csname res:acc-ecfp4-count-fpsketchm1-4096-rmsesqrtd\endcsname{0.59}
\expandafter\def\csname res:acc-ecfp4-count-fpsketchm1-4096-spec\endcsname{0.030}
\expandafter\def\csname res:acc-ecfp4-count-fpsketchm1-4096-specaff\endcsname{0.025}
\expandafter\def\csname res:acc-ecfp4-count-fpsketchm1-512-bias\endcsname{0.00017}
\expandafter\def\csname res:acc-ecfp4-count-fpsketchm1-512-offsetsd\endcsname{0.0086}
\expandafter\def\csname res:acc-ecfp4-count-fpsketchm1-512-over-fpsketch\endcsname{1.0}
\expandafter\def\csname res:acc-ecfp4-count-fpsketchm1-512-q001\endcsname{\ensuremath{-}0.079}
\expandafter\def\csname res:acc-ecfp4-count-fpsketchm1-512-q999\endcsname{0.085}
\expandafter\def\csname res:acc-ecfp4-count-fpsketchm1-512-q9999abs\endcsname{0.11}
\expandafter\def\csname res:acc-ecfp4-count-fpsketchm1-512-rmse\endcsname{0.027}
\expandafter\def\csname res:acc-ecfp4-count-fpsketchm1-512-rmsesqrtd\endcsname{0.61}
\expandafter\def\csname res:acc-ecfp4-count-fpsketchm1-512-spec\endcsname{0.098}
\expandafter\def\csname res:acc-ecfp4-count-fpsketchm1-512-specaff\endcsname{0.071}
\expandafter\def\csname res:acc-ecfp4-count-fpsketchm1-8192-bias\endcsname{\ensuremath{-}0.00018}
\expandafter\def\csname res:acc-ecfp4-count-fpsketchm1-8192-offsetsd\endcsname{0.0016}
\expandafter\def\csname res:acc-ecfp4-count-fpsketchm1-8192-over-fpsketch\endcsname{1.0}
\expandafter\def\csname res:acc-ecfp4-count-fpsketchm1-8192-q001\endcsname{\ensuremath{-}0.026}
\expandafter\def\csname res:acc-ecfp4-count-fpsketchm1-8192-q999\endcsname{0.026}
\expandafter\def\csname res:acc-ecfp4-count-fpsketchm1-8192-q9999abs\endcsname{0.037}
\expandafter\def\csname res:acc-ecfp4-count-fpsketchm1-8192-rmse\endcsname{0.0068}
\expandafter\def\csname res:acc-ecfp4-count-fpsketchm1-8192-rmsesqrtd\endcsname{0.62}
\expandafter\def\csname res:acc-ecfp4-count-fpsketchm1-8192-spec\endcsname{0.023}
\expandafter\def\csname res:acc-ecfp4-count-fpsketchm1-8192-specaff\endcsname{0.019}
\expandafter\def\csname res:acc-ecfp4-count-fpsketchm16-1024-bias\endcsname{0.0033}
\expandafter\def\csname res:acc-ecfp4-count-fpsketchm16-1024-offsetsd\endcsname{0.0066}
\expandafter\def\csname res:acc-ecfp4-count-fpsketchm16-1024-over-fpsketch\endcsname{1.0}
\expandafter\def\csname res:acc-ecfp4-count-fpsketchm16-1024-q001\endcsname{\ensuremath{-}0.052}
\expandafter\def\csname res:acc-ecfp4-count-fpsketchm16-1024-q999\endcsname{0.061}
\expandafter\def\csname res:acc-ecfp4-count-fpsketchm16-1024-q9999abs\endcsname{0.076}
\expandafter\def\csname res:acc-ecfp4-count-fpsketchm16-1024-rmse\endcsname{0.020}
\expandafter\def\csname res:acc-ecfp4-count-fpsketchm16-1024-rmsesqrtd\endcsname{0.63}
\expandafter\def\csname res:acc-ecfp4-count-fpsketchm16-1024-spec\endcsname{0.076}
\expandafter\def\csname res:acc-ecfp4-count-fpsketchm16-1024-specaff\endcsname{0.051}
\expandafter\def\csname res:acc-ecfp4-count-fpsketchm16-128-bias\endcsname{0.0046}
\expandafter\def\csname res:acc-ecfp4-count-fpsketchm16-128-offsetsd\endcsname{0.017}
\expandafter\def\csname res:acc-ecfp4-count-fpsketchm16-128-over-fpsketch\endcsname{1.0}
\expandafter\def\csname res:acc-ecfp4-count-fpsketchm16-128-q001\endcsname{\ensuremath{-}0.14}
\expandafter\def\csname res:acc-ecfp4-count-fpsketchm16-128-q999\endcsname{0.17}
\expandafter\def\csname res:acc-ecfp4-count-fpsketchm16-128-q9999abs\endcsname{0.21}
\expandafter\def\csname res:acc-ecfp4-count-fpsketchm16-128-rmse\endcsname{0.054}
\expandafter\def\csname res:acc-ecfp4-count-fpsketchm16-128-rmsesqrtd\endcsname{0.61}
\expandafter\def\csname res:acc-ecfp4-count-fpsketchm16-128-spec\endcsname{0.20}
\expandafter\def\csname res:acc-ecfp4-count-fpsketchm16-128-specaff\endcsname{0.15}
\expandafter\def\csname res:acc-ecfp4-count-fpsketchm16-2048-bias\endcsname{0.0031}
\expandafter\def\csname res:acc-ecfp4-count-fpsketchm16-2048-offsetsd\endcsname{0.0041}
\expandafter\def\csname res:acc-ecfp4-count-fpsketchm16-2048-over-fpsketch\endcsname{1.0}
\expandafter\def\csname res:acc-ecfp4-count-fpsketchm16-2048-q001\endcsname{\ensuremath{-}0.036}
\expandafter\def\csname res:acc-ecfp4-count-fpsketchm16-2048-q999\endcsname{0.044}
\expandafter\def\csname res:acc-ecfp4-count-fpsketchm16-2048-q9999abs\endcsname{0.053}
\expandafter\def\csname res:acc-ecfp4-count-fpsketchm16-2048-rmse\endcsname{0.014}
\expandafter\def\csname res:acc-ecfp4-count-fpsketchm16-2048-rmsesqrtd\endcsname{0.62}
\expandafter\def\csname res:acc-ecfp4-count-fpsketchm16-2048-spec\endcsname{0.050}
\expandafter\def\csname res:acc-ecfp4-count-fpsketchm16-2048-specaff\endcsname{0.035}
\expandafter\def\csname res:acc-ecfp4-count-fpsketchm16-256-bias\endcsname{0.0039}
\expandafter\def\csname res:acc-ecfp4-count-fpsketchm16-256-offsetsd\endcsname{0.013}
\expandafter\def\csname res:acc-ecfp4-count-fpsketchm16-256-over-fpsketch\endcsname{1.0}
\expandafter\def\csname res:acc-ecfp4-count-fpsketchm16-256-q001\endcsname{\ensuremath{-}0.10}
\expandafter\def\csname res:acc-ecfp4-count-fpsketchm16-256-q999\endcsname{0.12}
\expandafter\def\csname res:acc-ecfp4-count-fpsketchm16-256-q9999abs\endcsname{0.15}
\expandafter\def\csname res:acc-ecfp4-count-fpsketchm16-256-rmse\endcsname{0.039}
\expandafter\def\csname res:acc-ecfp4-count-fpsketchm16-256-rmsesqrtd\endcsname{0.62}
\expandafter\def\csname res:acc-ecfp4-count-fpsketchm16-256-spec\endcsname{0.14}
\expandafter\def\csname res:acc-ecfp4-count-fpsketchm16-256-specaff\endcsname{0.10}
\expandafter\def\csname res:acc-ecfp4-count-fpsketchm16-4096-bias\endcsname{0.0020}
\expandafter\def\csname res:acc-ecfp4-count-fpsketchm16-4096-offsetsd\endcsname{0.0036}
\expandafter\def\csname res:acc-ecfp4-count-fpsketchm16-4096-over-fpsketch\endcsname{1.0}
\expandafter\def\csname res:acc-ecfp4-count-fpsketchm16-4096-q001\endcsname{\ensuremath{-}0.026}
\expandafter\def\csname res:acc-ecfp4-count-fpsketchm16-4096-q999\endcsname{0.030}
\expandafter\def\csname res:acc-ecfp4-count-fpsketchm16-4096-q9999abs\endcsname{0.037}
\expandafter\def\csname res:acc-ecfp4-count-fpsketchm16-4096-rmse\endcsname{0.0098}
\expandafter\def\csname res:acc-ecfp4-count-fpsketchm16-4096-rmsesqrtd\endcsname{0.63}
\expandafter\def\csname res:acc-ecfp4-count-fpsketchm16-4096-spec\endcsname{0.036}
\expandafter\def\csname res:acc-ecfp4-count-fpsketchm16-4096-specaff\endcsname{0.024}
\expandafter\def\csname res:acc-ecfp4-count-fpsketchm16-512-bias\endcsname{0.0021}
\expandafter\def\csname res:acc-ecfp4-count-fpsketchm16-512-offsetsd\endcsname{0.0090}
\expandafter\def\csname res:acc-ecfp4-count-fpsketchm16-512-over-fpsketch\endcsname{1.0}
\expandafter\def\csname res:acc-ecfp4-count-fpsketchm16-512-q001\endcsname{\ensuremath{-}0.075}
\expandafter\def\csname res:acc-ecfp4-count-fpsketchm16-512-q999\endcsname{0.085}
\expandafter\def\csname res:acc-ecfp4-count-fpsketchm16-512-q9999abs\endcsname{0.11}
\expandafter\def\csname res:acc-ecfp4-count-fpsketchm16-512-rmse\endcsname{0.027}
\expandafter\def\csname res:acc-ecfp4-count-fpsketchm16-512-rmsesqrtd\endcsname{0.61}
\expandafter\def\csname res:acc-ecfp4-count-fpsketchm16-512-spec\endcsname{0.099}
\expandafter\def\csname res:acc-ecfp4-count-fpsketchm16-512-specaff\endcsname{0.070}
\expandafter\def\csname res:acc-ecfp4-count-fpsketchm16-8192-bias\endcsname{0.0013}
\expandafter\def\csname res:acc-ecfp4-count-fpsketchm16-8192-offsetsd\endcsname{0.0025}
\expandafter\def\csname res:acc-ecfp4-count-fpsketchm16-8192-over-fpsketch\endcsname{1.0}
\expandafter\def\csname res:acc-ecfp4-count-fpsketchm16-8192-q001\endcsname{\ensuremath{-}0.018}
\expandafter\def\csname res:acc-ecfp4-count-fpsketchm16-8192-q999\endcsname{0.021}
\expandafter\def\csname res:acc-ecfp4-count-fpsketchm16-8192-q9999abs\endcsname{0.027}
\expandafter\def\csname res:acc-ecfp4-count-fpsketchm16-8192-rmse\endcsname{0.0069}
\expandafter\def\csname res:acc-ecfp4-count-fpsketchm16-8192-rmsesqrtd\endcsname{0.62}
\expandafter\def\csname res:acc-ecfp4-count-fpsketchm16-8192-spec\endcsname{0.026}
\expandafter\def\csname res:acc-ecfp4-count-fpsketchm16-8192-specaff\endcsname{0.017}
\expandafter\def\csname res:acc-ecfp4-count-fpsketchm2-1024-bias\endcsname{0.0013}
\expandafter\def\csname res:acc-ecfp4-count-fpsketchm2-1024-offsetsd\endcsname{0.0043}
\expandafter\def\csname res:acc-ecfp4-count-fpsketchm2-1024-over-fpsketch\endcsname{1.0}
\expandafter\def\csname res:acc-ecfp4-count-fpsketchm2-1024-q001\endcsname{\ensuremath{-}0.055}
\expandafter\def\csname res:acc-ecfp4-count-fpsketchm2-1024-q999\endcsname{0.060}
\expandafter\def\csname res:acc-ecfp4-count-fpsketchm2-1024-q9999abs\endcsname{0.075}
\expandafter\def\csname res:acc-ecfp4-count-fpsketchm2-1024-rmse\endcsname{0.019}
\expandafter\def\csname res:acc-ecfp4-count-fpsketchm2-1024-rmsesqrtd\endcsname{0.60}
\expandafter\def\csname res:acc-ecfp4-count-fpsketchm2-1024-spec\endcsname{0.064}
\expandafter\def\csname res:acc-ecfp4-count-fpsketchm2-1024-specaff\endcsname{0.050}
\expandafter\def\csname res:acc-ecfp4-count-fpsketchm2-128-bias\endcsname{0.0016}
\expandafter\def\csname res:acc-ecfp4-count-fpsketchm2-128-offsetsd\endcsname{0.015}
\expandafter\def\csname res:acc-ecfp4-count-fpsketchm2-128-over-fpsketch\endcsname{1.0}
\expandafter\def\csname res:acc-ecfp4-count-fpsketchm2-128-q001\endcsname{\ensuremath{-}0.15}
\expandafter\def\csname res:acc-ecfp4-count-fpsketchm2-128-q999\endcsname{0.17}
\expandafter\def\csname res:acc-ecfp4-count-fpsketchm2-128-q9999abs\endcsname{0.21}
\expandafter\def\csname res:acc-ecfp4-count-fpsketchm2-128-rmse\endcsname{0.053}
\expandafter\def\csname res:acc-ecfp4-count-fpsketchm2-128-rmsesqrtd\endcsname{0.60}
\expandafter\def\csname res:acc-ecfp4-count-fpsketchm2-128-spec\endcsname{0.18}
\expandafter\def\csname res:acc-ecfp4-count-fpsketchm2-128-specaff\endcsname{0.14}
\expandafter\def\csname res:acc-ecfp4-count-fpsketchm2-2048-bias\endcsname{0.0013}
\expandafter\def\csname res:acc-ecfp4-count-fpsketchm2-2048-offsetsd\endcsname{0.0036}
\expandafter\def\csname res:acc-ecfp4-count-fpsketchm2-2048-over-fpsketch\endcsname{1.0}
\expandafter\def\csname res:acc-ecfp4-count-fpsketchm2-2048-q001\endcsname{\ensuremath{-}0.039}
\expandafter\def\csname res:acc-ecfp4-count-fpsketchm2-2048-q999\endcsname{0.043}
\expandafter\def\csname res:acc-ecfp4-count-fpsketchm2-2048-q9999abs\endcsname{0.055}
\expandafter\def\csname res:acc-ecfp4-count-fpsketchm2-2048-rmse\endcsname{0.013}
\expandafter\def\csname res:acc-ecfp4-count-fpsketchm2-2048-rmsesqrtd\endcsname{0.61}
\expandafter\def\csname res:acc-ecfp4-count-fpsketchm2-2048-spec\endcsname{0.049}
\expandafter\def\csname res:acc-ecfp4-count-fpsketchm2-2048-specaff\endcsname{0.036}
\expandafter\def\csname res:acc-ecfp4-count-fpsketchm2-256-bias\endcsname{0.00019}
\expandafter\def\csname res:acc-ecfp4-count-fpsketchm2-256-offsetsd\endcsname{0.011}
\expandafter\def\csname res:acc-ecfp4-count-fpsketchm2-256-over-fpsketch\endcsname{1.0}
\expandafter\def\csname res:acc-ecfp4-count-fpsketchm2-256-q001\endcsname{\ensuremath{-}0.11}
\expandafter\def\csname res:acc-ecfp4-count-fpsketchm2-256-q999\endcsname{0.12}
\expandafter\def\csname res:acc-ecfp4-count-fpsketchm2-256-q9999abs\endcsname{0.15}
\expandafter\def\csname res:acc-ecfp4-count-fpsketchm2-256-rmse\endcsname{0.038}
\expandafter\def\csname res:acc-ecfp4-count-fpsketchm2-256-rmsesqrtd\endcsname{0.60}
\expandafter\def\csname res:acc-ecfp4-count-fpsketchm2-256-spec\endcsname{0.13}
\expandafter\def\csname res:acc-ecfp4-count-fpsketchm2-256-specaff\endcsname{0.10}
\expandafter\def\csname res:acc-ecfp4-count-fpsketchm2-4096-bias\endcsname{0.00053}
\expandafter\def\csname res:acc-ecfp4-count-fpsketchm2-4096-offsetsd\endcsname{0.0029}
\expandafter\def\csname res:acc-ecfp4-count-fpsketchm2-4096-over-fpsketch\endcsname{1.0}
\expandafter\def\csname res:acc-ecfp4-count-fpsketchm2-4096-q001\endcsname{\ensuremath{-}0.029}
\expandafter\def\csname res:acc-ecfp4-count-fpsketchm2-4096-q999\endcsname{0.030}
\expandafter\def\csname res:acc-ecfp4-count-fpsketchm2-4096-q9999abs\endcsname{0.040}
\expandafter\def\csname res:acc-ecfp4-count-fpsketchm2-4096-rmse\endcsname{0.0094}
\expandafter\def\csname res:acc-ecfp4-count-fpsketchm2-4096-rmsesqrtd\endcsname{0.60}
\expandafter\def\csname res:acc-ecfp4-count-fpsketchm2-4096-spec\endcsname{0.033}
\expandafter\def\csname res:acc-ecfp4-count-fpsketchm2-4096-specaff\endcsname{0.024}
\expandafter\def\csname res:acc-ecfp4-count-fpsketchm2-512-bias\endcsname{0.0017}
\expandafter\def\csname res:acc-ecfp4-count-fpsketchm2-512-offsetsd\endcsname{0.0087}
\expandafter\def\csname res:acc-ecfp4-count-fpsketchm2-512-over-fpsketch\endcsname{1.0}
\expandafter\def\csname res:acc-ecfp4-count-fpsketchm2-512-q001\endcsname{\ensuremath{-}0.076}
\expandafter\def\csname res:acc-ecfp4-count-fpsketchm2-512-q999\endcsname{0.084}
\expandafter\def\csname res:acc-ecfp4-count-fpsketchm2-512-q9999abs\endcsname{0.11}
\expandafter\def\csname res:acc-ecfp4-count-fpsketchm2-512-rmse\endcsname{0.027}
\expandafter\def\csname res:acc-ecfp4-count-fpsketchm2-512-rmsesqrtd\endcsname{0.61}
\expandafter\def\csname res:acc-ecfp4-count-fpsketchm2-512-spec\endcsname{0.095}
\expandafter\def\csname res:acc-ecfp4-count-fpsketchm2-512-specaff\endcsname{0.070}
\expandafter\def\csname res:acc-ecfp4-count-fpsketchm2-8192-bias\endcsname{0.00046}
\expandafter\def\csname res:acc-ecfp4-count-fpsketchm2-8192-offsetsd\endcsname{0.0024}
\expandafter\def\csname res:acc-ecfp4-count-fpsketchm2-8192-over-fpsketch\endcsname{1.0}
\expandafter\def\csname res:acc-ecfp4-count-fpsketchm2-8192-q001\endcsname{\ensuremath{-}0.021}
\expandafter\def\csname res:acc-ecfp4-count-fpsketchm2-8192-q999\endcsname{0.022}
\expandafter\def\csname res:acc-ecfp4-count-fpsketchm2-8192-q9999abs\endcsname{0.030}
\expandafter\def\csname res:acc-ecfp4-count-fpsketchm2-8192-rmse\endcsname{0.0067}
\expandafter\def\csname res:acc-ecfp4-count-fpsketchm2-8192-rmsesqrtd\endcsname{0.61}
\expandafter\def\csname res:acc-ecfp4-count-fpsketchm2-8192-spec\endcsname{0.024}
\expandafter\def\csname res:acc-ecfp4-count-fpsketchm2-8192-specaff\endcsname{0.017}
\expandafter\def\csname res:acc-ecfp4-count-fpsketchm8-1024-bias\endcsname{0.0024}
\expandafter\def\csname res:acc-ecfp4-count-fpsketchm8-1024-offsetsd\endcsname{0.0057}
\expandafter\def\csname res:acc-ecfp4-count-fpsketchm8-1024-over-fpsketch\endcsname{1.0}
\expandafter\def\csname res:acc-ecfp4-count-fpsketchm8-1024-q001\endcsname{\ensuremath{-}0.052}
\expandafter\def\csname res:acc-ecfp4-count-fpsketchm8-1024-q999\endcsname{0.060}
\expandafter\def\csname res:acc-ecfp4-count-fpsketchm8-1024-q9999abs\endcsname{0.074}
\expandafter\def\csname res:acc-ecfp4-count-fpsketchm8-1024-rmse\endcsname{0.019}
\expandafter\def\csname res:acc-ecfp4-count-fpsketchm8-1024-rmsesqrtd\endcsname{0.60}
\expandafter\def\csname res:acc-ecfp4-count-fpsketchm8-1024-spec\endcsname{0.066}
\expandafter\def\csname res:acc-ecfp4-count-fpsketchm8-1024-specaff\endcsname{0.049}
\expandafter\def\csname res:acc-ecfp4-count-fpsketchm8-128-bias\endcsname{0.0021}
\expandafter\def\csname res:acc-ecfp4-count-fpsketchm8-128-offsetsd\endcsname{0.013}
\expandafter\def\csname res:acc-ecfp4-count-fpsketchm8-128-over-fpsketch\endcsname{1.0}
\expandafter\def\csname res:acc-ecfp4-count-fpsketchm8-128-q001\endcsname{\ensuremath{-}0.14}
\expandafter\def\csname res:acc-ecfp4-count-fpsketchm8-128-q999\endcsname{0.17}
\expandafter\def\csname res:acc-ecfp4-count-fpsketchm8-128-q9999abs\endcsname{0.21}
\expandafter\def\csname res:acc-ecfp4-count-fpsketchm8-128-rmse\endcsname{0.052}
\expandafter\def\csname res:acc-ecfp4-count-fpsketchm8-128-rmsesqrtd\endcsname{0.59}
\expandafter\def\csname res:acc-ecfp4-count-fpsketchm8-128-spec\endcsname{0.18}
\expandafter\def\csname res:acc-ecfp4-count-fpsketchm8-128-specaff\endcsname{0.14}
\expandafter\def\csname res:acc-ecfp4-count-fpsketchm8-2048-bias\endcsname{0.0013}
\expandafter\def\csname res:acc-ecfp4-count-fpsketchm8-2048-offsetsd\endcsname{0.0048}
\expandafter\def\csname res:acc-ecfp4-count-fpsketchm8-2048-over-fpsketch\endcsname{1.0}
\expandafter\def\csname res:acc-ecfp4-count-fpsketchm8-2048-q001\endcsname{\ensuremath{-}0.038}
\expandafter\def\csname res:acc-ecfp4-count-fpsketchm8-2048-q999\endcsname{0.042}
\expandafter\def\csname res:acc-ecfp4-count-fpsketchm8-2048-q9999abs\endcsname{0.053}
\expandafter\def\csname res:acc-ecfp4-count-fpsketchm8-2048-rmse\endcsname{0.014}
\expandafter\def\csname res:acc-ecfp4-count-fpsketchm8-2048-rmsesqrtd\endcsname{0.62}
\expandafter\def\csname res:acc-ecfp4-count-fpsketchm8-2048-spec\endcsname{0.051}
\expandafter\def\csname res:acc-ecfp4-count-fpsketchm8-2048-specaff\endcsname{0.035}
\expandafter\def\csname res:acc-ecfp4-count-fpsketchm8-256-bias\endcsname{0.00066}
\expandafter\def\csname res:acc-ecfp4-count-fpsketchm8-256-offsetsd\endcsname{0.0085}
\expandafter\def\csname res:acc-ecfp4-count-fpsketchm8-256-over-fpsketch\endcsname{1.0}
\expandafter\def\csname res:acc-ecfp4-count-fpsketchm8-256-q001\endcsname{\ensuremath{-}0.11}
\expandafter\def\csname res:acc-ecfp4-count-fpsketchm8-256-q999\endcsname{0.12}
\expandafter\def\csname res:acc-ecfp4-count-fpsketchm8-256-q9999abs\endcsname{0.15}
\expandafter\def\csname res:acc-ecfp4-count-fpsketchm8-256-rmse\endcsname{0.037}
\expandafter\def\csname res:acc-ecfp4-count-fpsketchm8-256-rmsesqrtd\endcsname{0.59}
\expandafter\def\csname res:acc-ecfp4-count-fpsketchm8-256-spec\endcsname{0.12}
\expandafter\def\csname res:acc-ecfp4-count-fpsketchm8-256-specaff\endcsname{0.098}
\expandafter\def\csname res:acc-ecfp4-count-fpsketchm8-4096-bias\endcsname{0.0015}
\expandafter\def\csname res:acc-ecfp4-count-fpsketchm8-4096-offsetsd\endcsname{0.0036}
\expandafter\def\csname res:acc-ecfp4-count-fpsketchm8-4096-over-fpsketch\endcsname{1.0}
\expandafter\def\csname res:acc-ecfp4-count-fpsketchm8-4096-q001\endcsname{\ensuremath{-}0.026}
\expandafter\def\csname res:acc-ecfp4-count-fpsketchm8-4096-q999\endcsname{0.030}
\expandafter\def\csname res:acc-ecfp4-count-fpsketchm8-4096-q9999abs\endcsname{0.038}
\expandafter\def\csname res:acc-ecfp4-count-fpsketchm8-4096-rmse\endcsname{0.0097}
\expandafter\def\csname res:acc-ecfp4-count-fpsketchm8-4096-rmsesqrtd\endcsname{0.62}
\expandafter\def\csname res:acc-ecfp4-count-fpsketchm8-4096-spec\endcsname{0.037}
\expandafter\def\csname res:acc-ecfp4-count-fpsketchm8-4096-specaff\endcsname{0.024}
\expandafter\def\csname res:acc-ecfp4-count-fpsketchm8-512-bias\endcsname{0.0031}
\expandafter\def\csname res:acc-ecfp4-count-fpsketchm8-512-offsetsd\endcsname{0.0060}
\expandafter\def\csname res:acc-ecfp4-count-fpsketchm8-512-over-fpsketch\endcsname{1.0}
\expandafter\def\csname res:acc-ecfp4-count-fpsketchm8-512-q001\endcsname{\ensuremath{-}0.073}
\expandafter\def\csname res:acc-ecfp4-count-fpsketchm8-512-q999\endcsname{0.085}
\expandafter\def\csname res:acc-ecfp4-count-fpsketchm8-512-q9999abs\endcsname{0.10}
\expandafter\def\csname res:acc-ecfp4-count-fpsketchm8-512-rmse\endcsname{0.026}
\expandafter\def\csname res:acc-ecfp4-count-fpsketchm8-512-rmsesqrtd\endcsname{0.59}
\expandafter\def\csname res:acc-ecfp4-count-fpsketchm8-512-spec\endcsname{0.090}
\expandafter\def\csname res:acc-ecfp4-count-fpsketchm8-512-specaff\endcsname{0.070}
\expandafter\def\csname res:acc-ecfp4-count-fpsketchm8-8192-bias\endcsname{0.0012}
\expandafter\def\csname res:acc-ecfp4-count-fpsketchm8-8192-offsetsd\endcsname{0.0029}
\expandafter\def\csname res:acc-ecfp4-count-fpsketchm8-8192-over-fpsketch\endcsname{1.0}
\expandafter\def\csname res:acc-ecfp4-count-fpsketchm8-8192-q001\endcsname{\ensuremath{-}0.018}
\expandafter\def\csname res:acc-ecfp4-count-fpsketchm8-8192-q999\endcsname{0.021}
\expandafter\def\csname res:acc-ecfp4-count-fpsketchm8-8192-q9999abs\endcsname{0.027}
\expandafter\def\csname res:acc-ecfp4-count-fpsketchm8-8192-rmse\endcsname{0.0070}
\expandafter\def\csname res:acc-ecfp4-count-fpsketchm8-8192-rmsesqrtd\endcsname{0.64}
\expandafter\def\csname res:acc-ecfp4-count-fpsketchm8-8192-spec\endcsname{0.028}
\expandafter\def\csname res:acc-ecfp4-count-fpsketchm8-8192-specaff\endcsname{0.017}
\expandafter\def\csname res:acc-ecfp4-count-icws-1024-bias\endcsname{\ensuremath{-}0.0030}
\expandafter\def\csname res:acc-ecfp4-count-icws-1024-offsetsd\endcsname{0.0046}
\expandafter\def\csname res:acc-ecfp4-count-icws-1024-over-fpsketch\endcsname{0.6}
\expandafter\def\csname res:acc-ecfp4-count-icws-1024-q001\endcsname{\ensuremath{-}0.035}
\expandafter\def\csname res:acc-ecfp4-count-icws-1024-q999\endcsname{0.030}
\expandafter\def\csname res:acc-ecfp4-count-icws-1024-q9999abs\endcsname{0.045}
\expandafter\def\csname res:acc-ecfp4-count-icws-1024-rmse\endcsname{0.011}
\expandafter\def\csname res:acc-ecfp4-count-icws-1024-rmsesqrtd\endcsname{0.36}
\expandafter\def\csname res:acc-ecfp4-count-icws-1024-spec\endcsname{0.049}
\expandafter\def\csname res:acc-ecfp4-count-icws-1024-specaff\endcsname{0.031}
\expandafter\def\csname res:acc-ecfp4-count-icws-128-bias\endcsname{\ensuremath{-}0.0021}
\expandafter\def\csname res:acc-ecfp4-count-icws-128-offsetsd\endcsname{0.011}
\expandafter\def\csname res:acc-ecfp4-count-icws-128-over-fpsketch\endcsname{0.5}
\expandafter\def\csname res:acc-ecfp4-count-icws-128-q001\endcsname{\ensuremath{-}0.086}
\expandafter\def\csname res:acc-ecfp4-count-icws-128-q999\endcsname{0.091}
\expandafter\def\csname res:acc-ecfp4-count-icws-128-q9999abs\endcsname{0.12}
\expandafter\def\csname res:acc-ecfp4-count-icws-128-rmse\endcsname{0.029}
\expandafter\def\csname res:acc-ecfp4-count-icws-128-rmsesqrtd\endcsname{0.33}
\expandafter\def\csname res:acc-ecfp4-count-icws-128-spec\endcsname{0.12}
\expandafter\def\csname res:acc-ecfp4-count-icws-128-specaff\endcsname{0.085}
\expandafter\def\csname res:acc-ecfp4-count-icws-2048-bias\endcsname{\ensuremath{-}0.0011}
\expandafter\def\csname res:acc-ecfp4-count-icws-2048-offsetsd\endcsname{0.0024}
\expandafter\def\csname res:acc-ecfp4-count-icws-2048-over-fpsketch\endcsname{0.6}
\expandafter\def\csname res:acc-ecfp4-count-icws-2048-q001\endcsname{\ensuremath{-}0.023}
\expandafter\def\csname res:acc-ecfp4-count-icws-2048-q999\endcsname{0.022}
\expandafter\def\csname res:acc-ecfp4-count-icws-2048-q9999abs\endcsname{0.030}
\expandafter\def\csname res:acc-ecfp4-count-icws-2048-rmse\endcsname{0.0073}
\expandafter\def\csname res:acc-ecfp4-count-icws-2048-rmsesqrtd\endcsname{0.33}
\expandafter\def\csname res:acc-ecfp4-count-icws-2048-spec\endcsname{0.030}
\expandafter\def\csname res:acc-ecfp4-count-icws-2048-specaff\endcsname{0.023}
\expandafter\def\csname res:acc-ecfp4-count-icws-256-bias\endcsname{0.00066}
\expandafter\def\csname res:acc-ecfp4-count-icws-256-offsetsd\endcsname{0.0074}
\expandafter\def\csname res:acc-ecfp4-count-icws-256-over-fpsketch\endcsname{0.6}
\expandafter\def\csname res:acc-ecfp4-count-icws-256-q001\endcsname{\ensuremath{-}0.061}
\expandafter\def\csname res:acc-ecfp4-count-icws-256-q999\endcsname{0.067}
\expandafter\def\csname res:acc-ecfp4-count-icws-256-q9999abs\endcsname{0.087}
\expandafter\def\csname res:acc-ecfp4-count-icws-256-rmse\endcsname{0.021}
\expandafter\def\csname res:acc-ecfp4-count-icws-256-rmsesqrtd\endcsname{0.33}
\expandafter\def\csname res:acc-ecfp4-count-icws-256-spec\endcsname{0.083}
\expandafter\def\csname res:acc-ecfp4-count-icws-256-specaff\endcsname{0.062}
\expandafter\def\csname res:acc-ecfp4-count-icws-4096-bias\endcsname{\ensuremath{-}0.00047}
\expandafter\def\csname res:acc-ecfp4-count-icws-4096-offsetsd\endcsname{0.0024}
\expandafter\def\csname res:acc-ecfp4-count-icws-4096-over-fpsketch\endcsname{0.5}
\expandafter\def\csname res:acc-ecfp4-count-icws-4096-q001\endcsname{\ensuremath{-}0.016}
\expandafter\def\csname res:acc-ecfp4-count-icws-4096-q999\endcsname{0.016}
\expandafter\def\csname res:acc-ecfp4-count-icws-4096-q9999abs\endcsname{0.022}
\expandafter\def\csname res:acc-ecfp4-count-icws-4096-rmse\endcsname{0.0053}
\expandafter\def\csname res:acc-ecfp4-count-icws-4096-rmsesqrtd\endcsname{0.34}
\expandafter\def\csname res:acc-ecfp4-count-icws-4096-spec\endcsname{0.024}
\expandafter\def\csname res:acc-ecfp4-count-icws-4096-specaff\endcsname{0.015}
\expandafter\def\csname res:acc-ecfp4-count-icws-512-bias\endcsname{\ensuremath{-}0.0034}
\expandafter\def\csname res:acc-ecfp4-count-icws-512-offsetsd\endcsname{0.0042}
\expandafter\def\csname res:acc-ecfp4-count-icws-512-over-fpsketch\endcsname{0.5}
\expandafter\def\csname res:acc-ecfp4-count-icws-512-q001\endcsname{\ensuremath{-}0.048}
\expandafter\def\csname res:acc-ecfp4-count-icws-512-q999\endcsname{0.043}
\expandafter\def\csname res:acc-ecfp4-count-icws-512-q9999abs\endcsname{0.061}
\expandafter\def\csname res:acc-ecfp4-count-icws-512-rmse\endcsname{0.015}
\expandafter\def\csname res:acc-ecfp4-count-icws-512-rmsesqrtd\endcsname{0.33}
\expandafter\def\csname res:acc-ecfp4-count-icws-512-spec\endcsname{0.062}
\expandafter\def\csname res:acc-ecfp4-count-icws-512-specaff\endcsname{0.044}
\expandafter\def\csname res:acc-ecfp4-count-icws-8192-bias\endcsname{\ensuremath{-}0.00012}
\expandafter\def\csname res:acc-ecfp4-count-icws-8192-offsetsd\endcsname{0.0021}
\expandafter\def\csname res:acc-ecfp4-count-icws-8192-over-fpsketch\endcsname{0.6}
\expandafter\def\csname res:acc-ecfp4-count-icws-8192-q001\endcsname{\ensuremath{-}0.011}
\expandafter\def\csname res:acc-ecfp4-count-icws-8192-q999\endcsname{0.012}
\expandafter\def\csname res:acc-ecfp4-count-icws-8192-q9999abs\endcsname{0.016}
\expandafter\def\csname res:acc-ecfp4-count-icws-8192-rmse\endcsname{0.0040}
\expandafter\def\csname res:acc-ecfp4-count-icws-8192-rmsesqrtd\endcsname{0.36}
\expandafter\def\csname res:acc-ecfp4-count-icws-8192-spec\endcsname{0.019}
\expandafter\def\csname res:acc-ecfp4-count-icws-8192-specaff\endcsname{0.011}
\expandafter\def\csname res:acc-ecfp4-count-minhash-1024-bias\endcsname{\ensuremath{-}0.000019}
\expandafter\def\csname res:acc-ecfp4-count-minhash-1024-offsetsd\endcsname{0.0054}
\expandafter\def\csname res:acc-ecfp4-count-minhash-1024-over-fpsketch\endcsname{0.6}
\expandafter\def\csname res:acc-ecfp4-count-minhash-1024-q001\endcsname{\ensuremath{-}0.031}
\expandafter\def\csname res:acc-ecfp4-count-minhash-1024-q999\endcsname{0.033}
\expandafter\def\csname res:acc-ecfp4-count-minhash-1024-q9999abs\endcsname{0.045}
\expandafter\def\csname res:acc-ecfp4-count-minhash-1024-rmse\endcsname{0.011}
\expandafter\def\csname res:acc-ecfp4-count-minhash-1024-rmsesqrtd\endcsname{0.35}
\expandafter\def\csname res:acc-ecfp4-count-minhash-1024-spec\endcsname{0.049}
\expandafter\def\csname res:acc-ecfp4-count-minhash-1024-specaff\endcsname{0.031}
\expandafter\def\csname res:acc-ecfp4-count-minhash-128-bias\endcsname{0.0000021}
\expandafter\def\csname res:acc-ecfp4-count-minhash-128-offsetsd\endcsname{0.014}
\expandafter\def\csname res:acc-ecfp4-count-minhash-128-over-fpsketch\endcsname{0.6}
\expandafter\def\csname res:acc-ecfp4-count-minhash-128-q001\endcsname{\ensuremath{-}0.088}
\expandafter\def\csname res:acc-ecfp4-count-minhash-128-q999\endcsname{0.094}
\expandafter\def\csname res:acc-ecfp4-count-minhash-128-q9999abs\endcsname{0.13}
\expandafter\def\csname res:acc-ecfp4-count-minhash-128-rmse\endcsname{0.031}
\expandafter\def\csname res:acc-ecfp4-count-minhash-128-rmsesqrtd\endcsname{0.35}
\expandafter\def\csname res:acc-ecfp4-count-minhash-128-spec\endcsname{0.14}
\expandafter\def\csname res:acc-ecfp4-count-minhash-128-specaff\endcsname{0.090}
\expandafter\def\csname res:acc-ecfp4-count-minhash-2048-bias\endcsname{\ensuremath{-}0.00074}
\expandafter\def\csname res:acc-ecfp4-count-minhash-2048-offsetsd\endcsname{0.0024}
\expandafter\def\csname res:acc-ecfp4-count-minhash-2048-over-fpsketch\endcsname{0.6}
\expandafter\def\csname res:acc-ecfp4-count-minhash-2048-q001\endcsname{\ensuremath{-}0.023}
\expandafter\def\csname res:acc-ecfp4-count-minhash-2048-q999\endcsname{0.022}
\expandafter\def\csname res:acc-ecfp4-count-minhash-2048-q9999abs\endcsname{0.031}
\expandafter\def\csname res:acc-ecfp4-count-minhash-2048-rmse\endcsname{0.0073}
\expandafter\def\csname res:acc-ecfp4-count-minhash-2048-rmsesqrtd\endcsname{0.33}
\expandafter\def\csname res:acc-ecfp4-count-minhash-2048-spec\endcsname{0.030}
\expandafter\def\csname res:acc-ecfp4-count-minhash-2048-specaff\endcsname{0.022}
\expandafter\def\csname res:acc-ecfp4-count-minhash-256-bias\endcsname{0.0012}
\expandafter\def\csname res:acc-ecfp4-count-minhash-256-offsetsd\endcsname{0.010}
\expandafter\def\csname res:acc-ecfp4-count-minhash-256-over-fpsketch\endcsname{0.6}
\expandafter\def\csname res:acc-ecfp4-count-minhash-256-q001\endcsname{\ensuremath{-}0.061}
\expandafter\def\csname res:acc-ecfp4-count-minhash-256-q999\endcsname{0.067}
\expandafter\def\csname res:acc-ecfp4-count-minhash-256-q9999abs\endcsname{0.090}
\expandafter\def\csname res:acc-ecfp4-count-minhash-256-rmse\endcsname{0.022}
\expandafter\def\csname res:acc-ecfp4-count-minhash-256-rmsesqrtd\endcsname{0.35}
\expandafter\def\csname res:acc-ecfp4-count-minhash-256-spec\endcsname{0.099}
\expandafter\def\csname res:acc-ecfp4-count-minhash-256-specaff\endcsname{0.064}
\expandafter\def\csname res:acc-ecfp4-count-minhash-4096-bias\endcsname{0.00044}
\expandafter\def\csname res:acc-ecfp4-count-minhash-4096-offsetsd\endcsname{0.0017}
\expandafter\def\csname res:acc-ecfp4-count-minhash-4096-over-fpsketch\endcsname{0.5}
\expandafter\def\csname res:acc-ecfp4-count-minhash-4096-q001\endcsname{\ensuremath{-}0.015}
\expandafter\def\csname res:acc-ecfp4-count-minhash-4096-q999\endcsname{0.016}
\expandafter\def\csname res:acc-ecfp4-count-minhash-4096-q9999abs\endcsname{0.021}
\expandafter\def\csname res:acc-ecfp4-count-minhash-4096-rmse\endcsname{0.0051}
\expandafter\def\csname res:acc-ecfp4-count-minhash-4096-rmsesqrtd\endcsname{0.33}
\expandafter\def\csname res:acc-ecfp4-count-minhash-4096-spec\endcsname{0.020}
\expandafter\def\csname res:acc-ecfp4-count-minhash-4096-specaff\endcsname{0.015}
\expandafter\def\csname res:acc-ecfp4-count-minhash-512-bias\endcsname{\ensuremath{-}0.00029}
\expandafter\def\csname res:acc-ecfp4-count-minhash-512-offsetsd\endcsname{0.0078}
\expandafter\def\csname res:acc-ecfp4-count-minhash-512-over-fpsketch\endcsname{0.6}
\expandafter\def\csname res:acc-ecfp4-count-minhash-512-q001\endcsname{\ensuremath{-}0.045}
\expandafter\def\csname res:acc-ecfp4-count-minhash-512-q999\endcsname{0.046}
\expandafter\def\csname res:acc-ecfp4-count-minhash-512-q9999abs\endcsname{0.063}
\expandafter\def\csname res:acc-ecfp4-count-minhash-512-rmse\endcsname{0.016}
\expandafter\def\csname res:acc-ecfp4-count-minhash-512-rmsesqrtd\endcsname{0.36}
\expandafter\def\csname res:acc-ecfp4-count-minhash-512-spec\endcsname{0.072}
\expandafter\def\csname res:acc-ecfp4-count-minhash-512-specaff\endcsname{0.046}
\expandafter\def\csname res:acc-ecfp4-count-minhash-8192-bias\endcsname{0.00075}
\expandafter\def\csname res:acc-ecfp4-count-minhash-8192-offsetsd\endcsname{0.0012}
\expandafter\def\csname res:acc-ecfp4-count-minhash-8192-over-fpsketch\endcsname{0.6}
\expandafter\def\csname res:acc-ecfp4-count-minhash-8192-q001\endcsname{\ensuremath{-}0.011}
\expandafter\def\csname res:acc-ecfp4-count-minhash-8192-q999\endcsname{0.012}
\expandafter\def\csname res:acc-ecfp4-count-minhash-8192-q9999abs\endcsname{0.016}
\expandafter\def\csname res:acc-ecfp4-count-minhash-8192-rmse\endcsname{0.0038}
\expandafter\def\csname res:acc-ecfp4-count-minhash-8192-rmsesqrtd\endcsname{0.34}
\expandafter\def\csname res:acc-ecfp4-count-minhash-8192-spec\endcsname{0.016}
\expandafter\def\csname res:acc-ecfp4-count-minhash-8192-specaff\endcsname{0.011}
\expandafter\def\csname res:acc-ecfp4-count-sortslicetmm-1024-bias\endcsname{0.044}
\expandafter\def\csname res:acc-ecfp4-count-sortslicetmm-1024-over-fpsketch\endcsname{2.5}
\expandafter\def\csname res:acc-ecfp4-count-sortslicetmm-1024-q001\endcsname{0}
\expandafter\def\csname res:acc-ecfp4-count-sortslicetmm-1024-q999\endcsname{0.13}
\expandafter\def\csname res:acc-ecfp4-count-sortslicetmm-1024-q9999abs\endcsname{0.16}
\expandafter\def\csname res:acc-ecfp4-count-sortslicetmm-1024-rmse\endcsname{0.048}
\expandafter\def\csname res:acc-ecfp4-count-sortslicetmm-1024-rmsesqrtd\endcsname{1.5}
\expandafter\def\csname res:acc-ecfp4-count-sortslicetmm-1024-spec\endcsname{0.30}
\expandafter\def\csname res:acc-ecfp4-count-sortslicetmm-1024-specaff\endcsname{0.056}
\expandafter\def\csname res:acc-ecfp4-count-sortslicetmm-128-bias\endcsname{0.11}
\expandafter\def\csname res:acc-ecfp4-count-sortslicetmm-128-over-fpsketch\endcsname{2.3}
\expandafter\def\csname res:acc-ecfp4-count-sortslicetmm-128-q001\endcsname{0}
\expandafter\def\csname res:acc-ecfp4-count-sortslicetmm-128-q999\endcsname{0.28}
\expandafter\def\csname res:acc-ecfp4-count-sortslicetmm-128-q9999abs\endcsname{0.33}
\expandafter\def\csname res:acc-ecfp4-count-sortslicetmm-128-rmse\endcsname{0.12}
\expandafter\def\csname res:acc-ecfp4-count-sortslicetmm-128-rmsesqrtd\endcsname{1.4}
\expandafter\def\csname res:acc-ecfp4-count-sortslicetmm-128-spec\endcsname{0.78}
\expandafter\def\csname res:acc-ecfp4-count-sortslicetmm-128-specaff\endcsname{0.095}
\expandafter\def\csname res:acc-ecfp4-count-sortslicetmm-2048-bias\endcsname{0.031}
\expandafter\def\csname res:acc-ecfp4-count-sortslicetmm-2048-over-fpsketch\endcsname{2.6}
\expandafter\def\csname res:acc-ecfp4-count-sortslicetmm-2048-q001\endcsname{0}
\expandafter\def\csname res:acc-ecfp4-count-sortslicetmm-2048-q999\endcsname{0.099}
\expandafter\def\csname res:acc-ecfp4-count-sortslicetmm-2048-q9999abs\endcsname{0.13}
\expandafter\def\csname res:acc-ecfp4-count-sortslicetmm-2048-rmse\endcsname{0.035}
\expandafter\def\csname res:acc-ecfp4-count-sortslicetmm-2048-rmsesqrtd\endcsname{1.6}
\expandafter\def\csname res:acc-ecfp4-count-sortslicetmm-2048-spec\endcsname{0.22}
\expandafter\def\csname res:acc-ecfp4-count-sortslicetmm-2048-specaff\endcsname{0.048}
\expandafter\def\csname res:acc-ecfp4-count-sortslicetmm-256-bias\endcsname{0.083}
\expandafter\def\csname res:acc-ecfp4-count-sortslicetmm-256-over-fpsketch\endcsname{2.4}
\expandafter\def\csname res:acc-ecfp4-count-sortslicetmm-256-q001\endcsname{0}
\expandafter\def\csname res:acc-ecfp4-count-sortslicetmm-256-q999\endcsname{0.21}
\expandafter\def\csname res:acc-ecfp4-count-sortslicetmm-256-q9999abs\endcsname{0.26}
\expandafter\def\csname res:acc-ecfp4-count-sortslicetmm-256-rmse\endcsname{0.089}
\expandafter\def\csname res:acc-ecfp4-count-sortslicetmm-256-rmsesqrtd\endcsname{1.4}
\expandafter\def\csname res:acc-ecfp4-count-sortslicetmm-256-spec\endcsname{0.56}
\expandafter\def\csname res:acc-ecfp4-count-sortslicetmm-256-specaff\endcsname{0.079}
\expandafter\def\csname res:acc-ecfp4-count-sortslicetmm-4096-bias\endcsname{0.022}
\expandafter\def\csname res:acc-ecfp4-count-sortslicetmm-4096-over-fpsketch\endcsname{2.5}
\expandafter\def\csname res:acc-ecfp4-count-sortslicetmm-4096-q001\endcsname{0}
\expandafter\def\csname res:acc-ecfp4-count-sortslicetmm-4096-q999\endcsname{0.079}
\expandafter\def\csname res:acc-ecfp4-count-sortslicetmm-4096-q9999abs\endcsname{0.10}
\expandafter\def\csname res:acc-ecfp4-count-sortslicetmm-4096-rmse\endcsname{0.025}
\expandafter\def\csname res:acc-ecfp4-count-sortslicetmm-4096-rmsesqrtd\endcsname{1.6}
\expandafter\def\csname res:acc-ecfp4-count-sortslicetmm-4096-spec\endcsname{0.16}
\expandafter\def\csname res:acc-ecfp4-count-sortslicetmm-4096-specaff\endcsname{0.042}
\expandafter\def\csname res:acc-ecfp4-count-sortslicetmm-512-bias\endcsname{0.060}
\expandafter\def\csname res:acc-ecfp4-count-sortslicetmm-512-over-fpsketch\endcsname{2.4}
\expandafter\def\csname res:acc-ecfp4-count-sortslicetmm-512-q001\endcsname{0}
\expandafter\def\csname res:acc-ecfp4-count-sortslicetmm-512-q999\endcsname{0.16}
\expandafter\def\csname res:acc-ecfp4-count-sortslicetmm-512-q9999abs\endcsname{0.20}
\expandafter\def\csname res:acc-ecfp4-count-sortslicetmm-512-rmse\endcsname{0.065}
\expandafter\def\csname res:acc-ecfp4-count-sortslicetmm-512-rmsesqrtd\endcsname{1.5}
\expandafter\def\csname res:acc-ecfp4-count-sortslicetmm-512-spec\endcsname{0.41}
\expandafter\def\csname res:acc-ecfp4-count-sortslicetmm-512-specaff\endcsname{0.065}
\expandafter\def\csname res:acc-ecfp4-count-sortslicetmm-8192-bias\endcsname{0.015}
\expandafter\def\csname res:acc-ecfp4-count-sortslicetmm-8192-over-fpsketch\endcsname{2.6}
\expandafter\def\csname res:acc-ecfp4-count-sortslicetmm-8192-q001\endcsname{\ensuremath{-}0.0000000030}
\expandafter\def\csname res:acc-ecfp4-count-sortslicetmm-8192-q999\endcsname{0.062}
\expandafter\def\csname res:acc-ecfp4-count-sortslicetmm-8192-q9999abs\endcsname{0.082}
\expandafter\def\csname res:acc-ecfp4-count-sortslicetmm-8192-rmse\endcsname{0.018}
\expandafter\def\csname res:acc-ecfp4-count-sortslicetmm-8192-rmsesqrtd\endcsname{1.6}
\expandafter\def\csname res:acc-ecfp4-count-sortslicetmm-8192-spec\endcsname{0.11}
\expandafter\def\csname res:acc-ecfp4-count-sortslicetmm-8192-specaff\endcsname{0.036}
\expandafter\def\csname res:acc-ecfp4-count-trf-1024-bias\endcsname{\ensuremath{-}0.0017}
\expandafter\def\csname res:acc-ecfp4-count-trf-1024-offsetsd\endcsname{0.0059}
\expandafter\def\csname res:acc-ecfp4-count-trf-1024-over-fpsketch\endcsname{1.6}
\expandafter\def\csname res:acc-ecfp4-count-trf-1024-q001\endcsname{\ensuremath{-}0.096}
\expandafter\def\csname res:acc-ecfp4-count-trf-1024-q999\endcsname{0.092}
\expandafter\def\csname res:acc-ecfp4-count-trf-1024-q9999abs\endcsname{0.12}
\expandafter\def\csname res:acc-ecfp4-count-trf-1024-rmse\endcsname{0.031}
\expandafter\def\csname res:acc-ecfp4-count-trf-1024-rmsesqrtd\endcsname{0.99}
\expandafter\def\csname res:acc-ecfp4-count-trf-1024-spec\endcsname{0.083}
\expandafter\def\csname res:acc-ecfp4-count-trf-1024-specaff\endcsname{0.066}
\expandafter\def\csname res:acc-ecfp4-count-trf-128-bias\endcsname{0.000099}
\expandafter\def\csname res:acc-ecfp4-count-trf-128-offsetsd\endcsname{0.019}
\expandafter\def\csname res:acc-ecfp4-count-trf-128-over-fpsketch\endcsname{1.7}
\expandafter\def\csname res:acc-ecfp4-count-trf-128-q001\endcsname{\ensuremath{-}0.27}
\expandafter\def\csname res:acc-ecfp4-count-trf-128-q999\endcsname{0.26}
\expandafter\def\csname res:acc-ecfp4-count-trf-128-q9999abs\endcsname{0.34}
\expandafter\def\csname res:acc-ecfp4-count-trf-128-rmse\endcsname{0.088}
\expandafter\def\csname res:acc-ecfp4-count-trf-128-rmsesqrtd\endcsname{1.00}
\expandafter\def\csname res:acc-ecfp4-count-trf-128-spec\endcsname{0.25}
\expandafter\def\csname res:acc-ecfp4-count-trf-128-specaff\endcsname{0.20}
\expandafter\def\csname res:acc-ecfp4-count-trf-2048-bias\endcsname{\ensuremath{-}0.0016}
\expandafter\def\csname res:acc-ecfp4-count-trf-2048-offsetsd\endcsname{0.0039}
\expandafter\def\csname res:acc-ecfp4-count-trf-2048-over-fpsketch\endcsname{1.6}
\expandafter\def\csname res:acc-ecfp4-count-trf-2048-q001\endcsname{\ensuremath{-}0.068}
\expandafter\def\csname res:acc-ecfp4-count-trf-2048-q999\endcsname{0.065}
\expandafter\def\csname res:acc-ecfp4-count-trf-2048-q9999abs\endcsname{0.085}
\expandafter\def\csname res:acc-ecfp4-count-trf-2048-rmse\endcsname{0.022}
\expandafter\def\csname res:acc-ecfp4-count-trf-2048-rmsesqrtd\endcsname{0.99}
\expandafter\def\csname res:acc-ecfp4-count-trf-2048-spec\endcsname{0.057}
\expandafter\def\csname res:acc-ecfp4-count-trf-2048-specaff\endcsname{0.047}
\expandafter\def\csname res:acc-ecfp4-count-trf-256-bias\endcsname{\ensuremath{-}0.00072}
\expandafter\def\csname res:acc-ecfp4-count-trf-256-offsetsd\endcsname{0.011}
\expandafter\def\csname res:acc-ecfp4-count-trf-256-over-fpsketch\endcsname{1.7}
\expandafter\def\csname res:acc-ecfp4-count-trf-256-q001\endcsname{\ensuremath{-}0.19}
\expandafter\def\csname res:acc-ecfp4-count-trf-256-q999\endcsname{0.19}
\expandafter\def\csname res:acc-ecfp4-count-trf-256-q9999abs\endcsname{0.24}
\expandafter\def\csname res:acc-ecfp4-count-trf-256-rmse\endcsname{0.062}
\expandafter\def\csname res:acc-ecfp4-count-trf-256-rmsesqrtd\endcsname{0.99}
\expandafter\def\csname res:acc-ecfp4-count-trf-256-spec\endcsname{0.17}
\expandafter\def\csname res:acc-ecfp4-count-trf-256-specaff\endcsname{0.14}
\expandafter\def\csname res:acc-ecfp4-count-trf-4096-bias\endcsname{\ensuremath{-}0.00063}
\expandafter\def\csname res:acc-ecfp4-count-trf-4096-offsetsd\endcsname{0.0028}
\expandafter\def\csname res:acc-ecfp4-count-trf-4096-over-fpsketch\endcsname{1.6}
\expandafter\def\csname res:acc-ecfp4-count-trf-4096-q001\endcsname{\ensuremath{-}0.048}
\expandafter\def\csname res:acc-ecfp4-count-trf-4096-q999\endcsname{0.046}
\expandafter\def\csname res:acc-ecfp4-count-trf-4096-q9999abs\endcsname{0.060}
\expandafter\def\csname res:acc-ecfp4-count-trf-4096-rmse\endcsname{0.015}
\expandafter\def\csname res:acc-ecfp4-count-trf-4096-rmsesqrtd\endcsname{0.98}
\expandafter\def\csname res:acc-ecfp4-count-trf-4096-spec\endcsname{0.040}
\expandafter\def\csname res:acc-ecfp4-count-trf-4096-specaff\endcsname{0.032}
\expandafter\def\csname res:acc-ecfp4-count-trf-512-bias\endcsname{\ensuremath{-}0.0027}
\expandafter\def\csname res:acc-ecfp4-count-trf-512-offsetsd\endcsname{0.0081}
\expandafter\def\csname res:acc-ecfp4-count-trf-512-over-fpsketch\endcsname{1.6}
\expandafter\def\csname res:acc-ecfp4-count-trf-512-q001\endcsname{\ensuremath{-}0.14}
\expandafter\def\csname res:acc-ecfp4-count-trf-512-q999\endcsname{0.13}
\expandafter\def\csname res:acc-ecfp4-count-trf-512-q9999abs\endcsname{0.17}
\expandafter\def\csname res:acc-ecfp4-count-trf-512-rmse\endcsname{0.044}
\expandafter\def\csname res:acc-ecfp4-count-trf-512-rmsesqrtd\endcsname{0.99}
\expandafter\def\csname res:acc-ecfp4-count-trf-512-spec\endcsname{0.11}
\expandafter\def\csname res:acc-ecfp4-count-trf-512-specaff\endcsname{0.093}
\expandafter\def\csname res:acc-ecfp4-count-trf-8192-bias\endcsname{0.00012}
\expandafter\def\csname res:acc-ecfp4-count-trf-8192-offsetsd\endcsname{0.0016}
\expandafter\def\csname res:acc-ecfp4-count-trf-8192-over-fpsketch\endcsname{1.6}
\expandafter\def\csname res:acc-ecfp4-count-trf-8192-q001\endcsname{\ensuremath{-}0.033}
\expandafter\def\csname res:acc-ecfp4-count-trf-8192-q999\endcsname{0.033}
\expandafter\def\csname res:acc-ecfp4-count-trf-8192-q9999abs\endcsname{0.042}
\expandafter\def\csname res:acc-ecfp4-count-trf-8192-rmse\endcsname{0.011}
\expandafter\def\csname res:acc-ecfp4-count-trf-8192-rmsesqrtd\endcsname{0.98}
\expandafter\def\csname res:acc-ecfp4-count-trf-8192-spec\endcsname{0.027}
\expandafter\def\csname res:acc-ecfp4-count-trf-8192-specaff\endcsname{0.023}
\expandafter\def\csname res:acc-fpsketch-rmsesqrtd-max\endcsname{0.63}
\expandafter\def\csname res:acc-fpsketch-rmsesqrtd-min\endcsname{0.53}
\expandafter\def\csname res:acc-giant-binary-foldtmm-1024-bias\endcsname{0.46}
\expandafter\def\csname res:acc-giant-binary-foldtmm-1024-offsetsd\endcsname{0.0012}
\expandafter\def\csname res:acc-giant-binary-foldtmm-1024-over-fpsketch\endcsname{29}
\expandafter\def\csname res:acc-giant-binary-foldtmm-1024-q001\endcsname{0.14}
\expandafter\def\csname res:acc-giant-binary-foldtmm-1024-q999\endcsname{0.83}
\expandafter\def\csname res:acc-giant-binary-foldtmm-1024-q9999abs\endcsname{0.89}
\expandafter\def\csname res:acc-giant-binary-foldtmm-1024-rmse\endcsname{0.47}
\expandafter\def\csname res:acc-giant-binary-foldtmm-1024-rmsesqrtd\endcsname{15}
\expandafter\def\csname res:acc-giant-binary-foldtmm-1024-spec\endcsname{6.7}
\expandafter\def\csname res:acc-giant-binary-foldtmm-1024-specaff\endcsname{1.3}
\expandafter\def\csname res:acc-giant-binary-foldtmm-128-bias\endcsname{0.93}
\expandafter\def\csname res:acc-giant-binary-foldtmm-128-offsetsd\endcsname{0.00025}
\expandafter\def\csname res:acc-giant-binary-foldtmm-128-over-fpsketch\endcsname{20}
\expandafter\def\csname res:acc-giant-binary-foldtmm-128-q001\endcsname{0.68}
\expandafter\def\csname res:acc-giant-binary-foldtmm-128-q999\endcsname{0.99}
\expandafter\def\csname res:acc-giant-binary-foldtmm-128-q9999abs\endcsname{1.00}
\expandafter\def\csname res:acc-giant-binary-foldtmm-128-rmse\endcsname{0.93}
\expandafter\def\csname res:acc-giant-binary-foldtmm-128-rmsesqrtd\endcsname{11}
\expandafter\def\csname res:acc-giant-binary-foldtmm-128-spec\endcsname{13}
\expandafter\def\csname res:acc-giant-binary-foldtmm-128-specaff\endcsname{0.20}
\expandafter\def\csname res:acc-giant-binary-foldtmm-2048-bias\endcsname{0.25}
\expandafter\def\csname res:acc-giant-binary-foldtmm-2048-offsetsd\endcsname{0.00024}
\expandafter\def\csname res:acc-giant-binary-foldtmm-2048-over-fpsketch\endcsname{23}
\expandafter\def\csname res:acc-giant-binary-foldtmm-2048-q001\endcsname{0.067}
\expandafter\def\csname res:acc-giant-binary-foldtmm-2048-q999\endcsname{0.56}
\expandafter\def\csname res:acc-giant-binary-foldtmm-2048-q9999abs\endcsname{0.64}
\expandafter\def\csname res:acc-giant-binary-foldtmm-2048-rmse\endcsname{0.26}
\expandafter\def\csname res:acc-giant-binary-foldtmm-2048-rmsesqrtd\endcsname{12}
\expandafter\def\csname res:acc-giant-binary-foldtmm-2048-spec\endcsname{3.7}
\expandafter\def\csname res:acc-giant-binary-foldtmm-2048-specaff\endcsname{0.87}
\expandafter\def\csname res:acc-giant-binary-foldtmm-256-bias\endcsname{0.88}
\expandafter\def\csname res:acc-giant-binary-foldtmm-256-offsetsd\endcsname{0.00079}
\expandafter\def\csname res:acc-giant-binary-foldtmm-256-over-fpsketch\endcsname{26}
\expandafter\def\csname res:acc-giant-binary-foldtmm-256-q001\endcsname{0.47}
\expandafter\def\csname res:acc-giant-binary-foldtmm-256-q999\endcsname{0.98}
\expandafter\def\csname res:acc-giant-binary-foldtmm-256-q9999abs\endcsname{0.99}
\expandafter\def\csname res:acc-giant-binary-foldtmm-256-rmse\endcsname{0.88}
\expandafter\def\csname res:acc-giant-binary-foldtmm-256-rmsesqrtd\endcsname{14}
\expandafter\def\csname res:acc-giant-binary-foldtmm-256-spec\endcsname{13}
\expandafter\def\csname res:acc-giant-binary-foldtmm-256-specaff\endcsname{0.67}
\expandafter\def\csname res:acc-giant-binary-foldtmm-4096-bias\endcsname{0.13}
\expandafter\def\csname res:acc-giant-binary-foldtmm-4096-offsetsd\endcsname{0.00047}
\expandafter\def\csname res:acc-giant-binary-foldtmm-4096-over-fpsketch\endcsname{16}
\expandafter\def\csname res:acc-giant-binary-foldtmm-4096-q001\endcsname{0.032}
\expandafter\def\csname res:acc-giant-binary-foldtmm-4096-q999\endcsname{0.31}
\expandafter\def\csname res:acc-giant-binary-foldtmm-4096-q9999abs\endcsname{0.37}
\expandafter\def\csname res:acc-giant-binary-foldtmm-4096-rmse\endcsname{0.14}
\expandafter\def\csname res:acc-giant-binary-foldtmm-4096-rmsesqrtd\endcsname{8.7}
\expandafter\def\csname res:acc-giant-binary-foldtmm-4096-spec\endcsname{1.9}
\expandafter\def\csname res:acc-giant-binary-foldtmm-4096-specaff\endcsname{0.48}
\expandafter\def\csname res:acc-giant-binary-foldtmm-512-bias\endcsname{0.71}
\expandafter\def\csname res:acc-giant-binary-foldtmm-512-offsetsd\endcsname{0.00078}
\expandafter\def\csname res:acc-giant-binary-foldtmm-512-over-fpsketch\endcsname{31}
\expandafter\def\csname res:acc-giant-binary-foldtmm-512-q001\endcsname{0.26}
\expandafter\def\csname res:acc-giant-binary-foldtmm-512-q999\endcsname{0.96}
\expandafter\def\csname res:acc-giant-binary-foldtmm-512-q9999abs\endcsname{0.97}
\expandafter\def\csname res:acc-giant-binary-foldtmm-512-rmse\endcsname{0.72}
\expandafter\def\csname res:acc-giant-binary-foldtmm-512-rmsesqrtd\endcsname{16}
\expandafter\def\csname res:acc-giant-binary-foldtmm-512-spec\endcsname{10}
\expandafter\def\csname res:acc-giant-binary-foldtmm-512-specaff\endcsname{1.3}
\expandafter\def\csname res:acc-giant-binary-foldtmm-8192-bias\endcsname{0.066}
\expandafter\def\csname res:acc-giant-binary-foldtmm-8192-offsetsd\endcsname{0.00042}
\expandafter\def\csname res:acc-giant-binary-foldtmm-8192-over-fpsketch\endcsname{12}
\expandafter\def\csname res:acc-giant-binary-foldtmm-8192-q001\endcsname{0.015}
\expandafter\def\csname res:acc-giant-binary-foldtmm-8192-q999\endcsname{0.16}
\expandafter\def\csname res:acc-giant-binary-foldtmm-8192-q9999abs\endcsname{0.19}
\expandafter\def\csname res:acc-giant-binary-foldtmm-8192-rmse\endcsname{0.069}
\expandafter\def\csname res:acc-giant-binary-foldtmm-8192-rmsesqrtd\endcsname{6.3}
\expandafter\def\csname res:acc-giant-binary-foldtmm-8192-spec\endcsname{0.97}
\expandafter\def\csname res:acc-giant-binary-foldtmm-8192-specaff\endcsname{0.25}
\expandafter\def\csname res:acc-giant-binary-foldtmm-beats-fpsketch-from\endcsname{never}
\expandafter\def\csname res:acc-giant-binary-fpsketch-1024-bias\endcsname{0.000072}
\expandafter\def\csname res:acc-giant-binary-fpsketch-1024-offsetsd\endcsname{0.0015}
\expandafter\def\csname res:acc-giant-binary-fpsketch-1024-over-fpsketch\endcsname{1.0}
\expandafter\def\csname res:acc-giant-binary-fpsketch-1024-q001\endcsname{\ensuremath{-}0.050}
\expandafter\def\csname res:acc-giant-binary-fpsketch-1024-q999\endcsname{0.054}
\expandafter\def\csname res:acc-giant-binary-fpsketch-1024-q9999abs\endcsname{0.067}
\expandafter\def\csname res:acc-giant-binary-fpsketch-1024-rmse\endcsname{0.017}
\expandafter\def\csname res:acc-giant-binary-fpsketch-1024-rmsesqrtd\endcsname{0.53}
\expandafter\def\csname res:acc-giant-binary-fpsketch-1024-spec\endcsname{0.084}
\expandafter\def\csname res:acc-giant-binary-fpsketch-1024-specaff\endcsname{0.078}
\expandafter\def\csname res:acc-giant-binary-fpsketch-128-bias\endcsname{0.0012}
\expandafter\def\csname res:acc-giant-binary-fpsketch-128-offsetsd\endcsname{0.0058}
\expandafter\def\csname res:acc-giant-binary-fpsketch-128-over-fpsketch\endcsname{1.0}
\expandafter\def\csname res:acc-giant-binary-fpsketch-128-q001\endcsname{\ensuremath{-}0.13}
\expandafter\def\csname res:acc-giant-binary-fpsketch-128-q999\endcsname{0.16}
\expandafter\def\csname res:acc-giant-binary-fpsketch-128-q9999abs\endcsname{0.20}
\expandafter\def\csname res:acc-giant-binary-fpsketch-128-rmse\endcsname{0.047}
\expandafter\def\csname res:acc-giant-binary-fpsketch-128-rmsesqrtd\endcsname{0.53}
\expandafter\def\csname res:acc-giant-binary-fpsketch-128-spec\endcsname{0.26}
\expandafter\def\csname res:acc-giant-binary-fpsketch-128-specaff\endcsname{0.24}
\expandafter\def\csname res:acc-giant-binary-fpsketch-2048-bias\endcsname{\ensuremath{-}0.000099}
\expandafter\def\csname res:acc-giant-binary-fpsketch-2048-offsetsd\endcsname{0.00061}
\expandafter\def\csname res:acc-giant-binary-fpsketch-2048-over-fpsketch\endcsname{1.0}
\expandafter\def\csname res:acc-giant-binary-fpsketch-2048-q001\endcsname{\ensuremath{-}0.036}
\expandafter\def\csname res:acc-giant-binary-fpsketch-2048-q999\endcsname{0.037}
\expandafter\def\csname res:acc-giant-binary-fpsketch-2048-q9999abs\endcsname{0.047}
\expandafter\def\csname res:acc-giant-binary-fpsketch-2048-rmse\endcsname{0.012}
\expandafter\def\csname res:acc-giant-binary-fpsketch-2048-rmsesqrtd\endcsname{0.53}
\expandafter\def\csname res:acc-giant-binary-fpsketch-2048-spec\endcsname{0.056}
\expandafter\def\csname res:acc-giant-binary-fpsketch-2048-specaff\endcsname{0.054}
\expandafter\def\csname res:acc-giant-binary-fpsketch-256-bias\endcsname{\ensuremath{-}0.00024}
\expandafter\def\csname res:acc-giant-binary-fpsketch-256-offsetsd\endcsname{0.0046}
\expandafter\def\csname res:acc-giant-binary-fpsketch-256-over-fpsketch\endcsname{1.0}
\expandafter\def\csname res:acc-giant-binary-fpsketch-256-q001\endcsname{\ensuremath{-}0.098}
\expandafter\def\csname res:acc-giant-binary-fpsketch-256-q999\endcsname{0.11}
\expandafter\def\csname res:acc-giant-binary-fpsketch-256-q9999abs\endcsname{0.14}
\expandafter\def\csname res:acc-giant-binary-fpsketch-256-rmse\endcsname{0.033}
\expandafter\def\csname res:acc-giant-binary-fpsketch-256-rmsesqrtd\endcsname{0.54}
\expandafter\def\csname res:acc-giant-binary-fpsketch-256-spec\endcsname{0.18}
\expandafter\def\csname res:acc-giant-binary-fpsketch-256-specaff\endcsname{0.16}
\expandafter\def\csname res:acc-giant-binary-fpsketch-4096-bias\endcsname{0.00015}
\expandafter\def\csname res:acc-giant-binary-fpsketch-4096-offsetsd\endcsname{0.0011}
\expandafter\def\csname res:acc-giant-binary-fpsketch-4096-over-fpsketch\endcsname{1.0}
\expandafter\def\csname res:acc-giant-binary-fpsketch-4096-q001\endcsname{\ensuremath{-}0.025}
\expandafter\def\csname res:acc-giant-binary-fpsketch-4096-q999\endcsname{0.027}
\expandafter\def\csname res:acc-giant-binary-fpsketch-4096-q9999abs\endcsname{0.033}
\expandafter\def\csname res:acc-giant-binary-fpsketch-4096-rmse\endcsname{0.0083}
\expandafter\def\csname res:acc-giant-binary-fpsketch-4096-rmsesqrtd\endcsname{0.53}
\expandafter\def\csname res:acc-giant-binary-fpsketch-4096-spec\endcsname{0.045}
\expandafter\def\csname res:acc-giant-binary-fpsketch-4096-specaff\endcsname{0.039}
\expandafter\def\csname res:acc-giant-binary-fpsketch-512-bias\endcsname{0.0015}
\expandafter\def\csname res:acc-giant-binary-fpsketch-512-offsetsd\endcsname{0.0028}
\expandafter\def\csname res:acc-giant-binary-fpsketch-512-over-fpsketch\endcsname{1.0}
\expandafter\def\csname res:acc-giant-binary-fpsketch-512-q001\endcsname{\ensuremath{-}0.069}
\expandafter\def\csname res:acc-giant-binary-fpsketch-512-q999\endcsname{0.079}
\expandafter\def\csname res:acc-giant-binary-fpsketch-512-q9999abs\endcsname{0.097}
\expandafter\def\csname res:acc-giant-binary-fpsketch-512-rmse\endcsname{0.024}
\expandafter\def\csname res:acc-giant-binary-fpsketch-512-rmsesqrtd\endcsname{0.54}
\expandafter\def\csname res:acc-giant-binary-fpsketch-512-spec\endcsname{0.13}
\expandafter\def\csname res:acc-giant-binary-fpsketch-512-specaff\endcsname{0.11}
\expandafter\def\csname res:acc-giant-binary-fpsketch-8192-bias\endcsname{\ensuremath{-}0.000088}
\expandafter\def\csname res:acc-giant-binary-fpsketch-8192-offsetsd\endcsname{0.00078}
\expandafter\def\csname res:acc-giant-binary-fpsketch-8192-over-fpsketch\endcsname{1.0}
\expandafter\def\csname res:acc-giant-binary-fpsketch-8192-q001\endcsname{\ensuremath{-}0.018}
\expandafter\def\csname res:acc-giant-binary-fpsketch-8192-q999\endcsname{0.019}
\expandafter\def\csname res:acc-giant-binary-fpsketch-8192-q9999abs\endcsname{0.024}
\expandafter\def\csname res:acc-giant-binary-fpsketch-8192-rmse\endcsname{0.0059}
\expandafter\def\csname res:acc-giant-binary-fpsketch-8192-rmsesqrtd\endcsname{0.53}
\expandafter\def\csname res:acc-giant-binary-fpsketch-8192-spec\endcsname{0.032}
\expandafter\def\csname res:acc-giant-binary-fpsketch-8192-specaff\endcsname{0.027}
\expandafter\def\csname res:acc-giant-binary-fpsketch-maxabsbias\endcsname{0.0015}
\expandafter\def\csname res:acc-giant-binary-fpsketch-over-minhash-max\endcsname{2.3}
\expandafter\def\csname res:acc-giant-binary-fpsketch-over-minhash-min\endcsname{2.1}
\expandafter\def\csname res:acc-giant-binary-fpsketch-rmsesqrtd-max\endcsname{0.54}
\expandafter\def\csname res:acc-giant-binary-fpsketch-rmsesqrtd-min\endcsname{0.53}
\expandafter\def\csname res:acc-giant-binary-fpsketchm1-1024-bias\endcsname{0.00064}
\expandafter\def\csname res:acc-giant-binary-fpsketchm1-1024-offsetsd\endcsname{0.0021}
\expandafter\def\csname res:acc-giant-binary-fpsketchm1-1024-over-fpsketch\endcsname{1.0}
\expandafter\def\csname res:acc-giant-binary-fpsketchm1-1024-q001\endcsname{\ensuremath{-}0.049}
\expandafter\def\csname res:acc-giant-binary-fpsketchm1-1024-q999\endcsname{0.054}
\expandafter\def\csname res:acc-giant-binary-fpsketchm1-1024-q9999abs\endcsname{0.067}
\expandafter\def\csname res:acc-giant-binary-fpsketchm1-1024-rmse\endcsname{0.017}
\expandafter\def\csname res:acc-giant-binary-fpsketchm1-1024-rmsesqrtd\endcsname{0.53}
\expandafter\def\csname res:acc-giant-binary-fpsketchm1-1024-spec\endcsname{0.088}
\expandafter\def\csname res:acc-giant-binary-fpsketchm1-1024-specaff\endcsname{0.077}
\expandafter\def\csname res:acc-giant-binary-fpsketchm1-128-bias\endcsname{0.0032}
\expandafter\def\csname res:acc-giant-binary-fpsketchm1-128-offsetsd\endcsname{0.0069}
\expandafter\def\csname res:acc-giant-binary-fpsketchm1-128-over-fpsketch\endcsname{1.0}
\expandafter\def\csname res:acc-giant-binary-fpsketchm1-128-q001\endcsname{\ensuremath{-}0.13}
\expandafter\def\csname res:acc-giant-binary-fpsketchm1-128-q999\endcsname{0.16}
\expandafter\def\csname res:acc-giant-binary-fpsketchm1-128-q9999abs\endcsname{0.20}
\expandafter\def\csname res:acc-giant-binary-fpsketchm1-128-rmse\endcsname{0.047}
\expandafter\def\csname res:acc-giant-binary-fpsketchm1-128-rmsesqrtd\endcsname{0.54}
\expandafter\def\csname res:acc-giant-binary-fpsketchm1-128-spec\endcsname{0.27}
\expandafter\def\csname res:acc-giant-binary-fpsketchm1-128-specaff\endcsname{0.24}
\expandafter\def\csname res:acc-giant-binary-fpsketchm1-2048-bias\endcsname{0.00022}
\expandafter\def\csname res:acc-giant-binary-fpsketchm1-2048-offsetsd\endcsname{0.0017}
\expandafter\def\csname res:acc-giant-binary-fpsketchm1-2048-over-fpsketch\endcsname{1.0}
\expandafter\def\csname res:acc-giant-binary-fpsketchm1-2048-q001\endcsname{\ensuremath{-}0.036}
\expandafter\def\csname res:acc-giant-binary-fpsketchm1-2048-q999\endcsname{0.038}
\expandafter\def\csname res:acc-giant-binary-fpsketchm1-2048-q9999abs\endcsname{0.048}
\expandafter\def\csname res:acc-giant-binary-fpsketchm1-2048-rmse\endcsname{0.012}
\expandafter\def\csname res:acc-giant-binary-fpsketchm1-2048-rmsesqrtd\endcsname{0.53}
\expandafter\def\csname res:acc-giant-binary-fpsketchm1-2048-spec\endcsname{0.063}
\expandafter\def\csname res:acc-giant-binary-fpsketchm1-2048-specaff\endcsname{0.054}
\expandafter\def\csname res:acc-giant-binary-fpsketchm1-256-bias\endcsname{0.0024}
\expandafter\def\csname res:acc-giant-binary-fpsketchm1-256-offsetsd\endcsname{0.0036}
\expandafter\def\csname res:acc-giant-binary-fpsketchm1-256-over-fpsketch\endcsname{1.0}
\expandafter\def\csname res:acc-giant-binary-fpsketchm1-256-q001\endcsname{\ensuremath{-}0.095}
\expandafter\def\csname res:acc-giant-binary-fpsketchm1-256-q999\endcsname{0.11}
\expandafter\def\csname res:acc-giant-binary-fpsketchm1-256-q9999abs\endcsname{0.14}
\expandafter\def\csname res:acc-giant-binary-fpsketchm1-256-rmse\endcsname{0.033}
\expandafter\def\csname res:acc-giant-binary-fpsketchm1-256-rmsesqrtd\endcsname{0.53}
\expandafter\def\csname res:acc-giant-binary-fpsketchm1-256-spec\endcsname{0.18}
\expandafter\def\csname res:acc-giant-binary-fpsketchm1-256-specaff\endcsname{0.16}
\expandafter\def\csname res:acc-giant-binary-fpsketchm1-4096-bias\endcsname{\ensuremath{-}0.00018}
\expandafter\def\csname res:acc-giant-binary-fpsketchm1-4096-offsetsd\endcsname{0.00054}
\expandafter\def\csname res:acc-giant-binary-fpsketchm1-4096-over-fpsketch\endcsname{1.0}
\expandafter\def\csname res:acc-giant-binary-fpsketchm1-4096-q001\endcsname{\ensuremath{-}0.026}
\expandafter\def\csname res:acc-giant-binary-fpsketchm1-4096-q999\endcsname{0.026}
\expandafter\def\csname res:acc-giant-binary-fpsketchm1-4096-q9999abs\endcsname{0.033}
\expandafter\def\csname res:acc-giant-binary-fpsketchm1-4096-rmse\endcsname{0.0082}
\expandafter\def\csname res:acc-giant-binary-fpsketchm1-4096-rmsesqrtd\endcsname{0.53}
\expandafter\def\csname res:acc-giant-binary-fpsketchm1-4096-spec\endcsname{0.040}
\expandafter\def\csname res:acc-giant-binary-fpsketchm1-4096-specaff\endcsname{0.037}
\expandafter\def\csname res:acc-giant-binary-fpsketchm1-512-bias\endcsname{0.0014}
\expandafter\def\csname res:acc-giant-binary-fpsketchm1-512-offsetsd\endcsname{0.0036}
\expandafter\def\csname res:acc-giant-binary-fpsketchm1-512-over-fpsketch\endcsname{1.0}
\expandafter\def\csname res:acc-giant-binary-fpsketchm1-512-q001\endcsname{\ensuremath{-}0.069}
\expandafter\def\csname res:acc-giant-binary-fpsketchm1-512-q999\endcsname{0.078}
\expandafter\def\csname res:acc-giant-binary-fpsketchm1-512-q9999abs\endcsname{0.097}
\expandafter\def\csname res:acc-giant-binary-fpsketchm1-512-rmse\endcsname{0.024}
\expandafter\def\csname res:acc-giant-binary-fpsketchm1-512-rmsesqrtd\endcsname{0.54}
\expandafter\def\csname res:acc-giant-binary-fpsketchm1-512-spec\endcsname{0.13}
\expandafter\def\csname res:acc-giant-binary-fpsketchm1-512-specaff\endcsname{0.11}
\expandafter\def\csname res:acc-giant-binary-fpsketchm1-8192-bias\endcsname{\ensuremath{-}0.00021}
\expandafter\def\csname res:acc-giant-binary-fpsketchm1-8192-offsetsd\endcsname{0.00069}
\expandafter\def\csname res:acc-giant-binary-fpsketchm1-8192-over-fpsketch\endcsname{1.0}
\expandafter\def\csname res:acc-giant-binary-fpsketchm1-8192-q001\endcsname{\ensuremath{-}0.018}
\expandafter\def\csname res:acc-giant-binary-fpsketchm1-8192-q999\endcsname{0.018}
\expandafter\def\csname res:acc-giant-binary-fpsketchm1-8192-q9999abs\endcsname{0.024}
\expandafter\def\csname res:acc-giant-binary-fpsketchm1-8192-rmse\endcsname{0.0059}
\expandafter\def\csname res:acc-giant-binary-fpsketchm1-8192-rmsesqrtd\endcsname{0.53}
\expandafter\def\csname res:acc-giant-binary-fpsketchm1-8192-spec\endcsname{0.031}
\expandafter\def\csname res:acc-giant-binary-fpsketchm1-8192-specaff\endcsname{0.027}
\expandafter\def\csname res:acc-giant-binary-fpsketchm16-1024-bias\endcsname{0.00079}
\expandafter\def\csname res:acc-giant-binary-fpsketchm16-1024-offsetsd\endcsname{0.0033}
\expandafter\def\csname res:acc-giant-binary-fpsketchm16-1024-over-fpsketch\endcsname{1.0}
\expandafter\def\csname res:acc-giant-binary-fpsketchm16-1024-q001\endcsname{\ensuremath{-}0.050}
\expandafter\def\csname res:acc-giant-binary-fpsketchm16-1024-q999\endcsname{0.055}
\expandafter\def\csname res:acc-giant-binary-fpsketchm16-1024-q9999abs\endcsname{0.069}
\expandafter\def\csname res:acc-giant-binary-fpsketchm16-1024-rmse\endcsname{0.017}
\expandafter\def\csname res:acc-giant-binary-fpsketchm16-1024-rmsesqrtd\endcsname{0.54}
\expandafter\def\csname res:acc-giant-binary-fpsketchm16-1024-spec\endcsname{0.097}
\expandafter\def\csname res:acc-giant-binary-fpsketchm16-1024-specaff\endcsname{0.080}
\expandafter\def\csname res:acc-giant-binary-fpsketchm16-128-bias\endcsname{0.0041}
\expandafter\def\csname res:acc-giant-binary-fpsketchm16-128-offsetsd\endcsname{0.0060}
\expandafter\def\csname res:acc-giant-binary-fpsketchm16-128-over-fpsketch\endcsname{1.0}
\expandafter\def\csname res:acc-giant-binary-fpsketchm16-128-q001\endcsname{\ensuremath{-}0.13}
\expandafter\def\csname res:acc-giant-binary-fpsketchm16-128-q999\endcsname{0.16}
\expandafter\def\csname res:acc-giant-binary-fpsketchm16-128-q9999abs\endcsname{0.20}
\expandafter\def\csname res:acc-giant-binary-fpsketchm16-128-rmse\endcsname{0.047}
\expandafter\def\csname res:acc-giant-binary-fpsketchm16-128-rmsesqrtd\endcsname{0.54}
\expandafter\def\csname res:acc-giant-binary-fpsketchm16-128-spec\endcsname{0.28}
\expandafter\def\csname res:acc-giant-binary-fpsketchm16-128-specaff\endcsname{0.24}
\expandafter\def\csname res:acc-giant-binary-fpsketchm16-2048-bias\endcsname{0.00068}
\expandafter\def\csname res:acc-giant-binary-fpsketchm16-2048-offsetsd\endcsname{0.0027}
\expandafter\def\csname res:acc-giant-binary-fpsketchm16-2048-over-fpsketch\endcsname{1.0}
\expandafter\def\csname res:acc-giant-binary-fpsketchm16-2048-q001\endcsname{\ensuremath{-}0.036}
\expandafter\def\csname res:acc-giant-binary-fpsketchm16-2048-q999\endcsname{0.039}
\expandafter\def\csname res:acc-giant-binary-fpsketchm16-2048-q9999abs\endcsname{0.048}
\expandafter\def\csname res:acc-giant-binary-fpsketchm16-2048-rmse\endcsname{0.012}
\expandafter\def\csname res:acc-giant-binary-fpsketchm16-2048-rmsesqrtd\endcsname{0.55}
\expandafter\def\csname res:acc-giant-binary-fpsketchm16-2048-spec\endcsname{0.070}
\expandafter\def\csname res:acc-giant-binary-fpsketchm16-2048-specaff\endcsname{0.057}
\expandafter\def\csname res:acc-giant-binary-fpsketchm16-256-bias\endcsname{0.0036}
\expandafter\def\csname res:acc-giant-binary-fpsketchm16-256-offsetsd\endcsname{0.0069}
\expandafter\def\csname res:acc-giant-binary-fpsketchm16-256-over-fpsketch\endcsname{1.0}
\expandafter\def\csname res:acc-giant-binary-fpsketchm16-256-q001\endcsname{\ensuremath{-}0.094}
\expandafter\def\csname res:acc-giant-binary-fpsketchm16-256-q999\endcsname{0.11}
\expandafter\def\csname res:acc-giant-binary-fpsketchm16-256-q9999abs\endcsname{0.14}
\expandafter\def\csname res:acc-giant-binary-fpsketchm16-256-rmse\endcsname{0.034}
\expandafter\def\csname res:acc-giant-binary-fpsketchm16-256-rmsesqrtd\endcsname{0.55}
\expandafter\def\csname res:acc-giant-binary-fpsketchm16-256-spec\endcsname{0.21}
\expandafter\def\csname res:acc-giant-binary-fpsketchm16-256-specaff\endcsname{0.17}
\expandafter\def\csname res:acc-giant-binary-fpsketchm16-4096-bias\endcsname{0.000060}
\expandafter\def\csname res:acc-giant-binary-fpsketchm16-4096-offsetsd\endcsname{0.0013}
\expandafter\def\csname res:acc-giant-binary-fpsketchm16-4096-over-fpsketch\endcsname{1.0}
\expandafter\def\csname res:acc-giant-binary-fpsketchm16-4096-q001\endcsname{\ensuremath{-}0.026}
\expandafter\def\csname res:acc-giant-binary-fpsketchm16-4096-q999\endcsname{0.027}
\expandafter\def\csname res:acc-giant-binary-fpsketchm16-4096-q9999abs\endcsname{0.034}
\expandafter\def\csname res:acc-giant-binary-fpsketchm16-4096-rmse\endcsname{0.0084}
\expandafter\def\csname res:acc-giant-binary-fpsketchm16-4096-rmsesqrtd\endcsname{0.54}
\expandafter\def\csname res:acc-giant-binary-fpsketchm16-4096-spec\endcsname{0.047}
\expandafter\def\csname res:acc-giant-binary-fpsketchm16-4096-specaff\endcsname{0.040}
\expandafter\def\csname res:acc-giant-binary-fpsketchm16-512-bias\endcsname{0.0038}
\expandafter\def\csname res:acc-giant-binary-fpsketchm16-512-offsetsd\endcsname{0.0046}
\expandafter\def\csname res:acc-giant-binary-fpsketchm16-512-over-fpsketch\endcsname{1.0}
\expandafter\def\csname res:acc-giant-binary-fpsketchm16-512-q001\endcsname{\ensuremath{-}0.067}
\expandafter\def\csname res:acc-giant-binary-fpsketchm16-512-q999\endcsname{0.081}
\expandafter\def\csname res:acc-giant-binary-fpsketchm16-512-q9999abs\endcsname{0.099}
\expandafter\def\csname res:acc-giant-binary-fpsketchm16-512-rmse\endcsname{0.024}
\expandafter\def\csname res:acc-giant-binary-fpsketchm16-512-rmsesqrtd\endcsname{0.55}
\expandafter\def\csname res:acc-giant-binary-fpsketchm16-512-spec\endcsname{0.15}
\expandafter\def\csname res:acc-giant-binary-fpsketchm16-512-specaff\endcsname{0.12}
\expandafter\def\csname res:acc-giant-binary-fpsketchm16-8192-bias\endcsname{\ensuremath{-}0.00037}
\expandafter\def\csname res:acc-giant-binary-fpsketchm16-8192-offsetsd\endcsname{0.00088}
\expandafter\def\csname res:acc-giant-binary-fpsketchm16-8192-over-fpsketch\endcsname{1.0}
\expandafter\def\csname res:acc-giant-binary-fpsketchm16-8192-q001\endcsname{\ensuremath{-}0.019}
\expandafter\def\csname res:acc-giant-binary-fpsketchm16-8192-q999\endcsname{0.018}
\expandafter\def\csname res:acc-giant-binary-fpsketchm16-8192-q9999abs\endcsname{0.024}
\expandafter\def\csname res:acc-giant-binary-fpsketchm16-8192-rmse\endcsname{0.0059}
\expandafter\def\csname res:acc-giant-binary-fpsketchm16-8192-rmsesqrtd\endcsname{0.54}
\expandafter\def\csname res:acc-giant-binary-fpsketchm16-8192-spec\endcsname{0.033}
\expandafter\def\csname res:acc-giant-binary-fpsketchm16-8192-specaff\endcsname{0.027}
\expandafter\def\csname res:acc-giant-binary-fpsketchm2-1024-bias\endcsname{0.00016}
\expandafter\def\csname res:acc-giant-binary-fpsketchm2-1024-offsetsd\endcsname{0.0021}
\expandafter\def\csname res:acc-giant-binary-fpsketchm2-1024-over-fpsketch\endcsname{1.0}
\expandafter\def\csname res:acc-giant-binary-fpsketchm2-1024-q001\endcsname{\ensuremath{-}0.050}
\expandafter\def\csname res:acc-giant-binary-fpsketchm2-1024-q999\endcsname{0.054}
\expandafter\def\csname res:acc-giant-binary-fpsketchm2-1024-q9999abs\endcsname{0.067}
\expandafter\def\csname res:acc-giant-binary-fpsketchm2-1024-rmse\endcsname{0.017}
\expandafter\def\csname res:acc-giant-binary-fpsketchm2-1024-rmsesqrtd\endcsname{0.53}
\expandafter\def\csname res:acc-giant-binary-fpsketchm2-1024-spec\endcsname{0.089}
\expandafter\def\csname res:acc-giant-binary-fpsketchm2-1024-specaff\endcsname{0.077}
\expandafter\def\csname res:acc-giant-binary-fpsketchm2-128-bias\endcsname{0.0019}
\expandafter\def\csname res:acc-giant-binary-fpsketchm2-128-offsetsd\endcsname{0.0080}
\expandafter\def\csname res:acc-giant-binary-fpsketchm2-128-over-fpsketch\endcsname{1.0}
\expandafter\def\csname res:acc-giant-binary-fpsketchm2-128-q001\endcsname{\ensuremath{-}0.13}
\expandafter\def\csname res:acc-giant-binary-fpsketchm2-128-q999\endcsname{0.16}
\expandafter\def\csname res:acc-giant-binary-fpsketchm2-128-q9999abs\endcsname{0.20}
\expandafter\def\csname res:acc-giant-binary-fpsketchm2-128-rmse\endcsname{0.047}
\expandafter\def\csname res:acc-giant-binary-fpsketchm2-128-rmsesqrtd\endcsname{0.54}
\expandafter\def\csname res:acc-giant-binary-fpsketchm2-128-spec\endcsname{0.27}
\expandafter\def\csname res:acc-giant-binary-fpsketchm2-128-specaff\endcsname{0.24}
\expandafter\def\csname res:acc-giant-binary-fpsketchm2-2048-bias\endcsname{0.00025}
\expandafter\def\csname res:acc-giant-binary-fpsketchm2-2048-offsetsd\endcsname{0.0013}
\expandafter\def\csname res:acc-giant-binary-fpsketchm2-2048-over-fpsketch\endcsname{1.0}
\expandafter\def\csname res:acc-giant-binary-fpsketchm2-2048-q001\endcsname{\ensuremath{-}0.036}
\expandafter\def\csname res:acc-giant-binary-fpsketchm2-2048-q999\endcsname{0.038}
\expandafter\def\csname res:acc-giant-binary-fpsketchm2-2048-q9999abs\endcsname{0.047}
\expandafter\def\csname res:acc-giant-binary-fpsketchm2-2048-rmse\endcsname{0.012}
\expandafter\def\csname res:acc-giant-binary-fpsketchm2-2048-rmsesqrtd\endcsname{0.53}
\expandafter\def\csname res:acc-giant-binary-fpsketchm2-2048-spec\endcsname{0.061}
\expandafter\def\csname res:acc-giant-binary-fpsketchm2-2048-specaff\endcsname{0.054}
\expandafter\def\csname res:acc-giant-binary-fpsketchm2-256-bias\endcsname{0.0015}
\expandafter\def\csname res:acc-giant-binary-fpsketchm2-256-offsetsd\endcsname{0.0059}
\expandafter\def\csname res:acc-giant-binary-fpsketchm2-256-over-fpsketch\endcsname{1.0}
\expandafter\def\csname res:acc-giant-binary-fpsketchm2-256-q001\endcsname{\ensuremath{-}0.096}
\expandafter\def\csname res:acc-giant-binary-fpsketchm2-256-q999\endcsname{0.11}
\expandafter\def\csname res:acc-giant-binary-fpsketchm2-256-q9999abs\endcsname{0.14}
\expandafter\def\csname res:acc-giant-binary-fpsketchm2-256-rmse\endcsname{0.034}
\expandafter\def\csname res:acc-giant-binary-fpsketchm2-256-rmsesqrtd\endcsname{0.54}
\expandafter\def\csname res:acc-giant-binary-fpsketchm2-256-spec\endcsname{0.19}
\expandafter\def\csname res:acc-giant-binary-fpsketchm2-256-specaff\endcsname{0.16}
\expandafter\def\csname res:acc-giant-binary-fpsketchm2-4096-bias\endcsname{\ensuremath{-}0.000086}
\expandafter\def\csname res:acc-giant-binary-fpsketchm2-4096-offsetsd\endcsname{0.0010}
\expandafter\def\csname res:acc-giant-binary-fpsketchm2-4096-over-fpsketch\endcsname{1.0}
\expandafter\def\csname res:acc-giant-binary-fpsketchm2-4096-q001\endcsname{\ensuremath{-}0.026}
\expandafter\def\csname res:acc-giant-binary-fpsketchm2-4096-q999\endcsname{0.026}
\expandafter\def\csname res:acc-giant-binary-fpsketchm2-4096-q9999abs\endcsname{0.033}
\expandafter\def\csname res:acc-giant-binary-fpsketchm2-4096-rmse\endcsname{0.0083}
\expandafter\def\csname res:acc-giant-binary-fpsketchm2-4096-rmsesqrtd\endcsname{0.53}
\expandafter\def\csname res:acc-giant-binary-fpsketchm2-4096-spec\endcsname{0.044}
\expandafter\def\csname res:acc-giant-binary-fpsketchm2-4096-specaff\endcsname{0.039}
\expandafter\def\csname res:acc-giant-binary-fpsketchm2-512-bias\endcsname{0.00063}
\expandafter\def\csname res:acc-giant-binary-fpsketchm2-512-offsetsd\endcsname{0.0040}
\expandafter\def\csname res:acc-giant-binary-fpsketchm2-512-over-fpsketch\endcsname{1.0}
\expandafter\def\csname res:acc-giant-binary-fpsketchm2-512-q001\endcsname{\ensuremath{-}0.070}
\expandafter\def\csname res:acc-giant-binary-fpsketchm2-512-q999\endcsname{0.077}
\expandafter\def\csname res:acc-giant-binary-fpsketchm2-512-q9999abs\endcsname{0.096}
\expandafter\def\csname res:acc-giant-binary-fpsketchm2-512-rmse\endcsname{0.024}
\expandafter\def\csname res:acc-giant-binary-fpsketchm2-512-rmsesqrtd\endcsname{0.53}
\expandafter\def\csname res:acc-giant-binary-fpsketchm2-512-spec\endcsname{0.13}
\expandafter\def\csname res:acc-giant-binary-fpsketchm2-512-specaff\endcsname{0.11}
\expandafter\def\csname res:acc-giant-binary-fpsketchm2-8192-bias\endcsname{\ensuremath{-}0.00014}
\expandafter\def\csname res:acc-giant-binary-fpsketchm2-8192-offsetsd\endcsname{0.00060}
\expandafter\def\csname res:acc-giant-binary-fpsketchm2-8192-over-fpsketch\endcsname{1.0}
\expandafter\def\csname res:acc-giant-binary-fpsketchm2-8192-q001\endcsname{\ensuremath{-}0.018}
\expandafter\def\csname res:acc-giant-binary-fpsketchm2-8192-q999\endcsname{0.018}
\expandafter\def\csname res:acc-giant-binary-fpsketchm2-8192-q9999abs\endcsname{0.024}
\expandafter\def\csname res:acc-giant-binary-fpsketchm2-8192-rmse\endcsname{0.0058}
\expandafter\def\csname res:acc-giant-binary-fpsketchm2-8192-rmsesqrtd\endcsname{0.53}
\expandafter\def\csname res:acc-giant-binary-fpsketchm2-8192-spec\endcsname{0.030}
\expandafter\def\csname res:acc-giant-binary-fpsketchm2-8192-specaff\endcsname{0.027}
\expandafter\def\csname res:acc-giant-binary-fpsketchm8-1024-bias\endcsname{0.0012}
\expandafter\def\csname res:acc-giant-binary-fpsketchm8-1024-offsetsd\endcsname{0.0024}
\expandafter\def\csname res:acc-giant-binary-fpsketchm8-1024-over-fpsketch\endcsname{1.0}
\expandafter\def\csname res:acc-giant-binary-fpsketchm8-1024-q001\endcsname{\ensuremath{-}0.049}
\expandafter\def\csname res:acc-giant-binary-fpsketchm8-1024-q999\endcsname{0.055}
\expandafter\def\csname res:acc-giant-binary-fpsketchm8-1024-q9999abs\endcsname{0.068}
\expandafter\def\csname res:acc-giant-binary-fpsketchm8-1024-rmse\endcsname{0.017}
\expandafter\def\csname res:acc-giant-binary-fpsketchm8-1024-rmsesqrtd\endcsname{0.54}
\expandafter\def\csname res:acc-giant-binary-fpsketchm8-1024-spec\endcsname{0.096}
\expandafter\def\csname res:acc-giant-binary-fpsketchm8-1024-specaff\endcsname{0.080}
\expandafter\def\csname res:acc-giant-binary-fpsketchm8-128-bias\endcsname{0.0058}
\expandafter\def\csname res:acc-giant-binary-fpsketchm8-128-offsetsd\endcsname{0.0053}
\expandafter\def\csname res:acc-giant-binary-fpsketchm8-128-over-fpsketch\endcsname{1.0}
\expandafter\def\csname res:acc-giant-binary-fpsketchm8-128-q001\endcsname{\ensuremath{-}0.13}
\expandafter\def\csname res:acc-giant-binary-fpsketchm8-128-q999\endcsname{0.17}
\expandafter\def\csname res:acc-giant-binary-fpsketchm8-128-q9999abs\endcsname{0.20}
\expandafter\def\csname res:acc-giant-binary-fpsketchm8-128-rmse\endcsname{0.047}
\expandafter\def\csname res:acc-giant-binary-fpsketchm8-128-rmsesqrtd\endcsname{0.54}
\expandafter\def\csname res:acc-giant-binary-fpsketchm8-128-spec\endcsname{0.28}
\expandafter\def\csname res:acc-giant-binary-fpsketchm8-128-specaff\endcsname{0.24}
\expandafter\def\csname res:acc-giant-binary-fpsketchm8-2048-bias\endcsname{0.00010}
\expandafter\def\csname res:acc-giant-binary-fpsketchm8-2048-offsetsd\endcsname{0.0013}
\expandafter\def\csname res:acc-giant-binary-fpsketchm8-2048-over-fpsketch\endcsname{1.0}
\expandafter\def\csname res:acc-giant-binary-fpsketchm8-2048-q001\endcsname{\ensuremath{-}0.036}
\expandafter\def\csname res:acc-giant-binary-fpsketchm8-2048-q999\endcsname{0.038}
\expandafter\def\csname res:acc-giant-binary-fpsketchm8-2048-q9999abs\endcsname{0.047}
\expandafter\def\csname res:acc-giant-binary-fpsketchm8-2048-rmse\endcsname{0.012}
\expandafter\def\csname res:acc-giant-binary-fpsketchm8-2048-rmsesqrtd\endcsname{0.53}
\expandafter\def\csname res:acc-giant-binary-fpsketchm8-2048-spec\endcsname{0.062}
\expandafter\def\csname res:acc-giant-binary-fpsketchm8-2048-specaff\endcsname{0.055}
\expandafter\def\csname res:acc-giant-binary-fpsketchm8-256-bias\endcsname{0.0040}
\expandafter\def\csname res:acc-giant-binary-fpsketchm8-256-offsetsd\endcsname{0.0055}
\expandafter\def\csname res:acc-giant-binary-fpsketchm8-256-over-fpsketch\endcsname{1.0}
\expandafter\def\csname res:acc-giant-binary-fpsketchm8-256-q001\endcsname{\ensuremath{-}0.094}
\expandafter\def\csname res:acc-giant-binary-fpsketchm8-256-q999\endcsname{0.11}
\expandafter\def\csname res:acc-giant-binary-fpsketchm8-256-q9999abs\endcsname{0.14}
\expandafter\def\csname res:acc-giant-binary-fpsketchm8-256-rmse\endcsname{0.034}
\expandafter\def\csname res:acc-giant-binary-fpsketchm8-256-rmsesqrtd\endcsname{0.54}
\expandafter\def\csname res:acc-giant-binary-fpsketchm8-256-spec\endcsname{0.21}
\expandafter\def\csname res:acc-giant-binary-fpsketchm8-256-specaff\endcsname{0.16}
\expandafter\def\csname res:acc-giant-binary-fpsketchm8-4096-bias\endcsname{\ensuremath{-}0.00020}
\expandafter\def\csname res:acc-giant-binary-fpsketchm8-4096-offsetsd\endcsname{0.00081}
\expandafter\def\csname res:acc-giant-binary-fpsketchm8-4096-over-fpsketch\endcsname{1.0}
\expandafter\def\csname res:acc-giant-binary-fpsketchm8-4096-q001\endcsname{\ensuremath{-}0.026}
\expandafter\def\csname res:acc-giant-binary-fpsketchm8-4096-q999\endcsname{0.026}
\expandafter\def\csname res:acc-giant-binary-fpsketchm8-4096-q9999abs\endcsname{0.033}
\expandafter\def\csname res:acc-giant-binary-fpsketchm8-4096-rmse\endcsname{0.0083}
\expandafter\def\csname res:acc-giant-binary-fpsketchm8-4096-rmsesqrtd\endcsname{0.53}
\expandafter\def\csname res:acc-giant-binary-fpsketchm8-4096-spec\endcsname{0.043}
\expandafter\def\csname res:acc-giant-binary-fpsketchm8-4096-specaff\endcsname{0.039}
\expandafter\def\csname res:acc-giant-binary-fpsketchm8-512-bias\endcsname{0.0012}
\expandafter\def\csname res:acc-giant-binary-fpsketchm8-512-offsetsd\endcsname{0.0041}
\expandafter\def\csname res:acc-giant-binary-fpsketchm8-512-over-fpsketch\endcsname{1.0}
\expandafter\def\csname res:acc-giant-binary-fpsketchm8-512-q001\endcsname{\ensuremath{-}0.070}
\expandafter\def\csname res:acc-giant-binary-fpsketchm8-512-q999\endcsname{0.078}
\expandafter\def\csname res:acc-giant-binary-fpsketchm8-512-q9999abs\endcsname{0.098}
\expandafter\def\csname res:acc-giant-binary-fpsketchm8-512-rmse\endcsname{0.024}
\expandafter\def\csname res:acc-giant-binary-fpsketchm8-512-rmsesqrtd\endcsname{0.54}
\expandafter\def\csname res:acc-giant-binary-fpsketchm8-512-spec\endcsname{0.14}
\expandafter\def\csname res:acc-giant-binary-fpsketchm8-512-specaff\endcsname{0.11}
\expandafter\def\csname res:acc-giant-binary-fpsketchm8-8192-bias\endcsname{0.000054}
\expandafter\def\csname res:acc-giant-binary-fpsketchm8-8192-offsetsd\endcsname{0.00042}
\expandafter\def\csname res:acc-giant-binary-fpsketchm8-8192-over-fpsketch\endcsname{1.0}
\expandafter\def\csname res:acc-giant-binary-fpsketchm8-8192-q001\endcsname{\ensuremath{-}0.018}
\expandafter\def\csname res:acc-giant-binary-fpsketchm8-8192-q999\endcsname{0.019}
\expandafter\def\csname res:acc-giant-binary-fpsketchm8-8192-q9999abs\endcsname{0.024}
\expandafter\def\csname res:acc-giant-binary-fpsketchm8-8192-rmse\endcsname{0.0059}
\expandafter\def\csname res:acc-giant-binary-fpsketchm8-8192-rmsesqrtd\endcsname{0.53}
\expandafter\def\csname res:acc-giant-binary-fpsketchm8-8192-spec\endcsname{0.029}
\expandafter\def\csname res:acc-giant-binary-fpsketchm8-8192-specaff\endcsname{0.027}
\expandafter\def\csname res:acc-giant-binary-minhash-1024-bias\endcsname{0.00076}
\expandafter\def\csname res:acc-giant-binary-minhash-1024-offsetsd\endcsname{0.0025}
\expandafter\def\csname res:acc-giant-binary-minhash-1024-over-fpsketch\endcsname{0.5}
\expandafter\def\csname res:acc-giant-binary-minhash-1024-q001\endcsname{\ensuremath{-}0.025}
\expandafter\def\csname res:acc-giant-binary-minhash-1024-q999\endcsname{0.028}
\expandafter\def\csname res:acc-giant-binary-minhash-1024-q9999abs\endcsname{0.038}
\expandafter\def\csname res:acc-giant-binary-minhash-1024-rmse\endcsname{0.0077}
\expandafter\def\csname res:acc-giant-binary-minhash-1024-rmsesqrtd\endcsname{0.25}
\expandafter\def\csname res:acc-giant-binary-minhash-1024-spec\endcsname{0.062}
\expandafter\def\csname res:acc-giant-binary-minhash-1024-specaff\endcsname{0.046}
\expandafter\def\csname res:acc-giant-binary-minhash-128-bias\endcsname{\ensuremath{-}0.00037}
\expandafter\def\csname res:acc-giant-binary-minhash-128-offsetsd\endcsname{0.0064}
\expandafter\def\csname res:acc-giant-binary-minhash-128-over-fpsketch\endcsname{0.4}
\expandafter\def\csname res:acc-giant-binary-minhash-128-q001\endcsname{\ensuremath{-}0.070}
\expandafter\def\csname res:acc-giant-binary-minhash-128-q999\endcsname{0.078}
\expandafter\def\csname res:acc-giant-binary-minhash-128-q9999abs\endcsname{0.11}
\expandafter\def\csname res:acc-giant-binary-minhash-128-rmse\endcsname{0.021}
\expandafter\def\csname res:acc-giant-binary-minhash-128-rmsesqrtd\endcsname{0.24}
\expandafter\def\csname res:acc-giant-binary-minhash-128-spec\endcsname{0.16}
\expandafter\def\csname res:acc-giant-binary-minhash-128-specaff\endcsname{0.13}
\expandafter\def\csname res:acc-giant-binary-minhash-2048-bias\endcsname{0.00093}
\expandafter\def\csname res:acc-giant-binary-minhash-2048-offsetsd\endcsname{0.0025}
\expandafter\def\csname res:acc-giant-binary-minhash-2048-over-fpsketch\endcsname{0.5}
\expandafter\def\csname res:acc-giant-binary-minhash-2048-q001\endcsname{\ensuremath{-}0.017}
\expandafter\def\csname res:acc-giant-binary-minhash-2048-q999\endcsname{0.019}
\expandafter\def\csname res:acc-giant-binary-minhash-2048-q9999abs\endcsname{0.027}
\expandafter\def\csname res:acc-giant-binary-minhash-2048-rmse\endcsname{0.0056}
\expandafter\def\csname res:acc-giant-binary-minhash-2048-rmsesqrtd\endcsname{0.25}
\expandafter\def\csname res:acc-giant-binary-minhash-2048-spec\endcsname{0.050}
\expandafter\def\csname res:acc-giant-binary-minhash-2048-specaff\endcsname{0.031}
\expandafter\def\csname res:acc-giant-binary-minhash-256-bias\endcsname{\ensuremath{-}0.00057}
\expandafter\def\csname res:acc-giant-binary-minhash-256-offsetsd\endcsname{0.0053}
\expandafter\def\csname res:acc-giant-binary-minhash-256-over-fpsketch\endcsname{0.5}
\expandafter\def\csname res:acc-giant-binary-minhash-256-q001\endcsname{\ensuremath{-}0.052}
\expandafter\def\csname res:acc-giant-binary-minhash-256-q999\endcsname{0.053}
\expandafter\def\csname res:acc-giant-binary-minhash-256-q9999abs\endcsname{0.075}
\expandafter\def\csname res:acc-giant-binary-minhash-256-rmse\endcsname{0.015}
\expandafter\def\csname res:acc-giant-binary-minhash-256-rmsesqrtd\endcsname{0.24}
\expandafter\def\csname res:acc-giant-binary-minhash-256-spec\endcsname{0.12}
\expandafter\def\csname res:acc-giant-binary-minhash-256-specaff\endcsname{0.092}
\expandafter\def\csname res:acc-giant-binary-minhash-4096-bias\endcsname{0.00048}
\expandafter\def\csname res:acc-giant-binary-minhash-4096-offsetsd\endcsname{0.0016}
\expandafter\def\csname res:acc-giant-binary-minhash-4096-over-fpsketch\endcsname{0.5}
\expandafter\def\csname res:acc-giant-binary-minhash-4096-q001\endcsname{\ensuremath{-}0.012}
\expandafter\def\csname res:acc-giant-binary-minhash-4096-q999\endcsname{0.014}
\expandafter\def\csname res:acc-giant-binary-minhash-4096-q9999abs\endcsname{0.019}
\expandafter\def\csname res:acc-giant-binary-minhash-4096-rmse\endcsname{0.0039}
\expandafter\def\csname res:acc-giant-binary-minhash-4096-rmsesqrtd\endcsname{0.25}
\expandafter\def\csname res:acc-giant-binary-minhash-4096-spec\endcsname{0.035}
\expandafter\def\csname res:acc-giant-binary-minhash-4096-specaff\endcsname{0.022}
\expandafter\def\csname res:acc-giant-binary-minhash-512-bias\endcsname{0.0012}
\expandafter\def\csname res:acc-giant-binary-minhash-512-offsetsd\endcsname{0.0039}
\expandafter\def\csname res:acc-giant-binary-minhash-512-over-fpsketch\endcsname{0.5}
\expandafter\def\csname res:acc-giant-binary-minhash-512-q001\endcsname{\ensuremath{-}0.035}
\expandafter\def\csname res:acc-giant-binary-minhash-512-q999\endcsname{0.040}
\expandafter\def\csname res:acc-giant-binary-minhash-512-q9999abs\endcsname{0.055}
\expandafter\def\csname res:acc-giant-binary-minhash-512-rmse\endcsname{0.011}
\expandafter\def\csname res:acc-giant-binary-minhash-512-rmsesqrtd\endcsname{0.25}
\expandafter\def\csname res:acc-giant-binary-minhash-512-spec\endcsname{0.092}
\expandafter\def\csname res:acc-giant-binary-minhash-512-specaff\endcsname{0.065}
\expandafter\def\csname res:acc-giant-binary-minhash-8192-bias\endcsname{\ensuremath{-}0.0000096}
\expandafter\def\csname res:acc-giant-binary-minhash-8192-offsetsd\endcsname{0.0013}
\expandafter\def\csname res:acc-giant-binary-minhash-8192-over-fpsketch\endcsname{0.5}
\expandafter\def\csname res:acc-giant-binary-minhash-8192-q001\endcsname{\ensuremath{-}0.0090}
\expandafter\def\csname res:acc-giant-binary-minhash-8192-q999\endcsname{0.0093}
\expandafter\def\csname res:acc-giant-binary-minhash-8192-q9999abs\endcsname{0.013}
\expandafter\def\csname res:acc-giant-binary-minhash-8192-rmse\endcsname{0.0027}
\expandafter\def\csname res:acc-giant-binary-minhash-8192-rmsesqrtd\endcsname{0.25}
\expandafter\def\csname res:acc-giant-binary-minhash-8192-spec\endcsname{0.023}
\expandafter\def\csname res:acc-giant-binary-minhash-8192-specaff\endcsname{0.015}
\expandafter\def\csname res:acc-giant-binary-sb-1024-bias\endcsname{0.00096}
\expandafter\def\csname res:acc-giant-binary-sb-1024-offsetsd\endcsname{0.0019}
\expandafter\def\csname res:acc-giant-binary-sb-1024-over-fpsketch\endcsname{1.7}
\expandafter\def\csname res:acc-giant-binary-sb-1024-q001\endcsname{\ensuremath{-}0.085}
\expandafter\def\csname res:acc-giant-binary-sb-1024-q999\endcsname{0.11}
\expandafter\def\csname res:acc-giant-binary-sb-1024-q9999abs\endcsname{0.16}
\expandafter\def\csname res:acc-giant-binary-sb-1024-rmse\endcsname{0.029}
\expandafter\def\csname res:acc-giant-binary-sb-1024-rmsesqrtd\endcsname{0.92}
\expandafter\def\csname res:acc-giant-binary-sb-1024-spec\endcsname{0.098}
\expandafter\def\csname res:acc-giant-binary-sb-1024-specaff\endcsname{0.091}
\expandafter\def\csname res:acc-giant-binary-sb-128-bias\endcsname{0.87}
\expandafter\def\csname res:acc-giant-binary-sb-128-offsetsd\endcsname{0.0027}
\expandafter\def\csname res:acc-giant-binary-sb-128-over-fpsketch\endcsname{19}
\expandafter\def\csname res:acc-giant-binary-sb-128-q001\endcsname{0.12}
\expandafter\def\csname res:acc-giant-binary-sb-128-q999\endcsname{0.99}
\expandafter\def\csname res:acc-giant-binary-sb-128-q9999abs\endcsname{1.00}
\expandafter\def\csname res:acc-giant-binary-sb-128-rmse\endcsname{0.88}
\expandafter\def\csname res:acc-giant-binary-sb-128-rmsesqrtd\endcsname{10.0}
\expandafter\def\csname res:acc-giant-binary-sb-128-spec\endcsname{12}
\expandafter\def\csname res:acc-giant-binary-sb-128-specaff\endcsname{1.4}
\expandafter\def\csname res:acc-giant-binary-sb-2048-bias\endcsname{0.00028}
\expandafter\def\csname res:acc-giant-binary-sb-2048-offsetsd\endcsname{0.0014}
\expandafter\def\csname res:acc-giant-binary-sb-2048-over-fpsketch\endcsname{1.2}
\expandafter\def\csname res:acc-giant-binary-sb-2048-q001\endcsname{\ensuremath{-}0.044}
\expandafter\def\csname res:acc-giant-binary-sb-2048-q999\endcsname{0.048}
\expandafter\def\csname res:acc-giant-binary-sb-2048-q9999abs\endcsname{0.061}
\expandafter\def\csname res:acc-giant-binary-sb-2048-rmse\endcsname{0.015}
\expandafter\def\csname res:acc-giant-binary-sb-2048-rmsesqrtd\endcsname{0.66}
\expandafter\def\csname res:acc-giant-binary-sb-2048-spec\endcsname{0.059}
\expandafter\def\csname res:acc-giant-binary-sb-2048-specaff\endcsname{0.051}
\expandafter\def\csname res:acc-giant-binary-sb-256-bias\endcsname{0.43}
\expandafter\def\csname res:acc-giant-binary-sb-256-offsetsd\endcsname{0.0052}
\expandafter\def\csname res:acc-giant-binary-sb-256-over-fpsketch\endcsname{15}
\expandafter\def\csname res:acc-giant-binary-sb-256-q001\endcsname{\ensuremath{-}0.15}
\expandafter\def\csname res:acc-giant-binary-sb-256-q999\endcsname{0.98}
\expandafter\def\csname res:acc-giant-binary-sb-256-q9999abs\endcsname{0.99}
\expandafter\def\csname res:acc-giant-binary-sb-256-rmse\endcsname{0.51}
\expandafter\def\csname res:acc-giant-binary-sb-256-rmsesqrtd\endcsname{8.2}
\expandafter\def\csname res:acc-giant-binary-sb-256-spec\endcsname{7.2}
\expandafter\def\csname res:acc-giant-binary-sb-256-specaff\endcsname{3.0}
\expandafter\def\csname res:acc-giant-binary-sb-4096-bias\endcsname{0.00047}
\expandafter\def\csname res:acc-giant-binary-sb-4096-offsetsd\endcsname{0.00081}
\expandafter\def\csname res:acc-giant-binary-sb-4096-over-fpsketch\endcsname{1.0}
\expandafter\def\csname res:acc-giant-binary-sb-4096-q001\endcsname{\ensuremath{-}0.026}
\expandafter\def\csname res:acc-giant-binary-sb-4096-q999\endcsname{0.029}
\expandafter\def\csname res:acc-giant-binary-sb-4096-q9999abs\endcsname{0.035}
\expandafter\def\csname res:acc-giant-binary-sb-4096-rmse\endcsname{0.0087}
\expandafter\def\csname res:acc-giant-binary-sb-4096-rmsesqrtd\endcsname{0.56}
\expandafter\def\csname res:acc-giant-binary-sb-4096-spec\endcsname{0.038}
\expandafter\def\csname res:acc-giant-binary-sb-4096-specaff\endcsname{0.032}
\expandafter\def\csname res:acc-giant-binary-sb-512-bias\endcsname{0.025}
\expandafter\def\csname res:acc-giant-binary-sb-512-offsetsd\endcsname{0.0013}
\expandafter\def\csname res:acc-giant-binary-sb-512-over-fpsketch\endcsname{4.0}
\expandafter\def\csname res:acc-giant-binary-sb-512-q001\endcsname{\ensuremath{-}0.16}
\expandafter\def\csname res:acc-giant-binary-sb-512-q999\endcsname{0.62}
\expandafter\def\csname res:acc-giant-binary-sb-512-q9999abs\endcsname{0.87}
\expandafter\def\csname res:acc-giant-binary-sb-512-rmse\endcsname{0.094}
\expandafter\def\csname res:acc-giant-binary-sb-512-rmsesqrtd\endcsname{2.1}
\expandafter\def\csname res:acc-giant-binary-sb-512-spec\endcsname{0.91}
\expandafter\def\csname res:acc-giant-binary-sb-512-specaff\endcsname{0.74}
\expandafter\def\csname res:acc-giant-binary-sb-8192-bias\endcsname{0.00029}
\expandafter\def\csname res:acc-giant-binary-sb-8192-offsetsd\endcsname{0.00052}
\expandafter\def\csname res:acc-giant-binary-sb-8192-over-fpsketch\endcsname{1.0}
\expandafter\def\csname res:acc-giant-binary-sb-8192-q001\endcsname{\ensuremath{-}0.017}
\expandafter\def\csname res:acc-giant-binary-sb-8192-q999\endcsname{0.019}
\expandafter\def\csname res:acc-giant-binary-sb-8192-q9999abs\endcsname{0.023}
\expandafter\def\csname res:acc-giant-binary-sb-8192-rmse\endcsname{0.0057}
\expandafter\def\csname res:acc-giant-binary-sb-8192-rmsesqrtd\endcsname{0.52}
\expandafter\def\csname res:acc-giant-binary-sb-8192-spec\endcsname{0.025}
\expandafter\def\csname res:acc-giant-binary-sb-8192-specaff\endcsname{0.022}
\expandafter\def\csname res:acc-giant-binary-sbnoclip-1024-bias\endcsname{\ensuremath{-}0.00048}
\expandafter\def\csname res:acc-giant-binary-sbnoclip-1024-offsetsd\endcsname{0.0020}
\expandafter\def\csname res:acc-giant-binary-sbnoclip-1024-over-fpsketch\endcsname{1.9}
\expandafter\def\csname res:acc-giant-binary-sbnoclip-1024-q001\endcsname{\ensuremath{-}0.14}
\expandafter\def\csname res:acc-giant-binary-sbnoclip-1024-q999\endcsname{0.11}
\expandafter\def\csname res:acc-giant-binary-sbnoclip-1024-q9999abs\endcsname{0.22}
\expandafter\def\csname res:acc-giant-binary-sbnoclip-1024-rmse\endcsname{0.031}
\expandafter\def\csname res:acc-giant-binary-sbnoclip-1024-rmsesqrtd\endcsname{1.0}
\expandafter\def\csname res:acc-giant-binary-sbnoclip-1024-spec\endcsname{0.10}
\expandafter\def\csname res:acc-giant-binary-sbnoclip-1024-specaff\endcsname{0.098}
\expandafter\def\csname res:acc-giant-binary-sbnoclip-128-bias\endcsname{0.87}
\expandafter\def\csname res:acc-giant-binary-sbnoclip-128-offsetsd\endcsname{0.0027}
\expandafter\def\csname res:acc-giant-binary-sbnoclip-128-over-fpsketch\endcsname{19}
\expandafter\def\csname res:acc-giant-binary-sbnoclip-128-q001\endcsname{0.12}
\expandafter\def\csname res:acc-giant-binary-sbnoclip-128-q999\endcsname{0.99}
\expandafter\def\csname res:acc-giant-binary-sbnoclip-128-q9999abs\endcsname{1.00}
\expandafter\def\csname res:acc-giant-binary-sbnoclip-128-rmse\endcsname{0.88}
\expandafter\def\csname res:acc-giant-binary-sbnoclip-128-rmsesqrtd\endcsname{10.0}
\expandafter\def\csname res:acc-giant-binary-sbnoclip-128-spec\endcsname{12}
\expandafter\def\csname res:acc-giant-binary-sbnoclip-128-specaff\endcsname{1.4}
\expandafter\def\csname res:acc-giant-binary-sbnoclip-2048-bias\endcsname{0.00017}
\expandafter\def\csname res:acc-giant-binary-sbnoclip-2048-offsetsd\endcsname{0.0014}
\expandafter\def\csname res:acc-giant-binary-sbnoclip-2048-over-fpsketch\endcsname{1.3}
\expandafter\def\csname res:acc-giant-binary-sbnoclip-2048-q001\endcsname{\ensuremath{-}0.047}
\expandafter\def\csname res:acc-giant-binary-sbnoclip-2048-q999\endcsname{0.048}
\expandafter\def\csname res:acc-giant-binary-sbnoclip-2048-q9999abs\endcsname{0.064}
\expandafter\def\csname res:acc-giant-binary-sbnoclip-2048-rmse\endcsname{0.015}
\expandafter\def\csname res:acc-giant-binary-sbnoclip-2048-rmsesqrtd\endcsname{0.66}
\expandafter\def\csname res:acc-giant-binary-sbnoclip-2048-spec\endcsname{0.060}
\expandafter\def\csname res:acc-giant-binary-sbnoclip-2048-specaff\endcsname{0.052}
\expandafter\def\csname res:acc-giant-binary-sbnoclip-256-bias\endcsname{0.43}
\expandafter\def\csname res:acc-giant-binary-sbnoclip-256-offsetsd\endcsname{0.0052}
\expandafter\def\csname res:acc-giant-binary-sbnoclip-256-over-fpsketch\endcsname{15}
\expandafter\def\csname res:acc-giant-binary-sbnoclip-256-q001\endcsname{\ensuremath{-}0.25}
\expandafter\def\csname res:acc-giant-binary-sbnoclip-256-q999\endcsname{0.98}
\expandafter\def\csname res:acc-giant-binary-sbnoclip-256-q9999abs\endcsname{0.99}
\expandafter\def\csname res:acc-giant-binary-sbnoclip-256-rmse\endcsname{0.51}
\expandafter\def\csname res:acc-giant-binary-sbnoclip-256-rmsesqrtd\endcsname{8.2}
\expandafter\def\csname res:acc-giant-binary-sbnoclip-256-spec\endcsname{7.2}
\expandafter\def\csname res:acc-giant-binary-sbnoclip-256-specaff\endcsname{3.0}
\expandafter\def\csname res:acc-giant-binary-sbnoclip-4096-bias\endcsname{0.00045}
\expandafter\def\csname res:acc-giant-binary-sbnoclip-4096-offsetsd\endcsname{0.00081}
\expandafter\def\csname res:acc-giant-binary-sbnoclip-4096-over-fpsketch\endcsname{1.1}
\expandafter\def\csname res:acc-giant-binary-sbnoclip-4096-q001\endcsname{\ensuremath{-}0.026}
\expandafter\def\csname res:acc-giant-binary-sbnoclip-4096-q999\endcsname{0.029}
\expandafter\def\csname res:acc-giant-binary-sbnoclip-4096-q9999abs\endcsname{0.035}
\expandafter\def\csname res:acc-giant-binary-sbnoclip-4096-rmse\endcsname{0.0087}
\expandafter\def\csname res:acc-giant-binary-sbnoclip-4096-rmsesqrtd\endcsname{0.56}
\expandafter\def\csname res:acc-giant-binary-sbnoclip-4096-spec\endcsname{0.038}
\expandafter\def\csname res:acc-giant-binary-sbnoclip-4096-specaff\endcsname{0.033}
\expandafter\def\csname res:acc-giant-binary-sbnoclip-512-bias\endcsname{0.012}
\expandafter\def\csname res:acc-giant-binary-sbnoclip-512-offsetsd\endcsname{0.0019}
\expandafter\def\csname res:acc-giant-binary-sbnoclip-512-over-fpsketch\endcsname{4.6}
\expandafter\def\csname res:acc-giant-binary-sbnoclip-512-q001\endcsname{\ensuremath{-}0.31}
\expandafter\def\csname res:acc-giant-binary-sbnoclip-512-q999\endcsname{0.62}
\expandafter\def\csname res:acc-giant-binary-sbnoclip-512-q9999abs\endcsname{0.87}
\expandafter\def\csname res:acc-giant-binary-sbnoclip-512-rmse\endcsname{0.11}
\expandafter\def\csname res:acc-giant-binary-sbnoclip-512-rmsesqrtd\endcsname{2.4}
\expandafter\def\csname res:acc-giant-binary-sbnoclip-512-spec\endcsname{0.85}
\expandafter\def\csname res:acc-giant-binary-sbnoclip-512-specaff\endcsname{0.78}
\expandafter\def\csname res:acc-giant-binary-sbnoclip-8192-bias\endcsname{0.00028}
\expandafter\def\csname res:acc-giant-binary-sbnoclip-8192-offsetsd\endcsname{0.00053}
\expandafter\def\csname res:acc-giant-binary-sbnoclip-8192-over-fpsketch\endcsname{1.0}
\expandafter\def\csname res:acc-giant-binary-sbnoclip-8192-q001\endcsname{\ensuremath{-}0.017}
\expandafter\def\csname res:acc-giant-binary-sbnoclip-8192-q999\endcsname{0.019}
\expandafter\def\csname res:acc-giant-binary-sbnoclip-8192-q9999abs\endcsname{0.023}
\expandafter\def\csname res:acc-giant-binary-sbnoclip-8192-rmse\endcsname{0.0057}
\expandafter\def\csname res:acc-giant-binary-sbnoclip-8192-rmsesqrtd\endcsname{0.52}
\expandafter\def\csname res:acc-giant-binary-sbnoclip-8192-spec\endcsname{0.025}
\expandafter\def\csname res:acc-giant-binary-sbnoclip-8192-specaff\endcsname{0.022}
\expandafter\def\csname res:acc-giant-binary-sortslicetmm-1024-bias\endcsname{0.19}
\expandafter\def\csname res:acc-giant-binary-sortslicetmm-1024-over-fpsketch\endcsname{12}
\expandafter\def\csname res:acc-giant-binary-sortslicetmm-1024-q001\endcsname{0.0069}
\expandafter\def\csname res:acc-giant-binary-sortslicetmm-1024-q999\endcsname{0.48}
\expandafter\def\csname res:acc-giant-binary-sortslicetmm-1024-q9999abs\endcsname{0.54}
\expandafter\def\csname res:acc-giant-binary-sortslicetmm-1024-rmse\endcsname{0.20}
\expandafter\def\csname res:acc-giant-binary-sortslicetmm-1024-rmsesqrtd\endcsname{6.5}
\expandafter\def\csname res:acc-giant-binary-sortslicetmm-1024-spec\endcsname{2.7}
\expandafter\def\csname res:acc-giant-binary-sortslicetmm-1024-specaff\endcsname{0.49}
\expandafter\def\csname res:acc-giant-binary-sortslicetmm-128-bias\endcsname{0.49}
\expandafter\def\csname res:acc-giant-binary-sortslicetmm-128-over-fpsketch\endcsname{11}
\expandafter\def\csname res:acc-giant-binary-sortslicetmm-128-q001\endcsname{0.026}
\expandafter\def\csname res:acc-giant-binary-sortslicetmm-128-q999\endcsname{0.85}
\expandafter\def\csname res:acc-giant-binary-sortslicetmm-128-q9999abs\endcsname{0.88}
\expandafter\def\csname res:acc-giant-binary-sortslicetmm-128-rmse\endcsname{0.52}
\expandafter\def\csname res:acc-giant-binary-sortslicetmm-128-rmsesqrtd\endcsname{5.9}
\expandafter\def\csname res:acc-giant-binary-sortslicetmm-128-spec\endcsname{7.2}
\expandafter\def\csname res:acc-giant-binary-sortslicetmm-128-specaff\endcsname{1.6}
\expandafter\def\csname res:acc-giant-binary-sortslicetmm-2048-bias\endcsname{0.13}
\expandafter\def\csname res:acc-giant-binary-sortslicetmm-2048-over-fpsketch\endcsname{12}
\expandafter\def\csname res:acc-giant-binary-sortslicetmm-2048-q001\endcsname{0.0047}
\expandafter\def\csname res:acc-giant-binary-sortslicetmm-2048-q999\endcsname{0.36}
\expandafter\def\csname res:acc-giant-binary-sortslicetmm-2048-q9999abs\endcsname{0.42}
\expandafter\def\csname res:acc-giant-binary-sortslicetmm-2048-rmse\endcsname{0.14}
\expandafter\def\csname res:acc-giant-binary-sortslicetmm-2048-rmsesqrtd\endcsname{6.4}
\expandafter\def\csname res:acc-giant-binary-sortslicetmm-2048-spec\endcsname{1.9}
\expandafter\def\csname res:acc-giant-binary-sortslicetmm-2048-specaff\endcsname{0.36}
\expandafter\def\csname res:acc-giant-binary-sortslicetmm-256-bias\endcsname{0.37}
\expandafter\def\csname res:acc-giant-binary-sortslicetmm-256-over-fpsketch\endcsname{12}
\expandafter\def\csname res:acc-giant-binary-sortslicetmm-256-q001\endcsname{0.019}
\expandafter\def\csname res:acc-giant-binary-sortslicetmm-256-q999\endcsname{0.68}
\expandafter\def\csname res:acc-giant-binary-sortslicetmm-256-q9999abs\endcsname{0.73}
\expandafter\def\csname res:acc-giant-binary-sortslicetmm-256-rmse\endcsname{0.39}
\expandafter\def\csname res:acc-giant-binary-sortslicetmm-256-rmsesqrtd\endcsname{6.2}
\expandafter\def\csname res:acc-giant-binary-sortslicetmm-256-spec\endcsname{5.4}
\expandafter\def\csname res:acc-giant-binary-sortslicetmm-256-specaff\endcsname{1.0}
\expandafter\def\csname res:acc-giant-binary-sortslicetmm-4096-bias\endcsname{0.089}
\expandafter\def\csname res:acc-giant-binary-sortslicetmm-4096-over-fpsketch\endcsname{12}
\expandafter\def\csname res:acc-giant-binary-sortslicetmm-4096-q001\endcsname{0.0031}
\expandafter\def\csname res:acc-giant-binary-sortslicetmm-4096-q999\endcsname{0.28}
\expandafter\def\csname res:acc-giant-binary-sortslicetmm-4096-q9999abs\endcsname{0.34}
\expandafter\def\csname res:acc-giant-binary-sortslicetmm-4096-rmse\endcsname{0.099}
\expandafter\def\csname res:acc-giant-binary-sortslicetmm-4096-rmsesqrtd\endcsname{6.3}
\expandafter\def\csname res:acc-giant-binary-sortslicetmm-4096-spec\endcsname{1.3}
\expandafter\def\csname res:acc-giant-binary-sortslicetmm-4096-specaff\endcsname{0.26}
\expandafter\def\csname res:acc-giant-binary-sortslicetmm-512-bias\endcsname{0.26}
\expandafter\def\csname res:acc-giant-binary-sortslicetmm-512-over-fpsketch\endcsname{12}
\expandafter\def\csname res:acc-giant-binary-sortslicetmm-512-q001\endcsname{0.012}
\expandafter\def\csname res:acc-giant-binary-sortslicetmm-512-q999\endcsname{0.58}
\expandafter\def\csname res:acc-giant-binary-sortslicetmm-512-q9999abs\endcsname{0.64}
\expandafter\def\csname res:acc-giant-binary-sortslicetmm-512-rmse\endcsname{0.28}
\expandafter\def\csname res:acc-giant-binary-sortslicetmm-512-rmsesqrtd\endcsname{6.4}
\expandafter\def\csname res:acc-giant-binary-sortslicetmm-512-spec\endcsname{3.8}
\expandafter\def\csname res:acc-giant-binary-sortslicetmm-512-specaff\endcsname{0.69}
\expandafter\def\csname res:acc-giant-binary-sortslicetmm-8192-bias\endcsname{0.060}
\expandafter\def\csname res:acc-giant-binary-sortslicetmm-8192-over-fpsketch\endcsname{11}
\expandafter\def\csname res:acc-giant-binary-sortslicetmm-8192-q001\endcsname{0.0021}
\expandafter\def\csname res:acc-giant-binary-sortslicetmm-8192-q999\endcsname{0.21}
\expandafter\def\csname res:acc-giant-binary-sortslicetmm-8192-q9999abs\endcsname{0.27}
\expandafter\def\csname res:acc-giant-binary-sortslicetmm-8192-rmse\endcsname{0.067}
\expandafter\def\csname res:acc-giant-binary-sortslicetmm-8192-rmsesqrtd\endcsname{6.1}
\expandafter\def\csname res:acc-giant-binary-sortslicetmm-8192-spec\endcsname{0.88}
\expandafter\def\csname res:acc-giant-binary-sortslicetmm-8192-specaff\endcsname{0.20}
\expandafter\def\csname res:acc-giant-binary-trf-1024-bias\endcsname{0.0010}
\expandafter\def\csname res:acc-giant-binary-trf-1024-offsetsd\endcsname{0.0032}
\expandafter\def\csname res:acc-giant-binary-trf-1024-over-fpsketch\endcsname{1.9}
\expandafter\def\csname res:acc-giant-binary-trf-1024-q001\endcsname{\ensuremath{-}0.095}
\expandafter\def\csname res:acc-giant-binary-trf-1024-q999\endcsname{0.097}
\expandafter\def\csname res:acc-giant-binary-trf-1024-q9999abs\endcsname{0.12}
\expandafter\def\csname res:acc-giant-binary-trf-1024-rmse\endcsname{0.031}
\expandafter\def\csname res:acc-giant-binary-trf-1024-rmsesqrtd\endcsname{1.00}
\expandafter\def\csname res:acc-giant-binary-trf-1024-spec\endcsname{0.13}
\expandafter\def\csname res:acc-giant-binary-trf-1024-specaff\endcsname{0.11}
\expandafter\def\csname res:acc-giant-binary-trf-128-bias\endcsname{\ensuremath{-}0.00032}
\expandafter\def\csname res:acc-giant-binary-trf-128-offsetsd\endcsname{0.0091}
\expandafter\def\csname res:acc-giant-binary-trf-128-over-fpsketch\endcsname{1.9}
\expandafter\def\csname res:acc-giant-binary-trf-128-q001\endcsname{\ensuremath{-}0.27}
\expandafter\def\csname res:acc-giant-binary-trf-128-q999\endcsname{0.27}
\expandafter\def\csname res:acc-giant-binary-trf-128-q9999abs\endcsname{0.34}
\expandafter\def\csname res:acc-giant-binary-trf-128-rmse\endcsname{0.088}
\expandafter\def\csname res:acc-giant-binary-trf-128-rmsesqrtd\endcsname{1.00}
\expandafter\def\csname res:acc-giant-binary-trf-128-spec\endcsname{0.38}
\expandafter\def\csname res:acc-giant-binary-trf-128-specaff\endcsname{0.35}
\expandafter\def\csname res:acc-giant-binary-trf-2048-bias\endcsname{0.0011}
\expandafter\def\csname res:acc-giant-binary-trf-2048-offsetsd\endcsname{0.0028}
\expandafter\def\csname res:acc-giant-binary-trf-2048-over-fpsketch\endcsname{1.9}
\expandafter\def\csname res:acc-giant-binary-trf-2048-q001\endcsname{\ensuremath{-}0.067}
\expandafter\def\csname res:acc-giant-binary-trf-2048-q999\endcsname{0.069}
\expandafter\def\csname res:acc-giant-binary-trf-2048-q9999abs\endcsname{0.086}
\expandafter\def\csname res:acc-giant-binary-trf-2048-rmse\endcsname{0.022}
\expandafter\def\csname res:acc-giant-binary-trf-2048-rmsesqrtd\endcsname{1.00}
\expandafter\def\csname res:acc-giant-binary-trf-2048-spec\endcsname{0.093}
\expandafter\def\csname res:acc-giant-binary-trf-2048-specaff\endcsname{0.075}
\expandafter\def\csname res:acc-giant-binary-trf-256-bias\endcsname{\ensuremath{-}0.0014}
\expandafter\def\csname res:acc-giant-binary-trf-256-offsetsd\endcsname{0.0066}
\expandafter\def\csname res:acc-giant-binary-trf-256-over-fpsketch\endcsname{1.9}
\expandafter\def\csname res:acc-giant-binary-trf-256-q001\endcsname{\ensuremath{-}0.19}
\expandafter\def\csname res:acc-giant-binary-trf-256-q999\endcsname{0.19}
\expandafter\def\csname res:acc-giant-binary-trf-256-q9999abs\endcsname{0.24}
\expandafter\def\csname res:acc-giant-binary-trf-256-rmse\endcsname{0.062}
\expandafter\def\csname res:acc-giant-binary-trf-256-rmsesqrtd\endcsname{1.00}
\expandafter\def\csname res:acc-giant-binary-trf-256-spec\endcsname{0.26}
\expandafter\def\csname res:acc-giant-binary-trf-256-specaff\endcsname{0.23}
\expandafter\def\csname res:acc-giant-binary-trf-4096-bias\endcsname{0.00055}
\expandafter\def\csname res:acc-giant-binary-trf-4096-offsetsd\endcsname{0.0019}
\expandafter\def\csname res:acc-giant-binary-trf-4096-over-fpsketch\endcsname{1.9}
\expandafter\def\csname res:acc-giant-binary-trf-4096-q001\endcsname{\ensuremath{-}0.047}
\expandafter\def\csname res:acc-giant-binary-trf-4096-q999\endcsname{0.048}
\expandafter\def\csname res:acc-giant-binary-trf-4096-q9999abs\endcsname{0.061}
\expandafter\def\csname res:acc-giant-binary-trf-4096-rmse\endcsname{0.016}
\expandafter\def\csname res:acc-giant-binary-trf-4096-rmsesqrtd\endcsname{1.00}
\expandafter\def\csname res:acc-giant-binary-trf-4096-spec\endcsname{0.064}
\expandafter\def\csname res:acc-giant-binary-trf-4096-specaff\endcsname{0.053}
\expandafter\def\csname res:acc-giant-binary-trf-512-bias\endcsname{0.00087}
\expandafter\def\csname res:acc-giant-binary-trf-512-offsetsd\endcsname{0.0043}
\expandafter\def\csname res:acc-giant-binary-trf-512-over-fpsketch\endcsname{1.9}
\expandafter\def\csname res:acc-giant-binary-trf-512-q001\endcsname{\ensuremath{-}0.13}
\expandafter\def\csname res:acc-giant-binary-trf-512-q999\endcsname{0.14}
\expandafter\def\csname res:acc-giant-binary-trf-512-q9999abs\endcsname{0.17}
\expandafter\def\csname res:acc-giant-binary-trf-512-rmse\endcsname{0.044}
\expandafter\def\csname res:acc-giant-binary-trf-512-rmsesqrtd\endcsname{1.00}
\expandafter\def\csname res:acc-giant-binary-trf-512-spec\endcsname{0.18}
\expandafter\def\csname res:acc-giant-binary-trf-512-specaff\endcsname{0.16}
\expandafter\def\csname res:acc-giant-binary-trf-8192-bias\endcsname{0.00026}
\expandafter\def\csname res:acc-giant-binary-trf-8192-offsetsd\endcsname{0.0013}
\expandafter\def\csname res:acc-giant-binary-trf-8192-over-fpsketch\endcsname{1.9}
\expandafter\def\csname res:acc-giant-binary-trf-8192-q001\endcsname{\ensuremath{-}0.034}
\expandafter\def\csname res:acc-giant-binary-trf-8192-q999\endcsname{0.034}
\expandafter\def\csname res:acc-giant-binary-trf-8192-q9999abs\endcsname{0.043}
\expandafter\def\csname res:acc-giant-binary-trf-8192-rmse\endcsname{0.011}
\expandafter\def\csname res:acc-giant-binary-trf-8192-rmsesqrtd\endcsname{1.00}
\expandafter\def\csname res:acc-giant-binary-trf-8192-spec\endcsname{0.044}
\expandafter\def\csname res:acc-giant-binary-trf-8192-specaff\endcsname{0.037}
\expandafter\def\csname res:acc-giant-count-foldtdot-1024-bias\endcsname{0.28}
\expandafter\def\csname res:acc-giant-count-foldtdot-1024-offsetsd\endcsname{0.0028}
\expandafter\def\csname res:acc-giant-count-foldtdot-1024-over-fpsketch\endcsname{17}
\expandafter\def\csname res:acc-giant-count-foldtdot-1024-q001\endcsname{0.020}
\expandafter\def\csname res:acc-giant-count-foldtdot-1024-q999\endcsname{0.50}
\expandafter\def\csname res:acc-giant-count-foldtdot-1024-q9999abs\endcsname{0.54}
\expandafter\def\csname res:acc-giant-count-foldtdot-1024-rmse\endcsname{0.29}
\expandafter\def\csname res:acc-giant-count-foldtdot-1024-rmsesqrtd\endcsname{9.2}
\expandafter\def\csname res:acc-giant-count-foldtdot-1024-spec\endcsname{3.6}
\expandafter\def\csname res:acc-giant-count-foldtdot-1024-specaff\endcsname{0.70}
\expandafter\def\csname res:acc-giant-count-foldtdot-128-bias\endcsname{0.58}
\expandafter\def\csname res:acc-giant-count-foldtdot-128-offsetsd\endcsname{0.0019}
\expandafter\def\csname res:acc-giant-count-foldtdot-128-over-fpsketch\endcsname{12}
\expandafter\def\csname res:acc-giant-count-foldtdot-128-q001\endcsname{0.084}
\expandafter\def\csname res:acc-giant-count-foldtdot-128-q999\endcsname{0.84}
\expandafter\def\csname res:acc-giant-count-foldtdot-128-q9999abs\endcsname{0.86}
\expandafter\def\csname res:acc-giant-count-foldtdot-128-rmse\endcsname{0.60}
\expandafter\def\csname res:acc-giant-count-foldtdot-128-rmsesqrtd\endcsname{6.8}
\expandafter\def\csname res:acc-giant-count-foldtdot-128-spec\endcsname{7.4}
\expandafter\def\csname res:acc-giant-count-foldtdot-128-specaff\endcsname{1.3}
\expandafter\def\csname res:acc-giant-count-foldtdot-2048-bias\endcsname{0.19}
\expandafter\def\csname res:acc-giant-count-foldtdot-2048-offsetsd\endcsname{0.0028}
\expandafter\def\csname res:acc-giant-count-foldtdot-2048-over-fpsketch\endcsname{17}
\expandafter\def\csname res:acc-giant-count-foldtdot-2048-q001\endcsname{0.0031}
\expandafter\def\csname res:acc-giant-count-foldtdot-2048-q999\endcsname{0.38}
\expandafter\def\csname res:acc-giant-count-foldtdot-2048-q9999abs\endcsname{0.42}
\expandafter\def\csname res:acc-giant-count-foldtdot-2048-rmse\endcsname{0.20}
\expandafter\def\csname res:acc-giant-count-foldtdot-2048-rmsesqrtd\endcsname{9.3}
\expandafter\def\csname res:acc-giant-count-foldtdot-2048-spec\endcsname{2.5}
\expandafter\def\csname res:acc-giant-count-foldtdot-2048-specaff\endcsname{0.51}
\expandafter\def\csname res:acc-giant-count-foldtdot-256-bias\endcsname{0.49}
\expandafter\def\csname res:acc-giant-count-foldtdot-256-offsetsd\endcsname{0.0020}
\expandafter\def\csname res:acc-giant-count-foldtdot-256-over-fpsketch\endcsname{15}
\expandafter\def\csname res:acc-giant-count-foldtdot-256-q001\endcsname{0.071}
\expandafter\def\csname res:acc-giant-count-foldtdot-256-q999\endcsname{0.75}
\expandafter\def\csname res:acc-giant-count-foldtdot-256-q9999abs\endcsname{0.78}
\expandafter\def\csname res:acc-giant-count-foldtdot-256-rmse\endcsname{0.50}
\expandafter\def\csname res:acc-giant-count-foldtdot-256-rmsesqrtd\endcsname{8.1}
\expandafter\def\csname res:acc-giant-count-foldtdot-256-spec\endcsname{6.3}
\expandafter\def\csname res:acc-giant-count-foldtdot-256-specaff\endcsname{1.1}
\expandafter\def\csname res:acc-giant-count-foldtdot-4096-bias\endcsname{0.14}
\expandafter\def\csname res:acc-giant-count-foldtdot-4096-offsetsd\endcsname{0.0023}
\expandafter\def\csname res:acc-giant-count-foldtdot-4096-over-fpsketch\endcsname{18}
\expandafter\def\csname res:acc-giant-count-foldtdot-4096-q001\endcsname{\ensuremath{-}0.0089}
\expandafter\def\csname res:acc-giant-count-foldtdot-4096-q999\endcsname{0.31}
\expandafter\def\csname res:acc-giant-count-foldtdot-4096-q9999abs\endcsname{0.35}
\expandafter\def\csname res:acc-giant-count-foldtdot-4096-rmse\endcsname{0.15}
\expandafter\def\csname res:acc-giant-count-foldtdot-4096-rmsesqrtd\endcsname{9.5}
\expandafter\def\csname res:acc-giant-count-foldtdot-4096-spec\endcsname{1.8}
\expandafter\def\csname res:acc-giant-count-foldtdot-4096-specaff\endcsname{0.38}
\expandafter\def\csname res:acc-giant-count-foldtdot-512-bias\endcsname{0.38}
\expandafter\def\csname res:acc-giant-count-foldtdot-512-offsetsd\endcsname{0.0023}
\expandafter\def\csname res:acc-giant-count-foldtdot-512-over-fpsketch\endcsname{17}
\expandafter\def\csname res:acc-giant-count-foldtdot-512-q001\endcsname{0.047}
\expandafter\def\csname res:acc-giant-count-foldtdot-512-q999\endcsname{0.64}
\expandafter\def\csname res:acc-giant-count-foldtdot-512-q9999abs\endcsname{0.68}
\expandafter\def\csname res:acc-giant-count-foldtdot-512-rmse\endcsname{0.40}
\expandafter\def\csname res:acc-giant-count-foldtdot-512-rmsesqrtd\endcsname{9.0}
\expandafter\def\csname res:acc-giant-count-foldtdot-512-spec\endcsname{4.9}
\expandafter\def\csname res:acc-giant-count-foldtdot-512-specaff\endcsname{0.91}
\expandafter\def\csname res:acc-giant-count-foldtdot-8192-bias\endcsname{0.11}
\expandafter\def\csname res:acc-giant-count-foldtdot-8192-offsetsd\endcsname{0.0017}
\expandafter\def\csname res:acc-giant-count-foldtdot-8192-over-fpsketch\endcsname{19}
\expandafter\def\csname res:acc-giant-count-foldtdot-8192-q001\endcsname{\ensuremath{-}0.018}
\expandafter\def\csname res:acc-giant-count-foldtdot-8192-q999\endcsname{0.28}
\expandafter\def\csname res:acc-giant-count-foldtdot-8192-q9999abs\endcsname{0.33}
\expandafter\def\csname res:acc-giant-count-foldtdot-8192-rmse\endcsname{0.12}
\expandafter\def\csname res:acc-giant-count-foldtdot-8192-rmsesqrtd\endcsname{10}
\expandafter\def\csname res:acc-giant-count-foldtdot-8192-spec\endcsname{1.4}
\expandafter\def\csname res:acc-giant-count-foldtdot-8192-specaff\endcsname{0.33}
\expandafter\def\csname res:acc-giant-count-foldtmm-1024-bias\endcsname{0.22}
\expandafter\def\csname res:acc-giant-count-foldtmm-1024-offsetsd\endcsname{0.0010}
\expandafter\def\csname res:acc-giant-count-foldtmm-1024-over-fpsketch\endcsname{14}
\expandafter\def\csname res:acc-giant-count-foldtmm-1024-q001\endcsname{0.054}
\expandafter\def\csname res:acc-giant-count-foldtmm-1024-q999\endcsname{0.41}
\expandafter\def\csname res:acc-giant-count-foldtmm-1024-q9999abs\endcsname{0.44}
\expandafter\def\csname res:acc-giant-count-foldtmm-1024-rmse\endcsname{0.23}
\expandafter\def\csname res:acc-giant-count-foldtmm-1024-rmsesqrtd\endcsname{7.4}
\expandafter\def\csname res:acc-giant-count-foldtmm-1024-spec\endcsname{2.9}
\expandafter\def\csname res:acc-giant-count-foldtmm-1024-specaff\endcsname{0.56}
\expandafter\def\csname res:acc-giant-count-foldtmm-128-bias\endcsname{0.47}
\expandafter\def\csname res:acc-giant-count-foldtmm-128-offsetsd\endcsname{0.0012}
\expandafter\def\csname res:acc-giant-count-foldtmm-128-over-fpsketch\endcsname{10}
\expandafter\def\csname res:acc-giant-count-foldtmm-128-q001\endcsname{0.079}
\expandafter\def\csname res:acc-giant-count-foldtmm-128-q999\endcsname{0.70}
\expandafter\def\csname res:acc-giant-count-foldtmm-128-q9999abs\endcsname{0.73}
\expandafter\def\csname res:acc-giant-count-foldtmm-128-rmse\endcsname{0.49}
\expandafter\def\csname res:acc-giant-count-foldtmm-128-rmsesqrtd\endcsname{5.5}
\expandafter\def\csname res:acc-giant-count-foldtmm-128-spec\endcsname{6.1}
\expandafter\def\csname res:acc-giant-count-foldtmm-128-specaff\endcsname{1.0}
\expandafter\def\csname res:acc-giant-count-foldtmm-2048-bias\endcsname{0.14}
\expandafter\def\csname res:acc-giant-count-foldtmm-2048-offsetsd\endcsname{0.00079}
\expandafter\def\csname res:acc-giant-count-foldtmm-2048-over-fpsketch\endcsname{12}
\expandafter\def\csname res:acc-giant-count-foldtmm-2048-q001\endcsname{0.032}
\expandafter\def\csname res:acc-giant-count-foldtmm-2048-q999\endcsname{0.29}
\expandafter\def\csname res:acc-giant-count-foldtmm-2048-q9999abs\endcsname{0.32}
\expandafter\def\csname res:acc-giant-count-foldtmm-2048-rmse\endcsname{0.15}
\expandafter\def\csname res:acc-giant-count-foldtmm-2048-rmsesqrtd\endcsname{6.6}
\expandafter\def\csname res:acc-giant-count-foldtmm-2048-spec\endcsname{1.8}
\expandafter\def\csname res:acc-giant-count-foldtmm-2048-specaff\endcsname{0.40}
\expandafter\def\csname res:acc-giant-count-foldtmm-256-bias\endcsname{0.41}
\expandafter\def\csname res:acc-giant-count-foldtmm-256-offsetsd\endcsname{0.0010}
\expandafter\def\csname res:acc-giant-count-foldtmm-256-over-fpsketch\endcsname{12}
\expandafter\def\csname res:acc-giant-count-foldtmm-256-q001\endcsname{0.078}
\expandafter\def\csname res:acc-giant-count-foldtmm-256-q999\endcsname{0.62}
\expandafter\def\csname res:acc-giant-count-foldtmm-256-q9999abs\endcsname{0.65}
\expandafter\def\csname res:acc-giant-count-foldtmm-256-rmse\endcsname{0.42}
\expandafter\def\csname res:acc-giant-count-foldtmm-256-rmsesqrtd\endcsname{6.7}
\expandafter\def\csname res:acc-giant-count-foldtmm-256-spec\endcsname{5.2}
\expandafter\def\csname res:acc-giant-count-foldtmm-256-specaff\endcsname{0.86}
\expandafter\def\csname res:acc-giant-count-foldtmm-4096-bias\endcsname{0.079}
\expandafter\def\csname res:acc-giant-count-foldtmm-4096-offsetsd\endcsname{0.00071}
\expandafter\def\csname res:acc-giant-count-foldtmm-4096-over-fpsketch\endcsname{9.9}
\expandafter\def\csname res:acc-giant-count-foldtmm-4096-q001\endcsname{0.017}
\expandafter\def\csname res:acc-giant-count-foldtmm-4096-q999\endcsname{0.18}
\expandafter\def\csname res:acc-giant-count-foldtmm-4096-q9999abs\endcsname{0.21}
\expandafter\def\csname res:acc-giant-count-foldtmm-4096-rmse\endcsname{0.083}
\expandafter\def\csname res:acc-giant-count-foldtmm-4096-rmsesqrtd\endcsname{5.3}
\expandafter\def\csname res:acc-giant-count-foldtmm-4096-spec\endcsname{1.0}
\expandafter\def\csname res:acc-giant-count-foldtmm-4096-specaff\endcsname{0.25}
\expandafter\def\csname res:acc-giant-count-foldtmm-512-bias\endcsname{0.32}
\expandafter\def\csname res:acc-giant-count-foldtmm-512-offsetsd\endcsname{0.0010}
\expandafter\def\csname res:acc-giant-count-foldtmm-512-over-fpsketch\endcsname{14}
\expandafter\def\csname res:acc-giant-count-foldtmm-512-q001\endcsname{0.073}
\expandafter\def\csname res:acc-giant-count-foldtmm-512-q999\endcsname{0.52}
\expandafter\def\csname res:acc-giant-count-foldtmm-512-q9999abs\endcsname{0.55}
\expandafter\def\csname res:acc-giant-count-foldtmm-512-rmse\endcsname{0.33}
\expandafter\def\csname res:acc-giant-count-foldtmm-512-rmsesqrtd\endcsname{7.5}
\expandafter\def\csname res:acc-giant-count-foldtmm-512-spec\endcsname{4.1}
\expandafter\def\csname res:acc-giant-count-foldtmm-512-specaff\endcsname{0.71}
\expandafter\def\csname res:acc-giant-count-foldtmm-8192-bias\endcsname{0.042}
\expandafter\def\csname res:acc-giant-count-foldtmm-8192-offsetsd\endcsname{0.00053}
\expandafter\def\csname res:acc-giant-count-foldtmm-8192-over-fpsketch\endcsname{7.5}
\expandafter\def\csname res:acc-giant-count-foldtmm-8192-q001\endcsname{0.0079}
\expandafter\def\csname res:acc-giant-count-foldtmm-8192-q999\endcsname{0.10}
\expandafter\def\csname res:acc-giant-count-foldtmm-8192-q9999abs\endcsname{0.12}
\expandafter\def\csname res:acc-giant-count-foldtmm-8192-rmse\endcsname{0.045}
\expandafter\def\csname res:acc-giant-count-foldtmm-8192-rmsesqrtd\endcsname{4.1}
\expandafter\def\csname res:acc-giant-count-foldtmm-8192-spec\endcsname{0.56}
\expandafter\def\csname res:acc-giant-count-foldtmm-8192-specaff\endcsname{0.14}
\expandafter\def\csname res:acc-giant-count-foldtmm-beats-fpsketch-from\endcsname{never}
\expandafter\def\csname res:acc-giant-count-fpsketch-1024-bias\endcsname{0.00060}
\expandafter\def\csname res:acc-giant-count-fpsketch-1024-offsetsd\endcsname{0.0024}
\expandafter\def\csname res:acc-giant-count-fpsketch-1024-over-fpsketch\endcsname{1.0}
\expandafter\def\csname res:acc-giant-count-fpsketch-1024-q001\endcsname{\ensuremath{-}0.050}
\expandafter\def\csname res:acc-giant-count-fpsketch-1024-q999\endcsname{0.054}
\expandafter\def\csname res:acc-giant-count-fpsketch-1024-q9999abs\endcsname{0.068}
\expandafter\def\csname res:acc-giant-count-fpsketch-1024-rmse\endcsname{0.017}
\expandafter\def\csname res:acc-giant-count-fpsketch-1024-rmsesqrtd\endcsname{0.54}
\expandafter\def\csname res:acc-giant-count-fpsketch-1024-spec\endcsname{0.083}
\expandafter\def\csname res:acc-giant-count-fpsketch-1024-specaff\endcsname{0.073}
\expandafter\def\csname res:acc-giant-count-fpsketch-128-bias\endcsname{0.0019}
\expandafter\def\csname res:acc-giant-count-fpsketch-128-offsetsd\endcsname{0.0081}
\expandafter\def\csname res:acc-giant-count-fpsketch-128-over-fpsketch\endcsname{1.0}
\expandafter\def\csname res:acc-giant-count-fpsketch-128-q001\endcsname{\ensuremath{-}0.13}
\expandafter\def\csname res:acc-giant-count-fpsketch-128-q999\endcsname{0.16}
\expandafter\def\csname res:acc-giant-count-fpsketch-128-q9999abs\endcsname{0.20}
\expandafter\def\csname res:acc-giant-count-fpsketch-128-rmse\endcsname{0.048}
\expandafter\def\csname res:acc-giant-count-fpsketch-128-rmsesqrtd\endcsname{0.54}
\expandafter\def\csname res:acc-giant-count-fpsketch-128-spec\endcsname{0.26}
\expandafter\def\csname res:acc-giant-count-fpsketch-128-specaff\endcsname{0.22}
\expandafter\def\csname res:acc-giant-count-fpsketch-2048-bias\endcsname{0.000023}
\expandafter\def\csname res:acc-giant-count-fpsketch-2048-offsetsd\endcsname{0.0013}
\expandafter\def\csname res:acc-giant-count-fpsketch-2048-over-fpsketch\endcsname{1.0}
\expandafter\def\csname res:acc-giant-count-fpsketch-2048-q001\endcsname{\ensuremath{-}0.036}
\expandafter\def\csname res:acc-giant-count-fpsketch-2048-q999\endcsname{0.038}
\expandafter\def\csname res:acc-giant-count-fpsketch-2048-q9999abs\endcsname{0.048}
\expandafter\def\csname res:acc-giant-count-fpsketch-2048-rmse\endcsname{0.012}
\expandafter\def\csname res:acc-giant-count-fpsketch-2048-rmsesqrtd\endcsname{0.53}
\expandafter\def\csname res:acc-giant-count-fpsketch-2048-spec\endcsname{0.058}
\expandafter\def\csname res:acc-giant-count-fpsketch-2048-specaff\endcsname{0.051}
\expandafter\def\csname res:acc-giant-count-fpsketch-256-bias\endcsname{0.0013}
\expandafter\def\csname res:acc-giant-count-fpsketch-256-offsetsd\endcsname{0.0040}
\expandafter\def\csname res:acc-giant-count-fpsketch-256-over-fpsketch\endcsname{1.0}
\expandafter\def\csname res:acc-giant-count-fpsketch-256-q001\endcsname{\ensuremath{-}0.098}
\expandafter\def\csname res:acc-giant-count-fpsketch-256-q999\endcsname{0.11}
\expandafter\def\csname res:acc-giant-count-fpsketch-256-q9999abs\endcsname{0.14}
\expandafter\def\csname res:acc-giant-count-fpsketch-256-rmse\endcsname{0.034}
\expandafter\def\csname res:acc-giant-count-fpsketch-256-rmsesqrtd\endcsname{0.54}
\expandafter\def\csname res:acc-giant-count-fpsketch-256-spec\endcsname{0.17}
\expandafter\def\csname res:acc-giant-count-fpsketch-256-specaff\endcsname{0.15}
\expandafter\def\csname res:acc-giant-count-fpsketch-4096-bias\endcsname{0.00035}
\expandafter\def\csname res:acc-giant-count-fpsketch-4096-offsetsd\endcsname{0.0015}
\expandafter\def\csname res:acc-giant-count-fpsketch-4096-over-fpsketch\endcsname{1.0}
\expandafter\def\csname res:acc-giant-count-fpsketch-4096-q001\endcsname{\ensuremath{-}0.025}
\expandafter\def\csname res:acc-giant-count-fpsketch-4096-q999\endcsname{0.027}
\expandafter\def\csname res:acc-giant-count-fpsketch-4096-q9999abs\endcsname{0.034}
\expandafter\def\csname res:acc-giant-count-fpsketch-4096-rmse\endcsname{0.0084}
\expandafter\def\csname res:acc-giant-count-fpsketch-4096-rmsesqrtd\endcsname{0.54}
\expandafter\def\csname res:acc-giant-count-fpsketch-4096-spec\endcsname{0.044}
\expandafter\def\csname res:acc-giant-count-fpsketch-4096-specaff\endcsname{0.036}
\expandafter\def\csname res:acc-giant-count-fpsketch-512-bias\endcsname{0.0013}
\expandafter\def\csname res:acc-giant-count-fpsketch-512-offsetsd\endcsname{0.0041}
\expandafter\def\csname res:acc-giant-count-fpsketch-512-over-fpsketch\endcsname{1.0}
\expandafter\def\csname res:acc-giant-count-fpsketch-512-q001\endcsname{\ensuremath{-}0.070}
\expandafter\def\csname res:acc-giant-count-fpsketch-512-q999\endcsname{0.079}
\expandafter\def\csname res:acc-giant-count-fpsketch-512-q9999abs\endcsname{0.098}
\expandafter\def\csname res:acc-giant-count-fpsketch-512-rmse\endcsname{0.024}
\expandafter\def\csname res:acc-giant-count-fpsketch-512-rmsesqrtd\endcsname{0.54}
\expandafter\def\csname res:acc-giant-count-fpsketch-512-spec\endcsname{0.13}
\expandafter\def\csname res:acc-giant-count-fpsketch-512-specaff\endcsname{0.11}
\expandafter\def\csname res:acc-giant-count-fpsketch-8192-bias\endcsname{\ensuremath{-}0.000043}
\expandafter\def\csname res:acc-giant-count-fpsketch-8192-offsetsd\endcsname{0.00088}
\expandafter\def\csname res:acc-giant-count-fpsketch-8192-over-fpsketch\endcsname{1.0}
\expandafter\def\csname res:acc-giant-count-fpsketch-8192-q001\endcsname{\ensuremath{-}0.018}
\expandafter\def\csname res:acc-giant-count-fpsketch-8192-q999\endcsname{0.019}
\expandafter\def\csname res:acc-giant-count-fpsketch-8192-q9999abs\endcsname{0.024}
\expandafter\def\csname res:acc-giant-count-fpsketch-8192-rmse\endcsname{0.0059}
\expandafter\def\csname res:acc-giant-count-fpsketch-8192-rmsesqrtd\endcsname{0.54}
\expandafter\def\csname res:acc-giant-count-fpsketch-8192-spec\endcsname{0.031}
\expandafter\def\csname res:acc-giant-count-fpsketch-8192-specaff\endcsname{0.026}
\expandafter\def\csname res:acc-giant-count-fpsketch-maxabsbias\endcsname{0.0019}
\expandafter\def\csname res:acc-giant-count-fpsketch-over-minhash-max\endcsname{2.2}
\expandafter\def\csname res:acc-giant-count-fpsketch-over-minhash-min\endcsname{2.0}
\expandafter\def\csname res:acc-giant-count-fpsketch-rmsesqrtd-max\endcsname{0.54}
\expandafter\def\csname res:acc-giant-count-fpsketch-rmsesqrtd-min\endcsname{0.53}
\expandafter\def\csname res:acc-giant-count-fpsketchm1-1024-bias\endcsname{0.00086}
\expandafter\def\csname res:acc-giant-count-fpsketchm1-1024-offsetsd\endcsname{0.0027}
\expandafter\def\csname res:acc-giant-count-fpsketchm1-1024-over-fpsketch\endcsname{1.0}
\expandafter\def\csname res:acc-giant-count-fpsketchm1-1024-q001\endcsname{\ensuremath{-}0.050}
\expandafter\def\csname res:acc-giant-count-fpsketchm1-1024-q999\endcsname{0.055}
\expandafter\def\csname res:acc-giant-count-fpsketchm1-1024-q9999abs\endcsname{0.068}
\expandafter\def\csname res:acc-giant-count-fpsketchm1-1024-rmse\endcsname{0.017}
\expandafter\def\csname res:acc-giant-count-fpsketchm1-1024-rmsesqrtd\endcsname{0.54}
\expandafter\def\csname res:acc-giant-count-fpsketchm1-1024-spec\endcsname{0.088}
\expandafter\def\csname res:acc-giant-count-fpsketchm1-1024-specaff\endcsname{0.075}
\expandafter\def\csname res:acc-giant-count-fpsketchm1-128-bias\endcsname{0.0023}
\expandafter\def\csname res:acc-giant-count-fpsketchm1-128-offsetsd\endcsname{0.0049}
\expandafter\def\csname res:acc-giant-count-fpsketchm1-128-over-fpsketch\endcsname{1.0}
\expandafter\def\csname res:acc-giant-count-fpsketchm1-128-q001\endcsname{\ensuremath{-}0.13}
\expandafter\def\csname res:acc-giant-count-fpsketchm1-128-q999\endcsname{0.16}
\expandafter\def\csname res:acc-giant-count-fpsketchm1-128-q9999abs\endcsname{0.20}
\expandafter\def\csname res:acc-giant-count-fpsketchm1-128-rmse\endcsname{0.047}
\expandafter\def\csname res:acc-giant-count-fpsketchm1-128-rmsesqrtd\endcsname{0.53}
\expandafter\def\csname res:acc-giant-count-fpsketchm1-128-spec\endcsname{0.24}
\expandafter\def\csname res:acc-giant-count-fpsketchm1-128-specaff\endcsname{0.22}
\expandafter\def\csname res:acc-giant-count-fpsketchm1-2048-bias\endcsname{0.00097}
\expandafter\def\csname res:acc-giant-count-fpsketchm1-2048-offsetsd\endcsname{0.0018}
\expandafter\def\csname res:acc-giant-count-fpsketchm1-2048-over-fpsketch\endcsname{1.0}
\expandafter\def\csname res:acc-giant-count-fpsketchm1-2048-q001\endcsname{\ensuremath{-}0.035}
\expandafter\def\csname res:acc-giant-count-fpsketchm1-2048-q999\endcsname{0.039}
\expandafter\def\csname res:acc-giant-count-fpsketchm1-2048-q9999abs\endcsname{0.049}
\expandafter\def\csname res:acc-giant-count-fpsketchm1-2048-rmse\endcsname{0.012}
\expandafter\def\csname res:acc-giant-count-fpsketchm1-2048-rmsesqrtd\endcsname{0.54}
\expandafter\def\csname res:acc-giant-count-fpsketchm1-2048-spec\endcsname{0.065}
\expandafter\def\csname res:acc-giant-count-fpsketchm1-2048-specaff\endcsname{0.054}
\expandafter\def\csname res:acc-giant-count-fpsketchm1-256-bias\endcsname{0.0025}
\expandafter\def\csname res:acc-giant-count-fpsketchm1-256-offsetsd\endcsname{0.0042}
\expandafter\def\csname res:acc-giant-count-fpsketchm1-256-over-fpsketch\endcsname{1.0}
\expandafter\def\csname res:acc-giant-count-fpsketchm1-256-q001\endcsname{\ensuremath{-}0.096}
\expandafter\def\csname res:acc-giant-count-fpsketchm1-256-q999\endcsname{0.11}
\expandafter\def\csname res:acc-giant-count-fpsketchm1-256-q9999abs\endcsname{0.14}
\expandafter\def\csname res:acc-giant-count-fpsketchm1-256-rmse\endcsname{0.034}
\expandafter\def\csname res:acc-giant-count-fpsketchm1-256-rmsesqrtd\endcsname{0.54}
\expandafter\def\csname res:acc-giant-count-fpsketchm1-256-spec\endcsname{0.17}
\expandafter\def\csname res:acc-giant-count-fpsketchm1-256-specaff\endcsname{0.15}
\expandafter\def\csname res:acc-giant-count-fpsketchm1-4096-bias\endcsname{0.00046}
\expandafter\def\csname res:acc-giant-count-fpsketchm1-4096-offsetsd\endcsname{0.0014}
\expandafter\def\csname res:acc-giant-count-fpsketchm1-4096-over-fpsketch\endcsname{1.0}
\expandafter\def\csname res:acc-giant-count-fpsketchm1-4096-q001\endcsname{\ensuremath{-}0.025}
\expandafter\def\csname res:acc-giant-count-fpsketchm1-4096-q999\endcsname{0.027}
\expandafter\def\csname res:acc-giant-count-fpsketchm1-4096-q9999abs\endcsname{0.034}
\expandafter\def\csname res:acc-giant-count-fpsketchm1-4096-rmse\endcsname{0.0085}
\expandafter\def\csname res:acc-giant-count-fpsketchm1-4096-rmsesqrtd\endcsname{0.54}
\expandafter\def\csname res:acc-giant-count-fpsketchm1-4096-spec\endcsname{0.046}
\expandafter\def\csname res:acc-giant-count-fpsketchm1-4096-specaff\endcsname{0.037}
\expandafter\def\csname res:acc-giant-count-fpsketchm1-512-bias\endcsname{0.000093}
\expandafter\def\csname res:acc-giant-count-fpsketchm1-512-offsetsd\endcsname{0.0025}
\expandafter\def\csname res:acc-giant-count-fpsketchm1-512-over-fpsketch\endcsname{1.0}
\expandafter\def\csname res:acc-giant-count-fpsketchm1-512-q001\endcsname{\ensuremath{-}0.070}
\expandafter\def\csname res:acc-giant-count-fpsketchm1-512-q999\endcsname{0.077}
\expandafter\def\csname res:acc-giant-count-fpsketchm1-512-q9999abs\endcsname{0.095}
\expandafter\def\csname res:acc-giant-count-fpsketchm1-512-rmse\endcsname{0.024}
\expandafter\def\csname res:acc-giant-count-fpsketchm1-512-rmsesqrtd\endcsname{0.53}
\expandafter\def\csname res:acc-giant-count-fpsketchm1-512-spec\endcsname{0.11}
\expandafter\def\csname res:acc-giant-count-fpsketchm1-512-specaff\endcsname{0.10}
\expandafter\def\csname res:acc-giant-count-fpsketchm1-8192-bias\endcsname{0.00019}
\expandafter\def\csname res:acc-giant-count-fpsketchm1-8192-offsetsd\endcsname{0.0011}
\expandafter\def\csname res:acc-giant-count-fpsketchm1-8192-over-fpsketch\endcsname{1.0}
\expandafter\def\csname res:acc-giant-count-fpsketchm1-8192-q001\endcsname{\ensuremath{-}0.018}
\expandafter\def\csname res:acc-giant-count-fpsketchm1-8192-q999\endcsname{0.019}
\expandafter\def\csname res:acc-giant-count-fpsketchm1-8192-q9999abs\endcsname{0.024}
\expandafter\def\csname res:acc-giant-count-fpsketchm1-8192-rmse\endcsname{0.0060}
\expandafter\def\csname res:acc-giant-count-fpsketchm1-8192-rmsesqrtd\endcsname{0.54}
\expandafter\def\csname res:acc-giant-count-fpsketchm1-8192-spec\endcsname{0.032}
\expandafter\def\csname res:acc-giant-count-fpsketchm1-8192-specaff\endcsname{0.026}
\expandafter\def\csname res:acc-giant-count-fpsketchm16-1024-bias\endcsname{0.00095}
\expandafter\def\csname res:acc-giant-count-fpsketchm16-1024-offsetsd\endcsname{0.0022}
\expandafter\def\csname res:acc-giant-count-fpsketchm16-1024-over-fpsketch\endcsname{1.0}
\expandafter\def\csname res:acc-giant-count-fpsketchm16-1024-q001\endcsname{\ensuremath{-}0.051}
\expandafter\def\csname res:acc-giant-count-fpsketchm16-1024-q999\endcsname{0.055}
\expandafter\def\csname res:acc-giant-count-fpsketchm16-1024-q9999abs\endcsname{0.069}
\expandafter\def\csname res:acc-giant-count-fpsketchm16-1024-rmse\endcsname{0.017}
\expandafter\def\csname res:acc-giant-count-fpsketchm16-1024-rmsesqrtd\endcsname{0.54}
\expandafter\def\csname res:acc-giant-count-fpsketchm16-1024-spec\endcsname{0.089}
\expandafter\def\csname res:acc-giant-count-fpsketchm16-1024-specaff\endcsname{0.077}
\expandafter\def\csname res:acc-giant-count-fpsketchm16-128-bias\endcsname{0.00042}
\expandafter\def\csname res:acc-giant-count-fpsketchm16-128-offsetsd\endcsname{0.0072}
\expandafter\def\csname res:acc-giant-count-fpsketchm16-128-over-fpsketch\endcsname{1.0}
\expandafter\def\csname res:acc-giant-count-fpsketchm16-128-q001\endcsname{\ensuremath{-}0.14}
\expandafter\def\csname res:acc-giant-count-fpsketchm16-128-q999\endcsname{0.16}
\expandafter\def\csname res:acc-giant-count-fpsketchm16-128-q9999abs\endcsname{0.20}
\expandafter\def\csname res:acc-giant-count-fpsketchm16-128-rmse\endcsname{0.048}
\expandafter\def\csname res:acc-giant-count-fpsketchm16-128-rmsesqrtd\endcsname{0.54}
\expandafter\def\csname res:acc-giant-count-fpsketchm16-128-spec\endcsname{0.25}
\expandafter\def\csname res:acc-giant-count-fpsketchm16-128-specaff\endcsname{0.22}
\expandafter\def\csname res:acc-giant-count-fpsketchm16-2048-bias\endcsname{0.00053}
\expandafter\def\csname res:acc-giant-count-fpsketchm16-2048-offsetsd\endcsname{0.0017}
\expandafter\def\csname res:acc-giant-count-fpsketchm16-2048-over-fpsketch\endcsname{1.0}
\expandafter\def\csname res:acc-giant-count-fpsketchm16-2048-q001\endcsname{\ensuremath{-}0.036}
\expandafter\def\csname res:acc-giant-count-fpsketchm16-2048-q999\endcsname{0.039}
\expandafter\def\csname res:acc-giant-count-fpsketchm16-2048-q9999abs\endcsname{0.048}
\expandafter\def\csname res:acc-giant-count-fpsketchm16-2048-rmse\endcsname{0.012}
\expandafter\def\csname res:acc-giant-count-fpsketchm16-2048-rmsesqrtd\endcsname{0.54}
\expandafter\def\csname res:acc-giant-count-fpsketchm16-2048-spec\endcsname{0.062}
\expandafter\def\csname res:acc-giant-count-fpsketchm16-2048-specaff\endcsname{0.052}
\expandafter\def\csname res:acc-giant-count-fpsketchm16-256-bias\endcsname{0.0031}
\expandafter\def\csname res:acc-giant-count-fpsketchm16-256-offsetsd\endcsname{0.0044}
\expandafter\def\csname res:acc-giant-count-fpsketchm16-256-over-fpsketch\endcsname{1.0}
\expandafter\def\csname res:acc-giant-count-fpsketchm16-256-q001\endcsname{\ensuremath{-}0.096}
\expandafter\def\csname res:acc-giant-count-fpsketchm16-256-q999\endcsname{0.11}
\expandafter\def\csname res:acc-giant-count-fpsketchm16-256-q9999abs\endcsname{0.14}
\expandafter\def\csname res:acc-giant-count-fpsketchm16-256-rmse\endcsname{0.034}
\expandafter\def\csname res:acc-giant-count-fpsketchm16-256-rmsesqrtd\endcsname{0.54}
\expandafter\def\csname res:acc-giant-count-fpsketchm16-256-spec\endcsname{0.18}
\expandafter\def\csname res:acc-giant-count-fpsketchm16-256-specaff\endcsname{0.16}
\expandafter\def\csname res:acc-giant-count-fpsketchm16-4096-bias\endcsname{0.00025}
\expandafter\def\csname res:acc-giant-count-fpsketchm16-4096-offsetsd\endcsname{0.0010}
\expandafter\def\csname res:acc-giant-count-fpsketchm16-4096-over-fpsketch\endcsname{1.0}
\expandafter\def\csname res:acc-giant-count-fpsketchm16-4096-q001\endcsname{\ensuremath{-}0.025}
\expandafter\def\csname res:acc-giant-count-fpsketchm16-4096-q999\endcsname{0.027}
\expandafter\def\csname res:acc-giant-count-fpsketchm16-4096-q9999abs\endcsname{0.034}
\expandafter\def\csname res:acc-giant-count-fpsketchm16-4096-rmse\endcsname{0.0084}
\expandafter\def\csname res:acc-giant-count-fpsketchm16-4096-rmsesqrtd\endcsname{0.54}
\expandafter\def\csname res:acc-giant-count-fpsketchm16-4096-spec\endcsname{0.042}
\expandafter\def\csname res:acc-giant-count-fpsketchm16-4096-specaff\endcsname{0.036}
\expandafter\def\csname res:acc-giant-count-fpsketchm16-512-bias\endcsname{0.0031}
\expandafter\def\csname res:acc-giant-count-fpsketchm16-512-offsetsd\endcsname{0.0033}
\expandafter\def\csname res:acc-giant-count-fpsketchm16-512-over-fpsketch\endcsname{1.0}
\expandafter\def\csname res:acc-giant-count-fpsketchm16-512-q001\endcsname{\ensuremath{-}0.068}
\expandafter\def\csname res:acc-giant-count-fpsketchm16-512-q999\endcsname{0.081}
\expandafter\def\csname res:acc-giant-count-fpsketchm16-512-q9999abs\endcsname{0.099}
\expandafter\def\csname res:acc-giant-count-fpsketchm16-512-rmse\endcsname{0.024}
\expandafter\def\csname res:acc-giant-count-fpsketchm16-512-rmsesqrtd\endcsname{0.55}
\expandafter\def\csname res:acc-giant-count-fpsketchm16-512-spec\endcsname{0.13}
\expandafter\def\csname res:acc-giant-count-fpsketchm16-512-specaff\endcsname{0.11}
\expandafter\def\csname res:acc-giant-count-fpsketchm16-8192-bias\endcsname{0.00015}
\expandafter\def\csname res:acc-giant-count-fpsketchm16-8192-offsetsd\endcsname{0.00095}
\expandafter\def\csname res:acc-giant-count-fpsketchm16-8192-over-fpsketch\endcsname{1.0}
\expandafter\def\csname res:acc-giant-count-fpsketchm16-8192-q001\endcsname{\ensuremath{-}0.018}
\expandafter\def\csname res:acc-giant-count-fpsketchm16-8192-q999\endcsname{0.019}
\expandafter\def\csname res:acc-giant-count-fpsketchm16-8192-q9999abs\endcsname{0.024}
\expandafter\def\csname res:acc-giant-count-fpsketchm16-8192-rmse\endcsname{0.0060}
\expandafter\def\csname res:acc-giant-count-fpsketchm16-8192-rmsesqrtd\endcsname{0.54}
\expandafter\def\csname res:acc-giant-count-fpsketchm16-8192-spec\endcsname{0.031}
\expandafter\def\csname res:acc-giant-count-fpsketchm16-8192-specaff\endcsname{0.026}
\expandafter\def\csname res:acc-giant-count-fpsketchm2-1024-bias\endcsname{\ensuremath{-}0.00056}
\expandafter\def\csname res:acc-giant-count-fpsketchm2-1024-offsetsd\endcsname{0.0025}
\expandafter\def\csname res:acc-giant-count-fpsketchm2-1024-over-fpsketch\endcsname{1.0}
\expandafter\def\csname res:acc-giant-count-fpsketchm2-1024-q001\endcsname{\ensuremath{-}0.051}
\expandafter\def\csname res:acc-giant-count-fpsketchm2-1024-q999\endcsname{0.053}
\expandafter\def\csname res:acc-giant-count-fpsketchm2-1024-q9999abs\endcsname{0.068}
\expandafter\def\csname res:acc-giant-count-fpsketchm2-1024-rmse\endcsname{0.017}
\expandafter\def\csname res:acc-giant-count-fpsketchm2-1024-rmsesqrtd\endcsname{0.54}
\expandafter\def\csname res:acc-giant-count-fpsketchm2-1024-spec\endcsname{0.082}
\expandafter\def\csname res:acc-giant-count-fpsketchm2-1024-specaff\endcsname{0.072}
\expandafter\def\csname res:acc-giant-count-fpsketchm2-128-bias\endcsname{0.0016}
\expandafter\def\csname res:acc-giant-count-fpsketchm2-128-offsetsd\endcsname{0.0036}
\expandafter\def\csname res:acc-giant-count-fpsketchm2-128-over-fpsketch\endcsname{1.0}
\expandafter\def\csname res:acc-giant-count-fpsketchm2-128-q001\endcsname{\ensuremath{-}0.13}
\expandafter\def\csname res:acc-giant-count-fpsketchm2-128-q999\endcsname{0.16}
\expandafter\def\csname res:acc-giant-count-fpsketchm2-128-q9999abs\endcsname{0.20}
\expandafter\def\csname res:acc-giant-count-fpsketchm2-128-rmse\endcsname{0.047}
\expandafter\def\csname res:acc-giant-count-fpsketchm2-128-rmsesqrtd\endcsname{0.54}
\expandafter\def\csname res:acc-giant-count-fpsketchm2-128-spec\endcsname{0.23}
\expandafter\def\csname res:acc-giant-count-fpsketchm2-128-specaff\endcsname{0.22}
\expandafter\def\csname res:acc-giant-count-fpsketchm2-2048-bias\endcsname{\ensuremath{-}0.00013}
\expandafter\def\csname res:acc-giant-count-fpsketchm2-2048-offsetsd\endcsname{0.0017}
\expandafter\def\csname res:acc-giant-count-fpsketchm2-2048-over-fpsketch\endcsname{1.0}
\expandafter\def\csname res:acc-giant-count-fpsketchm2-2048-q001\endcsname{\ensuremath{-}0.036}
\expandafter\def\csname res:acc-giant-count-fpsketchm2-2048-q999\endcsname{0.038}
\expandafter\def\csname res:acc-giant-count-fpsketchm2-2048-q9999abs\endcsname{0.048}
\expandafter\def\csname res:acc-giant-count-fpsketchm2-2048-rmse\endcsname{0.012}
\expandafter\def\csname res:acc-giant-count-fpsketchm2-2048-rmsesqrtd\endcsname{0.54}
\expandafter\def\csname res:acc-giant-count-fpsketchm2-2048-spec\endcsname{0.058}
\expandafter\def\csname res:acc-giant-count-fpsketchm2-2048-specaff\endcsname{0.051}
\expandafter\def\csname res:acc-giant-count-fpsketchm2-256-bias\endcsname{0.00077}
\expandafter\def\csname res:acc-giant-count-fpsketchm2-256-offsetsd\endcsname{0.0043}
\expandafter\def\csname res:acc-giant-count-fpsketchm2-256-over-fpsketch\endcsname{1.0}
\expandafter\def\csname res:acc-giant-count-fpsketchm2-256-q001\endcsname{\ensuremath{-}0.098}
\expandafter\def\csname res:acc-giant-count-fpsketchm2-256-q999\endcsname{0.11}
\expandafter\def\csname res:acc-giant-count-fpsketchm2-256-q9999abs\endcsname{0.14}
\expandafter\def\csname res:acc-giant-count-fpsketchm2-256-rmse\endcsname{0.033}
\expandafter\def\csname res:acc-giant-count-fpsketchm2-256-rmsesqrtd\endcsname{0.53}
\expandafter\def\csname res:acc-giant-count-fpsketchm2-256-spec\endcsname{0.17}
\expandafter\def\csname res:acc-giant-count-fpsketchm2-256-specaff\endcsname{0.15}
\expandafter\def\csname res:acc-giant-count-fpsketchm2-4096-bias\endcsname{\ensuremath{-}0.00014}
\expandafter\def\csname res:acc-giant-count-fpsketchm2-4096-offsetsd\endcsname{0.0016}
\expandafter\def\csname res:acc-giant-count-fpsketchm2-4096-over-fpsketch\endcsname{1.0}
\expandafter\def\csname res:acc-giant-count-fpsketchm2-4096-q001\endcsname{\ensuremath{-}0.026}
\expandafter\def\csname res:acc-giant-count-fpsketchm2-4096-q999\endcsname{0.027}
\expandafter\def\csname res:acc-giant-count-fpsketchm2-4096-q9999abs\endcsname{0.034}
\expandafter\def\csname res:acc-giant-count-fpsketchm2-4096-rmse\endcsname{0.0085}
\expandafter\def\csname res:acc-giant-count-fpsketchm2-4096-rmsesqrtd\endcsname{0.54}
\expandafter\def\csname res:acc-giant-count-fpsketchm2-4096-spec\endcsname{0.045}
\expandafter\def\csname res:acc-giant-count-fpsketchm2-4096-specaff\endcsname{0.036}
\expandafter\def\csname res:acc-giant-count-fpsketchm2-512-bias\endcsname{0.00076}
\expandafter\def\csname res:acc-giant-count-fpsketchm2-512-offsetsd\endcsname{0.0023}
\expandafter\def\csname res:acc-giant-count-fpsketchm2-512-over-fpsketch\endcsname{1.0}
\expandafter\def\csname res:acc-giant-count-fpsketchm2-512-q001\endcsname{\ensuremath{-}0.070}
\expandafter\def\csname res:acc-giant-count-fpsketchm2-512-q999\endcsname{0.078}
\expandafter\def\csname res:acc-giant-count-fpsketchm2-512-q9999abs\endcsname{0.096}
\expandafter\def\csname res:acc-giant-count-fpsketchm2-512-rmse\endcsname{0.024}
\expandafter\def\csname res:acc-giant-count-fpsketchm2-512-rmsesqrtd\endcsname{0.53}
\expandafter\def\csname res:acc-giant-count-fpsketchm2-512-spec\endcsname{0.11}
\expandafter\def\csname res:acc-giant-count-fpsketchm2-512-specaff\endcsname{0.10}
\expandafter\def\csname res:acc-giant-count-fpsketchm2-8192-bias\endcsname{\ensuremath{-}0.0000061}
\expandafter\def\csname res:acc-giant-count-fpsketchm2-8192-offsetsd\endcsname{0.0013}
\expandafter\def\csname res:acc-giant-count-fpsketchm2-8192-over-fpsketch\endcsname{1.0}
\expandafter\def\csname res:acc-giant-count-fpsketchm2-8192-q001\endcsname{\ensuremath{-}0.018}
\expandafter\def\csname res:acc-giant-count-fpsketchm2-8192-q999\endcsname{0.019}
\expandafter\def\csname res:acc-giant-count-fpsketchm2-8192-q9999abs\endcsname{0.024}
\expandafter\def\csname res:acc-giant-count-fpsketchm2-8192-rmse\endcsname{0.0060}
\expandafter\def\csname res:acc-giant-count-fpsketchm2-8192-rmsesqrtd\endcsname{0.54}
\expandafter\def\csname res:acc-giant-count-fpsketchm2-8192-spec\endcsname{0.033}
\expandafter\def\csname res:acc-giant-count-fpsketchm2-8192-specaff\endcsname{0.026}
\expandafter\def\csname res:acc-giant-count-fpsketchm8-1024-bias\endcsname{0.00079}
\expandafter\def\csname res:acc-giant-count-fpsketchm8-1024-offsetsd\endcsname{0.0026}
\expandafter\def\csname res:acc-giant-count-fpsketchm8-1024-over-fpsketch\endcsname{1.0}
\expandafter\def\csname res:acc-giant-count-fpsketchm8-1024-q001\endcsname{\ensuremath{-}0.050}
\expandafter\def\csname res:acc-giant-count-fpsketchm8-1024-q999\endcsname{0.055}
\expandafter\def\csname res:acc-giant-count-fpsketchm8-1024-q9999abs\endcsname{0.069}
\expandafter\def\csname res:acc-giant-count-fpsketchm8-1024-rmse\endcsname{0.017}
\expandafter\def\csname res:acc-giant-count-fpsketchm8-1024-rmsesqrtd\endcsname{0.54}
\expandafter\def\csname res:acc-giant-count-fpsketchm8-1024-spec\endcsname{0.087}
\expandafter\def\csname res:acc-giant-count-fpsketchm8-1024-specaff\endcsname{0.074}
\expandafter\def\csname res:acc-giant-count-fpsketchm8-128-bias\endcsname{0.0053}
\expandafter\def\csname res:acc-giant-count-fpsketchm8-128-offsetsd\endcsname{0.0088}
\expandafter\def\csname res:acc-giant-count-fpsketchm8-128-over-fpsketch\endcsname{1.0}
\expandafter\def\csname res:acc-giant-count-fpsketchm8-128-q001\endcsname{\ensuremath{-}0.13}
\expandafter\def\csname res:acc-giant-count-fpsketchm8-128-q999\endcsname{0.17}
\expandafter\def\csname res:acc-giant-count-fpsketchm8-128-q9999abs\endcsname{0.20}
\expandafter\def\csname res:acc-giant-count-fpsketchm8-128-rmse\endcsname{0.049}
\expandafter\def\csname res:acc-giant-count-fpsketchm8-128-rmsesqrtd\endcsname{0.55}
\expandafter\def\csname res:acc-giant-count-fpsketchm8-128-spec\endcsname{0.28}
\expandafter\def\csname res:acc-giant-count-fpsketchm8-128-specaff\endcsname{0.23}
\expandafter\def\csname res:acc-giant-count-fpsketchm8-2048-bias\endcsname{0.00035}
\expandafter\def\csname res:acc-giant-count-fpsketchm8-2048-offsetsd\endcsname{0.0017}
\expandafter\def\csname res:acc-giant-count-fpsketchm8-2048-over-fpsketch\endcsname{1.0}
\expandafter\def\csname res:acc-giant-count-fpsketchm8-2048-q001\endcsname{\ensuremath{-}0.036}
\expandafter\def\csname res:acc-giant-count-fpsketchm8-2048-q999\endcsname{0.038}
\expandafter\def\csname res:acc-giant-count-fpsketchm8-2048-q9999abs\endcsname{0.048}
\expandafter\def\csname res:acc-giant-count-fpsketchm8-2048-rmse\endcsname{0.012}
\expandafter\def\csname res:acc-giant-count-fpsketchm8-2048-rmsesqrtd\endcsname{0.54}
\expandafter\def\csname res:acc-giant-count-fpsketchm8-2048-spec\endcsname{0.061}
\expandafter\def\csname res:acc-giant-count-fpsketchm8-2048-specaff\endcsname{0.051}
\expandafter\def\csname res:acc-giant-count-fpsketchm8-256-bias\endcsname{0.0031}
\expandafter\def\csname res:acc-giant-count-fpsketchm8-256-offsetsd\endcsname{0.0075}
\expandafter\def\csname res:acc-giant-count-fpsketchm8-256-over-fpsketch\endcsname{1.0}
\expandafter\def\csname res:acc-giant-count-fpsketchm8-256-q001\endcsname{\ensuremath{-}0.096}
\expandafter\def\csname res:acc-giant-count-fpsketchm8-256-q999\endcsname{0.11}
\expandafter\def\csname res:acc-giant-count-fpsketchm8-256-q9999abs\endcsname{0.14}
\expandafter\def\csname res:acc-giant-count-fpsketchm8-256-rmse\endcsname{0.034}
\expandafter\def\csname res:acc-giant-count-fpsketchm8-256-rmsesqrtd\endcsname{0.55}
\expandafter\def\csname res:acc-giant-count-fpsketchm8-256-spec\endcsname{0.20}
\expandafter\def\csname res:acc-giant-count-fpsketchm8-256-specaff\endcsname{0.15}
\expandafter\def\csname res:acc-giant-count-fpsketchm8-4096-bias\endcsname{0.00013}
\expandafter\def\csname res:acc-giant-count-fpsketchm8-4096-offsetsd\endcsname{0.0010}
\expandafter\def\csname res:acc-giant-count-fpsketchm8-4096-over-fpsketch\endcsname{1.0}
\expandafter\def\csname res:acc-giant-count-fpsketchm8-4096-q001\endcsname{\ensuremath{-}0.026}
\expandafter\def\csname res:acc-giant-count-fpsketchm8-4096-q999\endcsname{0.027}
\expandafter\def\csname res:acc-giant-count-fpsketchm8-4096-q9999abs\endcsname{0.034}
\expandafter\def\csname res:acc-giant-count-fpsketchm8-4096-rmse\endcsname{0.0084}
\expandafter\def\csname res:acc-giant-count-fpsketchm8-4096-rmsesqrtd\endcsname{0.54}
\expandafter\def\csname res:acc-giant-count-fpsketchm8-4096-spec\endcsname{0.043}
\expandafter\def\csname res:acc-giant-count-fpsketchm8-4096-specaff\endcsname{0.037}
\expandafter\def\csname res:acc-giant-count-fpsketchm8-512-bias\endcsname{0.0012}
\expandafter\def\csname res:acc-giant-count-fpsketchm8-512-offsetsd\endcsname{0.0038}
\expandafter\def\csname res:acc-giant-count-fpsketchm8-512-over-fpsketch\endcsname{1.0}
\expandafter\def\csname res:acc-giant-count-fpsketchm8-512-q001\endcsname{\ensuremath{-}0.070}
\expandafter\def\csname res:acc-giant-count-fpsketchm8-512-q999\endcsname{0.079}
\expandafter\def\csname res:acc-giant-count-fpsketchm8-512-q9999abs\endcsname{0.098}
\expandafter\def\csname res:acc-giant-count-fpsketchm8-512-rmse\endcsname{0.024}
\expandafter\def\csname res:acc-giant-count-fpsketchm8-512-rmsesqrtd\endcsname{0.54}
\expandafter\def\csname res:acc-giant-count-fpsketchm8-512-spec\endcsname{0.13}
\expandafter\def\csname res:acc-giant-count-fpsketchm8-512-specaff\endcsname{0.11}
\expandafter\def\csname res:acc-giant-count-fpsketchm8-8192-bias\endcsname{0.00057}
\expandafter\def\csname res:acc-giant-count-fpsketchm8-8192-offsetsd\endcsname{0.00089}
\expandafter\def\csname res:acc-giant-count-fpsketchm8-8192-over-fpsketch\endcsname{1.0}
\expandafter\def\csname res:acc-giant-count-fpsketchm8-8192-q001\endcsname{\ensuremath{-}0.018}
\expandafter\def\csname res:acc-giant-count-fpsketchm8-8192-q999\endcsname{0.019}
\expandafter\def\csname res:acc-giant-count-fpsketchm8-8192-q9999abs\endcsname{0.024}
\expandafter\def\csname res:acc-giant-count-fpsketchm8-8192-rmse\endcsname{0.0060}
\expandafter\def\csname res:acc-giant-count-fpsketchm8-8192-rmsesqrtd\endcsname{0.54}
\expandafter\def\csname res:acc-giant-count-fpsketchm8-8192-spec\endcsname{0.032}
\expandafter\def\csname res:acc-giant-count-fpsketchm8-8192-specaff\endcsname{0.026}
\expandafter\def\csname res:acc-giant-count-icws-1024-bias\endcsname{0.00015}
\expandafter\def\csname res:acc-giant-count-icws-1024-offsetsd\endcsname{0.0030}
\expandafter\def\csname res:acc-giant-count-icws-1024-over-fpsketch\endcsname{0.5}
\expandafter\def\csname res:acc-giant-count-icws-1024-q001\endcsname{\ensuremath{-}0.026}
\expandafter\def\csname res:acc-giant-count-icws-1024-q999\endcsname{0.028}
\expandafter\def\csname res:acc-giant-count-icws-1024-q9999abs\endcsname{0.038}
\expandafter\def\csname res:acc-giant-count-icws-1024-rmse\endcsname{0.0079}
\expandafter\def\csname res:acc-giant-count-icws-1024-rmsesqrtd\endcsname{0.25}
\expandafter\def\csname res:acc-giant-count-icws-1024-spec\endcsname{0.059}
\expandafter\def\csname res:acc-giant-count-icws-1024-specaff\endcsname{0.041}
\expandafter\def\csname res:acc-giant-count-icws-128-bias\endcsname{0.00095}
\expandafter\def\csname res:acc-giant-count-icws-128-offsetsd\endcsname{0.0059}
\expandafter\def\csname res:acc-giant-count-icws-128-over-fpsketch\endcsname{0.4}
\expandafter\def\csname res:acc-giant-count-icws-128-q001\endcsname{\ensuremath{-}0.068}
\expandafter\def\csname res:acc-giant-count-icws-128-q999\endcsname{0.083}
\expandafter\def\csname res:acc-giant-count-icws-128-q9999abs\endcsname{0.11}
\expandafter\def\csname res:acc-giant-count-icws-128-rmse\endcsname{0.021}
\expandafter\def\csname res:acc-giant-count-icws-128-rmsesqrtd\endcsname{0.24}
\expandafter\def\csname res:acc-giant-count-icws-128-spec\endcsname{0.14}
\expandafter\def\csname res:acc-giant-count-icws-128-specaff\endcsname{0.11}
\expandafter\def\csname res:acc-giant-count-icws-2048-bias\endcsname{\ensuremath{-}0.00073}
\expandafter\def\csname res:acc-giant-count-icws-2048-offsetsd\endcsname{0.0022}
\expandafter\def\csname res:acc-giant-count-icws-2048-over-fpsketch\endcsname{0.5}
\expandafter\def\csname res:acc-giant-count-icws-2048-q001\endcsname{\ensuremath{-}0.020}
\expandafter\def\csname res:acc-giant-count-icws-2048-q999\endcsname{0.019}
\expandafter\def\csname res:acc-giant-count-icws-2048-q9999abs\endcsname{0.027}
\expandafter\def\csname res:acc-giant-count-icws-2048-rmse\endcsname{0.0058}
\expandafter\def\csname res:acc-giant-count-icws-2048-rmsesqrtd\endcsname{0.26}
\expandafter\def\csname res:acc-giant-count-icws-2048-spec\endcsname{0.044}
\expandafter\def\csname res:acc-giant-count-icws-2048-specaff\endcsname{0.031}
\expandafter\def\csname res:acc-giant-count-icws-256-bias\endcsname{0.0016}
\expandafter\def\csname res:acc-giant-count-icws-256-offsetsd\endcsname{0.0067}
\expandafter\def\csname res:acc-giant-count-icws-256-over-fpsketch\endcsname{0.5}
\expandafter\def\csname res:acc-giant-count-icws-256-q001\endcsname{\ensuremath{-}0.048}
\expandafter\def\csname res:acc-giant-count-icws-256-q999\endcsname{0.059}
\expandafter\def\csname res:acc-giant-count-icws-256-q9999abs\endcsname{0.078}
\expandafter\def\csname res:acc-giant-count-icws-256-rmse\endcsname{0.016}
\expandafter\def\csname res:acc-giant-count-icws-256-rmsesqrtd\endcsname{0.26}
\expandafter\def\csname res:acc-giant-count-icws-256-spec\endcsname{0.12}
\expandafter\def\csname res:acc-giant-count-icws-256-specaff\endcsname{0.084}
\expandafter\def\csname res:acc-giant-count-icws-4096-bias\endcsname{0.000060}
\expandafter\def\csname res:acc-giant-count-icws-4096-offsetsd\endcsname{0.0013}
\expandafter\def\csname res:acc-giant-count-icws-4096-over-fpsketch\endcsname{0.5}
\expandafter\def\csname res:acc-giant-count-icws-4096-q001\endcsname{\ensuremath{-}0.013}
\expandafter\def\csname res:acc-giant-count-icws-4096-q999\endcsname{0.014}
\expandafter\def\csname res:acc-giant-count-icws-4096-q9999abs\endcsname{0.020}
\expandafter\def\csname res:acc-giant-count-icws-4096-rmse\endcsname{0.0040}
\expandafter\def\csname res:acc-giant-count-icws-4096-rmsesqrtd\endcsname{0.25}
\expandafter\def\csname res:acc-giant-count-icws-4096-spec\endcsname{0.029}
\expandafter\def\csname res:acc-giant-count-icws-4096-specaff\endcsname{0.021}
\expandafter\def\csname res:acc-giant-count-icws-512-bias\endcsname{\ensuremath{-}0.00051}
\expandafter\def\csname res:acc-giant-count-icws-512-offsetsd\endcsname{0.0048}
\expandafter\def\csname res:acc-giant-count-icws-512-over-fpsketch\endcsname{0.5}
\expandafter\def\csname res:acc-giant-count-icws-512-q001\endcsname{\ensuremath{-}0.037}
\expandafter\def\csname res:acc-giant-count-icws-512-q999\endcsname{0.039}
\expandafter\def\csname res:acc-giant-count-icws-512-q9999abs\endcsname{0.054}
\expandafter\def\csname res:acc-giant-count-icws-512-rmse\endcsname{0.011}
\expandafter\def\csname res:acc-giant-count-icws-512-rmsesqrtd\endcsname{0.26}
\expandafter\def\csname res:acc-giant-count-icws-512-spec\endcsname{0.088}
\expandafter\def\csname res:acc-giant-count-icws-512-specaff\endcsname{0.057}
\expandafter\def\csname res:acc-giant-count-icws-8192-bias\endcsname{0.000064}
\expandafter\def\csname res:acc-giant-count-icws-8192-offsetsd\endcsname{0.0011}
\expandafter\def\csname res:acc-giant-count-icws-8192-over-fpsketch\endcsname{0.5}
\expandafter\def\csname res:acc-giant-count-icws-8192-q001\endcsname{\ensuremath{-}0.0094}
\expandafter\def\csname res:acc-giant-count-icws-8192-q999\endcsname{0.0099}
\expandafter\def\csname res:acc-giant-count-icws-8192-q9999abs\endcsname{0.014}
\expandafter\def\csname res:acc-giant-count-icws-8192-rmse\endcsname{0.0029}
\expandafter\def\csname res:acc-giant-count-icws-8192-rmsesqrtd\endcsname{0.26}
\expandafter\def\csname res:acc-giant-count-icws-8192-spec\endcsname{0.022}
\expandafter\def\csname res:acc-giant-count-icws-8192-specaff\endcsname{0.015}
\expandafter\def\csname res:acc-giant-count-minhash-1024-bias\endcsname{0.00074}
\expandafter\def\csname res:acc-giant-count-minhash-1024-offsetsd\endcsname{0.0034}
\expandafter\def\csname res:acc-giant-count-minhash-1024-over-fpsketch\endcsname{0.5}
\expandafter\def\csname res:acc-giant-count-minhash-1024-q001\endcsname{\ensuremath{-}0.026}
\expandafter\def\csname res:acc-giant-count-minhash-1024-q999\endcsname{0.028}
\expandafter\def\csname res:acc-giant-count-minhash-1024-q9999abs\endcsname{0.039}
\expandafter\def\csname res:acc-giant-count-minhash-1024-rmse\endcsname{0.0081}
\expandafter\def\csname res:acc-giant-count-minhash-1024-rmsesqrtd\endcsname{0.26}
\expandafter\def\csname res:acc-giant-count-minhash-1024-spec\endcsname{0.061}
\expandafter\def\csname res:acc-giant-count-minhash-1024-specaff\endcsname{0.040}
\expandafter\def\csname res:acc-giant-count-minhash-128-bias\endcsname{0.00043}
\expandafter\def\csname res:acc-giant-count-minhash-128-offsetsd\endcsname{0.0055}
\expandafter\def\csname res:acc-giant-count-minhash-128-over-fpsketch\endcsname{0.4}
\expandafter\def\csname res:acc-giant-count-minhash-128-q001\endcsname{\ensuremath{-}0.071}
\expandafter\def\csname res:acc-giant-count-minhash-128-q999\endcsname{0.080}
\expandafter\def\csname res:acc-giant-count-minhash-128-q9999abs\endcsname{0.11}
\expandafter\def\csname res:acc-giant-count-minhash-128-rmse\endcsname{0.022}
\expandafter\def\csname res:acc-giant-count-minhash-128-rmsesqrtd\endcsname{0.24}
\expandafter\def\csname res:acc-giant-count-minhash-128-spec\endcsname{0.15}
\expandafter\def\csname res:acc-giant-count-minhash-128-specaff\endcsname{0.12}
\expandafter\def\csname res:acc-giant-count-minhash-2048-bias\endcsname{0.00075}
\expandafter\def\csname res:acc-giant-count-minhash-2048-offsetsd\endcsname{0.0024}
\expandafter\def\csname res:acc-giant-count-minhash-2048-over-fpsketch\endcsname{0.5}
\expandafter\def\csname res:acc-giant-count-minhash-2048-q001\endcsname{\ensuremath{-}0.018}
\expandafter\def\csname res:acc-giant-count-minhash-2048-q999\endcsname{0.020}
\expandafter\def\csname res:acc-giant-count-minhash-2048-q9999abs\endcsname{0.028}
\expandafter\def\csname res:acc-giant-count-minhash-2048-rmse\endcsname{0.0058}
\expandafter\def\csname res:acc-giant-count-minhash-2048-rmsesqrtd\endcsname{0.26}
\expandafter\def\csname res:acc-giant-count-minhash-2048-spec\endcsname{0.046}
\expandafter\def\csname res:acc-giant-count-minhash-2048-specaff\endcsname{0.029}
\expandafter\def\csname res:acc-giant-count-minhash-256-bias\endcsname{0.00039}
\expandafter\def\csname res:acc-giant-count-minhash-256-offsetsd\endcsname{0.0045}
\expandafter\def\csname res:acc-giant-count-minhash-256-over-fpsketch\endcsname{0.5}
\expandafter\def\csname res:acc-giant-count-minhash-256-q001\endcsname{\ensuremath{-}0.052}
\expandafter\def\csname res:acc-giant-count-minhash-256-q999\endcsname{0.055}
\expandafter\def\csname res:acc-giant-count-minhash-256-q9999abs\endcsname{0.077}
\expandafter\def\csname res:acc-giant-count-minhash-256-rmse\endcsname{0.015}
\expandafter\def\csname res:acc-giant-count-minhash-256-rmsesqrtd\endcsname{0.25}
\expandafter\def\csname res:acc-giant-count-minhash-256-spec\endcsname{0.10}
\expandafter\def\csname res:acc-giant-count-minhash-256-specaff\endcsname{0.083}
\expandafter\def\csname res:acc-giant-count-minhash-4096-bias\endcsname{0.00034}
\expandafter\def\csname res:acc-giant-count-minhash-4096-offsetsd\endcsname{0.0018}
\expandafter\def\csname res:acc-giant-count-minhash-4096-over-fpsketch\endcsname{0.5}
\expandafter\def\csname res:acc-giant-count-minhash-4096-q001\endcsname{\ensuremath{-}0.013}
\expandafter\def\csname res:acc-giant-count-minhash-4096-q999\endcsname{0.014}
\expandafter\def\csname res:acc-giant-count-minhash-4096-q9999abs\endcsname{0.020}
\expandafter\def\csname res:acc-giant-count-minhash-4096-rmse\endcsname{0.0042}
\expandafter\def\csname res:acc-giant-count-minhash-4096-rmsesqrtd\endcsname{0.27}
\expandafter\def\csname res:acc-giant-count-minhash-4096-spec\endcsname{0.034}
\expandafter\def\csname res:acc-giant-count-minhash-4096-specaff\endcsname{0.022}
\expandafter\def\csname res:acc-giant-count-minhash-512-bias\endcsname{0.00068}
\expandafter\def\csname res:acc-giant-count-minhash-512-offsetsd\endcsname{0.0046}
\expandafter\def\csname res:acc-giant-count-minhash-512-over-fpsketch\endcsname{0.5}
\expandafter\def\csname res:acc-giant-count-minhash-512-q001\endcsname{\ensuremath{-}0.037}
\expandafter\def\csname res:acc-giant-count-minhash-512-q999\endcsname{0.040}
\expandafter\def\csname res:acc-giant-count-minhash-512-q9999abs\endcsname{0.056}
\expandafter\def\csname res:acc-giant-count-minhash-512-rmse\endcsname{0.012}
\expandafter\def\csname res:acc-giant-count-minhash-512-rmsesqrtd\endcsname{0.26}
\expandafter\def\csname res:acc-giant-count-minhash-512-spec\endcsname{0.087}
\expandafter\def\csname res:acc-giant-count-minhash-512-specaff\endcsname{0.060}
\expandafter\def\csname res:acc-giant-count-minhash-8192-bias\endcsname{0.000017}
\expandafter\def\csname res:acc-giant-count-minhash-8192-offsetsd\endcsname{0.0014}
\expandafter\def\csname res:acc-giant-count-minhash-8192-over-fpsketch\endcsname{0.5}
\expandafter\def\csname res:acc-giant-count-minhash-8192-q001\endcsname{\ensuremath{-}0.0095}
\expandafter\def\csname res:acc-giant-count-minhash-8192-q999\endcsname{0.0096}
\expandafter\def\csname res:acc-giant-count-minhash-8192-q9999abs\endcsname{0.014}
\expandafter\def\csname res:acc-giant-count-minhash-8192-rmse\endcsname{0.0030}
\expandafter\def\csname res:acc-giant-count-minhash-8192-rmsesqrtd\endcsname{0.27}
\expandafter\def\csname res:acc-giant-count-minhash-8192-spec\endcsname{0.024}
\expandafter\def\csname res:acc-giant-count-minhash-8192-specaff\endcsname{0.015}
\expandafter\def\csname res:acc-giant-count-sortslicetmm-1024-bias\endcsname{0.13}
\expandafter\def\csname res:acc-giant-count-sortslicetmm-1024-over-fpsketch\endcsname{8.8}
\expandafter\def\csname res:acc-giant-count-sortslicetmm-1024-q001\endcsname{0.0017}
\expandafter\def\csname res:acc-giant-count-sortslicetmm-1024-q999\endcsname{0.37}
\expandafter\def\csname res:acc-giant-count-sortslicetmm-1024-q9999abs\endcsname{0.43}
\expandafter\def\csname res:acc-giant-count-sortslicetmm-1024-rmse\endcsname{0.15}
\expandafter\def\csname res:acc-giant-count-sortslicetmm-1024-rmsesqrtd\endcsname{4.7}
\expandafter\def\csname res:acc-giant-count-sortslicetmm-1024-spec\endcsname{1.8}
\expandafter\def\csname res:acc-giant-count-sortslicetmm-1024-specaff\endcsname{0.39}
\expandafter\def\csname res:acc-giant-count-sortslicetmm-128-bias\endcsname{0.30}
\expandafter\def\csname res:acc-giant-count-sortslicetmm-128-over-fpsketch\endcsname{6.8}
\expandafter\def\csname res:acc-giant-count-sortslicetmm-128-q001\endcsname{0.0069}
\expandafter\def\csname res:acc-giant-count-sortslicetmm-128-q999\endcsname{0.65}
\expandafter\def\csname res:acc-giant-count-sortslicetmm-128-q9999abs\endcsname{0.69}
\expandafter\def\csname res:acc-giant-count-sortslicetmm-128-rmse\endcsname{0.33}
\expandafter\def\csname res:acc-giant-count-sortslicetmm-128-rmsesqrtd\endcsname{3.7}
\expandafter\def\csname res:acc-giant-count-sortslicetmm-128-spec\endcsname{4.0}
\expandafter\def\csname res:acc-giant-count-sortslicetmm-128-specaff\endcsname{0.92}
\expandafter\def\csname res:acc-giant-count-sortslicetmm-2048-bias\endcsname{0.097}
\expandafter\def\csname res:acc-giant-count-sortslicetmm-2048-over-fpsketch\endcsname{9.3}
\expandafter\def\csname res:acc-giant-count-sortslicetmm-2048-q001\endcsname{0.00098}
\expandafter\def\csname res:acc-giant-count-sortslicetmm-2048-q999\endcsname{0.30}
\expandafter\def\csname res:acc-giant-count-sortslicetmm-2048-q9999abs\endcsname{0.35}
\expandafter\def\csname res:acc-giant-count-sortslicetmm-2048-rmse\endcsname{0.11}
\expandafter\def\csname res:acc-giant-count-sortslicetmm-2048-rmsesqrtd\endcsname{5.0}
\expandafter\def\csname res:acc-giant-count-sortslicetmm-2048-spec\endcsname{1.3}
\expandafter\def\csname res:acc-giant-count-sortslicetmm-2048-specaff\endcsname{0.32}
\expandafter\def\csname res:acc-giant-count-sortslicetmm-256-bias\endcsname{0.24}
\expandafter\def\csname res:acc-giant-count-sortslicetmm-256-over-fpsketch\endcsname{7.8}
\expandafter\def\csname res:acc-giant-count-sortslicetmm-256-q001\endcsname{0.0056}
\expandafter\def\csname res:acc-giant-count-sortslicetmm-256-q999\endcsname{0.53}
\expandafter\def\csname res:acc-giant-count-sortslicetmm-256-q9999abs\endcsname{0.57}
\expandafter\def\csname res:acc-giant-count-sortslicetmm-256-rmse\endcsname{0.26}
\expandafter\def\csname res:acc-giant-count-sortslicetmm-256-rmsesqrtd\endcsname{4.2}
\expandafter\def\csname res:acc-giant-count-sortslicetmm-256-spec\endcsname{3.2}
\expandafter\def\csname res:acc-giant-count-sortslicetmm-256-specaff\endcsname{0.68}
\expandafter\def\csname res:acc-giant-count-sortslicetmm-4096-bias\endcsname{0.068}
\expandafter\def\csname res:acc-giant-count-sortslicetmm-4096-over-fpsketch\endcsname{9.3}
\expandafter\def\csname res:acc-giant-count-sortslicetmm-4096-q001\endcsname{0.00091}
\expandafter\def\csname res:acc-giant-count-sortslicetmm-4096-q999\endcsname{0.24}
\expandafter\def\csname res:acc-giant-count-sortslicetmm-4096-q9999abs\endcsname{0.29}
\expandafter\def\csname res:acc-giant-count-sortslicetmm-4096-rmse\endcsname{0.078}
\expandafter\def\csname res:acc-giant-count-sortslicetmm-4096-rmsesqrtd\endcsname{5.0}
\expandafter\def\csname res:acc-giant-count-sortslicetmm-4096-spec\endcsname{0.92}
\expandafter\def\csname res:acc-giant-count-sortslicetmm-4096-specaff\endcsname{0.24}
\expandafter\def\csname res:acc-giant-count-sortslicetmm-512-bias\endcsname{0.18}
\expandafter\def\csname res:acc-giant-count-sortslicetmm-512-over-fpsketch\endcsname{8.3}
\expandafter\def\csname res:acc-giant-count-sortslicetmm-512-q001\endcsname{0.0036}
\expandafter\def\csname res:acc-giant-count-sortslicetmm-512-q999\endcsname{0.44}
\expandafter\def\csname res:acc-giant-count-sortslicetmm-512-q9999abs\endcsname{0.50}
\expandafter\def\csname res:acc-giant-count-sortslicetmm-512-rmse\endcsname{0.20}
\expandafter\def\csname res:acc-giant-count-sortslicetmm-512-rmsesqrtd\endcsname{4.5}
\expandafter\def\csname res:acc-giant-count-sortslicetmm-512-spec\endcsname{2.4}
\expandafter\def\csname res:acc-giant-count-sortslicetmm-512-specaff\endcsname{0.50}
\expandafter\def\csname res:acc-giant-count-sortslicetmm-8192-bias\endcsname{0.047}
\expandafter\def\csname res:acc-giant-count-sortslicetmm-8192-over-fpsketch\endcsname{9.1}
\expandafter\def\csname res:acc-giant-count-sortslicetmm-8192-q001\endcsname{0.00066}
\expandafter\def\csname res:acc-giant-count-sortslicetmm-8192-q999\endcsname{0.18}
\expandafter\def\csname res:acc-giant-count-sortslicetmm-8192-q9999abs\endcsname{0.23}
\expandafter\def\csname res:acc-giant-count-sortslicetmm-8192-rmse\endcsname{0.054}
\expandafter\def\csname res:acc-giant-count-sortslicetmm-8192-rmsesqrtd\endcsname{4.9}
\expandafter\def\csname res:acc-giant-count-sortslicetmm-8192-spec\endcsname{0.63}
\expandafter\def\csname res:acc-giant-count-sortslicetmm-8192-specaff\endcsname{0.18}
\expandafter\def\csname res:acc-giant-count-trf-1024-bias\endcsname{0.00022}
\expandafter\def\csname res:acc-giant-count-trf-1024-offsetsd\endcsname{0.0043}
\expandafter\def\csname res:acc-giant-count-trf-1024-over-fpsketch\endcsname{1.9}
\expandafter\def\csname res:acc-giant-count-trf-1024-q001\endcsname{\ensuremath{-}0.095}
\expandafter\def\csname res:acc-giant-count-trf-1024-q999\endcsname{0.096}
\expandafter\def\csname res:acc-giant-count-trf-1024-q9999abs\endcsname{0.12}
\expandafter\def\csname res:acc-giant-count-trf-1024-rmse\endcsname{0.031}
\expandafter\def\csname res:acc-giant-count-trf-1024-rmsesqrtd\endcsname{1.00}
\expandafter\def\csname res:acc-giant-count-trf-1024-spec\endcsname{0.12}
\expandafter\def\csname res:acc-giant-count-trf-1024-specaff\endcsname{0.099}
\expandafter\def\csname res:acc-giant-count-trf-128-bias\endcsname{\ensuremath{-}0.00056}
\expandafter\def\csname res:acc-giant-count-trf-128-offsetsd\endcsname{0.0074}
\expandafter\def\csname res:acc-giant-count-trf-128-over-fpsketch\endcsname{1.8}
\expandafter\def\csname res:acc-giant-count-trf-128-q001\endcsname{\ensuremath{-}0.27}
\expandafter\def\csname res:acc-giant-count-trf-128-q999\endcsname{0.27}
\expandafter\def\csname res:acc-giant-count-trf-128-q9999abs\endcsname{0.34}
\expandafter\def\csname res:acc-giant-count-trf-128-rmse\endcsname{0.088}
\expandafter\def\csname res:acc-giant-count-trf-128-rmsesqrtd\endcsname{0.99}
\expandafter\def\csname res:acc-giant-count-trf-128-spec\endcsname{0.33}
\expandafter\def\csname res:acc-giant-count-trf-128-specaff\endcsname{0.32}
\expandafter\def\csname res:acc-giant-count-trf-2048-bias\endcsname{0.00046}
\expandafter\def\csname res:acc-giant-count-trf-2048-offsetsd\endcsname{0.0029}
\expandafter\def\csname res:acc-giant-count-trf-2048-over-fpsketch\endcsname{1.9}
\expandafter\def\csname res:acc-giant-count-trf-2048-q001\endcsname{\ensuremath{-}0.067}
\expandafter\def\csname res:acc-giant-count-trf-2048-q999\endcsname{0.068}
\expandafter\def\csname res:acc-giant-count-trf-2048-q9999abs\endcsname{0.086}
\expandafter\def\csname res:acc-giant-count-trf-2048-rmse\endcsname{0.022}
\expandafter\def\csname res:acc-giant-count-trf-2048-rmsesqrtd\endcsname{1.00}
\expandafter\def\csname res:acc-giant-count-trf-2048-spec\endcsname{0.088}
\expandafter\def\csname res:acc-giant-count-trf-2048-specaff\endcsname{0.071}
\expandafter\def\csname res:acc-giant-count-trf-256-bias\endcsname{\ensuremath{-}0.00040}
\expandafter\def\csname res:acc-giant-count-trf-256-offsetsd\endcsname{0.0065}
\expandafter\def\csname res:acc-giant-count-trf-256-over-fpsketch\endcsname{1.8}
\expandafter\def\csname res:acc-giant-count-trf-256-q001\endcsname{\ensuremath{-}0.19}
\expandafter\def\csname res:acc-giant-count-trf-256-q999\endcsname{0.19}
\expandafter\def\csname res:acc-giant-count-trf-256-q9999abs\endcsname{0.24}
\expandafter\def\csname res:acc-giant-count-trf-256-rmse\endcsname{0.062}
\expandafter\def\csname res:acc-giant-count-trf-256-rmsesqrtd\endcsname{0.99}
\expandafter\def\csname res:acc-giant-count-trf-256-spec\endcsname{0.23}
\expandafter\def\csname res:acc-giant-count-trf-256-specaff\endcsname{0.21}
\expandafter\def\csname res:acc-giant-count-trf-4096-bias\endcsname{\ensuremath{-}0.000027}
\expandafter\def\csname res:acc-giant-count-trf-4096-offsetsd\endcsname{0.0023}
\expandafter\def\csname res:acc-giant-count-trf-4096-over-fpsketch\endcsname{1.9}
\expandafter\def\csname res:acc-giant-count-trf-4096-q001\endcsname{\ensuremath{-}0.048}
\expandafter\def\csname res:acc-giant-count-trf-4096-q999\endcsname{0.048}
\expandafter\def\csname res:acc-giant-count-trf-4096-q9999abs\endcsname{0.061}
\expandafter\def\csname res:acc-giant-count-trf-4096-rmse\endcsname{0.016}
\expandafter\def\csname res:acc-giant-count-trf-4096-rmsesqrtd\endcsname{1.00}
\expandafter\def\csname res:acc-giant-count-trf-4096-spec\endcsname{0.063}
\expandafter\def\csname res:acc-giant-count-trf-4096-specaff\endcsname{0.050}
\expandafter\def\csname res:acc-giant-count-trf-512-bias\endcsname{0.00018}
\expandafter\def\csname res:acc-giant-count-trf-512-offsetsd\endcsname{0.0049}
\expandafter\def\csname res:acc-giant-count-trf-512-over-fpsketch\endcsname{1.8}
\expandafter\def\csname res:acc-giant-count-trf-512-q001\endcsname{\ensuremath{-}0.14}
\expandafter\def\csname res:acc-giant-count-trf-512-q999\endcsname{0.13}
\expandafter\def\csname res:acc-giant-count-trf-512-q9999abs\endcsname{0.17}
\expandafter\def\csname res:acc-giant-count-trf-512-rmse\endcsname{0.044}
\expandafter\def\csname res:acc-giant-count-trf-512-rmsesqrtd\endcsname{0.99}
\expandafter\def\csname res:acc-giant-count-trf-512-spec\endcsname{0.17}
\expandafter\def\csname res:acc-giant-count-trf-512-specaff\endcsname{0.14}
\expandafter\def\csname res:acc-giant-count-trf-8192-bias\endcsname{\ensuremath{-}0.00015}
\expandafter\def\csname res:acc-giant-count-trf-8192-offsetsd\endcsname{0.0017}
\expandafter\def\csname res:acc-giant-count-trf-8192-over-fpsketch\endcsname{1.9}
\expandafter\def\csname res:acc-giant-count-trf-8192-q001\endcsname{\ensuremath{-}0.034}
\expandafter\def\csname res:acc-giant-count-trf-8192-q999\endcsname{0.034}
\expandafter\def\csname res:acc-giant-count-trf-8192-q9999abs\endcsname{0.043}
\expandafter\def\csname res:acc-giant-count-trf-8192-rmse\endcsname{0.011}
\expandafter\def\csname res:acc-giant-count-trf-8192-rmsesqrtd\endcsname{1.00}
\expandafter\def\csname res:acc-giant-count-trf-8192-spec\endcsname{0.044}
\expandafter\def\csname res:acc-giant-count-trf-8192-specaff\endcsname{0.035}
\expandafter\def\csname res:data-atompair-maxcount\endcsname{25}
\expandafter\def\csname res:data-atompair-meanmass\endcsname{267}
\expandafter\def\csname res:data-atompair-medianmass\endcsname{253}
\expandafter\def\csname res:data-atompair-mediannnz\endcsname{142}
\expandafter\def\csname res:data-atompair-uniquesubstructures\endcsname{4\,868}
\expandafter\def\csname res:data-ecfp12-maxcount\endcsname{16}
\expandafter\def\csname res:data-ecfp12-meanmass\endcsname{100}
\expandafter\def\csname res:data-ecfp12-medianmass\endcsname{101}
\expandafter\def\csname res:data-ecfp12-mediannnz\endcsname{81}
\expandafter\def\csname res:data-ecfp12-uniquesubstructures\endcsname{165\,294}
\expandafter\def\csname res:data-ecfp4-maxcount\endcsname{16}
\expandafter\def\csname res:data-ecfp4-meanmass\endcsname{65}
\expandafter\def\csname res:data-ecfp4-medianmass\endcsname{66}
\expandafter\def\csname res:data-ecfp4-mediannnz\endcsname{46}
\expandafter\def\csname res:data-ecfp4-uniquesubstructures\endcsname{25\,699}
\expandafter\def\csname res:data-fcfp12-maxcount\endcsname{26}
\expandafter\def\csname res:data-fcfp12-meanmass\endcsname{100}
\expandafter\def\csname res:data-fcfp12-medianmass\endcsname{101}
\expandafter\def\csname res:data-fcfp12-mediannnz\endcsname{71}
\expandafter\def\csname res:data-fcfp12-uniquesubstructures\endcsname{128\,207}
\expandafter\def\csname res:data-giant-maxcount\endcsname{262}
\expandafter\def\csname res:data-giant-meanmass\endcsname{2\,281}
\expandafter\def\csname res:data-giant-medianmass\endcsname{2\,080}
\expandafter\def\csname res:data-giant-mediannnz\endcsname{1\,178}
\expandafter\def\csname res:data-giant-uniquesubstructures\endcsname{703\,387}
\expandafter\def\csname res:data-nnz-ratio\endcsname{26}
\expandafter\def\csname res:data-path-mass-share\endcsname{78\%}
\expandafter\def\csname res:data-radius-1-nnz\endcsname{28}
\expandafter\def\csname res:data-radius-1-unique\endcsname{2\,695}
\expandafter\def\csname res:data-radius-2-nnz\endcsname{46}
\expandafter\def\csname res:data-radius-2-unique\endcsname{25\,699}
\expandafter\def\csname res:data-radius-3-nnz\endcsname{61}
\expandafter\def\csname res:data-radius-3-unique\endcsname{72\,743}
\expandafter\def\csname res:data-radius-4-nnz\endcsname{70}
\expandafter\def\csname res:data-radius-4-unique\endcsname{115\,199}
\expandafter\def\csname res:data-radius-5-nnz\endcsname{77}
\expandafter\def\csname res:data-radius-5-unique\endcsname{146\,107}
\expandafter\def\csname res:data-radius-6-nnz\endcsname{81}
\expandafter\def\csname res:data-radius-6-unique\endcsname{165\,294}
\expandafter\def\csname res:data-radius-7-nnz\endcsname{83}
\expandafter\def\csname res:data-radius-7-unique\endcsname{174\,768}
\expandafter\def\csname res:data-radius-8-nnz\endcsname{83}
\expandafter\def\csname res:data-radius-8-unique\endcsname{178\,028}
\expandafter\def\csname res:data-rdkitpath-maxcount\endcsname{262}
\expandafter\def\csname res:data-rdkitpath-meanmass\endcsname{1\,769}
\expandafter\def\csname res:data-rdkitpath-medianmass\endcsname{1\,580}
\expandafter\def\csname res:data-rdkitpath-mediannnz\endcsname{846}
\expandafter\def\csname res:data-rdkitpath-uniquesubstructures\endcsname{401\,411}
\expandafter\def\csname res:data-topologicaltorsion-maxcount\endcsname{18}
\expandafter\def\csname res:data-topologicaltorsion-meanmass\endcsname{44}
\expandafter\def\csname res:data-topologicaltorsion-medianmass\endcsname{43}
\expandafter\def\csname res:data-topologicaltorsion-mediannnz\endcsname{30}
\expandafter\def\csname res:data-topologicaltorsion-uniquesubstructures\endcsname{3\,607}
\expandafter\def\csname res:ds-classification-tasks\endcsname{\texttt{herg}, \texttt{ames}, \texttt{bbb\_martins}}
\expandafter\def\csname res:ds-ecfp4-gp-exact\endcsname{0.65}
\expandafter\def\csname res:ds-ecfp4-gp-foldtdot-128-delta\endcsname{\ensuremath{-}0.085}
\expandafter\def\csname res:ds-ecfp4-gp-foldtdot-2048-delta\endcsname{\ensuremath{-}0.017}
\expandafter\def\csname res:ds-ecfp4-gp-foldtdot-512-delta\endcsname{\ensuremath{-}0.045}
\expandafter\def\csname res:ds-ecfp4-gp-foldtmm-128-delta\endcsname{\ensuremath{-}0.10}
\expandafter\def\csname res:ds-ecfp4-gp-foldtmm-2048-delta\endcsname{\ensuremath{-}0.011}
\expandafter\def\csname res:ds-ecfp4-gp-foldtmm-512-delta\endcsname{\ensuremath{-}0.041}
\expandafter\def\csname res:ds-ecfp4-gp-fpsketch-128-delta\endcsname{\ensuremath{-}0.13}
\expandafter\def\csname res:ds-ecfp4-gp-fpsketch-2048-delta\endcsname{\ensuremath{-}0.018}
\expandafter\def\csname res:ds-ecfp4-gp-fpsketch-512-delta\endcsname{\ensuremath{-}0.058}
\expandafter\def\csname res:ds-ecfp4-gp-minhash-128-delta\endcsname{\ensuremath{-}0.050}
\expandafter\def\csname res:ds-ecfp4-gp-minhash-2048-delta\endcsname{\ensuremath{-}0.0080}
\expandafter\def\csname res:ds-ecfp4-gp-minhash-512-delta\endcsname{\ensuremath{-}0.019}
\expandafter\def\csname res:ds-ecfp4-gp-sortslicetmm-128-delta\endcsname{\ensuremath{-}0.030}
\expandafter\def\csname res:ds-ecfp4-gp-sortslicetmm-2048-delta\endcsname{\ensuremath{-}0.0068}
\expandafter\def\csname res:ds-ecfp4-gp-sortslicetmm-512-delta\endcsname{\ensuremath{-}0.021}
\expandafter\def\csname res:ds-ecfp4-gp-trf-128-delta\endcsname{\ensuremath{-}0.31}
\expandafter\def\csname res:ds-ecfp4-gp-trf-2048-delta\endcsname{\ensuremath{-}0.12}
\expandafter\def\csname res:ds-ecfp4-gp-trf-512-delta\endcsname{\ensuremath{-}0.20}
\expandafter\def\csname res:ds-ecfp4-svm-exact\endcsname{0.83}
\expandafter\def\csname res:ds-ecfp4-svm-foldtdot-128-delta\endcsname{\ensuremath{-}0.0088}
\expandafter\def\csname res:ds-ecfp4-svm-foldtdot-2048-delta\endcsname{0.0079}
\expandafter\def\csname res:ds-ecfp4-svm-foldtdot-512-delta\endcsname{\ensuremath{-}0.0022}
\expandafter\def\csname res:ds-ecfp4-svm-foldtmm-128-delta\endcsname{\ensuremath{-}0.0062}
\expandafter\def\csname res:ds-ecfp4-svm-foldtmm-2048-delta\endcsname{\ensuremath{-}0.0039}
\expandafter\def\csname res:ds-ecfp4-svm-foldtmm-512-delta\endcsname{\ensuremath{-}0.0054}
\expandafter\def\csname res:ds-ecfp4-svm-fpsketch-128-delta\endcsname{\ensuremath{-}0.031}
\expandafter\def\csname res:ds-ecfp4-svm-fpsketch-2048-delta\endcsname{\ensuremath{-}0.0081}
\expandafter\def\csname res:ds-ecfp4-svm-fpsketch-512-delta\endcsname{\ensuremath{-}0.0090}
\expandafter\def\csname res:ds-ecfp4-svm-minhash-128-delta\endcsname{\ensuremath{-}0.018}
\expandafter\def\csname res:ds-ecfp4-svm-minhash-2048-delta\endcsname{\ensuremath{-}0.0015}
\expandafter\def\csname res:ds-ecfp4-svm-minhash-512-delta\endcsname{\ensuremath{-}0.0012}
\expandafter\def\csname res:ds-ecfp4-svm-sortslicetmm-128-delta\endcsname{\ensuremath{-}0.0030}
\expandafter\def\csname res:ds-ecfp4-svm-sortslicetmm-2048-delta\endcsname{0.0045}
\expandafter\def\csname res:ds-ecfp4-svm-sortslicetmm-512-delta\endcsname{0.0031}
\expandafter\def\csname res:ds-ecfp4-svm-trf-128-delta\endcsname{\ensuremath{-}0.10}
\expandafter\def\csname res:ds-ecfp4-svm-trf-2048-delta\endcsname{\ensuremath{-}0.051}
\expandafter\def\csname res:ds-ecfp4-svm-trf-512-delta\endcsname{\ensuremath{-}0.081}
\expandafter\def\csname res:ds-giant-gp-exact\endcsname{0.64}
\expandafter\def\csname res:ds-giant-gp-foldtdot-128-delta\endcsname{\ensuremath{-}0.15}
\expandafter\def\csname res:ds-giant-gp-foldtdot-2048-delta\endcsname{\ensuremath{-}0.023}
\expandafter\def\csname res:ds-giant-gp-foldtdot-512-delta\endcsname{\ensuremath{-}0.058}
\expandafter\def\csname res:ds-giant-gp-foldtmm-128-delta\endcsname{\ensuremath{-}0.17}
\expandafter\def\csname res:ds-giant-gp-foldtmm-2048-delta\endcsname{\ensuremath{-}0.019}
\expandafter\def\csname res:ds-giant-gp-foldtmm-512-delta\endcsname{\ensuremath{-}0.064}
\expandafter\def\csname res:ds-giant-gp-fpsketch-128-delta\endcsname{\ensuremath{-}0.13}
\expandafter\def\csname res:ds-giant-gp-fpsketch-2048-delta\endcsname{\ensuremath{-}0.032}
\expandafter\def\csname res:ds-giant-gp-fpsketch-512-delta\endcsname{\ensuremath{-}0.084}
\expandafter\def\csname res:ds-giant-gp-minhash-128-delta\endcsname{\ensuremath{-}0.061}
\expandafter\def\csname res:ds-giant-gp-minhash-2048-delta\endcsname{\ensuremath{-}0.0069}
\expandafter\def\csname res:ds-giant-gp-minhash-512-delta\endcsname{\ensuremath{-}0.023}
\expandafter\def\csname res:ds-giant-gp-sortslicetmm-128-delta\endcsname{\ensuremath{-}0.098}
\expandafter\def\csname res:ds-giant-gp-sortslicetmm-2048-delta\endcsname{\ensuremath{-}0.011}
\expandafter\def\csname res:ds-giant-gp-sortslicetmm-512-delta\endcsname{\ensuremath{-}0.049}
\expandafter\def\csname res:ds-giant-gp-trf-128-delta\endcsname{\ensuremath{-}0.34}
\expandafter\def\csname res:ds-giant-gp-trf-2048-delta\endcsname{\ensuremath{-}0.15}
\expandafter\def\csname res:ds-giant-gp-trf-512-delta\endcsname{\ensuremath{-}0.24}
\expandafter\def\csname res:ds-giant-svm-exact\endcsname{0.84}
\expandafter\def\csname res:ds-giant-svm-foldtdot-128-delta\endcsname{\ensuremath{-}0.065}
\expandafter\def\csname res:ds-giant-svm-foldtdot-2048-delta\endcsname{\ensuremath{-}0.0092}
\expandafter\def\csname res:ds-giant-svm-foldtdot-512-delta\endcsname{\ensuremath{-}0.018}
\expandafter\def\csname res:ds-giant-svm-foldtmm-128-delta\endcsname{\ensuremath{-}0.072}
\expandafter\def\csname res:ds-giant-svm-foldtmm-2048-delta\endcsname{0.0063}
\expandafter\def\csname res:ds-giant-svm-foldtmm-512-delta\endcsname{\ensuremath{-}0.018}
\expandafter\def\csname res:ds-giant-svm-fpsketch-128-delta\endcsname{\ensuremath{-}0.039}
\expandafter\def\csname res:ds-giant-svm-fpsketch-2048-delta\endcsname{\ensuremath{-}0.0099}
\expandafter\def\csname res:ds-giant-svm-fpsketch-512-delta\endcsname{\ensuremath{-}0.019}
\expandafter\def\csname res:ds-giant-svm-minhash-128-delta\endcsname{\ensuremath{-}0.028}
\expandafter\def\csname res:ds-giant-svm-minhash-2048-delta\endcsname{\ensuremath{-}0.0073}
\expandafter\def\csname res:ds-giant-svm-minhash-512-delta\endcsname{\ensuremath{-}0.015}
\expandafter\def\csname res:ds-giant-svm-sortslicetmm-128-delta\endcsname{\ensuremath{-}0.026}
\expandafter\def\csname res:ds-giant-svm-sortslicetmm-2048-delta\endcsname{\ensuremath{-}0.0068}
\expandafter\def\csname res:ds-giant-svm-sortslicetmm-512-delta\endcsname{\ensuremath{-}0.011}
\expandafter\def\csname res:ds-giant-svm-trf-128-delta\endcsname{\ensuremath{-}0.14}
\expandafter\def\csname res:ds-giant-svm-trf-2048-delta\endcsname{\ensuremath{-}0.075}
\expandafter\def\csname res:ds-giant-svm-trf-512-delta\endcsname{\ensuremath{-}0.11}
\expandafter\def\csname res:ds-n-classification\endcsname{3}
\expandafter\def\csname res:ds-n-regression\endcsname{8}
\expandafter\def\csname res:ds-regression-tasks\endcsname{\texttt{caco2\_wang}, \texttt{half\_life\_obach}, \texttt{vdss\_lombardo}, \texttt{clearance\_microsome\_az}, \texttt{clearance\_hepatocyte\_az}, \texttt{ppbr\_az}, \texttt{lipophilicity\_astrazeneca}, \texttt{ld50\_zhu}}
\expandafter\def\csname res:ds-rf-trees\endcsname{300}
\expandafter\def\csname res:ds-svm-c\endcsname{0.1, 1, 10}
\expandafter\def\csname res:eig-ecfp4-foldtmm-1024\endcsname{0}
\expandafter\def\csname res:eig-ecfp4-foldtmm-128\endcsname{0}
\expandafter\def\csname res:eig-ecfp4-foldtmm-2048\endcsname{0}
\expandafter\def\csname res:eig-ecfp4-foldtmm-256\endcsname{0}
\expandafter\def\csname res:eig-ecfp4-foldtmm-4096\endcsname{0}
\expandafter\def\csname res:eig-ecfp4-foldtmm-512\endcsname{0}
\expandafter\def\csname res:eig-ecfp4-foldtmm-8192\endcsname{0}
\expandafter\def\csname res:eig-ecfp4-foldtmm-maxnegd\endcsname{none}
\expandafter\def\csname res:eig-ecfp4-foldtmm-min\endcsname{0}
\expandafter\def\csname res:eig-ecfp4-fpsketch-1024\endcsname{0}
\expandafter\def\csname res:eig-ecfp4-fpsketch-128\endcsname{0}
\expandafter\def\csname res:eig-ecfp4-fpsketch-2048\endcsname{0}
\expandafter\def\csname res:eig-ecfp4-fpsketch-256\endcsname{0}
\expandafter\def\csname res:eig-ecfp4-fpsketch-4096\endcsname{0}
\expandafter\def\csname res:eig-ecfp4-fpsketch-512\endcsname{0}
\expandafter\def\csname res:eig-ecfp4-fpsketch-8192\endcsname{0}
\expandafter\def\csname res:eig-ecfp4-fpsketch-maxnegd\endcsname{none}
\expandafter\def\csname res:eig-ecfp4-fpsketch-min\endcsname{0}
\expandafter\def\csname res:eig-ecfp4-sb-1024\endcsname{0}
\expandafter\def\csname res:eig-ecfp4-sb-128\endcsname{\ensuremath{-}0.81}
\expandafter\def\csname res:eig-ecfp4-sb-2048\endcsname{0}
\expandafter\def\csname res:eig-ecfp4-sb-256\endcsname{\ensuremath{-}0.40}
\expandafter\def\csname res:eig-ecfp4-sb-4096\endcsname{0}
\expandafter\def\csname res:eig-ecfp4-sb-512\endcsname{\ensuremath{-}0.034}
\expandafter\def\csname res:eig-ecfp4-sb-8192\endcsname{0}
\expandafter\def\csname res:eig-ecfp4-sb-maxnegd\endcsname{512}
\expandafter\def\csname res:eig-ecfp4-sb-min\endcsname{\ensuremath{-}0.81}
\expandafter\def\csname res:eig-ecfp4-sbnoclip-1024\endcsname{0}
\expandafter\def\csname res:eig-ecfp4-sbnoclip-128\endcsname{0}
\expandafter\def\csname res:eig-ecfp4-sbnoclip-2048\endcsname{0}
\expandafter\def\csname res:eig-ecfp4-sbnoclip-256\endcsname{0}
\expandafter\def\csname res:eig-ecfp4-sbnoclip-4096\endcsname{0}
\expandafter\def\csname res:eig-ecfp4-sbnoclip-512\endcsname{0}
\expandafter\def\csname res:eig-ecfp4-sbnoclip-8192\endcsname{0}
\expandafter\def\csname res:eig-ecfp4-sbnoclip-maxnegd\endcsname{none}
\expandafter\def\csname res:eig-ecfp4-sbnoclip-min\endcsname{0}
\expandafter\def\csname res:eig-giant-foldtmm-1024\endcsname{0}
\expandafter\def\csname res:eig-giant-foldtmm-128\endcsname{0}
\expandafter\def\csname res:eig-giant-foldtmm-2048\endcsname{0}
\expandafter\def\csname res:eig-giant-foldtmm-256\endcsname{0}
\expandafter\def\csname res:eig-giant-foldtmm-4096\endcsname{0}
\expandafter\def\csname res:eig-giant-foldtmm-512\endcsname{0}
\expandafter\def\csname res:eig-giant-foldtmm-8192\endcsname{0}
\expandafter\def\csname res:eig-giant-foldtmm-maxnegd\endcsname{none}
\expandafter\def\csname res:eig-giant-foldtmm-min\endcsname{0}
\expandafter\def\csname res:eig-giant-fpsketch-1024\endcsname{0}
\expandafter\def\csname res:eig-giant-fpsketch-128\endcsname{0}
\expandafter\def\csname res:eig-giant-fpsketch-2048\endcsname{0}
\expandafter\def\csname res:eig-giant-fpsketch-256\endcsname{0}
\expandafter\def\csname res:eig-giant-fpsketch-4096\endcsname{0}
\expandafter\def\csname res:eig-giant-fpsketch-512\endcsname{0}
\expandafter\def\csname res:eig-giant-fpsketch-8192\endcsname{0}
\expandafter\def\csname res:eig-giant-fpsketch-maxnegd\endcsname{none}
\expandafter\def\csname res:eig-giant-fpsketch-min\endcsname{0}
\expandafter\def\csname res:eig-giant-sb-1024\endcsname{\ensuremath{-}2.9}
\expandafter\def\csname res:eig-giant-sb-128\endcsname{\ensuremath{-}30}
\expandafter\def\csname res:eig-giant-sb-2048\endcsname{\ensuremath{-}0.096}
\expandafter\def\csname res:eig-giant-sb-256\endcsname{\ensuremath{-}195}
\expandafter\def\csname res:eig-giant-sb-4096\endcsname{0}
\expandafter\def\csname res:eig-giant-sb-512\endcsname{\ensuremath{-}64}
\expandafter\def\csname res:eig-giant-sb-8192\endcsname{0}
\expandafter\def\csname res:eig-giant-sb-maxnegd\endcsname{2048}
\expandafter\def\csname res:eig-giant-sb-min\endcsname{\ensuremath{-}195}
\expandafter\def\csname res:eig-giant-sbnoclip-1024\endcsname{\ensuremath{-}4.6}
\expandafter\def\csname res:eig-giant-sbnoclip-128\endcsname{\ensuremath{-}31}
\expandafter\def\csname res:eig-giant-sbnoclip-2048\endcsname{\ensuremath{-}0.12}
\expandafter\def\csname res:eig-giant-sbnoclip-256\endcsname{\ensuremath{-}209}
\expandafter\def\csname res:eig-giant-sbnoclip-4096\endcsname{0}
\expandafter\def\csname res:eig-giant-sbnoclip-512\endcsname{\ensuremath{-}89}
\expandafter\def\csname res:eig-giant-sbnoclip-8192\endcsname{0}
\expandafter\def\csname res:eig-giant-sbnoclip-maxnegd\endcsname{2048}
\expandafter\def\csname res:eig-giant-sbnoclip-min\endcsname{\ensuremath{-}209}
\expandafter\def\csname res:m-default\endcsname{4}
\expandafter\def\csname res:m-ecfp4-1-1024-q9999abs\endcsname{0.082}
\expandafter\def\csname res:m-ecfp4-1-1024-rmse\endcsname{0.019}
\expandafter\def\csname res:m-ecfp4-1-128-q9999abs\endcsname{0.21}
\expandafter\def\csname res:m-ecfp4-1-128-rmse\endcsname{0.053}
\expandafter\def\csname res:m-ecfp4-1-8192-q9999abs\endcsname{0.037}
\expandafter\def\csname res:m-ecfp4-1-8192-rmse\endcsname{0.0068}
\expandafter\def\csname res:m-ecfp4-16-1024-q9999abs\endcsname{0.076}
\expandafter\def\csname res:m-ecfp4-16-1024-rmse\endcsname{0.020}
\expandafter\def\csname res:m-ecfp4-16-128-q9999abs\endcsname{0.21}
\expandafter\def\csname res:m-ecfp4-16-128-rmse\endcsname{0.054}
\expandafter\def\csname res:m-ecfp4-16-8192-q9999abs\endcsname{0.027}
\expandafter\def\csname res:m-ecfp4-16-8192-rmse\endcsname{0.0069}
\expandafter\def\csname res:m-ecfp4-2-1024-q9999abs\endcsname{0.075}
\expandafter\def\csname res:m-ecfp4-2-1024-rmse\endcsname{0.019}
\expandafter\def\csname res:m-ecfp4-2-128-q9999abs\endcsname{0.21}
\expandafter\def\csname res:m-ecfp4-2-128-rmse\endcsname{0.053}
\expandafter\def\csname res:m-ecfp4-2-8192-q9999abs\endcsname{0.030}
\expandafter\def\csname res:m-ecfp4-2-8192-rmse\endcsname{0.0067}
\expandafter\def\csname res:m-ecfp4-4-1024-q9999abs\endcsname{0.075}
\expandafter\def\csname res:m-ecfp4-4-1024-rmse\endcsname{0.019}
\expandafter\def\csname res:m-ecfp4-4-128-q9999abs\endcsname{0.21}
\expandafter\def\csname res:m-ecfp4-4-128-rmse\endcsname{0.052}
\expandafter\def\csname res:m-ecfp4-4-8192-q9999abs\endcsname{0.027}
\expandafter\def\csname res:m-ecfp4-4-8192-rmse\endcsname{0.0068}
\expandafter\def\csname res:m-ecfp4-8-1024-q9999abs\endcsname{0.074}
\expandafter\def\csname res:m-ecfp4-8-1024-rmse\endcsname{0.019}
\expandafter\def\csname res:m-ecfp4-8-128-q9999abs\endcsname{0.21}
\expandafter\def\csname res:m-ecfp4-8-128-rmse\endcsname{0.052}
\expandafter\def\csname res:m-ecfp4-8-8192-q9999abs\endcsname{0.027}
\expandafter\def\csname res:m-ecfp4-8-8192-rmse\endcsname{0.0070}
\expandafter\def\csname res:m-giant-1-1024-q9999abs\endcsname{0.068}
\expandafter\def\csname res:m-giant-1-1024-rmse\endcsname{0.017}
\expandafter\def\csname res:m-giant-1-128-q9999abs\endcsname{0.20}
\expandafter\def\csname res:m-giant-1-128-rmse\endcsname{0.047}
\expandafter\def\csname res:m-giant-1-8192-q9999abs\endcsname{0.024}
\expandafter\def\csname res:m-giant-1-8192-rmse\endcsname{0.0060}
\expandafter\def\csname res:m-giant-16-1024-q9999abs\endcsname{0.069}
\expandafter\def\csname res:m-giant-16-1024-rmse\endcsname{0.017}
\expandafter\def\csname res:m-giant-16-128-q9999abs\endcsname{0.20}
\expandafter\def\csname res:m-giant-16-128-rmse\endcsname{0.048}
\expandafter\def\csname res:m-giant-16-8192-q9999abs\endcsname{0.024}
\expandafter\def\csname res:m-giant-16-8192-rmse\endcsname{0.0060}
\expandafter\def\csname res:m-giant-2-1024-q9999abs\endcsname{0.068}
\expandafter\def\csname res:m-giant-2-1024-rmse\endcsname{0.017}
\expandafter\def\csname res:m-giant-2-128-q9999abs\endcsname{0.20}
\expandafter\def\csname res:m-giant-2-128-rmse\endcsname{0.047}
\expandafter\def\csname res:m-giant-2-8192-q9999abs\endcsname{0.024}
\expandafter\def\csname res:m-giant-2-8192-rmse\endcsname{0.0060}
\expandafter\def\csname res:m-giant-4-1024-q9999abs\endcsname{0.068}
\expandafter\def\csname res:m-giant-4-1024-rmse\endcsname{0.017}
\expandafter\def\csname res:m-giant-4-128-q9999abs\endcsname{0.20}
\expandafter\def\csname res:m-giant-4-128-rmse\endcsname{0.048}
\expandafter\def\csname res:m-giant-4-8192-q9999abs\endcsname{0.024}
\expandafter\def\csname res:m-giant-4-8192-rmse\endcsname{0.0059}
\expandafter\def\csname res:m-giant-8-1024-q9999abs\endcsname{0.069}
\expandafter\def\csname res:m-giant-8-1024-rmse\endcsname{0.017}
\expandafter\def\csname res:m-giant-8-128-q9999abs\endcsname{0.20}
\expandafter\def\csname res:m-giant-8-128-rmse\endcsname{0.049}
\expandafter\def\csname res:m-giant-8-8192-q9999abs\endcsname{0.024}
\expandafter\def\csname res:m-giant-8-8192-rmse\endcsname{0.0060}
\expandafter\def\csname res:n-eval\endcsname{5\,000}
\expandafter\def\csname res:n-extra\endcsname{1\,000}
\expandafter\def\csname res:n-fit\endcsname{5\,000}
\expandafter\def\csname res:off-ecfp4-all-fpsketch-1024-pairsd\endcsname{0.018}
\expandafter\def\csname res:off-ecfp4-all-fpsketch-1024-sd\endcsname{0.0051}
\expandafter\def\csname res:off-ecfp4-all-fpsketch-128-pairsd\endcsname{0.051}
\expandafter\def\csname res:off-ecfp4-all-fpsketch-128-sd\endcsname{0.015}
\expandafter\def\csname res:off-ecfp4-all-minhash-1024-pairsd\endcsname{0.0098}
\expandafter\def\csname res:off-ecfp4-all-minhash-1024-sd\endcsname{0.0047}
\expandafter\def\csname res:off-ecfp4-all-minhash-128-pairsd\endcsname{0.028}
\expandafter\def\csname res:off-ecfp4-all-minhash-128-sd\endcsname{0.011}
\expandafter\def\csname res:off-ecfp4-common-fpsketch-1024-pairsd\endcsname{0.016}
\expandafter\def\csname res:off-ecfp4-common-fpsketch-1024-sd\endcsname{0.00075}
\expandafter\def\csname res:off-ecfp4-common-fpsketch-128-pairsd\endcsname{0.045}
\expandafter\def\csname res:off-ecfp4-common-fpsketch-128-sd\endcsname{0.0018}
\expandafter\def\csname res:off-ecfp4-common-minhash-1024-pairsd\endcsname{0.0040}
\expandafter\def\csname res:off-ecfp4-common-minhash-1024-sd\endcsname{0.00023}
\expandafter\def\csname res:off-ecfp4-common-minhash-128-pairsd\endcsname{0.011}
\expandafter\def\csname res:off-ecfp4-common-minhash-128-sd\endcsname{0.00070}
\expandafter\def\csname res:off-ecfp4-fpsketch-1024-reduction\endcsname{6.9}
\expandafter\def\csname res:off-ecfp4-fpsketch-128-reduction\endcsname{8.4}
\expandafter\def\csname res:off-ecfp4-minhash-1024-reduction\endcsname{21}
\expandafter\def\csname res:off-ecfp4-minhash-128-reduction\endcsname{16}
\expandafter\def\csname res:off-ecfp4-ncommon\endcsname{25}
\expandafter\def\csname res:off-giant-all-fpsketch-1024-pairsd\endcsname{0.017}
\expandafter\def\csname res:off-giant-all-fpsketch-1024-sd\endcsname{0.0027}
\expandafter\def\csname res:off-giant-all-fpsketch-128-pairsd\endcsname{0.047}
\expandafter\def\csname res:off-giant-all-fpsketch-128-sd\endcsname{0.0075}
\expandafter\def\csname res:off-giant-all-minhash-1024-pairsd\endcsname{0.0074}
\expandafter\def\csname res:off-giant-all-minhash-1024-sd\endcsname{0.0027}
\expandafter\def\csname res:off-giant-all-minhash-128-pairsd\endcsname{0.021}
\expandafter\def\csname res:off-giant-all-minhash-128-sd\endcsname{0.0078}
\expandafter\def\csname res:off-giant-common-fpsketch-1024-pairsd\endcsname{0.015}
\expandafter\def\csname res:off-giant-common-fpsketch-1024-sd\endcsname{0.00074}
\expandafter\def\csname res:off-giant-common-fpsketch-128-pairsd\endcsname{0.043}
\expandafter\def\csname res:off-giant-common-fpsketch-128-sd\endcsname{0.0017}
\expandafter\def\csname res:off-giant-common-minhash-1024-pairsd\endcsname{0.0038}
\expandafter\def\csname res:off-giant-common-minhash-1024-sd\endcsname{0.00021}
\expandafter\def\csname res:off-giant-common-minhash-128-pairsd\endcsname{0.011}
\expandafter\def\csname res:off-giant-common-minhash-128-sd\endcsname{0.00055}
\expandafter\def\csname res:off-giant-fpsketch-1024-reduction\endcsname{3.7}
\expandafter\def\csname res:off-giant-fpsketch-128-reduction\endcsname{4.5}
\expandafter\def\csname res:off-giant-minhash-1024-reduction\endcsname{13}
\expandafter\def\csname res:off-giant-minhash-128-reduction\endcsname{14}
\expandafter\def\csname res:off-giant-ncommon\endcsname{674}
\expandafter\def\csname res:pareto-fpsketch-min-rmse\endcsname{0.0059}
\expandafter\def\csname res:pareto-n-front\endcsname{16}
\expandafter\def\csname res:pareto-n-front-fpsketch\endcsname{7}
\expandafter\def\csname res:pareto-other-methods\endcsname{fold\_tdot, minhash, trf}
\expandafter\def\csname res:pareto-others-min-rmse\endcsname{0.0058}
\expandafter\def\csname res:ret-ecfp4-foldtdot-128-recall10\endcsname{0.35}
\expandafter\def\csname res:ret-ecfp4-foldtdot-128-spearman\endcsname{0.82}
\expandafter\def\csname res:ret-ecfp4-foldtdot-2048-recall10\endcsname{0.55}
\expandafter\def\csname res:ret-ecfp4-foldtdot-2048-spearman\endcsname{0.89}
\expandafter\def\csname res:ret-ecfp4-foldtdot-512-recall10\endcsname{0.49}
\expandafter\def\csname res:ret-ecfp4-foldtdot-512-spearman\endcsname{0.86}
\expandafter\def\csname res:ret-ecfp4-foldtmm-128-recall10\endcsname{0.44}
\expandafter\def\csname res:ret-ecfp4-foldtmm-128-spearman\endcsname{0.79}
\expandafter\def\csname res:ret-ecfp4-foldtmm-2048-recall10\endcsname{0.85}
\expandafter\def\csname res:ret-ecfp4-foldtmm-2048-spearman\endcsname{0.98}
\expandafter\def\csname res:ret-ecfp4-foldtmm-512-recall10\endcsname{0.70}
\expandafter\def\csname res:ret-ecfp4-foldtmm-512-spearman\endcsname{0.92}
\expandafter\def\csname res:ret-ecfp4-fpsketch-128-recall10\endcsname{0.37}
\expandafter\def\csname res:ret-ecfp4-fpsketch-128-spearman\endcsname{0.68}
\expandafter\def\csname res:ret-ecfp4-fpsketch-2048-recall10\endcsname{0.81}
\expandafter\def\csname res:ret-ecfp4-fpsketch-2048-spearman\endcsname{0.96}
\expandafter\def\csname res:ret-ecfp4-fpsketch-512-recall10\endcsname{0.65}
\expandafter\def\csname res:ret-ecfp4-fpsketch-512-spearman\endcsname{0.86}
\expandafter\def\csname res:ret-ecfp4-minhash-128-recall10\endcsname{0.57}
\expandafter\def\csname res:ret-ecfp4-minhash-128-spearman\endcsname{0.86}
\expandafter\def\csname res:ret-ecfp4-minhash-2048-recall10\endcsname{0.88}
\expandafter\def\csname res:ret-ecfp4-minhash-2048-spearman\endcsname{0.99}
\expandafter\def\csname res:ret-ecfp4-minhash-512-recall10\endcsname{0.76}
\expandafter\def\csname res:ret-ecfp4-minhash-512-spearman\endcsname{0.96}
\expandafter\def\csname res:ret-ecfp4-sortslicetmm-128-recall10\endcsname{0.46}
\expandafter\def\csname res:ret-ecfp4-sortslicetmm-128-spearman\endcsname{0.97}
\expandafter\def\csname res:ret-ecfp4-sortslicetmm-2048-recall10\endcsname{0.77}
\expandafter\def\csname res:ret-ecfp4-sortslicetmm-2048-spearman\endcsname{0.99}
\expandafter\def\csname res:ret-ecfp4-sortslicetmm-512-recall10\endcsname{0.64}
\expandafter\def\csname res:ret-ecfp4-sortslicetmm-512-spearman\endcsname{0.98}
\expandafter\def\csname res:ret-ecfp4-trf-128-recall10\endcsname{0.19}
\expandafter\def\csname res:ret-ecfp4-trf-128-spearman\endcsname{0.45}
\expandafter\def\csname res:ret-ecfp4-trf-2048-recall10\endcsname{0.72}
\expandafter\def\csname res:ret-ecfp4-trf-2048-spearman\endcsname{0.89}
\expandafter\def\csname res:ret-ecfp4-trf-512-recall10\endcsname{0.49}
\expandafter\def\csname res:ret-ecfp4-trf-512-spearman\endcsname{0.71}
\expandafter\def\csname res:ret-giant-foldtdot-128-recall10\endcsname{0.26}
\expandafter\def\csname res:ret-giant-foldtdot-128-spearman\endcsname{0.36}
\expandafter\def\csname res:ret-giant-foldtdot-2048-recall10\endcsname{0.59}
\expandafter\def\csname res:ret-giant-foldtdot-2048-spearman\endcsname{0.78}
\expandafter\def\csname res:ret-giant-foldtdot-512-recall10\endcsname{0.45}
\expandafter\def\csname res:ret-giant-foldtdot-512-spearman\endcsname{0.56}
\expandafter\def\csname res:ret-giant-foldtmm-128-recall10\endcsname{0.25}
\expandafter\def\csname res:ret-giant-foldtmm-128-spearman\endcsname{0.34}
\expandafter\def\csname res:ret-giant-foldtmm-2048-recall10\endcsname{0.72}
\expandafter\def\csname res:ret-giant-foldtmm-2048-spearman\endcsname{0.71}
\expandafter\def\csname res:ret-giant-foldtmm-512-recall10\endcsname{0.46}
\expandafter\def\csname res:ret-giant-foldtmm-512-spearman\endcsname{0.50}
\expandafter\def\csname res:ret-giant-fpsketch-128-recall10\endcsname{0.49}
\expandafter\def\csname res:ret-giant-fpsketch-128-spearman\endcsname{0.57}
\expandafter\def\csname res:ret-giant-fpsketch-2048-recall10\endcsname{0.85}
\expandafter\def\csname res:ret-giant-fpsketch-2048-spearman\endcsname{0.92}
\expandafter\def\csname res:ret-giant-fpsketch-512-recall10\endcsname{0.72}
\expandafter\def\csname res:ret-giant-fpsketch-512-spearman\endcsname{0.79}
\expandafter\def\csname res:ret-giant-minhash-128-recall10\endcsname{0.66}
\expandafter\def\csname res:ret-giant-minhash-128-spearman\endcsname{0.86}
\expandafter\def\csname res:ret-giant-minhash-2048-recall10\endcsname{0.91}
\expandafter\def\csname res:ret-giant-minhash-2048-spearman\endcsname{0.99}
\expandafter\def\csname res:ret-giant-minhash-512-recall10\endcsname{0.82}
\expandafter\def\csname res:ret-giant-minhash-512-spearman\endcsname{0.95}
\expandafter\def\csname res:ret-giant-sortslicetmm-128-recall10\endcsname{0.14}
\expandafter\def\csname res:ret-giant-sortslicetmm-128-spearman\endcsname{0.74}
\expandafter\def\csname res:ret-giant-sortslicetmm-2048-recall10\endcsname{0.44}
\expandafter\def\csname res:ret-giant-sortslicetmm-2048-spearman\endcsname{0.91}
\expandafter\def\csname res:ret-giant-sortslicetmm-512-recall10\endcsname{0.30}
\expandafter\def\csname res:ret-giant-sortslicetmm-512-spearman\endcsname{0.87}
\expandafter\def\csname res:ret-giant-trf-128-recall10\endcsname{0.27}
\expandafter\def\csname res:ret-giant-trf-128-spearman\endcsname{0.36}
\expandafter\def\csname res:ret-giant-trf-2048-recall10\endcsname{0.77}
\expandafter\def\csname res:ret-giant-trf-2048-spearman\endcsname{0.81}
\expandafter\def\csname res:ret-giant-trf-512-recall10\endcsname{0.57}
\expandafter\def\csname res:ret-giant-trf-512-spearman\endcsname{0.59}
\expandafter\def\csname res:ret-n-queries\endcsname{250}
\expandafter\def\csname res:rf-ecfp4-foldcounts-128\endcsname{0.56}
\expandafter\def\csname res:rf-ecfp4-foldcounts-2048\endcsname{0.62}
\expandafter\def\csname res:rf-ecfp4-foldcounts-512\endcsname{0.60}
\expandafter\def\csname res:rf-ecfp4-fpsketch-128\endcsname{0.50}
\expandafter\def\csname res:rf-ecfp4-fpsketch-2048\endcsname{0.61}
\expandafter\def\csname res:rf-ecfp4-fpsketch-512\endcsname{0.57}
\expandafter\def\csname res:rf-ecfp4-sortslicecounts-128\endcsname{0.60}
\expandafter\def\csname res:rf-ecfp4-sortslicecounts-2048\endcsname{0.62}
\expandafter\def\csname res:rf-ecfp4-sortslicecounts-512\endcsname{0.62}
\expandafter\def\csname res:rf-giant-foldcounts-128\endcsname{0.48}
\expandafter\def\csname res:rf-giant-foldcounts-2048\endcsname{0.56}
\expandafter\def\csname res:rf-giant-foldcounts-512\endcsname{0.53}
\expandafter\def\csname res:rf-giant-fpsketch-128\endcsname{0.46}
\expandafter\def\csname res:rf-giant-fpsketch-2048\endcsname{0.52}
\expandafter\def\csname res:rf-giant-fpsketch-512\endcsname{0.49}
\expandafter\def\csname res:rf-giant-sortslicecounts-128\endcsname{0.54}
\expandafter\def\csname res:rf-giant-sortslicecounts-2048\endcsname{0.62}
\expandafter\def\csname res:rf-giant-sortslicecounts-512\endcsname{0.57}
\expandafter\def\csname res:sbex-clipped-bits\endcsname{8}
\expandafter\def\csname res:sbex-clipped-eig\endcsname{\ensuremath{-}0.0121}
\expandafter\def\csname res:sbex-clipped-n\endcsname{6}
\expandafter\def\csname res:sbex-unclipped-bits\endcsname{100}
\expandafter\def\csname res:sbex-unclipped-eig\endcsname{\ensuremath{-}0.204}
\expandafter\def\csname res:sbex-unclipped-n\endcsname{5}
\expandafter\def\csname res:scale-1000-exact-total\endcsname{0.68}
\expandafter\def\csname res:scale-1000-foldtdot-total\endcsname{0.014}
\expandafter\def\csname res:scale-1000-foldtmm-total\endcsname{0.059}
\expandafter\def\csname res:scale-1000-fpsketch-total\endcsname{0.14}
\expandafter\def\csname res:scale-1000-icws-total\endcsname{31}
\expandafter\def\csname res:scale-1000-minhash-total\endcsname{0.61}
\expandafter\def\csname res:scale-1000-sortslicetmm-total\endcsname{0.038}
\expandafter\def\csname res:scale-1000-trf-total\endcsname{0.51}
\expandafter\def\csname res:scale-2000-exact-total\endcsname{2.3}
\expandafter\def\csname res:scale-2000-foldtdot-total\endcsname{0.030}
\expandafter\def\csname res:scale-2000-foldtmm-total\endcsname{0.19}
\expandafter\def\csname res:scale-2000-fpsketch-total\endcsname{0.26}
\expandafter\def\csname res:scale-2000-icws-total\endcsname{63}
\expandafter\def\csname res:scale-2000-minhash-total\endcsname{1.4}
\expandafter\def\csname res:scale-2000-sortslicetmm-total\endcsname{0.10}
\expandafter\def\csname res:scale-2000-trf-total\endcsname{1.0}
\expandafter\def\csname res:scale-3000-exact-total\endcsname{4.7}
\expandafter\def\csname res:scale-3000-foldtdot-total\endcsname{0.045}
\expandafter\def\csname res:scale-3000-foldtmm-total\endcsname{0.36}
\expandafter\def\csname res:scale-3000-fpsketch-total\endcsname{0.39}
\expandafter\def\csname res:scale-3000-icws-total\endcsname{92}
\expandafter\def\csname res:scale-3000-minhash-total\endcsname{2.4}
\expandafter\def\csname res:scale-3000-sortslicetmm-total\endcsname{0.21}
\expandafter\def\csname res:scale-3000-trf-total\endcsname{1.5}
\expandafter\def\csname res:scale-4000-exact-total\endcsname{7.8}
\expandafter\def\csname res:scale-4000-foldtdot-total\endcsname{0.063}
\expandafter\def\csname res:scale-4000-foldtmm-total\endcsname{0.58}
\expandafter\def\csname res:scale-4000-fpsketch-total\endcsname{0.52}
\expandafter\def\csname res:scale-4000-icws-total\endcsname{121}
\expandafter\def\csname res:scale-4000-minhash-total\endcsname{3.6}
\expandafter\def\csname res:scale-4000-sortslicetmm-total\endcsname{0.31}
\expandafter\def\csname res:scale-4000-trf-total\endcsname{2.0}
\expandafter\def\csname res:scale-500-exact-over-fpsketch\endcsname{3.3}
\expandafter\def\csname res:scale-500-exact-total\endcsname{0.21}
\expandafter\def\csname res:scale-500-foldtdot-total\endcsname{0.0067}
\expandafter\def\csname res:scale-500-foldtmm-total\endcsname{0.015}
\expandafter\def\csname res:scale-500-fpsketch-total\endcsname{0.066}
\expandafter\def\csname res:scale-500-icws-total\endcsname{20}
\expandafter\def\csname res:scale-500-minhash-total\endcsname{0.28}
\expandafter\def\csname res:scale-500-sortslicetmm-total\endcsname{0.018}
\expandafter\def\csname res:scale-500-trf-total\endcsname{0.26}
\expandafter\def\csname res:scale-5000-exact-over-fpsketch\endcsname{18}
\expandafter\def\csname res:scale-5000-exact-total\endcsname{11}
\expandafter\def\csname res:scale-5000-foldtdot-total\endcsname{0.082}
\expandafter\def\csname res:scale-5000-foldtmm-total\endcsname{0.87}
\expandafter\def\csname res:scale-5000-fpsketch-total\endcsname{0.65}
\expandafter\def\csname res:scale-5000-icws-total\endcsname{150}
\expandafter\def\csname res:scale-5000-minhash-total\endcsname{5.0}
\expandafter\def\csname res:scale-5000-sortslicetmm-total\endcsname{0.43}
\expandafter\def\csname res:scale-5000-trf-total\endcsname{2.5}
\expandafter\def\csname res:scale-n-max\endcsname{5\,000}
\expandafter\def\csname res:scale-n-min\endcsname{500}
\expandafter\def\csname res:seeds-acc\endcsname{10}
\expandafter\def\csname res:seeds-downstream\endcsname{3}
\expandafter\def\csname res:seeds-offset\endcsname{100}
\expandafter\def\csname res:seeds-offset-minhash\endcsname{30}
\expandafter\def\csname res:seeds-retrieval\endcsname{3}
\expandafter\def\csname res:seeds-theory\endcsname{200}
\expandafter\def\csname res:theory-pairs\endcsname{15\,528}
\expandafter\def\csname res:thy-ecfp4-all-foldtmm-1024-sdratio\endcsname{0.989}
\expandafter\def\csname res:thy-ecfp4-all-foldtmm-128-sdratio\endcsname{0.870}
\expandafter\def\csname res:thy-ecfp4-all-fpsketch-1024-sdratio\endcsname{0.993}
\expandafter\def\csname res:thy-ecfp4-all-fpsketch-128-sdratio\endcsname{1.00}
\expandafter\def\csname res:thy-ecfp4-common-foldtmm-1024-sdratio\endcsname{0.998}
\expandafter\def\csname res:thy-ecfp4-common-foldtmm-128-sdratio\endcsname{0.913}
\expandafter\def\csname res:thy-ecfp4-common-fpsketch-1024-sdratio\endcsname{0.995}
\expandafter\def\csname res:thy-ecfp4-common-fpsketch-128-sdratio\endcsname{0.998}
\expandafter\def\csname res:thy-giant-all-foldtmm-1024-sdratio\endcsname{0.752}
\expandafter\def\csname res:thy-giant-all-foldtmm-128-sdratio\endcsname{0.384}
\expandafter\def\csname res:thy-giant-all-fpsketch-1024-sdratio\endcsname{0.998}
\expandafter\def\csname res:thy-giant-all-fpsketch-128-sdratio\endcsname{0.998}
\expandafter\def\csname res:thy-giant-common-foldtmm-1024-sdratio\endcsname{0.779}
\expandafter\def\csname res:thy-giant-common-foldtmm-128-sdratio\endcsname{0.413}
\expandafter\def\csname res:thy-giant-common-fpsketch-1024-sdratio\endcsname{0.998}
\expandafter\def\csname res:thy-giant-common-fpsketch-128-sdratio\endcsname{1.00}
\expandafter\def\csname res:thy-syn-frac-within-2se\endcsname{96\%}
\expandafter\def\csname res:thy-syn-reps\endcsname{50\,000}
\expandafter\def\csname res:thy-syn-sdratio-max\endcsname{1.05}
\expandafter\def\csname res:thy-syn-sdratio-min\endcsname{0.942}
\expandafter\def\csname res:time-device\endcsname{the MPS GPU backend}
\expandafter\def\csname res:time-device-short\endcsname{MPS}
\expandafter\def\csname res:time-ecfp4-binary-exact\endcsname{0.52}
\expandafter\def\csname res:time-ecfp4-binary-foldtmm-1024-enc\endcsname{0.0086}
\expandafter\def\csname res:time-ecfp4-binary-foldtmm-1024-sim\endcsname{0.030}
\expandafter\def\csname res:time-ecfp4-binary-foldtmm-1024-simcpu\endcsname{0.055}
\expandafter\def\csname res:time-ecfp4-binary-foldtmm-1024-total\endcsname{0.038}
\expandafter\def\csname res:time-ecfp4-binary-foldtmm-128-enc\endcsname{0.0035}
\expandafter\def\csname res:time-ecfp4-binary-foldtmm-128-sim\endcsname{0.015}
\expandafter\def\csname res:time-ecfp4-binary-foldtmm-128-simcpu\endcsname{0.045}
\expandafter\def\csname res:time-ecfp4-binary-foldtmm-128-total\endcsname{0.018}
\expandafter\def\csname res:time-ecfp4-binary-foldtmm-2048-enc\endcsname{0.014}
\expandafter\def\csname res:time-ecfp4-binary-foldtmm-2048-sim\endcsname{0.048}
\expandafter\def\csname res:time-ecfp4-binary-foldtmm-2048-simcpu\endcsname{0.074}
\expandafter\def\csname res:time-ecfp4-binary-foldtmm-2048-total\endcsname{0.062}
\expandafter\def\csname res:time-ecfp4-binary-foldtmm-256-enc\endcsname{0.0042}
\expandafter\def\csname res:time-ecfp4-binary-foldtmm-256-sim\endcsname{0.017}
\expandafter\def\csname res:time-ecfp4-binary-foldtmm-256-simcpu\endcsname{0.047}
\expandafter\def\csname res:time-ecfp4-binary-foldtmm-256-total\endcsname{0.021}
\expandafter\def\csname res:time-ecfp4-binary-foldtmm-4096-enc\endcsname{0.018}
\expandafter\def\csname res:time-ecfp4-binary-foldtmm-4096-sim\endcsname{0.11}
\expandafter\def\csname res:time-ecfp4-binary-foldtmm-4096-simcpu\endcsname{0.11}
\expandafter\def\csname res:time-ecfp4-binary-foldtmm-4096-total\endcsname{0.13}
\expandafter\def\csname res:time-ecfp4-binary-foldtmm-512-enc\endcsname{0.0055}
\expandafter\def\csname res:time-ecfp4-binary-foldtmm-512-sim\endcsname{0.021}
\expandafter\def\csname res:time-ecfp4-binary-foldtmm-512-simcpu\endcsname{0.051}
\expandafter\def\csname res:time-ecfp4-binary-foldtmm-512-total\endcsname{0.027}
\expandafter\def\csname res:time-ecfp4-binary-foldtmm-8192-enc\endcsname{0.028}
\expandafter\def\csname res:time-ecfp4-binary-foldtmm-8192-sim\endcsname{0.24}
\expandafter\def\csname res:time-ecfp4-binary-foldtmm-8192-simcpu\endcsname{0.22}
\expandafter\def\csname res:time-ecfp4-binary-foldtmm-8192-total\endcsname{0.27}
\expandafter\def\csname res:time-ecfp4-binary-fpsketch-1024-enc\endcsname{0.019}
\expandafter\def\csname res:time-ecfp4-binary-fpsketch-1024-sim\endcsname{0.025}
\expandafter\def\csname res:time-ecfp4-binary-fpsketch-1024-simcpu\endcsname{0.051}
\expandafter\def\csname res:time-ecfp4-binary-fpsketch-1024-total\endcsname{0.043}
\expandafter\def\csname res:time-ecfp4-binary-fpsketch-128-enc\endcsname{0.013}
\expandafter\def\csname res:time-ecfp4-binary-fpsketch-128-sim\endcsname{0.012}
\expandafter\def\csname res:time-ecfp4-binary-fpsketch-128-simcpu\endcsname{0.040}
\expandafter\def\csname res:time-ecfp4-binary-fpsketch-128-total\endcsname{0.025}
\expandafter\def\csname res:time-ecfp4-binary-fpsketch-2048-enc\endcsname{0.032}
\expandafter\def\csname res:time-ecfp4-binary-fpsketch-2048-sim\endcsname{0.041}
\expandafter\def\csname res:time-ecfp4-binary-fpsketch-2048-simcpu\endcsname{0.067}
\expandafter\def\csname res:time-ecfp4-binary-fpsketch-2048-total\endcsname{0.072}
\expandafter\def\csname res:time-ecfp4-binary-fpsketch-256-enc\endcsname{0.014}
\expandafter\def\csname res:time-ecfp4-binary-fpsketch-256-sim\endcsname{0.013}
\expandafter\def\csname res:time-ecfp4-binary-fpsketch-256-simcpu\endcsname{0.042}
\expandafter\def\csname res:time-ecfp4-binary-fpsketch-256-total\endcsname{0.027}
\expandafter\def\csname res:time-ecfp4-binary-fpsketch-4096-enc\endcsname{0.043}
\expandafter\def\csname res:time-ecfp4-binary-fpsketch-4096-sim\endcsname{0.096}
\expandafter\def\csname res:time-ecfp4-binary-fpsketch-4096-simcpu\endcsname{0.096}
\expandafter\def\csname res:time-ecfp4-binary-fpsketch-4096-total\endcsname{0.14}
\expandafter\def\csname res:time-ecfp4-binary-fpsketch-512-enc\endcsname{0.021}
\expandafter\def\csname res:time-ecfp4-binary-fpsketch-512-sim\endcsname{0.017}
\expandafter\def\csname res:time-ecfp4-binary-fpsketch-512-simcpu\endcsname{0.047}
\expandafter\def\csname res:time-ecfp4-binary-fpsketch-512-total\endcsname{0.038}
\expandafter\def\csname res:time-ecfp4-binary-fpsketch-8192-enc\endcsname{0.057}
\expandafter\def\csname res:time-ecfp4-binary-fpsketch-8192-sim\endcsname{0.30}
\expandafter\def\csname res:time-ecfp4-binary-fpsketch-8192-simcpu\endcsname{0.16}
\expandafter\def\csname res:time-ecfp4-binary-fpsketch-8192-total\endcsname{0.36}
\expandafter\def\csname res:time-ecfp4-binary-fpsketchm1-1024-enc\endcsname{0.0085}
\expandafter\def\csname res:time-ecfp4-binary-fpsketchm1-1024-sim\endcsname{0.025}
\expandafter\def\csname res:time-ecfp4-binary-fpsketchm1-1024-simcpu\endcsname{0.051}
\expandafter\def\csname res:time-ecfp4-binary-fpsketchm1-1024-total\endcsname{0.033}
\expandafter\def\csname res:time-ecfp4-binary-fpsketchm1-128-enc\endcsname{0.0053}
\expandafter\def\csname res:time-ecfp4-binary-fpsketchm1-128-sim\endcsname{0.011}
\expandafter\def\csname res:time-ecfp4-binary-fpsketchm1-128-simcpu\endcsname{0.041}
\expandafter\def\csname res:time-ecfp4-binary-fpsketchm1-128-total\endcsname{0.017}
\expandafter\def\csname res:time-ecfp4-binary-fpsketchm1-2048-enc\endcsname{0.011}
\expandafter\def\csname res:time-ecfp4-binary-fpsketchm1-2048-sim\endcsname{0.041}
\expandafter\def\csname res:time-ecfp4-binary-fpsketchm1-2048-simcpu\endcsname{0.067}
\expandafter\def\csname res:time-ecfp4-binary-fpsketchm1-2048-total\endcsname{0.052}
\expandafter\def\csname res:time-ecfp4-binary-fpsketchm1-256-enc\endcsname{0.0059}
\expandafter\def\csname res:time-ecfp4-binary-fpsketchm1-256-sim\endcsname{0.013}
\expandafter\def\csname res:time-ecfp4-binary-fpsketchm1-256-simcpu\endcsname{0.043}
\expandafter\def\csname res:time-ecfp4-binary-fpsketchm1-256-total\endcsname{0.019}
\expandafter\def\csname res:time-ecfp4-binary-fpsketchm1-4096-enc\endcsname{0.016}
\expandafter\def\csname res:time-ecfp4-binary-fpsketchm1-4096-sim\endcsname{0.095}
\expandafter\def\csname res:time-ecfp4-binary-fpsketchm1-4096-simcpu\endcsname{0.097}
\expandafter\def\csname res:time-ecfp4-binary-fpsketchm1-4096-total\endcsname{0.11}
\expandafter\def\csname res:time-ecfp4-binary-fpsketchm1-512-enc\endcsname{0.0066}
\expandafter\def\csname res:time-ecfp4-binary-fpsketchm1-512-sim\endcsname{0.017}
\expandafter\def\csname res:time-ecfp4-binary-fpsketchm1-512-simcpu\endcsname{0.047}
\expandafter\def\csname res:time-ecfp4-binary-fpsketchm1-512-total\endcsname{0.024}
\expandafter\def\csname res:time-ecfp4-binary-fpsketchm1-8192-enc\endcsname{0.027}
\expandafter\def\csname res:time-ecfp4-binary-fpsketchm1-8192-sim\endcsname{0.30}
\expandafter\def\csname res:time-ecfp4-binary-fpsketchm1-8192-simcpu\endcsname{0.16}
\expandafter\def\csname res:time-ecfp4-binary-fpsketchm1-8192-total\endcsname{0.33}
\expandafter\def\csname res:time-ecfp4-binary-fpsketchm16-1024-enc\endcsname{0.047}
\expandafter\def\csname res:time-ecfp4-binary-fpsketchm16-1024-sim\endcsname{0.025}
\expandafter\def\csname res:time-ecfp4-binary-fpsketchm16-1024-simcpu\endcsname{0.051}
\expandafter\def\csname res:time-ecfp4-binary-fpsketchm16-1024-total\endcsname{0.072}
\expandafter\def\csname res:time-ecfp4-binary-fpsketchm16-128-enc\endcsname{0.042}
\expandafter\def\csname res:time-ecfp4-binary-fpsketchm16-128-sim\endcsname{0.012}
\expandafter\def\csname res:time-ecfp4-binary-fpsketchm16-128-simcpu\endcsname{0.041}
\expandafter\def\csname res:time-ecfp4-binary-fpsketchm16-128-total\endcsname{0.054}
\expandafter\def\csname res:time-ecfp4-binary-fpsketchm16-2048-enc\endcsname{0.054}
\expandafter\def\csname res:time-ecfp4-binary-fpsketchm16-2048-sim\endcsname{0.041}
\expandafter\def\csname res:time-ecfp4-binary-fpsketchm16-2048-simcpu\endcsname{0.067}
\expandafter\def\csname res:time-ecfp4-binary-fpsketchm16-2048-total\endcsname{0.094}
\expandafter\def\csname res:time-ecfp4-binary-fpsketchm16-256-enc\endcsname{0.042}
\expandafter\def\csname res:time-ecfp4-binary-fpsketchm16-256-sim\endcsname{0.013}
\expandafter\def\csname res:time-ecfp4-binary-fpsketchm16-256-simcpu\endcsname{0.043}
\expandafter\def\csname res:time-ecfp4-binary-fpsketchm16-256-total\endcsname{0.055}
\expandafter\def\csname res:time-ecfp4-binary-fpsketchm16-4096-enc\endcsname{0.066}
\expandafter\def\csname res:time-ecfp4-binary-fpsketchm16-4096-sim\endcsname{0.096}
\expandafter\def\csname res:time-ecfp4-binary-fpsketchm16-4096-simcpu\endcsname{0.096}
\expandafter\def\csname res:time-ecfp4-binary-fpsketchm16-4096-total\endcsname{0.16}
\expandafter\def\csname res:time-ecfp4-binary-fpsketchm16-512-enc\endcsname{0.043}
\expandafter\def\csname res:time-ecfp4-binary-fpsketchm16-512-sim\endcsname{0.017}
\expandafter\def\csname res:time-ecfp4-binary-fpsketchm16-512-simcpu\endcsname{0.047}
\expandafter\def\csname res:time-ecfp4-binary-fpsketchm16-512-total\endcsname{0.060}
\expandafter\def\csname res:time-ecfp4-binary-fpsketchm16-8192-enc\endcsname{0.089}
\expandafter\def\csname res:time-ecfp4-binary-fpsketchm16-8192-sim\endcsname{0.30}
\expandafter\def\csname res:time-ecfp4-binary-fpsketchm16-8192-simcpu\endcsname{0.16}
\expandafter\def\csname res:time-ecfp4-binary-fpsketchm16-8192-total\endcsname{0.39}
\expandafter\def\csname res:time-ecfp4-binary-fpsketchm2-1024-enc\endcsname{0.013}
\expandafter\def\csname res:time-ecfp4-binary-fpsketchm2-1024-sim\endcsname{0.025}
\expandafter\def\csname res:time-ecfp4-binary-fpsketchm2-1024-simcpu\endcsname{0.050}
\expandafter\def\csname res:time-ecfp4-binary-fpsketchm2-1024-total\endcsname{0.037}
\expandafter\def\csname res:time-ecfp4-binary-fpsketchm2-128-enc\endcsname{0.0077}
\expandafter\def\csname res:time-ecfp4-binary-fpsketchm2-128-sim\endcsname{0.012}
\expandafter\def\csname res:time-ecfp4-binary-fpsketchm2-128-simcpu\endcsname{0.041}
\expandafter\def\csname res:time-ecfp4-binary-fpsketchm2-128-total\endcsname{0.019}
\expandafter\def\csname res:time-ecfp4-binary-fpsketchm2-2048-enc\endcsname{0.018}
\expandafter\def\csname res:time-ecfp4-binary-fpsketchm2-2048-sim\endcsname{0.041}
\expandafter\def\csname res:time-ecfp4-binary-fpsketchm2-2048-simcpu\endcsname{0.067}
\expandafter\def\csname res:time-ecfp4-binary-fpsketchm2-2048-total\endcsname{0.058}
\expandafter\def\csname res:time-ecfp4-binary-fpsketchm2-256-enc\endcsname{0.0085}
\expandafter\def\csname res:time-ecfp4-binary-fpsketchm2-256-sim\endcsname{0.013}
\expandafter\def\csname res:time-ecfp4-binary-fpsketchm2-256-simcpu\endcsname{0.043}
\expandafter\def\csname res:time-ecfp4-binary-fpsketchm2-256-total\endcsname{0.022}
\expandafter\def\csname res:time-ecfp4-binary-fpsketchm2-4096-enc\endcsname{0.020}
\expandafter\def\csname res:time-ecfp4-binary-fpsketchm2-4096-sim\endcsname{0.096}
\expandafter\def\csname res:time-ecfp4-binary-fpsketchm2-4096-simcpu\endcsname{0.096}
\expandafter\def\csname res:time-ecfp4-binary-fpsketchm2-4096-total\endcsname{0.12}
\expandafter\def\csname res:time-ecfp4-binary-fpsketchm2-512-enc\endcsname{0.0100}
\expandafter\def\csname res:time-ecfp4-binary-fpsketchm2-512-sim\endcsname{0.017}
\expandafter\def\csname res:time-ecfp4-binary-fpsketchm2-512-simcpu\endcsname{0.047}
\expandafter\def\csname res:time-ecfp4-binary-fpsketchm2-512-total\endcsname{0.027}
\expandafter\def\csname res:time-ecfp4-binary-fpsketchm2-8192-enc\endcsname{0.030}
\expandafter\def\csname res:time-ecfp4-binary-fpsketchm2-8192-sim\endcsname{0.30}
\expandafter\def\csname res:time-ecfp4-binary-fpsketchm2-8192-simcpu\endcsname{0.16}
\expandafter\def\csname res:time-ecfp4-binary-fpsketchm2-8192-total\endcsname{0.33}
\expandafter\def\csname res:time-ecfp4-binary-fpsketchm8-1024-enc\endcsname{0.028}
\expandafter\def\csname res:time-ecfp4-binary-fpsketchm8-1024-sim\endcsname{0.025}
\expandafter\def\csname res:time-ecfp4-binary-fpsketchm8-1024-simcpu\endcsname{0.051}
\expandafter\def\csname res:time-ecfp4-binary-fpsketchm8-1024-total\endcsname{0.053}
\expandafter\def\csname res:time-ecfp4-binary-fpsketchm8-128-enc\endcsname{0.022}
\expandafter\def\csname res:time-ecfp4-binary-fpsketchm8-128-sim\endcsname{0.012}
\expandafter\def\csname res:time-ecfp4-binary-fpsketchm8-128-simcpu\endcsname{0.041}
\expandafter\def\csname res:time-ecfp4-binary-fpsketchm8-128-total\endcsname{0.034}
\expandafter\def\csname res:time-ecfp4-binary-fpsketchm8-2048-enc\endcsname{0.034}
\expandafter\def\csname res:time-ecfp4-binary-fpsketchm8-2048-sim\endcsname{0.041}
\expandafter\def\csname res:time-ecfp4-binary-fpsketchm8-2048-simcpu\endcsname{0.067}
\expandafter\def\csname res:time-ecfp4-binary-fpsketchm8-2048-total\endcsname{0.075}
\expandafter\def\csname res:time-ecfp4-binary-fpsketchm8-256-enc\endcsname{0.023}
\expandafter\def\csname res:time-ecfp4-binary-fpsketchm8-256-sim\endcsname{0.013}
\expandafter\def\csname res:time-ecfp4-binary-fpsketchm8-256-simcpu\endcsname{0.043}
\expandafter\def\csname res:time-ecfp4-binary-fpsketchm8-256-total\endcsname{0.036}
\expandafter\def\csname res:time-ecfp4-binary-fpsketchm8-4096-enc\endcsname{0.045}
\expandafter\def\csname res:time-ecfp4-binary-fpsketchm8-4096-sim\endcsname{0.096}
\expandafter\def\csname res:time-ecfp4-binary-fpsketchm8-4096-simcpu\endcsname{0.096}
\expandafter\def\csname res:time-ecfp4-binary-fpsketchm8-4096-total\endcsname{0.14}
\expandafter\def\csname res:time-ecfp4-binary-fpsketchm8-512-enc\endcsname{0.025}
\expandafter\def\csname res:time-ecfp4-binary-fpsketchm8-512-sim\endcsname{0.017}
\expandafter\def\csname res:time-ecfp4-binary-fpsketchm8-512-simcpu\endcsname{0.047}
\expandafter\def\csname res:time-ecfp4-binary-fpsketchm8-512-total\endcsname{0.042}
\expandafter\def\csname res:time-ecfp4-binary-fpsketchm8-8192-enc\endcsname{0.063}
\expandafter\def\csname res:time-ecfp4-binary-fpsketchm8-8192-sim\endcsname{0.30}
\expandafter\def\csname res:time-ecfp4-binary-fpsketchm8-8192-simcpu\endcsname{0.16}
\expandafter\def\csname res:time-ecfp4-binary-fpsketchm8-8192-total\endcsname{0.37}
\expandafter\def\csname res:time-ecfp4-binary-minhash-1024-enc\endcsname{0.049}
\expandafter\def\csname res:time-ecfp4-binary-minhash-1024-sim\endcsname{2.5}
\expandafter\def\csname res:time-ecfp4-binary-minhash-1024-simcpu\endcsname{4.4}
\expandafter\def\csname res:time-ecfp4-binary-minhash-1024-total\endcsname{2.5}
\expandafter\def\csname res:time-ecfp4-binary-minhash-128-enc\endcsname{0.0086}
\expandafter\def\csname res:time-ecfp4-binary-minhash-128-sim\endcsname{0.30}
\expandafter\def\csname res:time-ecfp4-binary-minhash-128-simcpu\endcsname{0.58}
\expandafter\def\csname res:time-ecfp4-binary-minhash-128-total\endcsname{0.31}
\expandafter\def\csname res:time-ecfp4-binary-minhash-2048-enc\endcsname{0.097}
\expandafter\def\csname res:time-ecfp4-binary-minhash-2048-sim\endcsname{5.0}
\expandafter\def\csname res:time-ecfp4-binary-minhash-2048-simcpu\endcsname{8.5}
\expandafter\def\csname res:time-ecfp4-binary-minhash-2048-total\endcsname{5.1}
\expandafter\def\csname res:time-ecfp4-binary-minhash-256-enc\endcsname{0.014}
\expandafter\def\csname res:time-ecfp4-binary-minhash-256-sim\endcsname{0.60}
\expandafter\def\csname res:time-ecfp4-binary-minhash-256-simcpu\endcsname{1.1}
\expandafter\def\csname res:time-ecfp4-binary-minhash-256-total\endcsname{0.62}
\expandafter\def\csname res:time-ecfp4-binary-minhash-4096-enc\endcsname{0.19}
\expandafter\def\csname res:time-ecfp4-binary-minhash-4096-sim\endcsname{10}
\expandafter\def\csname res:time-ecfp4-binary-minhash-4096-simcpu\endcsname{17}
\expandafter\def\csname res:time-ecfp4-binary-minhash-4096-total\endcsname{10}
\expandafter\def\csname res:time-ecfp4-binary-minhash-512-enc\endcsname{0.026}
\expandafter\def\csname res:time-ecfp4-binary-minhash-512-sim\endcsname{1.2}
\expandafter\def\csname res:time-ecfp4-binary-minhash-512-simcpu\endcsname{2.2}
\expandafter\def\csname res:time-ecfp4-binary-minhash-512-total\endcsname{1.3}
\expandafter\def\csname res:time-ecfp4-binary-minhash-8192-enc\endcsname{0.38}
\expandafter\def\csname res:time-ecfp4-binary-minhash-8192-sim\endcsname{20}
\expandafter\def\csname res:time-ecfp4-binary-minhash-8192-simcpu\endcsname{33}
\expandafter\def\csname res:time-ecfp4-binary-minhash-8192-total\endcsname{20}
\expandafter\def\csname res:time-ecfp4-binary-sb-1024-enc\endcsname{0.0086}
\expandafter\def\csname res:time-ecfp4-binary-sb-1024-sim\endcsname{0.048}
\expandafter\def\csname res:time-ecfp4-binary-sb-1024-simcpu\endcsname{0.071}
\expandafter\def\csname res:time-ecfp4-binary-sb-1024-total\endcsname{0.056}
\expandafter\def\csname res:time-ecfp4-binary-sb-128-enc\endcsname{0.0024}
\expandafter\def\csname res:time-ecfp4-binary-sb-128-sim\endcsname{0.036}
\expandafter\def\csname res:time-ecfp4-binary-sb-128-simcpu\endcsname{0.062}
\expandafter\def\csname res:time-ecfp4-binary-sb-128-total\endcsname{0.038}
\expandafter\def\csname res:time-ecfp4-binary-sb-2048-enc\endcsname{0.014}
\expandafter\def\csname res:time-ecfp4-binary-sb-2048-sim\endcsname{0.063}
\expandafter\def\csname res:time-ecfp4-binary-sb-2048-simcpu\endcsname{0.086}
\expandafter\def\csname res:time-ecfp4-binary-sb-2048-total\endcsname{0.076}
\expandafter\def\csname res:time-ecfp4-binary-sb-256-enc\endcsname{0.0029}
\expandafter\def\csname res:time-ecfp4-binary-sb-256-sim\endcsname{0.037}
\expandafter\def\csname res:time-ecfp4-binary-sb-256-simcpu\endcsname{0.064}
\expandafter\def\csname res:time-ecfp4-binary-sb-256-total\endcsname{0.040}
\expandafter\def\csname res:time-ecfp4-binary-sb-4096-enc\endcsname{0.023}
\expandafter\def\csname res:time-ecfp4-binary-sb-4096-sim\endcsname{0.12}
\expandafter\def\csname res:time-ecfp4-binary-sb-4096-simcpu\endcsname{0.11}
\expandafter\def\csname res:time-ecfp4-binary-sb-4096-total\endcsname{0.14}
\expandafter\def\csname res:time-ecfp4-binary-sb-512-enc\endcsname{0.0055}
\expandafter\def\csname res:time-ecfp4-binary-sb-512-sim\endcsname{0.041}
\expandafter\def\csname res:time-ecfp4-binary-sb-512-simcpu\endcsname{0.068}
\expandafter\def\csname res:time-ecfp4-binary-sb-512-total\endcsname{0.046}
\expandafter\def\csname res:time-ecfp4-binary-sb-8192-enc\endcsname{0.042}
\expandafter\def\csname res:time-ecfp4-binary-sb-8192-sim\endcsname{0.32}
\expandafter\def\csname res:time-ecfp4-binary-sb-8192-simcpu\endcsname{0.17}
\expandafter\def\csname res:time-ecfp4-binary-sb-8192-total\endcsname{0.36}
\expandafter\def\csname res:time-ecfp4-binary-sbnoclip-1024-enc\endcsname{0.0086}
\expandafter\def\csname res:time-ecfp4-binary-sbnoclip-1024-sim\endcsname{0.046}
\expandafter\def\csname res:time-ecfp4-binary-sbnoclip-1024-simcpu\endcsname{0.069}
\expandafter\def\csname res:time-ecfp4-binary-sbnoclip-1024-total\endcsname{0.055}
\expandafter\def\csname res:time-ecfp4-binary-sbnoclip-128-enc\endcsname{0.0035}
\expandafter\def\csname res:time-ecfp4-binary-sbnoclip-128-sim\endcsname{0.034}
\expandafter\def\csname res:time-ecfp4-binary-sbnoclip-128-simcpu\endcsname{0.060}
\expandafter\def\csname res:time-ecfp4-binary-sbnoclip-128-total\endcsname{0.038}
\expandafter\def\csname res:time-ecfp4-binary-sbnoclip-2048-enc\endcsname{0.014}
\expandafter\def\csname res:time-ecfp4-binary-sbnoclip-2048-sim\endcsname{0.061}
\expandafter\def\csname res:time-ecfp4-binary-sbnoclip-2048-simcpu\endcsname{0.084}
\expandafter\def\csname res:time-ecfp4-binary-sbnoclip-2048-total\endcsname{0.075}
\expandafter\def\csname res:time-ecfp4-binary-sbnoclip-256-enc\endcsname{0.0042}
\expandafter\def\csname res:time-ecfp4-binary-sbnoclip-256-sim\endcsname{0.036}
\expandafter\def\csname res:time-ecfp4-binary-sbnoclip-256-simcpu\endcsname{0.063}
\expandafter\def\csname res:time-ecfp4-binary-sbnoclip-256-total\endcsname{0.040}
\expandafter\def\csname res:time-ecfp4-binary-sbnoclip-4096-enc\endcsname{0.023}
\expandafter\def\csname res:time-ecfp4-binary-sbnoclip-4096-sim\endcsname{0.12}
\expandafter\def\csname res:time-ecfp4-binary-sbnoclip-4096-simcpu\endcsname{0.11}
\expandafter\def\csname res:time-ecfp4-binary-sbnoclip-4096-total\endcsname{0.14}
\expandafter\def\csname res:time-ecfp4-binary-sbnoclip-512-enc\endcsname{0.0055}
\expandafter\def\csname res:time-ecfp4-binary-sbnoclip-512-sim\endcsname{0.040}
\expandafter\def\csname res:time-ecfp4-binary-sbnoclip-512-simcpu\endcsname{0.066}
\expandafter\def\csname res:time-ecfp4-binary-sbnoclip-512-total\endcsname{0.045}
\expandafter\def\csname res:time-ecfp4-binary-sbnoclip-8192-enc\endcsname{0.027}
\expandafter\def\csname res:time-ecfp4-binary-sbnoclip-8192-sim\endcsname{0.32}
\expandafter\def\csname res:time-ecfp4-binary-sbnoclip-8192-simcpu\endcsname{0.17}
\expandafter\def\csname res:time-ecfp4-binary-sbnoclip-8192-total\endcsname{0.34}
\expandafter\def\csname res:time-ecfp4-binary-sortslicetmm-1024-enc\endcsname{0.0063}
\expandafter\def\csname res:time-ecfp4-binary-sortslicetmm-1024-sim\endcsname{0.030}
\expandafter\def\csname res:time-ecfp4-binary-sortslicetmm-1024-simcpu\endcsname{0.056}
\expandafter\def\csname res:time-ecfp4-binary-sortslicetmm-1024-total\endcsname{0.036}
\expandafter\def\csname res:time-ecfp4-binary-sortslicetmm-128-enc\endcsname{0.0064}
\expandafter\def\csname res:time-ecfp4-binary-sortslicetmm-128-sim\endcsname{0.015}
\expandafter\def\csname res:time-ecfp4-binary-sortslicetmm-128-simcpu\endcsname{0.044}
\expandafter\def\csname res:time-ecfp4-binary-sortslicetmm-128-total\endcsname{0.022}
\expandafter\def\csname res:time-ecfp4-binary-sortslicetmm-2048-enc\endcsname{0.0066}
\expandafter\def\csname res:time-ecfp4-binary-sortslicetmm-2048-sim\endcsname{0.048}
\expandafter\def\csname res:time-ecfp4-binary-sortslicetmm-2048-simcpu\endcsname{0.074}
\expandafter\def\csname res:time-ecfp4-binary-sortslicetmm-2048-total\endcsname{0.055}
\expandafter\def\csname res:time-ecfp4-binary-sortslicetmm-256-enc\endcsname{0.0065}
\expandafter\def\csname res:time-ecfp4-binary-sortslicetmm-256-sim\endcsname{0.017}
\expandafter\def\csname res:time-ecfp4-binary-sortslicetmm-256-simcpu\endcsname{0.047}
\expandafter\def\csname res:time-ecfp4-binary-sortslicetmm-256-total\endcsname{0.024}
\expandafter\def\csname res:time-ecfp4-binary-sortslicetmm-4096-enc\endcsname{0.0066}
\expandafter\def\csname res:time-ecfp4-binary-sortslicetmm-4096-sim\endcsname{0.11}
\expandafter\def\csname res:time-ecfp4-binary-sortslicetmm-4096-simcpu\endcsname{0.11}
\expandafter\def\csname res:time-ecfp4-binary-sortslicetmm-4096-total\endcsname{0.12}
\expandafter\def\csname res:time-ecfp4-binary-sortslicetmm-512-enc\endcsname{0.0065}
\expandafter\def\csname res:time-ecfp4-binary-sortslicetmm-512-sim\endcsname{0.021}
\expandafter\def\csname res:time-ecfp4-binary-sortslicetmm-512-simcpu\endcsname{0.051}
\expandafter\def\csname res:time-ecfp4-binary-sortslicetmm-512-total\endcsname{0.028}
\expandafter\def\csname res:time-ecfp4-binary-sortslicetmm-8192-enc\endcsname{0.0072}
\expandafter\def\csname res:time-ecfp4-binary-sortslicetmm-8192-sim\endcsname{0.23}
\expandafter\def\csname res:time-ecfp4-binary-sortslicetmm-8192-simcpu\endcsname{0.20}
\expandafter\def\csname res:time-ecfp4-binary-sortslicetmm-8192-total\endcsname{0.24}
\expandafter\def\csname res:time-ecfp4-binary-trf-1024-enc\endcsname{0.071}
\expandafter\def\csname res:time-ecfp4-binary-trf-1024-sim\endcsname{0.014}
\expandafter\def\csname res:time-ecfp4-binary-trf-1024-simcpu\endcsname{0.043}
\expandafter\def\csname res:time-ecfp4-binary-trf-1024-total\endcsname{0.085}
\expandafter\def\csname res:time-ecfp4-binary-trf-128-enc\endcsname{0.011}
\expandafter\def\csname res:time-ecfp4-binary-trf-128-sim\endcsname{0.0033}
\expandafter\def\csname res:time-ecfp4-binary-trf-128-simcpu\endcsname{0.033}
\expandafter\def\csname res:time-ecfp4-binary-trf-128-total\endcsname{0.014}
\expandafter\def\csname res:time-ecfp4-binary-trf-2048-enc\endcsname{0.14}
\expandafter\def\csname res:time-ecfp4-binary-trf-2048-sim\endcsname{0.029}
\expandafter\def\csname res:time-ecfp4-binary-trf-2048-simcpu\endcsname{0.057}
\expandafter\def\csname res:time-ecfp4-binary-trf-2048-total\endcsname{0.17}
\expandafter\def\csname res:time-ecfp4-binary-trf-256-enc\endcsname{0.020}
\expandafter\def\csname res:time-ecfp4-binary-trf-256-sim\endcsname{0.0041}
\expandafter\def\csname res:time-ecfp4-binary-trf-256-simcpu\endcsname{0.035}
\expandafter\def\csname res:time-ecfp4-binary-trf-256-total\endcsname{0.024}
\expandafter\def\csname res:time-ecfp4-binary-trf-4096-enc\endcsname{0.27}
\expandafter\def\csname res:time-ecfp4-binary-trf-4096-sim\endcsname{0.082}
\expandafter\def\csname res:time-ecfp4-binary-trf-4096-simcpu\endcsname{0.084}
\expandafter\def\csname res:time-ecfp4-binary-trf-4096-total\endcsname{0.35}
\expandafter\def\csname res:time-ecfp4-binary-trf-512-enc\endcsname{0.037}
\expandafter\def\csname res:time-ecfp4-binary-trf-512-sim\endcsname{0.0075}
\expandafter\def\csname res:time-ecfp4-binary-trf-512-simcpu\endcsname{0.039}
\expandafter\def\csname res:time-ecfp4-binary-trf-512-total\endcsname{0.045}
\expandafter\def\csname res:time-ecfp4-binary-trf-8192-enc\endcsname{0.54}
\expandafter\def\csname res:time-ecfp4-binary-trf-8192-sim\endcsname{0.29}
\expandafter\def\csname res:time-ecfp4-binary-trf-8192-simcpu\endcsname{0.14}
\expandafter\def\csname res:time-ecfp4-binary-trf-8192-total\endcsname{0.82}
\expandafter\def\csname res:time-ecfp4-count-exact\endcsname{0.68}
\expandafter\def\csname res:time-ecfp4-count-foldtdot-1024-enc\endcsname{0.0042}
\expandafter\def\csname res:time-ecfp4-count-foldtdot-1024-sim\endcsname{0.024}
\expandafter\def\csname res:time-ecfp4-count-foldtdot-1024-simcpu\endcsname{0.051}
\expandafter\def\csname res:time-ecfp4-count-foldtdot-1024-total\endcsname{0.028}
\expandafter\def\csname res:time-ecfp4-count-foldtdot-128-enc\endcsname{0.0022}
\expandafter\def\csname res:time-ecfp4-count-foldtdot-128-sim\endcsname{0.012}
\expandafter\def\csname res:time-ecfp4-count-foldtdot-128-simcpu\endcsname{0.041}
\expandafter\def\csname res:time-ecfp4-count-foldtdot-128-total\endcsname{0.014}
\expandafter\def\csname res:time-ecfp4-count-foldtdot-2048-enc\endcsname{0.0056}
\expandafter\def\csname res:time-ecfp4-count-foldtdot-2048-sim\endcsname{0.039}
\expandafter\def\csname res:time-ecfp4-count-foldtdot-2048-simcpu\endcsname{0.066}
\expandafter\def\csname res:time-ecfp4-count-foldtdot-2048-total\endcsname{0.045}
\expandafter\def\csname res:time-ecfp4-count-foldtdot-256-enc\endcsname{0.0026}
\expandafter\def\csname res:time-ecfp4-count-foldtdot-256-sim\endcsname{0.013}
\expandafter\def\csname res:time-ecfp4-count-foldtdot-256-simcpu\endcsname{0.045}
\expandafter\def\csname res:time-ecfp4-count-foldtdot-256-total\endcsname{0.016}
\expandafter\def\csname res:time-ecfp4-count-foldtdot-4096-enc\endcsname{0.0081}
\expandafter\def\csname res:time-ecfp4-count-foldtdot-4096-sim\endcsname{0.094}
\expandafter\def\csname res:time-ecfp4-count-foldtdot-4096-simcpu\endcsname{0.094}
\expandafter\def\csname res:time-ecfp4-count-foldtdot-4096-total\endcsname{0.10}
\expandafter\def\csname res:time-ecfp4-count-foldtdot-512-enc\endcsname{0.0030}
\expandafter\def\csname res:time-ecfp4-count-foldtdot-512-sim\endcsname{0.017}
\expandafter\def\csname res:time-ecfp4-count-foldtdot-512-simcpu\endcsname{0.047}
\expandafter\def\csname res:time-ecfp4-count-foldtdot-512-total\endcsname{0.020}
\expandafter\def\csname res:time-ecfp4-count-foldtdot-8192-enc\endcsname{0.013}
\expandafter\def\csname res:time-ecfp4-count-foldtdot-8192-sim\endcsname{0.30}
\expandafter\def\csname res:time-ecfp4-count-foldtdot-8192-simcpu\endcsname{0.15}
\expandafter\def\csname res:time-ecfp4-count-foldtdot-8192-total\endcsname{0.31}
\expandafter\def\csname res:time-ecfp4-count-foldtmm-1024-enc\endcsname{0.0042}
\expandafter\def\csname res:time-ecfp4-count-foldtmm-1024-sim\endcsname{0.052}
\expandafter\def\csname res:time-ecfp4-count-foldtmm-1024-simcpu\endcsname{0.077}
\expandafter\def\csname res:time-ecfp4-count-foldtmm-1024-total\endcsname{0.056}
\expandafter\def\csname res:time-ecfp4-count-foldtmm-128-enc\endcsname{0.0021}
\expandafter\def\csname res:time-ecfp4-count-foldtmm-128-sim\endcsname{0.024}
\expandafter\def\csname res:time-ecfp4-count-foldtmm-128-simcpu\endcsname{0.053}
\expandafter\def\csname res:time-ecfp4-count-foldtmm-128-total\endcsname{0.026}
\expandafter\def\csname res:time-ecfp4-count-foldtmm-2048-enc\endcsname{0.0056}
\expandafter\def\csname res:time-ecfp4-count-foldtmm-2048-sim\endcsname{0.076}
\expandafter\def\csname res:time-ecfp4-count-foldtmm-2048-simcpu\endcsname{0.099}
\expandafter\def\csname res:time-ecfp4-count-foldtmm-2048-total\endcsname{0.081}
\expandafter\def\csname res:time-ecfp4-count-foldtmm-256-enc\endcsname{0.0025}
\expandafter\def\csname res:time-ecfp4-count-foldtmm-256-sim\endcsname{0.028}
\expandafter\def\csname res:time-ecfp4-count-foldtmm-256-simcpu\endcsname{0.053}
\expandafter\def\csname res:time-ecfp4-count-foldtmm-256-total\endcsname{0.031}
\expandafter\def\csname res:time-ecfp4-count-foldtmm-4096-enc\endcsname{0.0081}
\expandafter\def\csname res:time-ecfp4-count-foldtmm-4096-sim\endcsname{0.18}
\expandafter\def\csname res:time-ecfp4-count-foldtmm-4096-simcpu\endcsname{0.14}
\expandafter\def\csname res:time-ecfp4-count-foldtmm-4096-total\endcsname{0.18}
\expandafter\def\csname res:time-ecfp4-count-foldtmm-512-enc\endcsname{0.0031}
\expandafter\def\csname res:time-ecfp4-count-foldtmm-512-sim\endcsname{0.038}
\expandafter\def\csname res:time-ecfp4-count-foldtmm-512-simcpu\endcsname{0.063}
\expandafter\def\csname res:time-ecfp4-count-foldtmm-512-total\endcsname{0.041}
\expandafter\def\csname res:time-ecfp4-count-foldtmm-8192-enc\endcsname{0.013}
\expandafter\def\csname res:time-ecfp4-count-foldtmm-8192-sim\endcsname{0.27}
\expandafter\def\csname res:time-ecfp4-count-foldtmm-8192-simcpu\endcsname{0.23}
\expandafter\def\csname res:time-ecfp4-count-foldtmm-8192-total\endcsname{0.28}
\expandafter\def\csname res:time-ecfp4-count-fpsketch-1024-enc\endcsname{0.025}
\expandafter\def\csname res:time-ecfp4-count-fpsketch-1024-sim\endcsname{0.025}
\expandafter\def\csname res:time-ecfp4-count-fpsketch-1024-simcpu\endcsname{0.050}
\expandafter\def\csname res:time-ecfp4-count-fpsketch-1024-total\endcsname{0.050}
\expandafter\def\csname res:time-ecfp4-count-fpsketch-128-enc\endcsname{0.019}
\expandafter\def\csname res:time-ecfp4-count-fpsketch-128-sim\endcsname{0.012}
\expandafter\def\csname res:time-ecfp4-count-fpsketch-128-simcpu\endcsname{0.041}
\expandafter\def\csname res:time-ecfp4-count-fpsketch-128-total\endcsname{0.030}
\expandafter\def\csname res:time-ecfp4-count-fpsketch-2048-enc\endcsname{0.030}
\expandafter\def\csname res:time-ecfp4-count-fpsketch-2048-sim\endcsname{0.041}
\expandafter\def\csname res:time-ecfp4-count-fpsketch-2048-simcpu\endcsname{0.067}
\expandafter\def\csname res:time-ecfp4-count-fpsketch-2048-total\endcsname{0.071}
\expandafter\def\csname res:time-ecfp4-count-fpsketch-256-enc\endcsname{0.019}
\expandafter\def\csname res:time-ecfp4-count-fpsketch-256-sim\endcsname{0.013}
\expandafter\def\csname res:time-ecfp4-count-fpsketch-256-simcpu\endcsname{0.042}
\expandafter\def\csname res:time-ecfp4-count-fpsketch-256-total\endcsname{0.033}
\expandafter\def\csname res:time-ecfp4-count-fpsketch-4096-enc\endcsname{0.039}
\expandafter\def\csname res:time-ecfp4-count-fpsketch-4096-sim\endcsname{0.096}
\expandafter\def\csname res:time-ecfp4-count-fpsketch-4096-simcpu\endcsname{0.096}
\expandafter\def\csname res:time-ecfp4-count-fpsketch-4096-total\endcsname{0.13}
\expandafter\def\csname res:time-ecfp4-count-fpsketch-512-enc\endcsname{0.021}
\expandafter\def\csname res:time-ecfp4-count-fpsketch-512-sim\endcsname{0.017}
\expandafter\def\csname res:time-ecfp4-count-fpsketch-512-simcpu\endcsname{0.047}
\expandafter\def\csname res:time-ecfp4-count-fpsketch-512-total\endcsname{0.038}
\expandafter\def\csname res:time-ecfp4-count-fpsketch-8192-enc\endcsname{0.054}
\expandafter\def\csname res:time-ecfp4-count-fpsketch-8192-sim\endcsname{0.30}
\expandafter\def\csname res:time-ecfp4-count-fpsketch-8192-simcpu\endcsname{0.16}
\expandafter\def\csname res:time-ecfp4-count-fpsketch-8192-total\endcsname{0.36}
\expandafter\def\csname res:time-ecfp4-count-fpsketchm1-1024-enc\endcsname{0.012}
\expandafter\def\csname res:time-ecfp4-count-fpsketchm1-1024-sim\endcsname{0.029}
\expandafter\def\csname res:time-ecfp4-count-fpsketchm1-1024-simcpu\endcsname{0.053}
\expandafter\def\csname res:time-ecfp4-count-fpsketchm1-1024-total\endcsname{0.041}
\expandafter\def\csname res:time-ecfp4-count-fpsketchm1-128-enc\endcsname{0.0097}
\expandafter\def\csname res:time-ecfp4-count-fpsketchm1-128-sim\endcsname{0.016}
\expandafter\def\csname res:time-ecfp4-count-fpsketchm1-128-simcpu\endcsname{0.051}
\expandafter\def\csname res:time-ecfp4-count-fpsketchm1-128-total\endcsname{0.026}
\expandafter\def\csname res:time-ecfp4-count-fpsketchm1-2048-enc\endcsname{0.015}
\expandafter\def\csname res:time-ecfp4-count-fpsketchm1-2048-sim\endcsname{0.041}
\expandafter\def\csname res:time-ecfp4-count-fpsketchm1-2048-simcpu\endcsname{0.068}
\expandafter\def\csname res:time-ecfp4-count-fpsketchm1-2048-total\endcsname{0.056}
\expandafter\def\csname res:time-ecfp4-count-fpsketchm1-256-enc\endcsname{0.0091}
\expandafter\def\csname res:time-ecfp4-count-fpsketchm1-256-sim\endcsname{0.016}
\expandafter\def\csname res:time-ecfp4-count-fpsketchm1-256-simcpu\endcsname{0.044}
\expandafter\def\csname res:time-ecfp4-count-fpsketchm1-256-total\endcsname{0.025}
\expandafter\def\csname res:time-ecfp4-count-fpsketchm1-4096-enc\endcsname{0.020}
\expandafter\def\csname res:time-ecfp4-count-fpsketchm1-4096-sim\endcsname{0.096}
\expandafter\def\csname res:time-ecfp4-count-fpsketchm1-4096-simcpu\endcsname{0.097}
\expandafter\def\csname res:time-ecfp4-count-fpsketchm1-4096-total\endcsname{0.12}
\expandafter\def\csname res:time-ecfp4-count-fpsketchm1-512-enc\endcsname{0.010}
\expandafter\def\csname res:time-ecfp4-count-fpsketchm1-512-sim\endcsname{0.020}
\expandafter\def\csname res:time-ecfp4-count-fpsketchm1-512-simcpu\endcsname{0.048}
\expandafter\def\csname res:time-ecfp4-count-fpsketchm1-512-total\endcsname{0.030}
\expandafter\def\csname res:time-ecfp4-count-fpsketchm1-8192-enc\endcsname{0.032}
\expandafter\def\csname res:time-ecfp4-count-fpsketchm1-8192-sim\endcsname{0.30}
\expandafter\def\csname res:time-ecfp4-count-fpsketchm1-8192-simcpu\endcsname{0.16}
\expandafter\def\csname res:time-ecfp4-count-fpsketchm1-8192-total\endcsname{0.34}
\expandafter\def\csname res:time-ecfp4-count-fpsketchm16-1024-enc\endcsname{0.064}
\expandafter\def\csname res:time-ecfp4-count-fpsketchm16-1024-sim\endcsname{0.025}
\expandafter\def\csname res:time-ecfp4-count-fpsketchm16-1024-simcpu\endcsname{0.052}
\expandafter\def\csname res:time-ecfp4-count-fpsketchm16-1024-total\endcsname{0.089}
\expandafter\def\csname res:time-ecfp4-count-fpsketchm16-128-enc\endcsname{0.061}
\expandafter\def\csname res:time-ecfp4-count-fpsketchm16-128-sim\endcsname{0.012}
\expandafter\def\csname res:time-ecfp4-count-fpsketchm16-128-simcpu\endcsname{0.041}
\expandafter\def\csname res:time-ecfp4-count-fpsketchm16-128-total\endcsname{0.073}
\expandafter\def\csname res:time-ecfp4-count-fpsketchm16-2048-enc\endcsname{0.072}
\expandafter\def\csname res:time-ecfp4-count-fpsketchm16-2048-sim\endcsname{0.041}
\expandafter\def\csname res:time-ecfp4-count-fpsketchm16-2048-simcpu\endcsname{0.068}
\expandafter\def\csname res:time-ecfp4-count-fpsketchm16-2048-total\endcsname{0.11}
\expandafter\def\csname res:time-ecfp4-count-fpsketchm16-256-enc\endcsname{0.060}
\expandafter\def\csname res:time-ecfp4-count-fpsketchm16-256-sim\endcsname{0.013}
\expandafter\def\csname res:time-ecfp4-count-fpsketchm16-256-simcpu\endcsname{0.043}
\expandafter\def\csname res:time-ecfp4-count-fpsketchm16-256-total\endcsname{0.074}
\expandafter\def\csname res:time-ecfp4-count-fpsketchm16-4096-enc\endcsname{0.085}
\expandafter\def\csname res:time-ecfp4-count-fpsketchm16-4096-sim\endcsname{0.097}
\expandafter\def\csname res:time-ecfp4-count-fpsketchm16-4096-simcpu\endcsname{0.097}
\expandafter\def\csname res:time-ecfp4-count-fpsketchm16-4096-total\endcsname{0.18}
\expandafter\def\csname res:time-ecfp4-count-fpsketchm16-512-enc\endcsname{0.061}
\expandafter\def\csname res:time-ecfp4-count-fpsketchm16-512-sim\endcsname{0.017}
\expandafter\def\csname res:time-ecfp4-count-fpsketchm16-512-simcpu\endcsname{0.047}
\expandafter\def\csname res:time-ecfp4-count-fpsketchm16-512-total\endcsname{0.078}
\expandafter\def\csname res:time-ecfp4-count-fpsketchm16-8192-enc\endcsname{0.11}
\expandafter\def\csname res:time-ecfp4-count-fpsketchm16-8192-sim\endcsname{0.30}
\expandafter\def\csname res:time-ecfp4-count-fpsketchm16-8192-simcpu\endcsname{0.16}
\expandafter\def\csname res:time-ecfp4-count-fpsketchm16-8192-total\endcsname{0.41}
\expandafter\def\csname res:time-ecfp4-count-fpsketchm2-1024-enc\endcsname{0.016}
\expandafter\def\csname res:time-ecfp4-count-fpsketchm2-1024-sim\endcsname{0.025}
\expandafter\def\csname res:time-ecfp4-count-fpsketchm2-1024-simcpu\endcsname{0.051}
\expandafter\def\csname res:time-ecfp4-count-fpsketchm2-1024-total\endcsname{0.041}
\expandafter\def\csname res:time-ecfp4-count-fpsketchm2-128-enc\endcsname{0.012}
\expandafter\def\csname res:time-ecfp4-count-fpsketchm2-128-sim\endcsname{0.012}
\expandafter\def\csname res:time-ecfp4-count-fpsketchm2-128-simcpu\endcsname{0.041}
\expandafter\def\csname res:time-ecfp4-count-fpsketchm2-128-total\endcsname{0.023}
\expandafter\def\csname res:time-ecfp4-count-fpsketchm2-2048-enc\endcsname{0.022}
\expandafter\def\csname res:time-ecfp4-count-fpsketchm2-2048-sim\endcsname{0.041}
\expandafter\def\csname res:time-ecfp4-count-fpsketchm2-2048-simcpu\endcsname{0.067}
\expandafter\def\csname res:time-ecfp4-count-fpsketchm2-2048-total\endcsname{0.062}
\expandafter\def\csname res:time-ecfp4-count-fpsketchm2-256-enc\endcsname{0.013}
\expandafter\def\csname res:time-ecfp4-count-fpsketchm2-256-sim\endcsname{0.013}
\expandafter\def\csname res:time-ecfp4-count-fpsketchm2-256-simcpu\endcsname{0.043}
\expandafter\def\csname res:time-ecfp4-count-fpsketchm2-256-total\endcsname{0.026}
\expandafter\def\csname res:time-ecfp4-count-fpsketchm2-4096-enc\endcsname{0.024}
\expandafter\def\csname res:time-ecfp4-count-fpsketchm2-4096-sim\endcsname{0.096}
\expandafter\def\csname res:time-ecfp4-count-fpsketchm2-4096-simcpu\endcsname{0.096}
\expandafter\def\csname res:time-ecfp4-count-fpsketchm2-4096-total\endcsname{0.12}
\expandafter\def\csname res:time-ecfp4-count-fpsketchm2-512-enc\endcsname{0.014}
\expandafter\def\csname res:time-ecfp4-count-fpsketchm2-512-sim\endcsname{0.017}
\expandafter\def\csname res:time-ecfp4-count-fpsketchm2-512-simcpu\endcsname{0.048}
\expandafter\def\csname res:time-ecfp4-count-fpsketchm2-512-total\endcsname{0.032}
\expandafter\def\csname res:time-ecfp4-count-fpsketchm2-8192-enc\endcsname{0.035}
\expandafter\def\csname res:time-ecfp4-count-fpsketchm2-8192-sim\endcsname{0.30}
\expandafter\def\csname res:time-ecfp4-count-fpsketchm2-8192-simcpu\endcsname{0.16}
\expandafter\def\csname res:time-ecfp4-count-fpsketchm2-8192-total\endcsname{0.34}
\expandafter\def\csname res:time-ecfp4-count-fpsketchm8-1024-enc\endcsname{0.038}
\expandafter\def\csname res:time-ecfp4-count-fpsketchm8-1024-sim\endcsname{0.025}
\expandafter\def\csname res:time-ecfp4-count-fpsketchm8-1024-simcpu\endcsname{0.052}
\expandafter\def\csname res:time-ecfp4-count-fpsketchm8-1024-total\endcsname{0.063}
\expandafter\def\csname res:time-ecfp4-count-fpsketchm8-128-enc\endcsname{0.032}
\expandafter\def\csname res:time-ecfp4-count-fpsketchm8-128-sim\endcsname{0.012}
\expandafter\def\csname res:time-ecfp4-count-fpsketchm8-128-simcpu\endcsname{0.040}
\expandafter\def\csname res:time-ecfp4-count-fpsketchm8-128-total\endcsname{0.044}
\expandafter\def\csname res:time-ecfp4-count-fpsketchm8-2048-enc\endcsname{0.044}
\expandafter\def\csname res:time-ecfp4-count-fpsketchm8-2048-sim\endcsname{0.041}
\expandafter\def\csname res:time-ecfp4-count-fpsketchm8-2048-simcpu\endcsname{0.068}
\expandafter\def\csname res:time-ecfp4-count-fpsketchm8-2048-total\endcsname{0.085}
\expandafter\def\csname res:time-ecfp4-count-fpsketchm8-256-enc\endcsname{0.033}
\expandafter\def\csname res:time-ecfp4-count-fpsketchm8-256-sim\endcsname{0.013}
\expandafter\def\csname res:time-ecfp4-count-fpsketchm8-256-simcpu\endcsname{0.043}
\expandafter\def\csname res:time-ecfp4-count-fpsketchm8-256-total\endcsname{0.046}
\expandafter\def\csname res:time-ecfp4-count-fpsketchm8-4096-enc\endcsname{0.055}
\expandafter\def\csname res:time-ecfp4-count-fpsketchm8-4096-sim\endcsname{0.096}
\expandafter\def\csname res:time-ecfp4-count-fpsketchm8-4096-simcpu\endcsname{0.096}
\expandafter\def\csname res:time-ecfp4-count-fpsketchm8-4096-total\endcsname{0.15}
\expandafter\def\csname res:time-ecfp4-count-fpsketchm8-512-enc\endcsname{0.034}
\expandafter\def\csname res:time-ecfp4-count-fpsketchm8-512-sim\endcsname{0.017}
\expandafter\def\csname res:time-ecfp4-count-fpsketchm8-512-simcpu\endcsname{0.047}
\expandafter\def\csname res:time-ecfp4-count-fpsketchm8-512-total\endcsname{0.052}
\expandafter\def\csname res:time-ecfp4-count-fpsketchm8-8192-enc\endcsname{0.073}
\expandafter\def\csname res:time-ecfp4-count-fpsketchm8-8192-sim\endcsname{0.30}
\expandafter\def\csname res:time-ecfp4-count-fpsketchm8-8192-simcpu\endcsname{0.16}
\expandafter\def\csname res:time-ecfp4-count-fpsketchm8-8192-total\endcsname{0.38}
\expandafter\def\csname res:time-ecfp4-count-icws-1024-enc\endcsname{8.5}
\expandafter\def\csname res:time-ecfp4-count-icws-1024-sim\endcsname{2.7}
\expandafter\def\csname res:time-ecfp4-count-icws-1024-simcpu\endcsname{5.4}
\expandafter\def\csname res:time-ecfp4-count-icws-1024-total\endcsname{11}
\expandafter\def\csname res:time-ecfp4-count-icws-128-enc\endcsname{0.82}
\expandafter\def\csname res:time-ecfp4-count-icws-128-sim\endcsname{0.31}
\expandafter\def\csname res:time-ecfp4-count-icws-128-simcpu\endcsname{0.58}
\expandafter\def\csname res:time-ecfp4-count-icws-128-total\endcsname{1.1}
\expandafter\def\csname res:time-ecfp4-count-icws-2048-enc\endcsname{14}
\expandafter\def\csname res:time-ecfp4-count-icws-2048-sim\endcsname{5.5}
\expandafter\def\csname res:time-ecfp4-count-icws-2048-simcpu\endcsname{10}
\expandafter\def\csname res:time-ecfp4-count-icws-2048-total\endcsname{19}
\expandafter\def\csname res:time-ecfp4-count-icws-256-enc\endcsname{1.6}
\expandafter\def\csname res:time-ecfp4-count-icws-256-sim\endcsname{0.62}
\expandafter\def\csname res:time-ecfp4-count-icws-256-simcpu\endcsname{1.1}
\expandafter\def\csname res:time-ecfp4-count-icws-256-total\endcsname{2.2}
\expandafter\def\csname res:time-ecfp4-count-icws-512-enc\endcsname{3.3}
\expandafter\def\csname res:time-ecfp4-count-icws-512-sim\endcsname{1.3}
\expandafter\def\csname res:time-ecfp4-count-icws-512-simcpu\endcsname{2.2}
\expandafter\def\csname res:time-ecfp4-count-icws-512-total\endcsname{4.5}
\expandafter\def\csname res:time-ecfp4-count-icws-8192-enc\endcsname{52}
\expandafter\def\csname res:time-ecfp4-count-icws-8192-sim\endcsname{21}
\expandafter\def\csname res:time-ecfp4-count-icws-8192-simcpu\endcsname{34}
\expandafter\def\csname res:time-ecfp4-count-icws-8192-total\endcsname{74}
\expandafter\def\csname res:time-ecfp4-count-minhash-1024-enc\endcsname{0.072}
\expandafter\def\csname res:time-ecfp4-count-minhash-1024-sim\endcsname{2.5}
\expandafter\def\csname res:time-ecfp4-count-minhash-1024-simcpu\endcsname{4.3}
\expandafter\def\csname res:time-ecfp4-count-minhash-1024-total\endcsname{2.5}
\expandafter\def\csname res:time-ecfp4-count-minhash-128-enc\endcsname{0.013}
\expandafter\def\csname res:time-ecfp4-count-minhash-128-sim\endcsname{0.30}
\expandafter\def\csname res:time-ecfp4-count-minhash-128-simcpu\endcsname{0.58}
\expandafter\def\csname res:time-ecfp4-count-minhash-128-total\endcsname{0.32}
\expandafter\def\csname res:time-ecfp4-count-minhash-2048-enc\endcsname{0.14}
\expandafter\def\csname res:time-ecfp4-count-minhash-2048-sim\endcsname{5.1}
\expandafter\def\csname res:time-ecfp4-count-minhash-2048-simcpu\endcsname{8.5}
\expandafter\def\csname res:time-ecfp4-count-minhash-2048-total\endcsname{5.3}
\expandafter\def\csname res:time-ecfp4-count-minhash-256-enc\endcsname{0.021}
\expandafter\def\csname res:time-ecfp4-count-minhash-256-sim\endcsname{0.61}
\expandafter\def\csname res:time-ecfp4-count-minhash-256-simcpu\endcsname{1.1}
\expandafter\def\csname res:time-ecfp4-count-minhash-256-total\endcsname{0.63}
\expandafter\def\csname res:time-ecfp4-count-minhash-4096-enc\endcsname{0.27}
\expandafter\def\csname res:time-ecfp4-count-minhash-4096-sim\endcsname{10}
\expandafter\def\csname res:time-ecfp4-count-minhash-4096-simcpu\endcsname{17}
\expandafter\def\csname res:time-ecfp4-count-minhash-4096-total\endcsname{10}
\expandafter\def\csname res:time-ecfp4-count-minhash-512-enc\endcsname{0.038}
\expandafter\def\csname res:time-ecfp4-count-minhash-512-sim\endcsname{1.2}
\expandafter\def\csname res:time-ecfp4-count-minhash-512-simcpu\endcsname{2.2}
\expandafter\def\csname res:time-ecfp4-count-minhash-512-total\endcsname{1.3}
\expandafter\def\csname res:time-ecfp4-count-minhash-8192-enc\endcsname{0.54}
\expandafter\def\csname res:time-ecfp4-count-minhash-8192-sim\endcsname{20}
\expandafter\def\csname res:time-ecfp4-count-minhash-8192-simcpu\endcsname{34}
\expandafter\def\csname res:time-ecfp4-count-minhash-8192-total\endcsname{21}
\expandafter\def\csname res:time-ecfp4-count-sortslicetmm-1024-enc\endcsname{0.0062}
\expandafter\def\csname res:time-ecfp4-count-sortslicetmm-1024-sim\endcsname{0.046}
\expandafter\def\csname res:time-ecfp4-count-sortslicetmm-1024-simcpu\endcsname{0.069}
\expandafter\def\csname res:time-ecfp4-count-sortslicetmm-1024-total\endcsname{0.052}
\expandafter\def\csname res:time-ecfp4-count-sortslicetmm-128-enc\endcsname{0.0065}
\expandafter\def\csname res:time-ecfp4-count-sortslicetmm-128-sim\endcsname{0.022}
\expandafter\def\csname res:time-ecfp4-count-sortslicetmm-128-simcpu\endcsname{0.050}
\expandafter\def\csname res:time-ecfp4-count-sortslicetmm-128-total\endcsname{0.028}
\expandafter\def\csname res:time-ecfp4-count-sortslicetmm-2048-enc\endcsname{0.0065}
\expandafter\def\csname res:time-ecfp4-count-sortslicetmm-2048-sim\endcsname{0.067}
\expandafter\def\csname res:time-ecfp4-count-sortslicetmm-2048-simcpu\endcsname{0.089}
\expandafter\def\csname res:time-ecfp4-count-sortslicetmm-2048-total\endcsname{0.073}
\expandafter\def\csname res:time-ecfp4-count-sortslicetmm-256-enc\endcsname{0.0065}
\expandafter\def\csname res:time-ecfp4-count-sortslicetmm-256-sim\endcsname{0.025}
\expandafter\def\csname res:time-ecfp4-count-sortslicetmm-256-simcpu\endcsname{0.056}
\expandafter\def\csname res:time-ecfp4-count-sortslicetmm-256-total\endcsname{0.032}
\expandafter\def\csname res:time-ecfp4-count-sortslicetmm-4096-enc\endcsname{0.0066}
\expandafter\def\csname res:time-ecfp4-count-sortslicetmm-4096-sim\endcsname{0.15}
\expandafter\def\csname res:time-ecfp4-count-sortslicetmm-4096-simcpu\endcsname{0.13}
\expandafter\def\csname res:time-ecfp4-count-sortslicetmm-4096-total\endcsname{0.16}
\expandafter\def\csname res:time-ecfp4-count-sortslicetmm-512-enc\endcsname{0.0064}
\expandafter\def\csname res:time-ecfp4-count-sortslicetmm-512-sim\endcsname{0.032}
\expandafter\def\csname res:time-ecfp4-count-sortslicetmm-512-simcpu\endcsname{0.059}
\expandafter\def\csname res:time-ecfp4-count-sortslicetmm-512-total\endcsname{0.039}
\expandafter\def\csname res:time-ecfp4-count-sortslicetmm-8192-enc\endcsname{0.0072}
\expandafter\def\csname res:time-ecfp4-count-sortslicetmm-8192-sim\endcsname{0.26}
\expandafter\def\csname res:time-ecfp4-count-sortslicetmm-8192-simcpu\endcsname{0.22}
\expandafter\def\csname res:time-ecfp4-count-sortslicetmm-8192-total\endcsname{0.26}
\expandafter\def\csname res:time-ecfp4-count-trf-1024-enc\endcsname{0.093}
\expandafter\def\csname res:time-ecfp4-count-trf-1024-sim\endcsname{0.015}
\expandafter\def\csname res:time-ecfp4-count-trf-1024-simcpu\endcsname{0.043}
\expandafter\def\csname res:time-ecfp4-count-trf-1024-total\endcsname{0.11}
\expandafter\def\csname res:time-ecfp4-count-trf-128-enc\endcsname{0.016}
\expandafter\def\csname res:time-ecfp4-count-trf-128-sim\endcsname{0.0042}
\expandafter\def\csname res:time-ecfp4-count-trf-128-simcpu\endcsname{0.034}
\expandafter\def\csname res:time-ecfp4-count-trf-128-total\endcsname{0.020}
\expandafter\def\csname res:time-ecfp4-count-trf-2048-enc\endcsname{0.18}
\expandafter\def\csname res:time-ecfp4-count-trf-2048-sim\endcsname{0.029}
\expandafter\def\csname res:time-ecfp4-count-trf-2048-simcpu\endcsname{0.058}
\expandafter\def\csname res:time-ecfp4-count-trf-2048-total\endcsname{0.21}
\expandafter\def\csname res:time-ecfp4-count-trf-256-enc\endcsname{0.027}
\expandafter\def\csname res:time-ecfp4-count-trf-256-sim\endcsname{0.0041}
\expandafter\def\csname res:time-ecfp4-count-trf-256-simcpu\endcsname{0.035}
\expandafter\def\csname res:time-ecfp4-count-trf-256-total\endcsname{0.031}
\expandafter\def\csname res:time-ecfp4-count-trf-4096-enc\endcsname{0.36}
\expandafter\def\csname res:time-ecfp4-count-trf-4096-sim\endcsname{0.081}
\expandafter\def\csname res:time-ecfp4-count-trf-4096-simcpu\endcsname{0.086}
\expandafter\def\csname res:time-ecfp4-count-trf-4096-total\endcsname{0.44}
\expandafter\def\csname res:time-ecfp4-count-trf-512-enc\endcsname{0.049}
\expandafter\def\csname res:time-ecfp4-count-trf-512-sim\endcsname{0.0075}
\expandafter\def\csname res:time-ecfp4-count-trf-512-simcpu\endcsname{0.039}
\expandafter\def\csname res:time-ecfp4-count-trf-512-total\endcsname{0.057}
\expandafter\def\csname res:time-ecfp4-count-trf-8192-enc\endcsname{0.70}
\expandafter\def\csname res:time-ecfp4-count-trf-8192-sim\endcsname{0.29}
\expandafter\def\csname res:time-ecfp4-count-trf-8192-simcpu\endcsname{0.15}
\expandafter\def\csname res:time-ecfp4-count-trf-8192-total\endcsname{0.99}
\expandafter\def\csname res:time-giant-binary-exact\endcsname{7.0}
\expandafter\def\csname res:time-giant-binary-foldtmm-1024-enc\endcsname{0.086}
\expandafter\def\csname res:time-giant-binary-foldtmm-1024-sim\endcsname{0.030}
\expandafter\def\csname res:time-giant-binary-foldtmm-1024-simcpu\endcsname{0.055}
\expandafter\def\csname res:time-giant-binary-foldtmm-1024-total\endcsname{0.12}
\expandafter\def\csname res:time-giant-binary-foldtmm-128-enc\endcsname{0.081}
\expandafter\def\csname res:time-giant-binary-foldtmm-128-sim\endcsname{0.015}
\expandafter\def\csname res:time-giant-binary-foldtmm-128-simcpu\endcsname{0.044}
\expandafter\def\csname res:time-giant-binary-foldtmm-128-total\endcsname{0.096}
\expandafter\def\csname res:time-giant-binary-foldtmm-2048-enc\endcsname{0.092}
\expandafter\def\csname res:time-giant-binary-foldtmm-2048-sim\endcsname{0.048}
\expandafter\def\csname res:time-giant-binary-foldtmm-2048-simcpu\endcsname{0.074}
\expandafter\def\csname res:time-giant-binary-foldtmm-2048-total\endcsname{0.14}
\expandafter\def\csname res:time-giant-binary-foldtmm-256-enc\endcsname{0.083}
\expandafter\def\csname res:time-giant-binary-foldtmm-256-sim\endcsname{0.017}
\expandafter\def\csname res:time-giant-binary-foldtmm-256-simcpu\endcsname{0.046}
\expandafter\def\csname res:time-giant-binary-foldtmm-256-total\endcsname{0.100}
\expandafter\def\csname res:time-giant-binary-foldtmm-4096-enc\endcsname{0.10}
\expandafter\def\csname res:time-giant-binary-foldtmm-4096-sim\endcsname{0.11}
\expandafter\def\csname res:time-giant-binary-foldtmm-4096-simcpu\endcsname{0.11}
\expandafter\def\csname res:time-giant-binary-foldtmm-4096-total\endcsname{0.21}
\expandafter\def\csname res:time-giant-binary-foldtmm-512-enc\endcsname{0.083}
\expandafter\def\csname res:time-giant-binary-foldtmm-512-sim\endcsname{0.021}
\expandafter\def\csname res:time-giant-binary-foldtmm-512-simcpu\endcsname{0.051}
\expandafter\def\csname res:time-giant-binary-foldtmm-512-total\endcsname{0.10}
\expandafter\def\csname res:time-giant-binary-foldtmm-8192-enc\endcsname{0.094}
\expandafter\def\csname res:time-giant-binary-foldtmm-8192-sim\endcsname{0.25}
\expandafter\def\csname res:time-giant-binary-foldtmm-8192-simcpu\endcsname{0.22}
\expandafter\def\csname res:time-giant-binary-foldtmm-8192-total\endcsname{0.34}
\expandafter\def\csname res:time-giant-binary-fpsketch-1024-enc\endcsname{0.33}
\expandafter\def\csname res:time-giant-binary-fpsketch-1024-sim\endcsname{0.025}
\expandafter\def\csname res:time-giant-binary-fpsketch-1024-simcpu\endcsname{0.051}
\expandafter\def\csname res:time-giant-binary-fpsketch-1024-total\endcsname{0.36}
\expandafter\def\csname res:time-giant-binary-fpsketch-128-enc\endcsname{0.33}
\expandafter\def\csname res:time-giant-binary-fpsketch-128-sim\endcsname{0.012}
\expandafter\def\csname res:time-giant-binary-fpsketch-128-simcpu\endcsname{0.041}
\expandafter\def\csname res:time-giant-binary-fpsketch-128-total\endcsname{0.34}
\expandafter\def\csname res:time-giant-binary-fpsketch-2048-enc\endcsname{0.47}
\expandafter\def\csname res:time-giant-binary-fpsketch-2048-sim\endcsname{0.041}
\expandafter\def\csname res:time-giant-binary-fpsketch-2048-simcpu\endcsname{0.067}
\expandafter\def\csname res:time-giant-binary-fpsketch-2048-total\endcsname{0.52}
\expandafter\def\csname res:time-giant-binary-fpsketch-256-enc\endcsname{0.33}
\expandafter\def\csname res:time-giant-binary-fpsketch-256-sim\endcsname{0.013}
\expandafter\def\csname res:time-giant-binary-fpsketch-256-simcpu\endcsname{0.043}
\expandafter\def\csname res:time-giant-binary-fpsketch-256-total\endcsname{0.34}
\expandafter\def\csname res:time-giant-binary-fpsketch-4096-enc\endcsname{0.34}
\expandafter\def\csname res:time-giant-binary-fpsketch-4096-sim\endcsname{0.096}
\expandafter\def\csname res:time-giant-binary-fpsketch-4096-simcpu\endcsname{0.096}
\expandafter\def\csname res:time-giant-binary-fpsketch-4096-total\endcsname{0.44}
\expandafter\def\csname res:time-giant-binary-fpsketch-512-enc\endcsname{0.33}
\expandafter\def\csname res:time-giant-binary-fpsketch-512-sim\endcsname{0.017}
\expandafter\def\csname res:time-giant-binary-fpsketch-512-simcpu\endcsname{0.048}
\expandafter\def\csname res:time-giant-binary-fpsketch-512-total\endcsname{0.35}
\expandafter\def\csname res:time-giant-binary-fpsketch-8192-enc\endcsname{0.36}
\expandafter\def\csname res:time-giant-binary-fpsketch-8192-sim\endcsname{0.30}
\expandafter\def\csname res:time-giant-binary-fpsketch-8192-simcpu\endcsname{0.16}
\expandafter\def\csname res:time-giant-binary-fpsketch-8192-total\endcsname{0.66}
\expandafter\def\csname res:time-giant-binary-fpsketchm1-1024-enc\endcsname{0.14}
\expandafter\def\csname res:time-giant-binary-fpsketchm1-1024-sim\endcsname{0.025}
\expandafter\def\csname res:time-giant-binary-fpsketchm1-1024-simcpu\endcsname{0.051}
\expandafter\def\csname res:time-giant-binary-fpsketchm1-1024-total\endcsname{0.17}
\expandafter\def\csname res:time-giant-binary-fpsketchm1-128-enc\endcsname{0.14}
\expandafter\def\csname res:time-giant-binary-fpsketchm1-128-sim\endcsname{0.012}
\expandafter\def\csname res:time-giant-binary-fpsketchm1-128-simcpu\endcsname{0.041}
\expandafter\def\csname res:time-giant-binary-fpsketchm1-128-total\endcsname{0.15}
\expandafter\def\csname res:time-giant-binary-fpsketchm1-2048-enc\endcsname{0.14}
\expandafter\def\csname res:time-giant-binary-fpsketchm1-2048-sim\endcsname{0.041}
\expandafter\def\csname res:time-giant-binary-fpsketchm1-2048-simcpu\endcsname{0.067}
\expandafter\def\csname res:time-giant-binary-fpsketchm1-2048-total\endcsname{0.19}
\expandafter\def\csname res:time-giant-binary-fpsketchm1-256-enc\endcsname{0.14}
\expandafter\def\csname res:time-giant-binary-fpsketchm1-256-sim\endcsname{0.013}
\expandafter\def\csname res:time-giant-binary-fpsketchm1-256-simcpu\endcsname{0.042}
\expandafter\def\csname res:time-giant-binary-fpsketchm1-256-total\endcsname{0.15}
\expandafter\def\csname res:time-giant-binary-fpsketchm1-4096-enc\endcsname{0.16}
\expandafter\def\csname res:time-giant-binary-fpsketchm1-4096-sim\endcsname{0.096}
\expandafter\def\csname res:time-giant-binary-fpsketchm1-4096-simcpu\endcsname{0.096}
\expandafter\def\csname res:time-giant-binary-fpsketchm1-4096-total\endcsname{0.25}
\expandafter\def\csname res:time-giant-binary-fpsketchm1-512-enc\endcsname{0.14}
\expandafter\def\csname res:time-giant-binary-fpsketchm1-512-sim\endcsname{0.017}
\expandafter\def\csname res:time-giant-binary-fpsketchm1-512-simcpu\endcsname{0.047}
\expandafter\def\csname res:time-giant-binary-fpsketchm1-512-total\endcsname{0.16}
\expandafter\def\csname res:time-giant-binary-fpsketchm1-8192-enc\endcsname{0.17}
\expandafter\def\csname res:time-giant-binary-fpsketchm1-8192-sim\endcsname{0.30}
\expandafter\def\csname res:time-giant-binary-fpsketchm1-8192-simcpu\endcsname{0.16}
\expandafter\def\csname res:time-giant-binary-fpsketchm1-8192-total\endcsname{0.48}
\expandafter\def\csname res:time-giant-binary-fpsketchm16-1024-enc\endcsname{1.1}
\expandafter\def\csname res:time-giant-binary-fpsketchm16-1024-sim\endcsname{0.025}
\expandafter\def\csname res:time-giant-binary-fpsketchm16-1024-simcpu\endcsname{0.051}
\expandafter\def\csname res:time-giant-binary-fpsketchm16-1024-total\endcsname{1.1}
\expandafter\def\csname res:time-giant-binary-fpsketchm16-128-enc\endcsname{1.2}
\expandafter\def\csname res:time-giant-binary-fpsketchm16-128-sim\endcsname{0.012}
\expandafter\def\csname res:time-giant-binary-fpsketchm16-128-simcpu\endcsname{0.041}
\expandafter\def\csname res:time-giant-binary-fpsketchm16-128-total\endcsname{1.2}
\expandafter\def\csname res:time-giant-binary-fpsketchm16-2048-enc\endcsname{1.1}
\expandafter\def\csname res:time-giant-binary-fpsketchm16-2048-sim\endcsname{0.041}
\expandafter\def\csname res:time-giant-binary-fpsketchm16-2048-simcpu\endcsname{0.067}
\expandafter\def\csname res:time-giant-binary-fpsketchm16-2048-total\endcsname{1.1}
\expandafter\def\csname res:time-giant-binary-fpsketchm16-256-enc\endcsname{1.1}
\expandafter\def\csname res:time-giant-binary-fpsketchm16-256-sim\endcsname{0.013}
\expandafter\def\csname res:time-giant-binary-fpsketchm16-256-simcpu\endcsname{0.043}
\expandafter\def\csname res:time-giant-binary-fpsketchm16-256-total\endcsname{1.1}
\expandafter\def\csname res:time-giant-binary-fpsketchm16-4096-enc\endcsname{1.1}
\expandafter\def\csname res:time-giant-binary-fpsketchm16-4096-sim\endcsname{0.096}
\expandafter\def\csname res:time-giant-binary-fpsketchm16-4096-simcpu\endcsname{0.096}
\expandafter\def\csname res:time-giant-binary-fpsketchm16-4096-total\endcsname{1.2}
\expandafter\def\csname res:time-giant-binary-fpsketchm16-512-enc\endcsname{1.1}
\expandafter\def\csname res:time-giant-binary-fpsketchm16-512-sim\endcsname{0.017}
\expandafter\def\csname res:time-giant-binary-fpsketchm16-512-simcpu\endcsname{0.047}
\expandafter\def\csname res:time-giant-binary-fpsketchm16-512-total\endcsname{1.1}
\expandafter\def\csname res:time-giant-binary-fpsketchm16-8192-enc\endcsname{1.1}
\expandafter\def\csname res:time-giant-binary-fpsketchm16-8192-sim\endcsname{0.30}
\expandafter\def\csname res:time-giant-binary-fpsketchm16-8192-simcpu\endcsname{0.16}
\expandafter\def\csname res:time-giant-binary-fpsketchm16-8192-total\endcsname{1.4}
\expandafter\def\csname res:time-giant-binary-fpsketchm2-1024-enc\endcsname{0.20}
\expandafter\def\csname res:time-giant-binary-fpsketchm2-1024-sim\endcsname{0.025}
\expandafter\def\csname res:time-giant-binary-fpsketchm2-1024-simcpu\endcsname{0.051}
\expandafter\def\csname res:time-giant-binary-fpsketchm2-1024-total\endcsname{0.23}
\expandafter\def\csname res:time-giant-binary-fpsketchm2-128-enc\endcsname{0.20}
\expandafter\def\csname res:time-giant-binary-fpsketchm2-128-sim\endcsname{0.012}
\expandafter\def\csname res:time-giant-binary-fpsketchm2-128-simcpu\endcsname{0.041}
\expandafter\def\csname res:time-giant-binary-fpsketchm2-128-total\endcsname{0.21}
\expandafter\def\csname res:time-giant-binary-fpsketchm2-2048-enc\endcsname{0.21}
\expandafter\def\csname res:time-giant-binary-fpsketchm2-2048-sim\endcsname{0.041}
\expandafter\def\csname res:time-giant-binary-fpsketchm2-2048-simcpu\endcsname{0.067}
\expandafter\def\csname res:time-giant-binary-fpsketchm2-2048-total\endcsname{0.25}
\expandafter\def\csname res:time-giant-binary-fpsketchm2-256-enc\endcsname{0.20}
\expandafter\def\csname res:time-giant-binary-fpsketchm2-256-sim\endcsname{0.013}
\expandafter\def\csname res:time-giant-binary-fpsketchm2-256-simcpu\endcsname{0.043}
\expandafter\def\csname res:time-giant-binary-fpsketchm2-256-total\endcsname{0.21}
\expandafter\def\csname res:time-giant-binary-fpsketchm2-4096-enc\endcsname{0.22}
\expandafter\def\csname res:time-giant-binary-fpsketchm2-4096-sim\endcsname{0.096}
\expandafter\def\csname res:time-giant-binary-fpsketchm2-4096-simcpu\endcsname{0.096}
\expandafter\def\csname res:time-giant-binary-fpsketchm2-4096-total\endcsname{0.31}
\expandafter\def\csname res:time-giant-binary-fpsketchm2-512-enc\endcsname{0.20}
\expandafter\def\csname res:time-giant-binary-fpsketchm2-512-sim\endcsname{0.017}
\expandafter\def\csname res:time-giant-binary-fpsketchm2-512-simcpu\endcsname{0.047}
\expandafter\def\csname res:time-giant-binary-fpsketchm2-512-total\endcsname{0.22}
\expandafter\def\csname res:time-giant-binary-fpsketchm2-8192-enc\endcsname{0.24}
\expandafter\def\csname res:time-giant-binary-fpsketchm2-8192-sim\endcsname{0.30}
\expandafter\def\csname res:time-giant-binary-fpsketchm2-8192-simcpu\endcsname{0.16}
\expandafter\def\csname res:time-giant-binary-fpsketchm2-8192-total\endcsname{0.54}
\expandafter\def\csname res:time-giant-binary-fpsketchm8-1024-enc\endcsname{0.58}
\expandafter\def\csname res:time-giant-binary-fpsketchm8-1024-sim\endcsname{0.025}
\expandafter\def\csname res:time-giant-binary-fpsketchm8-1024-simcpu\endcsname{0.051}
\expandafter\def\csname res:time-giant-binary-fpsketchm8-1024-total\endcsname{0.61}
\expandafter\def\csname res:time-giant-binary-fpsketchm8-128-enc\endcsname{0.59}
\expandafter\def\csname res:time-giant-binary-fpsketchm8-128-sim\endcsname{0.012}
\expandafter\def\csname res:time-giant-binary-fpsketchm8-128-simcpu\endcsname{0.041}
\expandafter\def\csname res:time-giant-binary-fpsketchm8-128-total\endcsname{0.61}
\expandafter\def\csname res:time-giant-binary-fpsketchm8-2048-enc\endcsname{0.58}
\expandafter\def\csname res:time-giant-binary-fpsketchm8-2048-sim\endcsname{0.041}
\expandafter\def\csname res:time-giant-binary-fpsketchm8-2048-simcpu\endcsname{0.068}
\expandafter\def\csname res:time-giant-binary-fpsketchm8-2048-total\endcsname{0.63}
\expandafter\def\csname res:time-giant-binary-fpsketchm8-256-enc\endcsname{0.58}
\expandafter\def\csname res:time-giant-binary-fpsketchm8-256-sim\endcsname{0.013}
\expandafter\def\csname res:time-giant-binary-fpsketchm8-256-simcpu\endcsname{0.043}
\expandafter\def\csname res:time-giant-binary-fpsketchm8-256-total\endcsname{0.60}
\expandafter\def\csname res:time-giant-binary-fpsketchm8-4096-enc\endcsname{0.60}
\expandafter\def\csname res:time-giant-binary-fpsketchm8-4096-sim\endcsname{0.096}
\expandafter\def\csname res:time-giant-binary-fpsketchm8-4096-simcpu\endcsname{0.096}
\expandafter\def\csname res:time-giant-binary-fpsketchm8-4096-total\endcsname{0.69}
\expandafter\def\csname res:time-giant-binary-fpsketchm8-512-enc\endcsname{0.58}
\expandafter\def\csname res:time-giant-binary-fpsketchm8-512-sim\endcsname{0.017}
\expandafter\def\csname res:time-giant-binary-fpsketchm8-512-simcpu\endcsname{0.047}
\expandafter\def\csname res:time-giant-binary-fpsketchm8-512-total\endcsname{0.60}
\expandafter\def\csname res:time-giant-binary-fpsketchm8-8192-enc\endcsname{0.61}
\expandafter\def\csname res:time-giant-binary-fpsketchm8-8192-sim\endcsname{0.30}
\expandafter\def\csname res:time-giant-binary-fpsketchm8-8192-simcpu\endcsname{0.16}
\expandafter\def\csname res:time-giant-binary-fpsketchm8-8192-total\endcsname{0.91}
\expandafter\def\csname res:time-giant-binary-minhash-1024-enc\endcsname{1.4}
\expandafter\def\csname res:time-giant-binary-minhash-1024-sim\endcsname{2.5}
\expandafter\def\csname res:time-giant-binary-minhash-1024-simcpu\endcsname{4.3}
\expandafter\def\csname res:time-giant-binary-minhash-1024-total\endcsname{3.8}
\expandafter\def\csname res:time-giant-binary-minhash-128-enc\endcsname{0.23}
\expandafter\def\csname res:time-giant-binary-minhash-128-sim\endcsname{0.30}
\expandafter\def\csname res:time-giant-binary-minhash-128-simcpu\endcsname{0.58}
\expandafter\def\csname res:time-giant-binary-minhash-128-total\endcsname{0.54}
\expandafter\def\csname res:time-giant-binary-minhash-2048-enc\endcsname{2.7}
\expandafter\def\csname res:time-giant-binary-minhash-2048-sim\endcsname{5.0}
\expandafter\def\csname res:time-giant-binary-minhash-2048-simcpu\endcsname{8.5}
\expandafter\def\csname res:time-giant-binary-minhash-2048-total\endcsname{7.7}
\expandafter\def\csname res:time-giant-binary-minhash-256-enc\endcsname{0.39}
\expandafter\def\csname res:time-giant-binary-minhash-256-sim\endcsname{0.61}
\expandafter\def\csname res:time-giant-binary-minhash-256-simcpu\endcsname{1.1}
\expandafter\def\csname res:time-giant-binary-minhash-256-total\endcsname{1.0}
\expandafter\def\csname res:time-giant-binary-minhash-4096-enc\endcsname{5.3}
\expandafter\def\csname res:time-giant-binary-minhash-4096-sim\endcsname{10}
\expandafter\def\csname res:time-giant-binary-minhash-4096-simcpu\endcsname{17}
\expandafter\def\csname res:time-giant-binary-minhash-4096-total\endcsname{15}
\expandafter\def\csname res:time-giant-binary-minhash-512-enc\endcsname{0.72}
\expandafter\def\csname res:time-giant-binary-minhash-512-sim\endcsname{1.2}
\expandafter\def\csname res:time-giant-binary-minhash-512-simcpu\endcsname{2.2}
\expandafter\def\csname res:time-giant-binary-minhash-512-total\endcsname{2.0}
\expandafter\def\csname res:time-giant-binary-minhash-8192-enc\endcsname{10}
\expandafter\def\csname res:time-giant-binary-minhash-8192-sim\endcsname{20}
\expandafter\def\csname res:time-giant-binary-minhash-8192-simcpu\endcsname{33}
\expandafter\def\csname res:time-giant-binary-minhash-8192-total\endcsname{30}
\expandafter\def\csname res:time-giant-binary-sb-1024-enc\endcsname{0.060}
\expandafter\def\csname res:time-giant-binary-sb-1024-sim\endcsname{0.048}
\expandafter\def\csname res:time-giant-binary-sb-1024-simcpu\endcsname{0.071}
\expandafter\def\csname res:time-giant-binary-sb-1024-total\endcsname{0.11}
\expandafter\def\csname res:time-giant-binary-sb-128-enc\endcsname{0.057}
\expandafter\def\csname res:time-giant-binary-sb-128-sim\endcsname{0.036}
\expandafter\def\csname res:time-giant-binary-sb-128-simcpu\endcsname{0.062}
\expandafter\def\csname res:time-giant-binary-sb-128-total\endcsname{0.093}
\expandafter\def\csname res:time-giant-binary-sb-2048-enc\endcsname{0.092}
\expandafter\def\csname res:time-giant-binary-sb-2048-sim\endcsname{0.062}
\expandafter\def\csname res:time-giant-binary-sb-2048-simcpu\endcsname{0.086}
\expandafter\def\csname res:time-giant-binary-sb-2048-total\endcsname{0.15}
\expandafter\def\csname res:time-giant-binary-sb-256-enc\endcsname{0.083}
\expandafter\def\csname res:time-giant-binary-sb-256-sim\endcsname{0.037}
\expandafter\def\csname res:time-giant-binary-sb-256-simcpu\endcsname{0.064}
\expandafter\def\csname res:time-giant-binary-sb-256-total\endcsname{0.12}
\expandafter\def\csname res:time-giant-binary-sb-4096-enc\endcsname{0.11}
\expandafter\def\csname res:time-giant-binary-sb-4096-sim\endcsname{0.12}
\expandafter\def\csname res:time-giant-binary-sb-4096-simcpu\endcsname{0.11}
\expandafter\def\csname res:time-giant-binary-sb-4096-total\endcsname{0.22}
\expandafter\def\csname res:time-giant-binary-sb-512-enc\endcsname{0.083}
\expandafter\def\csname res:time-giant-binary-sb-512-sim\endcsname{0.041}
\expandafter\def\csname res:time-giant-binary-sb-512-simcpu\endcsname{0.068}
\expandafter\def\csname res:time-giant-binary-sb-512-total\endcsname{0.12}
\expandafter\def\csname res:time-giant-binary-sb-8192-enc\endcsname{0.13}
\expandafter\def\csname res:time-giant-binary-sb-8192-sim\endcsname{0.32}
\expandafter\def\csname res:time-giant-binary-sb-8192-simcpu\endcsname{0.17}
\expandafter\def\csname res:time-giant-binary-sb-8192-total\endcsname{0.45}
\expandafter\def\csname res:time-giant-binary-sbnoclip-1024-enc\endcsname{0.060}
\expandafter\def\csname res:time-giant-binary-sbnoclip-1024-sim\endcsname{0.047}
\expandafter\def\csname res:time-giant-binary-sbnoclip-1024-simcpu\endcsname{0.069}
\expandafter\def\csname res:time-giant-binary-sbnoclip-1024-total\endcsname{0.11}
\expandafter\def\csname res:time-giant-binary-sbnoclip-128-enc\endcsname{0.057}
\expandafter\def\csname res:time-giant-binary-sbnoclip-128-sim\endcsname{0.035}
\expandafter\def\csname res:time-giant-binary-sbnoclip-128-simcpu\endcsname{0.060}
\expandafter\def\csname res:time-giant-binary-sbnoclip-128-total\endcsname{0.092}
\expandafter\def\csname res:time-giant-binary-sbnoclip-2048-enc\endcsname{0.065}
\expandafter\def\csname res:time-giant-binary-sbnoclip-2048-sim\endcsname{0.062}
\expandafter\def\csname res:time-giant-binary-sbnoclip-2048-simcpu\endcsname{0.084}
\expandafter\def\csname res:time-giant-binary-sbnoclip-2048-total\endcsname{0.13}
\expandafter\def\csname res:time-giant-binary-sbnoclip-256-enc\endcsname{0.057}
\expandafter\def\csname res:time-giant-binary-sbnoclip-256-sim\endcsname{0.036}
\expandafter\def\csname res:time-giant-binary-sbnoclip-256-simcpu\endcsname{0.062}
\expandafter\def\csname res:time-giant-binary-sbnoclip-256-total\endcsname{0.093}
\expandafter\def\csname res:time-giant-binary-sbnoclip-4096-enc\endcsname{0.079}
\expandafter\def\csname res:time-giant-binary-sbnoclip-4096-sim\endcsname{0.11}
\expandafter\def\csname res:time-giant-binary-sbnoclip-4096-simcpu\endcsname{0.11}
\expandafter\def\csname res:time-giant-binary-sbnoclip-4096-total\endcsname{0.19}
\expandafter\def\csname res:time-giant-binary-sbnoclip-512-enc\endcsname{0.083}
\expandafter\def\csname res:time-giant-binary-sbnoclip-512-sim\endcsname{0.040}
\expandafter\def\csname res:time-giant-binary-sbnoclip-512-simcpu\endcsname{0.066}
\expandafter\def\csname res:time-giant-binary-sbnoclip-512-total\endcsname{0.12}
\expandafter\def\csname res:time-giant-binary-sbnoclip-8192-enc\endcsname{0.096}
\expandafter\def\csname res:time-giant-binary-sbnoclip-8192-sim\endcsname{0.32}
\expandafter\def\csname res:time-giant-binary-sbnoclip-8192-simcpu\endcsname{0.17}
\expandafter\def\csname res:time-giant-binary-sbnoclip-8192-total\endcsname{0.41}
\expandafter\def\csname res:time-giant-binary-sortslicetmm-1024-enc\endcsname{0.14}
\expandafter\def\csname res:time-giant-binary-sortslicetmm-1024-sim\endcsname{0.030}
\expandafter\def\csname res:time-giant-binary-sortslicetmm-1024-simcpu\endcsname{0.056}
\expandafter\def\csname res:time-giant-binary-sortslicetmm-1024-total\endcsname{0.17}
\expandafter\def\csname res:time-giant-binary-sortslicetmm-128-enc\endcsname{0.11}
\expandafter\def\csname res:time-giant-binary-sortslicetmm-128-sim\endcsname{0.015}
\expandafter\def\csname res:time-giant-binary-sortslicetmm-128-simcpu\endcsname{0.044}
\expandafter\def\csname res:time-giant-binary-sortslicetmm-128-total\endcsname{0.13}
\expandafter\def\csname res:time-giant-binary-sortslicetmm-2048-enc\endcsname{0.16}
\expandafter\def\csname res:time-giant-binary-sortslicetmm-2048-sim\endcsname{0.048}
\expandafter\def\csname res:time-giant-binary-sortslicetmm-2048-simcpu\endcsname{0.074}
\expandafter\def\csname res:time-giant-binary-sortslicetmm-2048-total\endcsname{0.20}
\expandafter\def\csname res:time-giant-binary-sortslicetmm-256-enc\endcsname{0.12}
\expandafter\def\csname res:time-giant-binary-sortslicetmm-256-sim\endcsname{0.017}
\expandafter\def\csname res:time-giant-binary-sortslicetmm-256-simcpu\endcsname{0.046}
\expandafter\def\csname res:time-giant-binary-sortslicetmm-256-total\endcsname{0.13}
\expandafter\def\csname res:time-giant-binary-sortslicetmm-4096-enc\endcsname{0.17}
\expandafter\def\csname res:time-giant-binary-sortslicetmm-4096-sim\endcsname{0.11}
\expandafter\def\csname res:time-giant-binary-sortslicetmm-4096-simcpu\endcsname{0.11}
\expandafter\def\csname res:time-giant-binary-sortslicetmm-4096-total\endcsname{0.27}
\expandafter\def\csname res:time-giant-binary-sortslicetmm-512-enc\endcsname{0.13}
\expandafter\def\csname res:time-giant-binary-sortslicetmm-512-sim\endcsname{0.021}
\expandafter\def\csname res:time-giant-binary-sortslicetmm-512-simcpu\endcsname{0.051}
\expandafter\def\csname res:time-giant-binary-sortslicetmm-512-total\endcsname{0.15}
\expandafter\def\csname res:time-giant-binary-sortslicetmm-8192-enc\endcsname{0.18}
\expandafter\def\csname res:time-giant-binary-sortslicetmm-8192-sim\endcsname{0.25}
\expandafter\def\csname res:time-giant-binary-sortslicetmm-8192-simcpu\endcsname{0.21}
\expandafter\def\csname res:time-giant-binary-sortslicetmm-8192-total\endcsname{0.43}
\expandafter\def\csname res:time-giant-binary-trf-1024-enc\endcsname{1.4}
\expandafter\def\csname res:time-giant-binary-trf-1024-sim\endcsname{0.014}
\expandafter\def\csname res:time-giant-binary-trf-1024-simcpu\endcsname{0.042}
\expandafter\def\csname res:time-giant-binary-trf-1024-total\endcsname{1.4}
\expandafter\def\csname res:time-giant-binary-trf-128-enc\endcsname{0.24}
\expandafter\def\csname res:time-giant-binary-trf-128-sim\endcsname{0.0037}
\expandafter\def\csname res:time-giant-binary-trf-128-simcpu\endcsname{0.033}
\expandafter\def\csname res:time-giant-binary-trf-128-total\endcsname{0.24}
\expandafter\def\csname res:time-giant-binary-trf-2048-enc\endcsname{2.7}
\expandafter\def\csname res:time-giant-binary-trf-2048-sim\endcsname{0.029}
\expandafter\def\csname res:time-giant-binary-trf-2048-simcpu\endcsname{0.057}
\expandafter\def\csname res:time-giant-binary-trf-2048-total\endcsname{2.7}
\expandafter\def\csname res:time-giant-binary-trf-256-enc\endcsname{0.40}
\expandafter\def\csname res:time-giant-binary-trf-256-sim\endcsname{0.0041}
\expandafter\def\csname res:time-giant-binary-trf-256-simcpu\endcsname{0.035}
\expandafter\def\csname res:time-giant-binary-trf-256-total\endcsname{0.40}
\expandafter\def\csname res:time-giant-binary-trf-4096-enc\endcsname{5.3}
\expandafter\def\csname res:time-giant-binary-trf-4096-sim\endcsname{0.081}
\expandafter\def\csname res:time-giant-binary-trf-4096-simcpu\endcsname{0.084}
\expandafter\def\csname res:time-giant-binary-trf-4096-total\endcsname{5.4}
\expandafter\def\csname res:time-giant-binary-trf-512-enc\endcsname{0.73}
\expandafter\def\csname res:time-giant-binary-trf-512-sim\endcsname{0.0075}
\expandafter\def\csname res:time-giant-binary-trf-512-simcpu\endcsname{0.039}
\expandafter\def\csname res:time-giant-binary-trf-512-total\endcsname{0.74}
\expandafter\def\csname res:time-giant-binary-trf-8192-enc\endcsname{11}
\expandafter\def\csname res:time-giant-binary-trf-8192-sim\endcsname{0.29}
\expandafter\def\csname res:time-giant-binary-trf-8192-simcpu\endcsname{0.14}
\expandafter\def\csname res:time-giant-binary-trf-8192-total\endcsname{11}
\expandafter\def\csname res:time-giant-count-1024-enc-foldtmm-over-fpsketch\endcsname{0.1}
\expandafter\def\csname res:time-giant-count-1024-enc-icws-over-fpsketch\endcsname{236}
\expandafter\def\csname res:time-giant-count-1024-enc-minhash-over-fpsketch\endcsname{4.0}
\expandafter\def\csname res:time-giant-count-1024-enc-sortslicetmm-over-fpsketch\endcsname{0.2}
\expandafter\def\csname res:time-giant-count-exact\endcsname{12}
\expandafter\def\csname res:time-giant-count-foldtdot-1024-enc\endcsname{0.058}
\expandafter\def\csname res:time-giant-count-foldtdot-1024-sim\endcsname{0.024}
\expandafter\def\csname res:time-giant-count-foldtdot-1024-simcpu\endcsname{0.051}
\expandafter\def\csname res:time-giant-count-foldtdot-1024-total\endcsname{0.082}
\expandafter\def\csname res:time-giant-count-foldtdot-128-enc\endcsname{0.057}
\expandafter\def\csname res:time-giant-count-foldtdot-128-sim\endcsname{0.012}
\expandafter\def\csname res:time-giant-count-foldtdot-128-simcpu\endcsname{0.041}
\expandafter\def\csname res:time-giant-count-foldtdot-128-total\endcsname{0.069}
\expandafter\def\csname res:time-giant-count-foldtdot-2048-enc\endcsname{0.061}
\expandafter\def\csname res:time-giant-count-foldtdot-2048-sim\endcsname{0.039}
\expandafter\def\csname res:time-giant-count-foldtdot-2048-simcpu\endcsname{0.066}
\expandafter\def\csname res:time-giant-count-foldtdot-2048-total\endcsname{0.10}
\expandafter\def\csname res:time-giant-count-foldtdot-256-enc\endcsname{0.057}
\expandafter\def\csname res:time-giant-count-foldtdot-256-sim\endcsname{0.013}
\expandafter\def\csname res:time-giant-count-foldtdot-256-simcpu\endcsname{0.043}
\expandafter\def\csname res:time-giant-count-foldtdot-256-total\endcsname{0.070}
\expandafter\def\csname res:time-giant-count-foldtdot-4096-enc\endcsname{0.070}
\expandafter\def\csname res:time-giant-count-foldtdot-4096-sim\endcsname{0.093}
\expandafter\def\csname res:time-giant-count-foldtdot-4096-simcpu\endcsname{0.095}
\expandafter\def\csname res:time-giant-count-foldtdot-4096-total\endcsname{0.16}
\expandafter\def\csname res:time-giant-count-foldtdot-512-enc\endcsname{0.057}
\expandafter\def\csname res:time-giant-count-foldtdot-512-sim\endcsname{0.017}
\expandafter\def\csname res:time-giant-count-foldtdot-512-simcpu\endcsname{0.047}
\expandafter\def\csname res:time-giant-count-foldtdot-512-total\endcsname{0.074}
\expandafter\def\csname res:time-giant-count-foldtdot-8192-enc\endcsname{0.080}
\expandafter\def\csname res:time-giant-count-foldtdot-8192-sim\endcsname{0.30}
\expandafter\def\csname res:time-giant-count-foldtdot-8192-simcpu\endcsname{0.15}
\expandafter\def\csname res:time-giant-count-foldtdot-8192-total\endcsname{0.38}
\expandafter\def\csname res:time-giant-count-foldtmm-1024-enc\endcsname{0.061}
\expandafter\def\csname res:time-giant-count-foldtmm-1024-sim\endcsname{0.81}
\expandafter\def\csname res:time-giant-count-foldtmm-1024-simcpu\endcsname{0.54}
\expandafter\def\csname res:time-giant-count-foldtmm-1024-total\endcsname{0.87}
\expandafter\def\csname res:time-giant-count-foldtmm-128-enc\endcsname{0.057}
\expandafter\def\csname res:time-giant-count-foldtmm-128-sim\endcsname{0.23}
\expandafter\def\csname res:time-giant-count-foldtmm-128-simcpu\endcsname{0.24}
\expandafter\def\csname res:time-giant-count-foldtmm-128-total\endcsname{0.29}
\expandafter\def\csname res:time-giant-count-foldtmm-2048-enc\endcsname{0.061}
\expandafter\def\csname res:time-giant-count-foldtmm-2048-sim\endcsname{1.1}
\expandafter\def\csname res:time-giant-count-foldtmm-2048-simcpu\endcsname{0.76}
\expandafter\def\csname res:time-giant-count-foldtmm-2048-total\endcsname{1.1}
\expandafter\def\csname res:time-giant-count-foldtmm-256-enc\endcsname{0.057}
\expandafter\def\csname res:time-giant-count-foldtmm-256-sim\endcsname{0.45}
\expandafter\def\csname res:time-giant-count-foldtmm-256-simcpu\endcsname{0.36}
\expandafter\def\csname res:time-giant-count-foldtmm-256-total\endcsname{0.51}
\expandafter\def\csname res:time-giant-count-foldtmm-4096-enc\endcsname{0.070}
\expandafter\def\csname res:time-giant-count-foldtmm-4096-sim\endcsname{1.5}
\expandafter\def\csname res:time-giant-count-foldtmm-4096-simcpu\endcsname{1.1}
\expandafter\def\csname res:time-giant-count-foldtmm-4096-total\endcsname{1.6}
\expandafter\def\csname res:time-giant-count-foldtmm-512-enc\endcsname{0.057}
\expandafter\def\csname res:time-giant-count-foldtmm-512-sim\endcsname{0.58}
\expandafter\def\csname res:time-giant-count-foldtmm-512-simcpu\endcsname{0.44}
\expandafter\def\csname res:time-giant-count-foldtmm-512-total\endcsname{0.64}
\expandafter\def\csname res:time-giant-count-foldtmm-8192-enc\endcsname{0.080}
\expandafter\def\csname res:time-giant-count-foldtmm-8192-sim\endcsname{2.4}
\expandafter\def\csname res:time-giant-count-foldtmm-8192-simcpu\endcsname{1.6}
\expandafter\def\csname res:time-giant-count-foldtmm-8192-total\endcsname{2.4}
\expandafter\def\csname res:time-giant-count-fpsketch-1024-enc\endcsname{0.62}
\expandafter\def\csname res:time-giant-count-fpsketch-1024-sim\endcsname{0.025}
\expandafter\def\csname res:time-giant-count-fpsketch-1024-simcpu\endcsname{0.051}
\expandafter\def\csname res:time-giant-count-fpsketch-1024-total\endcsname{0.65}
\expandafter\def\csname res:time-giant-count-fpsketch-128-enc\endcsname{0.62}
\expandafter\def\csname res:time-giant-count-fpsketch-128-sim\endcsname{0.012}
\expandafter\def\csname res:time-giant-count-fpsketch-128-simcpu\endcsname{0.041}
\expandafter\def\csname res:time-giant-count-fpsketch-128-total\endcsname{0.63}
\expandafter\def\csname res:time-giant-count-fpsketch-2048-enc\endcsname{0.62}
\expandafter\def\csname res:time-giant-count-fpsketch-2048-sim\endcsname{0.041}
\expandafter\def\csname res:time-giant-count-fpsketch-2048-simcpu\endcsname{0.067}
\expandafter\def\csname res:time-giant-count-fpsketch-2048-total\endcsname{0.66}
\expandafter\def\csname res:time-giant-count-fpsketch-256-enc\endcsname{0.62}
\expandafter\def\csname res:time-giant-count-fpsketch-256-sim\endcsname{0.014}
\expandafter\def\csname res:time-giant-count-fpsketch-256-simcpu\endcsname{0.043}
\expandafter\def\csname res:time-giant-count-fpsketch-256-total\endcsname{0.64}
\expandafter\def\csname res:time-giant-count-fpsketch-4096-enc\endcsname{0.63}
\expandafter\def\csname res:time-giant-count-fpsketch-4096-sim\endcsname{0.096}
\expandafter\def\csname res:time-giant-count-fpsketch-4096-simcpu\endcsname{0.096}
\expandafter\def\csname res:time-giant-count-fpsketch-4096-total\endcsname{0.73}
\expandafter\def\csname res:time-giant-count-fpsketch-512-enc\endcsname{0.62}
\expandafter\def\csname res:time-giant-count-fpsketch-512-sim\endcsname{0.017}
\expandafter\def\csname res:time-giant-count-fpsketch-512-simcpu\endcsname{0.047}
\expandafter\def\csname res:time-giant-count-fpsketch-512-total\endcsname{0.64}
\expandafter\def\csname res:time-giant-count-fpsketch-8192-enc\endcsname{0.65}
\expandafter\def\csname res:time-giant-count-fpsketch-8192-sim\endcsname{0.30}
\expandafter\def\csname res:time-giant-count-fpsketch-8192-simcpu\endcsname{0.16}
\expandafter\def\csname res:time-giant-count-fpsketch-8192-total\endcsname{0.95}
\expandafter\def\csname res:time-giant-count-fpsketchm1-1024-enc\endcsname{0.29}
\expandafter\def\csname res:time-giant-count-fpsketchm1-1024-sim\endcsname{0.025}
\expandafter\def\csname res:time-giant-count-fpsketchm1-1024-simcpu\endcsname{0.051}
\expandafter\def\csname res:time-giant-count-fpsketchm1-1024-total\endcsname{0.31}
\expandafter\def\csname res:time-giant-count-fpsketchm1-128-enc\endcsname{0.28}
\expandafter\def\csname res:time-giant-count-fpsketchm1-128-sim\endcsname{0.012}
\expandafter\def\csname res:time-giant-count-fpsketchm1-128-simcpu\endcsname{0.041}
\expandafter\def\csname res:time-giant-count-fpsketchm1-128-total\endcsname{0.30}
\expandafter\def\csname res:time-giant-count-fpsketchm1-2048-enc\endcsname{0.29}
\expandafter\def\csname res:time-giant-count-fpsketchm1-2048-sim\endcsname{0.041}
\expandafter\def\csname res:time-giant-count-fpsketchm1-2048-simcpu\endcsname{0.067}
\expandafter\def\csname res:time-giant-count-fpsketchm1-2048-total\endcsname{0.33}
\expandafter\def\csname res:time-giant-count-fpsketchm1-256-enc\endcsname{0.28}
\expandafter\def\csname res:time-giant-count-fpsketchm1-256-sim\endcsname{0.013}
\expandafter\def\csname res:time-giant-count-fpsketchm1-256-simcpu\endcsname{0.043}
\expandafter\def\csname res:time-giant-count-fpsketchm1-256-total\endcsname{0.30}
\expandafter\def\csname res:time-giant-count-fpsketchm1-4096-enc\endcsname{0.30}
\expandafter\def\csname res:time-giant-count-fpsketchm1-4096-sim\endcsname{0.096}
\expandafter\def\csname res:time-giant-count-fpsketchm1-4096-simcpu\endcsname{0.096}
\expandafter\def\csname res:time-giant-count-fpsketchm1-4096-total\endcsname{0.40}
\expandafter\def\csname res:time-giant-count-fpsketchm1-512-enc\endcsname{0.28}
\expandafter\def\csname res:time-giant-count-fpsketchm1-512-sim\endcsname{0.017}
\expandafter\def\csname res:time-giant-count-fpsketchm1-512-simcpu\endcsname{0.047}
\expandafter\def\csname res:time-giant-count-fpsketchm1-512-total\endcsname{0.30}
\expandafter\def\csname res:time-giant-count-fpsketchm1-8192-enc\endcsname{0.32}
\expandafter\def\csname res:time-giant-count-fpsketchm1-8192-sim\endcsname{0.30}
\expandafter\def\csname res:time-giant-count-fpsketchm1-8192-simcpu\endcsname{0.16}
\expandafter\def\csname res:time-giant-count-fpsketchm1-8192-total\endcsname{0.62}
\expandafter\def\csname res:time-giant-count-fpsketchm16-1024-enc\endcsname{2.0}
\expandafter\def\csname res:time-giant-count-fpsketchm16-1024-sim\endcsname{0.025}
\expandafter\def\csname res:time-giant-count-fpsketchm16-1024-simcpu\endcsname{0.051}
\expandafter\def\csname res:time-giant-count-fpsketchm16-1024-total\endcsname{2.0}
\expandafter\def\csname res:time-giant-count-fpsketchm16-128-enc\endcsname{2.1}
\expandafter\def\csname res:time-giant-count-fpsketchm16-128-sim\endcsname{0.012}
\expandafter\def\csname res:time-giant-count-fpsketchm16-128-simcpu\endcsname{0.041}
\expandafter\def\csname res:time-giant-count-fpsketchm16-128-total\endcsname{2.1}
\expandafter\def\csname res:time-giant-count-fpsketchm16-2048-enc\endcsname{2.0}
\expandafter\def\csname res:time-giant-count-fpsketchm16-2048-sim\endcsname{0.041}
\expandafter\def\csname res:time-giant-count-fpsketchm16-2048-simcpu\endcsname{0.067}
\expandafter\def\csname res:time-giant-count-fpsketchm16-2048-total\endcsname{2.0}
\expandafter\def\csname res:time-giant-count-fpsketchm16-256-enc\endcsname{2.0}
\expandafter\def\csname res:time-giant-count-fpsketchm16-256-sim\endcsname{0.013}
\expandafter\def\csname res:time-giant-count-fpsketchm16-256-simcpu\endcsname{0.043}
\expandafter\def\csname res:time-giant-count-fpsketchm16-256-total\endcsname{2.0}
\expandafter\def\csname res:time-giant-count-fpsketchm16-4096-enc\endcsname{2.0}
\expandafter\def\csname res:time-giant-count-fpsketchm16-4096-sim\endcsname{0.096}
\expandafter\def\csname res:time-giant-count-fpsketchm16-4096-simcpu\endcsname{0.096}
\expandafter\def\csname res:time-giant-count-fpsketchm16-4096-total\endcsname{2.1}
\expandafter\def\csname res:time-giant-count-fpsketchm16-512-enc\endcsname{2.0}
\expandafter\def\csname res:time-giant-count-fpsketchm16-512-sim\endcsname{0.017}
\expandafter\def\csname res:time-giant-count-fpsketchm16-512-simcpu\endcsname{0.047}
\expandafter\def\csname res:time-giant-count-fpsketchm16-512-total\endcsname{2.0}
\expandafter\def\csname res:time-giant-count-fpsketchm16-8192-enc\endcsname{2.0}
\expandafter\def\csname res:time-giant-count-fpsketchm16-8192-sim\endcsname{0.30}
\expandafter\def\csname res:time-giant-count-fpsketchm16-8192-simcpu\endcsname{0.16}
\expandafter\def\csname res:time-giant-count-fpsketchm16-8192-total\endcsname{2.3}
\expandafter\def\csname res:time-giant-count-fpsketchm2-1024-enc\endcsname{0.40}
\expandafter\def\csname res:time-giant-count-fpsketchm2-1024-sim\endcsname{0.025}
\expandafter\def\csname res:time-giant-count-fpsketchm2-1024-simcpu\endcsname{0.051}
\expandafter\def\csname res:time-giant-count-fpsketchm2-1024-total\endcsname{0.42}
\expandafter\def\csname res:time-giant-count-fpsketchm2-128-enc\endcsname{0.40}
\expandafter\def\csname res:time-giant-count-fpsketchm2-128-sim\endcsname{0.012}
\expandafter\def\csname res:time-giant-count-fpsketchm2-128-simcpu\endcsname{0.041}
\expandafter\def\csname res:time-giant-count-fpsketchm2-128-total\endcsname{0.41}
\expandafter\def\csname res:time-giant-count-fpsketchm2-2048-enc\endcsname{0.40}
\expandafter\def\csname res:time-giant-count-fpsketchm2-2048-sim\endcsname{0.041}
\expandafter\def\csname res:time-giant-count-fpsketchm2-2048-simcpu\endcsname{0.068}
\expandafter\def\csname res:time-giant-count-fpsketchm2-2048-total\endcsname{0.44}
\expandafter\def\csname res:time-giant-count-fpsketchm2-256-enc\endcsname{0.40}
\expandafter\def\csname res:time-giant-count-fpsketchm2-256-sim\endcsname{0.013}
\expandafter\def\csname res:time-giant-count-fpsketchm2-256-simcpu\endcsname{0.043}
\expandafter\def\csname res:time-giant-count-fpsketchm2-256-total\endcsname{0.41}
\expandafter\def\csname res:time-giant-count-fpsketchm2-4096-enc\endcsname{0.41}
\expandafter\def\csname res:time-giant-count-fpsketchm2-4096-sim\endcsname{0.096}
\expandafter\def\csname res:time-giant-count-fpsketchm2-4096-simcpu\endcsname{0.096}
\expandafter\def\csname res:time-giant-count-fpsketchm2-4096-total\endcsname{0.51}
\expandafter\def\csname res:time-giant-count-fpsketchm2-512-enc\endcsname{0.40}
\expandafter\def\csname res:time-giant-count-fpsketchm2-512-sim\endcsname{0.017}
\expandafter\def\csname res:time-giant-count-fpsketchm2-512-simcpu\endcsname{0.048}
\expandafter\def\csname res:time-giant-count-fpsketchm2-512-total\endcsname{0.42}
\expandafter\def\csname res:time-giant-count-fpsketchm2-8192-enc\endcsname{0.43}
\expandafter\def\csname res:time-giant-count-fpsketchm2-8192-sim\endcsname{0.30}
\expandafter\def\csname res:time-giant-count-fpsketchm2-8192-simcpu\endcsname{0.16}
\expandafter\def\csname res:time-giant-count-fpsketchm2-8192-total\endcsname{0.74}
\expandafter\def\csname res:time-giant-count-fpsketchm8-1024-enc\endcsname{1.1}
\expandafter\def\csname res:time-giant-count-fpsketchm8-1024-sim\endcsname{0.025}
\expandafter\def\csname res:time-giant-count-fpsketchm8-1024-simcpu\endcsname{0.051}
\expandafter\def\csname res:time-giant-count-fpsketchm8-1024-total\endcsname{1.1}
\expandafter\def\csname res:time-giant-count-fpsketchm8-128-enc\endcsname{1.1}
\expandafter\def\csname res:time-giant-count-fpsketchm8-128-sim\endcsname{0.012}
\expandafter\def\csname res:time-giant-count-fpsketchm8-128-simcpu\endcsname{0.041}
\expandafter\def\csname res:time-giant-count-fpsketchm8-128-total\endcsname{1.1}
\expandafter\def\csname res:time-giant-count-fpsketchm8-2048-enc\endcsname{1.1}
\expandafter\def\csname res:time-giant-count-fpsketchm8-2048-sim\endcsname{0.041}
\expandafter\def\csname res:time-giant-count-fpsketchm8-2048-simcpu\endcsname{0.068}
\expandafter\def\csname res:time-giant-count-fpsketchm8-2048-total\endcsname{1.1}
\expandafter\def\csname res:time-giant-count-fpsketchm8-256-enc\endcsname{1.1}
\expandafter\def\csname res:time-giant-count-fpsketchm8-256-sim\endcsname{0.013}
\expandafter\def\csname res:time-giant-count-fpsketchm8-256-simcpu\endcsname{0.043}
\expandafter\def\csname res:time-giant-count-fpsketchm8-256-total\endcsname{1.1}
\expandafter\def\csname res:time-giant-count-fpsketchm8-4096-enc\endcsname{1.1}
\expandafter\def\csname res:time-giant-count-fpsketchm8-4096-sim\endcsname{0.096}
\expandafter\def\csname res:time-giant-count-fpsketchm8-4096-simcpu\endcsname{0.097}
\expandafter\def\csname res:time-giant-count-fpsketchm8-4096-total\endcsname{1.2}
\expandafter\def\csname res:time-giant-count-fpsketchm8-512-enc\endcsname{1.1}
\expandafter\def\csname res:time-giant-count-fpsketchm8-512-sim\endcsname{0.017}
\expandafter\def\csname res:time-giant-count-fpsketchm8-512-simcpu\endcsname{0.047}
\expandafter\def\csname res:time-giant-count-fpsketchm8-512-total\endcsname{1.1}
\expandafter\def\csname res:time-giant-count-fpsketchm8-8192-enc\endcsname{1.1}
\expandafter\def\csname res:time-giant-count-fpsketchm8-8192-sim\endcsname{0.30}
\expandafter\def\csname res:time-giant-count-fpsketchm8-8192-simcpu\endcsname{0.16}
\expandafter\def\csname res:time-giant-count-fpsketchm8-8192-total\endcsname{1.4}
\expandafter\def\csname res:time-giant-count-icws-1024-enc\endcsname{147}
\expandafter\def\csname res:time-giant-count-icws-1024-sim\endcsname{2.6}
\expandafter\def\csname res:time-giant-count-icws-1024-simcpu\endcsname{4.4}
\expandafter\def\csname res:time-giant-count-icws-1024-total\endcsname{150}
\expandafter\def\csname res:time-giant-count-icws-128-enc\endcsname{19}
\expandafter\def\csname res:time-giant-count-icws-128-sim\endcsname{0.31}
\expandafter\def\csname res:time-giant-count-icws-128-simcpu\endcsname{0.58}
\expandafter\def\csname res:time-giant-count-icws-128-total\endcsname{19}
\expandafter\def\csname res:time-giant-count-icws-2048-enc\endcsname{295}
\expandafter\def\csname res:time-giant-count-icws-2048-sim\endcsname{5.4}
\expandafter\def\csname res:time-giant-count-icws-2048-simcpu\endcsname{8.7}
\expandafter\def\csname res:time-giant-count-icws-2048-total\endcsname{300}
\expandafter\def\csname res:time-giant-count-icws-256-enc\endcsname{37}
\expandafter\def\csname res:time-giant-count-icws-256-sim\endcsname{0.62}
\expandafter\def\csname res:time-giant-count-icws-256-simcpu\endcsname{1.1}
\expandafter\def\csname res:time-giant-count-icws-256-total\endcsname{38}
\expandafter\def\csname res:time-giant-count-icws-512-enc\endcsname{74}
\expandafter\def\csname res:time-giant-count-icws-512-sim\endcsname{1.3}
\expandafter\def\csname res:time-giant-count-icws-512-simcpu\endcsname{2.2}
\expandafter\def\csname res:time-giant-count-icws-512-total\endcsname{75}
\expandafter\def\csname res:time-giant-count-icws-8192-enc\endcsname{1179}
\expandafter\def\csname res:time-giant-count-icws-8192-sim\endcsname{21}
\expandafter\def\csname res:time-giant-count-icws-8192-simcpu\endcsname{34}
\expandafter\def\csname res:time-giant-count-icws-8192-total\endcsname{1201}
\expandafter\def\csname res:time-giant-count-minhash-1024-enc\endcsname{2.5}
\expandafter\def\csname res:time-giant-count-minhash-1024-sim\endcsname{2.5}
\expandafter\def\csname res:time-giant-count-minhash-1024-simcpu\endcsname{4.3}
\expandafter\def\csname res:time-giant-count-minhash-1024-total\endcsname{5.0}
\expandafter\def\csname res:time-giant-count-minhash-128-enc\endcsname{0.47}
\expandafter\def\csname res:time-giant-count-minhash-128-sim\endcsname{0.30}
\expandafter\def\csname res:time-giant-count-minhash-128-simcpu\endcsname{0.58}
\expandafter\def\csname res:time-giant-count-minhash-128-total\endcsname{0.77}
\expandafter\def\csname res:time-giant-count-minhash-2048-enc\endcsname{4.9}
\expandafter\def\csname res:time-giant-count-minhash-2048-sim\endcsname{5.0}
\expandafter\def\csname res:time-giant-count-minhash-2048-simcpu\endcsname{8.4}
\expandafter\def\csname res:time-giant-count-minhash-2048-total\endcsname{9.9}
\expandafter\def\csname res:time-giant-count-minhash-256-enc\endcsname{0.76}
\expandafter\def\csname res:time-giant-count-minhash-256-sim\endcsname{0.60}
\expandafter\def\csname res:time-giant-count-minhash-256-simcpu\endcsname{1.1}
\expandafter\def\csname res:time-giant-count-minhash-256-total\endcsname{1.4}
\expandafter\def\csname res:time-giant-count-minhash-4096-enc\endcsname{9.5}
\expandafter\def\csname res:time-giant-count-minhash-4096-sim\endcsname{10}
\expandafter\def\csname res:time-giant-count-minhash-4096-simcpu\endcsname{17}
\expandafter\def\csname res:time-giant-count-minhash-4096-total\endcsname{20}
\expandafter\def\csname res:time-giant-count-minhash-512-enc\endcsname{1.3}
\expandafter\def\csname res:time-giant-count-minhash-512-sim\endcsname{1.2}
\expandafter\def\csname res:time-giant-count-minhash-512-simcpu\endcsname{2.2}
\expandafter\def\csname res:time-giant-count-minhash-512-total\endcsname{2.6}
\expandafter\def\csname res:time-giant-count-minhash-8192-enc\endcsname{19}
\expandafter\def\csname res:time-giant-count-minhash-8192-sim\endcsname{20}
\expandafter\def\csname res:time-giant-count-minhash-8192-simcpu\endcsname{34}
\expandafter\def\csname res:time-giant-count-minhash-8192-total\endcsname{39}
\expandafter\def\csname res:time-giant-count-sortslicetmm-1024-enc\endcsname{0.15}
\expandafter\def\csname res:time-giant-count-sortslicetmm-1024-sim\endcsname{0.30}
\expandafter\def\csname res:time-giant-count-sortslicetmm-1024-simcpu\endcsname{0.24}
\expandafter\def\csname res:time-giant-count-sortslicetmm-1024-total\endcsname{0.45}
\expandafter\def\csname res:time-giant-count-sortslicetmm-128-enc\endcsname{0.11}
\expandafter\def\csname res:time-giant-count-sortslicetmm-128-sim\endcsname{0.043}
\expandafter\def\csname res:time-giant-count-sortslicetmm-128-simcpu\endcsname{0.067}
\expandafter\def\csname res:time-giant-count-sortslicetmm-128-total\endcsname{0.15}
\expandafter\def\csname res:time-giant-count-sortslicetmm-2048-enc\endcsname{0.16}
\expandafter\def\csname res:time-giant-count-sortslicetmm-2048-sim\endcsname{0.54}
\expandafter\def\csname res:time-giant-count-sortslicetmm-2048-simcpu\endcsname{0.39}
\expandafter\def\csname res:time-giant-count-sortslicetmm-2048-total\endcsname{0.70}
\expandafter\def\csname res:time-giant-count-sortslicetmm-256-enc\endcsname{0.12}
\expandafter\def\csname res:time-giant-count-sortslicetmm-256-sim\endcsname{0.067}
\expandafter\def\csname res:time-giant-count-sortslicetmm-256-simcpu\endcsname{0.090}
\expandafter\def\csname res:time-giant-count-sortslicetmm-256-total\endcsname{0.19}
\expandafter\def\csname res:time-giant-count-sortslicetmm-4096-enc\endcsname{0.17}
\expandafter\def\csname res:time-giant-count-sortslicetmm-4096-sim\endcsname{0.91}
\expandafter\def\csname res:time-giant-count-sortslicetmm-4096-simcpu\endcsname{0.65}
\expandafter\def\csname res:time-giant-count-sortslicetmm-4096-total\endcsname{1.1}
\expandafter\def\csname res:time-giant-count-sortslicetmm-512-enc\endcsname{0.13}
\expandafter\def\csname res:time-giant-count-sortslicetmm-512-sim\endcsname{0.18}
\expandafter\def\csname res:time-giant-count-sortslicetmm-512-simcpu\endcsname{0.13}
\expandafter\def\csname res:time-giant-count-sortslicetmm-512-total\endcsname{0.32}
\expandafter\def\csname res:time-giant-count-sortslicetmm-8192-enc\endcsname{0.18}
\expandafter\def\csname res:time-giant-count-sortslicetmm-8192-sim\endcsname{1.5}
\expandafter\def\csname res:time-giant-count-sortslicetmm-8192-simcpu\endcsname{1.1}
\expandafter\def\csname res:time-giant-count-sortslicetmm-8192-total\endcsname{1.7}
\expandafter\def\csname res:time-giant-count-trf-1024-enc\endcsname{2.5}
\expandafter\def\csname res:time-giant-count-trf-1024-sim\endcsname{0.014}
\expandafter\def\csname res:time-giant-count-trf-1024-simcpu\endcsname{0.042}
\expandafter\def\csname res:time-giant-count-trf-1024-total\endcsname{2.5}
\expandafter\def\csname res:time-giant-count-trf-128-enc\endcsname{0.47}
\expandafter\def\csname res:time-giant-count-trf-128-sim\endcsname{0.0036}
\expandafter\def\csname res:time-giant-count-trf-128-simcpu\endcsname{0.034}
\expandafter\def\csname res:time-giant-count-trf-128-total\endcsname{0.47}
\expandafter\def\csname res:time-giant-count-trf-2048-enc\endcsname{4.9}
\expandafter\def\csname res:time-giant-count-trf-2048-sim\endcsname{0.029}
\expandafter\def\csname res:time-giant-count-trf-2048-simcpu\endcsname{0.057}
\expandafter\def\csname res:time-giant-count-trf-2048-total\endcsname{4.9}
\expandafter\def\csname res:time-giant-count-trf-256-enc\endcsname{0.76}
\expandafter\def\csname res:time-giant-count-trf-256-sim\endcsname{0.0041}
\expandafter\def\csname res:time-giant-count-trf-256-simcpu\endcsname{0.035}
\expandafter\def\csname res:time-giant-count-trf-256-total\endcsname{0.77}
\expandafter\def\csname res:time-giant-count-trf-4096-enc\endcsname{9.6}
\expandafter\def\csname res:time-giant-count-trf-4096-sim\endcsname{0.082}
\expandafter\def\csname res:time-giant-count-trf-4096-simcpu\endcsname{0.084}
\expandafter\def\csname res:time-giant-count-trf-4096-total\endcsname{9.7}
\expandafter\def\csname res:time-giant-count-trf-512-enc\endcsname{1.3}
\expandafter\def\csname res:time-giant-count-trf-512-sim\endcsname{0.0075}
\expandafter\def\csname res:time-giant-count-trf-512-simcpu\endcsname{0.039}
\expandafter\def\csname res:time-giant-count-trf-512-total\endcsname{1.4}
\expandafter\def\csname res:time-giant-count-trf-8192-enc\endcsname{19}
\expandafter\def\csname res:time-giant-count-trf-8192-sim\endcsname{0.28}
\expandafter\def\csname res:time-giant-count-trf-8192-simcpu\endcsname{0.14}
\expandafter\def\csname res:time-giant-count-trf-8192-total\endcsname{19}
}{}

\newtheorem{theorem}{Theorem}[section]
\newtheorem{lemma}[theorem]{Lemma}
\newtheorem{proposition}[theorem]{Proposition}
\newtheorem{corollary}[theorem]{Corollary}
\newtheorem{assumption}[theorem]{Assumption}
\theoremstyle{remark}
\newtheorem{claim}[theorem]{Claim}

\newcommand{\yes}{\ding{51}}
\newcommand{\no}{\ding{55}}

\title{\texttt{fpsketch}: GPU-friendly min-max Tanimoto similarity for count fingerprints}

\author{%
  Austin Tripp \\
  \texttt{www.austintripp.ca}
}

\begin{document}

\maketitle

\begin{abstract}
Molecular fingerprints represent a molecule as a sparse, high-dimensional vector of substructures,
and are usually compared using Tanimoto similarity. For \emph{binary} fingerprints, Tanimoto similarity
can be written in terms of dot products, so all pairwise similarities can be computed with a single
matrix multiplication on a GPU. For \emph{count} fingerprints, however, the standard min-max form of
Tanimoto similarity has no such formulation, and applying the dot-product formula to counts gives a
different similarity.
In this paper we introduce \texttt{fpsketch}, which combines CountSketch with a unary encoding of counts
to map each fingerprint to a fixed-size dense vector whose dot products are unbiased estimates of the
quantities in min-max Tanimoto similarity. The error of the resulting similarities shrinks with the sketch
dimension $d$, and does not grow with the number of substructures in the fingerprint.
Experimentally, \texttt{fpsketch} lies on the Pareto front of speed and accuracy across a wide range of accuracy levels.
\texttt{fpsketch} is publicly available on
\href{https://pypi.org/project/fpsketch/}{PyPI}
and
\href{https://github.com/AustinT/fpsketch}{GitHub}.

\end{abstract}

\section{Introduction}

Molecular fingerprints are a widely-used representation of molecules for machine learning \citep{yang2022concepts}.
Almost all fingerprints are sparse high-dimensional vectors with two variants: a \emph{binary} variant
whose non-zero entries record the \emph{presence} of certain substructures,
and a \emph{count} variant which also records the number of times each substructure occurs.
Although binary fingerprints have been more popular historically,
recent work has shown that count fingerprints tend to lead to better performance in downstream tasks \citep{huber2026count}.

Fingerprints are typically compared using \emph{Tanimoto similarity},
defined as
\begin{equation}
  T(\mathbf{x}, \mathbf{y}) = \frac{\sum_i \min(x_i, y_i)}{\sum_i \max(x_i, y_i)}
  \ ,
  \qquad
  \mathbf{x},\mathbf{y}\in\mathbb{R}^D
  \ .
  \label{eq:tanimoto-minmax}
\end{equation}
Machine learning algorithms such as Gaussian processes (GPs) require large matrices of Tanimoto similarities
to be computed (e.g.\@ between every pair of molecules from the training set).
Unfortunately, the combination of sparse high-dimensional inputs
and element-wise min/max operations makes Equation~\ref{eq:tanimoto-minmax} difficult to implement efficiently on a GPU.

In this paper we describe \texttt{fpsketch}, a GPU-friendly algorithm and python package to approximate
large matrices of Tanimoto similarities.
\texttt{fpsketch} is essentially a combination of CountSketch \citep{charikar2002finding,weinberger2009featurehashing}
and a unary encoding of count fingerprints.
Compared to alternative methods for approximating Tanimoto similarities,
the key advantages of \texttt{fpsketch} are a fast computation time,
lower bias, and some differentiability with respect to feature weights.\footnote{
  Table~\ref{tab:methods} shows a more detailed comparison.
}
\texttt{fpsketch} is available as an open source python package on 
\href{https://pypi.org/project/fpsketch/}{PyPI}.

\section{Background}
\label{sec:background}

\paragraph{Compressing sparse fingerprints}
Fingerprints such as ECFP \citep{rogers2010ecfp} typically have one dimension per substructure,
making them incredibly sparse and high-dimensional.
Common practice is to compress them to a fixed lower dimension $d$ before use,
allowing the fingerprints to be stored as (GPU-friendly) dense vectors.
The most common kind of compression is \emph{folding}, which hashes substructures
into $d$ bins and sums them. Distinct substructures which share a bin are called \emph{collisions},
and collisions tend to increase Tanimoto similarity values \citep{virany2025hash}.
\emph{Sort \& slice} tries to avoid collisions by instead keeping the $d$ most frequent substructures
in a reference set and dropping the rest \citep{dablander2024sort}.
These methods are illustrated in Figure~\ref{fig:toy-example}.

\paragraph{Dot product Tanimoto}
For binary variables $x,y\in\{0, 1\}$, $\min\left(x,y\right) = xy$ and $\max\left(x, y\right)=x^2+y^2-xy$.
This allows Tanimoto similarity for binary fingerprints to be written as
\begin{equation}
  \Tdot(\mathbf{x}, \mathbf{y})
  =
  \frac
    {\mathbf{x} \cdot \mathbf{y}}
    {
      \|\mathbf{x}\|^2
      +
      \|\mathbf{y}\|^2
      -
      \mathbf{x} \cdot \mathbf{y}
    }
    \ .
  \label{eq:tanimoto-dot}
\end{equation}
Equation~\ref{eq:tanimoto-dot} is incredibly GPU-friendly: because it involves only inner products
it can be efficiently vectorized using matrix multiplication (unlike Equation~\ref{eq:tanimoto-minmax}).
However, for \emph{count} fingerprints $T(\mathbf{x},\mathbf{y}) \neq \Tdot(\mathbf{x}, \mathbf{y})$
in general. In particular, $\Tdot$ overweights higher counts, because a substructure occurring $n$
times contributes $n^2$ to the denominator of Equation~\ref{eq:tanimoto-dot} but only $n$ in Equation~\ref{eq:tanimoto-minmax}.

\section{The \texttt{fpsketch} algorithm}
\label{sec:fpsketch}

The ingredients from \S\ref{sec:background} suggest a tempting recipe for GPU-friendly
Tanimoto similarity calculation.
Assuming fingerprints $\mathbf{x}_1, \ldots, \mathbf{x}_n\in\mathbb{R}^D$,
use a fast transform function $\varphi:\mathbb{R}^D\mapsto\mathbb{R}^d$
to create dense compressed fingerprints $\mathbf{z}_i = \varphi(\mathbf{x}_i)$.
Then, use $\Tdot(\mathbf{z}_i, \mathbf{z}_j)$
as an approximation of $T(\mathbf{x}_i, \mathbf{x}_j)$.
Folding is an obvious candidate for $\varphi$ in this recipe.
Although it is fast, the resulting approximation is not very accurate,
both because hash collisions systematically increase similarity values
and because $\Tdot$ overweights larger counts for count fingerprints.

\texttt{fpsketch} is essentially a modified $\varphi$ such that the approximation
$T(\mathbf{x}_i, \mathbf{x}_j) \approx \Tdot(\mathbf{z}_i, \mathbf{z}_j)$
holds much more accurately. It combines two simple ideas to make this work:

\begin{enumerate}
  \item \textbf{Unary encoding:}
        We rewrite the input count vector as a higher dimensional binary vector,
        such that a count of $c$ becomes $c$ binary features (i.e.\@ ``first copy'', ``second copy'', $\ldots$, ``$c$th copy'').
        We call this rewrite \emph{unary encoding} (also known as \emph{thermometer encoding}), $u$.
        For substructure $i$, two molecules will share exactly $\min(x_i, y_i)$ binary features.
        Therefore $u$ preserves Tanimoto similarities
        \begin{equation*}
          T(\mathbf{x},\mathbf{y}) = T\left(u(\mathbf{x}), u(\mathbf{y})\right)
          \ .
        \end{equation*}
        Furthermore, because $u(\cdot)$ is a \emph{binary} vector,
        $\Tdot$ can be used instead of $T$ (recall equations~\ref{eq:tanimoto-minmax} and \ref{eq:tanimoto-dot} are equal for binary vectors).
        Appendix~\ref{app:unary-derivation} works through an example.
  \item \textbf{CountSketch:}
        CountSketch \citep{charikar2002finding,weinberger2009featurehashing} is essentially folding but with a random sign:
        each feature is hashed to one of $d$ bins and added, but with a random sign of $\pm 1$.
        A hash collision is then equally likely to add or cancel, unlike folding where collisions only add.
        This property allows CountSketch to be an unbiased estimator of dot products:
        \begin{equation*}
          \mathbb{E}\left[
            \mathrm{CountSketch}\left(\mathbf{x}\right)
            \cdot
            \mathrm{CountSketch}\left(\mathbf{y}\right)
          \right]
          =
          \mathbf{x} \cdot \mathbf{y}
          \ .
        \end{equation*}
\end{enumerate}

\texttt{fpsketch} is essentially\footnote{
  More precisely it concatenates $m$ independent $(d/m)$-dimensional CountSketches
  to lighten the tail of the approximation error.
  See Appendix~\ref{sec:fpsketch-appendix}
  for a more precise description of \texttt{fpsketch}.
}
$\mathbf{z}=\varphi(\mathbf{x}) = \mathrm{CountSketch}\left(u(\mathbf{x})\right)$
(see Figure~\ref{fig:unary-example} for an illustration).

\paragraph{Approximation accuracy:}
\texttt{fpsketch} achieves 
$T(\mathbf{x}_i, \mathbf{x}_j) \approx \Tdot(\mathbf{z}_i, \mathbf{z}_j)$
because the unary encoding $u(\cdot)$ allows $\Tdot$ to be substituted for $T$ \emph{exactly},
and accurately approximating dot products ensures an accurate approximation of $\Tdot$.
More precisely, to leading order in $1/d$, Tanimoto similarities estimated with a $d$-dimensional \texttt{fpsketch}
have a bias of at most $0.26/d$ and a standard deviation of at most $0.67/\sqrt{d}$
(Theorem~\ref{thm:fpsketch} and Corollary~\ref{cor:fpsketch-uniform}).
For $d=1024$ this gives a bias of at most $0.0003$ and a standard deviation of at most $0.02$: small in absolute terms.
These bounds hold for \emph{every} pair of fingerprints, regardless of how many substructures they contain.
In contrast, the bias of folding grows linearly with the number of substructures (Proposition~\ref{prop:folding}).
See Appendix~\ref{sec:fpsketch-theory} for precise statements and proofs.

\paragraph{Computational properties:}
\texttt{fpsketch} inherits the favorable computational properties of CountSketch.
Encoding a fingerprint $\mathbf{x}$ takes $O(d + m\|\mathbf{x}\|_1)$ time,
where $\|\mathbf{x}\|_1$ is the total substructure count (i.e.\@ the number of non-zeros in $u(\mathbf{x})$),
and needs only $O(d)$ memory because the sketching matrix is never stored, only recomputed from hash functions.
There is no ``fitting'' step required and no dependence on the input fingerprint dimension $D$.
See Appendix~\ref{sec:fpsketch-complexity} for details.
Also, because CountSketch is a linear map, weighting the unary-encoded features before sketching
makes \texttt{fpsketch}'s features, and the resulting similarity estimates, differentiable with respect to those weights.
This allows, for example, per-substructure or per-fingerprint-type weights in a Tanimoto kernel to be learned by gradient descent
(Appendix~\ref{sec:differentiability}).

\paragraph{Practical usage:}
\texttt{fpsketch} runs on CPU using numpy and provides only the encoding function $\varphi$.
Tanimoto similarities can be computed with a few lines of python. For example in \texttt{torch}:
\begin{pycode}
Z = torch.from_numpy(fpsketch.encode_mols(mols, dim=1024)).float().to("cuda")  # or "mps"
D = Z @ Z.T + 1e-6;  diag = D.diagonal()      # 1e-6 avoids 0/0 for all-zero sketches
K = D / (diag[:, None] + diag[None, :] - D)   # n x n, approximately min-max Tanimoto
\end{pycode}

\section{Related work}
\label{sec:related-work-main-text}

Many prior works have studied the approximation of Tanimoto similarities.
We compare them with \texttt{fpsketch} in Table~\ref{tab:methods}.
The closest methods to \texttt{fpsketch}, combining either Sort \& Slice or folding with $T$ or $\Tdot$,
all have poorer accuracy. Sort \& Slice also requires fitting to a reference dataset.
\citet{swamidass2007mathematical} propose a correction to the similarity value after folding
(``S--B correction'' in Table~\ref{tab:methods}),
but this correction is only applicable to binary fingerprints,
and the corrected similarities are not a positive definite kernel.
Weighted MinHash \citep{ioffe2010improved} and Tanimoto Random Features \citep{tripp2023tanimoto}
are both hash-based methods with similar accuracy guarantees,
but their encoding cost grows with $d$ and they are not at all differentiable with respect to feature weights.
Appendix~\ref{sec:related-work-appendix} discusses these works (and others) in more detail.

\begin{table}[h]
  \caption{
    Comparison of methods to compute Tanimoto similarity of compressed fingerprints.
    ``GPU'' means efficient on GPU; ``no fit'' means it does not require training data;
    ``PD'' means positive semi-definite kernel.
    Further details in Appendix~\ref{sec:related-work-appendix}:
    \ref{sec:related-work-appendix:criteria} explains the table criteria more precisely
    and \ref{sec:related-work:detailed-method-comparison} reviews each method in detail.
  }
  \label{tab:methods}
  \centering
  \footnotesize
  \setlength{\tabcolsep}{3.5pt}
  \begin{tabular}{lcccccccc}
    \toprule
    method 
    & counts 
    & GPU
    & consistent
    & low bias 
    & uniform acc. 
    & no fit
    & differentiable
    & PD
    \\
    \midrule
    folding + $T$
    & \yes  
    & \no 
    & \yes 
    & \no 
    & \no 
    & \yes 
    & \yes 
    & \yes 
    \\
    folding + $\Tdot$
    & \yes  
    & \yes 
    & \no 
    & \no 
    & \no 
    & \yes 
    & \yes 
    & \yes 
    \\
    Sort \& Slice + $T$
    & \yes  
    & \no 
    & \no 
    & \no 
    & \no 
    & \no 
    & \yes 
    & \yes 
    \\
    Sort \& Slice + $\Tdot$
    & \yes  
    & \yes 
    & \no 
    & \no 
    & \no 
    & \no 
    & \yes 
    & \yes 
    \\
    folding + S--B correction
    & \no  
    & \yes 
    & \yes 
    & \yes 
    & \no 
    & \yes 
    & \no 
    & \no 
    \\
    weighted MinHash
    & \yes  
    & \no 
    & \yes 
    & \yes 
    & \yes 
    & \yes 
    & \no 
    & \yes 
    \\
    Tanimoto Random Features
    & \yes  
    & \yes 
    & \yes 
    & \yes 
    & \yes 
    & \yes 
    & \no 
    & \yes 
    \\
    \midrule
    \textbf{\texttt{fpsketch}} 
    & \yes  
    & \yes 
    & \yes 
    & \yes 
    & \yes 
    & \yes 
    & \yes 
    & \yes 
    \\
    \bottomrule
  \end{tabular}
\end{table}

\section{Experiments}
\label{sec:experiments}

Here we test whether \texttt{fpsketch} does what its construction promises:
estimate $T$ accurately for fingerprints of any size, at the cost of a matrix multiplication.
Appendix~\ref{sec:experiments-appendix} gives the full protocol and many additional results.

\paragraph{Data}
All experiments use \res{n-eval} molecules sampled at random from ZINC250k \citep{gomezbombarelli2018automatic,irwin2012zinc},
plus a disjoint sample of \res{n-fit} molecules used only to fit Sort \& Slice
(Appendix~\ref{sec:expt-appendix-data}).

\paragraph{Fingerprints}
We use two count fingerprints:
ECFP4 (a standard default, with a median of \res{data-ecfp4-mediannnz} substructures and a median total count of \res{data-ecfp4-medianmass} per molecule),
and a ``giant'' fingerprint that merges ECFP12, FCFP12, atom-pair, topological-torsion and RDKit path fingerprints
(median \res{data-giant-mediannnz} substructures and total count \res{data-giant-medianmass}).
The giant fingerprint stands in for the larger fingerprints that a cheap similarity would make practical.
Binary versions of both fingerprints are studied in Appendix~\ref{sec:expt-appendix-accuracy}.

\paragraph{Baselines}
We compare \texttt{fpsketch} (the published package, $m = \res{m-default}$) with
folding (with $T$ and with $\Tdot$),
Sort \& Slice + $T$ \citep{dablander2024sort},
two weighted MinHash estimators
(MinHash over the unary encoding, labeled ``MinHash'', and ICWS \citep{ioffe2010improved}),
and Tanimoto Random Features (TRF) \citep{tripp2023tanimoto}.
For MinHash, ICWS and TRF, $d$ is the number of hash samples.
All baselines are re-implemented by the author, based on the published code but adapted for speed
(Appendix~\ref{sec:expt-appendix-implementation}).
Every randomized method is run with \res{seeds-acc} hash seeds:
we compute each metric separately for each seed and report the mean over seeds.

\begin{figure}[t]
  \centering
  \includegraphics[width=\linewidth]{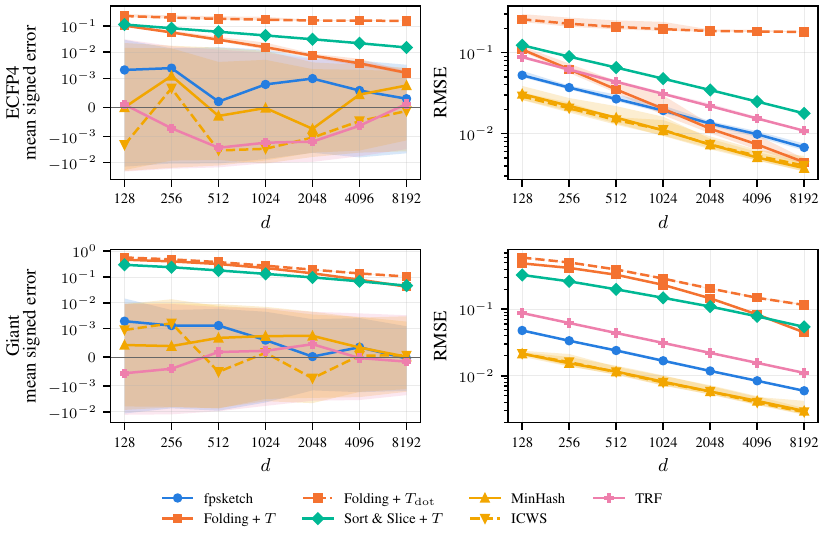}
  \caption{Accuracy of the estimated similarities of all pairs of the \res{n-eval} molecules, for count fingerprints.
  Left: mean signed error (symmetric log scale). Right: RMSE.
  Lines show the mean over seeds and bands the range over seeds.}
  \label{fig:accuracy-count}
\end{figure}

\subsection{\texttt{fpsketch} accurately estimates similarities}
\label{sec:expt-accuracy}

Figure~\ref{fig:accuracy-count} shows the mean signed error and the RMSE
of the estimated similarities of all pairs of molecules, as a function of $d$.
We highlight three findings.

\textbf{\texttt{fpsketch} has low bias.}
Its mean signed error is at most \res{acc-ecfp4-count-fpsketch-maxabsbias} (ECFP4)
and \res{acc-giant-count-fpsketch-maxabsbias} (giant) in magnitude at every $d$,
and most of this is an offset that is shared by all pairs for a given seed, rather than a bias
(Appendix~\ref{sec:expt-appendix-seeds}).
Folding and Sort \& Slice instead inflate similarities:
at $d = 128$, folding + $T$ overestimates $T$ by \res{acc-ecfp4-count-foldtmm-128-bias} on average on ECFP4
and by \res{acc-giant-count-foldtmm-128-bias} on the giant fingerprint.
Folding + $\Tdot$ computes the wrong similarity for counts, so its error does not vanish as $d$ grows.

\textbf{\texttt{fpsketch}'s accuracy does not depend on the fingerprint.}
Its RMSE falls as $1/\sqrt{d}$ and is almost the same for both fingerprints
(\res{acc-ecfp4-count-fpsketch-1024-rmse} on ECFP4 and \res{acc-giant-count-fpsketch-1024-rmse} on the giant fingerprint at $d = 1024$),
even though the giant fingerprint has \res{data-nnz-ratio} times as many substructures,
as predicted by Theorem~\ref{thm:fpsketch}.
By contrast, folding and Sort \& Slice degrade on the larger fingerprint:
on ECFP4, folding + $T$ is more accurate than \texttt{fpsketch} from $d = \res{acc-ecfp4-count-foldtmm-beats-fpsketch-from}$,
but on the giant fingerprint its RMSE at $d = 1024$ is \res{acc-giant-count-foldtmm-1024-over-fpsketch} times that of \texttt{fpsketch}
(Sort \& Slice: \res{acc-giant-count-sortslicetmm-1024-over-fpsketch} times).

\textbf{MinHash is the most accurate per sample, at a high cost.}
MinHash and ICWS have the lowest RMSE at every $d$:
\texttt{fpsketch}'s RMSE is \res{acc-giant-count-fpsketch-over-minhash-min}--\res{acc-giant-count-fpsketch-over-minhash-max} times that of MinHash
on the giant fingerprint.
TRF, which is computed from the same hash samples as MinHash, is the least accurate of the low-bias methods.
However, the next section will show that MinHash's samples are much more expensive to compute than \texttt{fpsketch}'s features.

\begin{figure}[t]
  \centering
  \includegraphics[width=\linewidth]{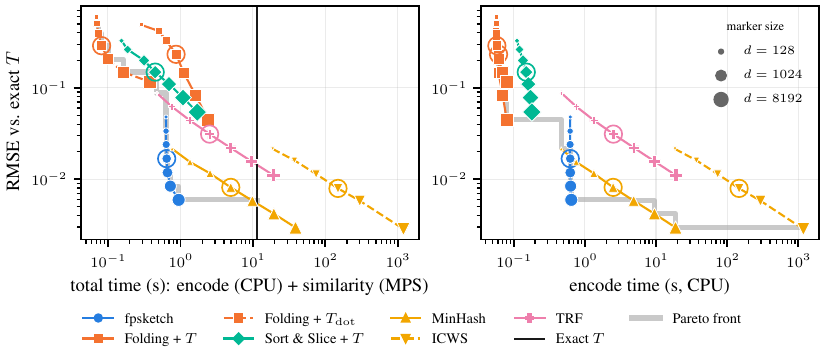}
  \caption{RMSE against run time for the \res{n-eval} molecules with the giant count fingerprint.
  Each line is one method with $d$ from 128 to 8192 (marker size grows with $d$; $d = 1024$ is circled).
  Left: total time, i.e.\@ encoding (CPU) plus similarity matrix (\res{time-device-short}).
  Right: encoding time only.
  Grey: Pareto front over all configurations. Black: time to compute exact $T$.}
  \label{fig:pareto}
\end{figure}

\subsection{\texttt{fpsketch} is fastest for its level of accuracy}
\label{sec:expt-speed}

Figure~\ref{fig:pareto} plots the RMSE of every method and $d$ against its run time
for the \res{n-eval} molecules with the giant fingerprint,
where the cost of computing similarities matters most.
Essentially three methods lie on the Pareto frontier in the left subfigure:\footnote{
  Strictly, TRF with $d = 128$ and MinHash with $K = 2048$ are also on the front,
  but only barely, and only at a single $d$ each.
}
folding + $\Tdot$ (fastest but very inaccurate),
\texttt{fpsketch} (fast and quite accurate),
and exact $T$ calculation (slow but perfect accuracy).
Computing exact $T$ takes \res{time-giant-count-exact}\,s,
whereas \texttt{fpsketch} with $d = 1024$ takes \res{time-giant-count-fpsketch-1024-total}\,s,
and this advantage grows with the number of molecules $n$
(\res{scale-500-exact-over-fpsketch} times faster for $n = \res{scale-n-min}$,
\res{scale-5000-exact-over-fpsketch} times faster for $n = \res{scale-n-max}$).
Compared to \texttt{fpsketch},
folding + $T$ and Sort \& Slice are similarly fast but much less accurate,
and TRF is less accurate and, except at small $d$, slower.
MinHash is more accurate at the same $d$, but much slower:
\texttt{fpsketch} with $d = 8192$ is about as accurate as MinHash with $K = 2048$
but takes \res{time-giant-count-fpsketch-8192-total}\,s instead of \res{time-giant-count-minhash-2048-total}\,s.

The right sub-figure shows the encoding time only, showing that \texttt{fpsketch}'s encoding
time is nearly constant in $d$, while the cost of MinHash (+ ICWS) and TRF grows linearly.
Appendix~\ref{sec:expt-appendix-timing} provides more detail,
including the encoding and similarity times separately for each fingerprint and device.

\subsection{Additional experiments}

Appendix~\ref{sec:experiments-appendix} contains many additional results.
Some highlights:
\begin{itemize}
  \item Results for binary fingerprints are similar to those for count fingerprints (\ref{sec:expt-appendix-accuracy}).
        The S--B correction is about as accurate as \texttt{fpsketch} on binary ECFP4,
        but fails on the binary giant fingerprint at small $d$, where almost every bin is occupied,
        and its similarity matrices have negative eigenvalues (\ref{sec:expt-appendix-sb}).
  \item For a fixed seed, the errors of all pairs share an offset,
        whose SD over seeds (\res{off-ecfp4-all-fpsketch-128-sd} on ECFP4 at $d = 128$) is much larger than the bias
        (\ref{sec:expt-appendix-seeds}).
        MinHash behaves the same way.
  \item The theory of Appendix~\ref{sec:fpsketch-theory} accurately predicts
        the standard deviation of \texttt{fpsketch}'s error for individual pairs of real molecules
        (median ratio of empirical to predicted SD: \res{thy-ecfp4-all-fpsketch-1024-sdratio} on ECFP4
        and \res{thy-giant-all-fpsketch-1024-sdratio} on the giant fingerprint at $d = 1024$),
        as well as the shape of its bias (Appendix~\ref{sec:expt-appendix-theory}).
  \item The number of independent sketches $m$ does not change the RMSE,
        lightens the extreme tail of the error at large $d$,
        and makes encoding linearly slower (Appendix~\ref{sec:expt-appendix-m}).
  \item In downstream GP regression and SVM classification, \texttt{fpsketch} kernels give slightly worse predictions than the exact $T$ kernel,
        and the gap shrinks with $d$ (\ref{sec:expt-appendix-downstream}).
        The gap is not smaller than for other approximations:
        MinHash and Sort \& Slice kernels lose less at the same $d$.
  \item Used as raw features in a random forest, \texttt{fpsketch} vectors perform worse than folded or Sort \& Slice counts,
        and in similarity search MinHash has the highest recall (Appendix~\ref{sec:expt-appendix-downstream}).
\end{itemize}

\section{Conclusions}

\texttt{fpsketch} does one thing: it turns min-max Tanimoto similarity of count fingerprints into a dot product.
Its estimates have low bias, their error shrinks as $1/\sqrt{d}$,
and unlike folding or Sort \& Slice, their accuracy does not depend on the size of the fingerprint.
Because the similarity matrix is a single matrix multiplication,
\texttt{fpsketch} is on the Pareto front of speed and accuracy over a wide range of $d$ (Figure~\ref{fig:pareto}).

\texttt{fpsketch} + $\Tdot$ can therefore replace exact min-max Tanimoto wherever a full similarity matrix is needed,
especially on a GPU.
However, \texttt{fpsketch} is probably \emph{not} the best choice in the following circumstances:
\begin{enumerate}
  \item If fast matrix multiplication and differentiability are not required,
        MinHash is preferable: it is more accurate at the same $d$.
        Examples of such scenarios are retrieval tasks or using fixed fingerprints on a single-threaded CPU.
  \item For regression or classification methods which use features directly,
        features from folding or Sort \& Slice perform better than features from \texttt{fpsketch}.
  \item For small fingerprints such as ECFP4 at large $d$, if the speed difference between $T$ and $\Tdot$ is not a concern,
        folding is slightly more accurate than \texttt{fpsketch}.
  \item If interpretable features are needed:
        each \texttt{fpsketch} dimension mixes many substructures with random signs,
        whereas each Sort \& Slice dimension is a single substructure.
\end{enumerate}

Within this scope, \texttt{fpsketch} makes two things practical that were previously impractical:
min-max Tanimoto kernels on fingerprints far larger than ECFP4, without the accuracy loss of folding,
and Tanimoto kernels whose per-feature weights can be learned by gradient descent
(Appendix~\ref{sec:differentiability}).
For anyone computing many Tanimoto similarities between count fingerprints,
it is a fast, accurate and simple default.

%

\bibliographystyle{plainnat}
\bibliography{references}

\clearpage
\appendix

\counterwithin{figure}{section}

\section{Detailed description of \texttt{fpsketch}}
\label{sec:fpsketch-appendix}

\texttt{fpsketch} combines a standard CountSketch with unary encoding.
A CountSketch is equivalent to a matrix multiplication with a
sparse matrix $A$ whose non-zero elements are determined by two hash functions.
It is implemented by simply iterating over the non-zero elements of an input
fingerprint $\mathbf{x}$ and using the hash functions to find the corresponding
elements of $A$.

We present two versions of the algorithm.

\subsection{Abstract algorithm}

\begin{algorithm}[H]
\caption{
  Abstract implementation of \texttt{fpsketch} with generic hash function.
}
\label{alg:fpsketch-abstract}
\begin{algorithmic}[1]
\Require sparse counts $\{(i, n_i)\}$, output size $d$, blocks $m$ (default 4)
\Require Column hash $\textproc{ColHash}$ outputting a positive integer
\Require Sign hash $\textproc{SignHash}$ outputting $\{-1, +1\}$
\State $z \gets \mathbf{0} \in \mathbb{R}^d$
\State $w \gets \lfloor d/m \rfloor$ \Comment{Standard block width}
\For{each $(i, n_i)$ with $n_i > 0$} \Comment{Iterate over features}
  \For{$r = 0, \dots, n_i - 1$} \Comment{one iteration per unary rung}
    \For{$j = 1, \dots, m$}
      \If{$j=m$}
        \State $w_j\gets w + \left(d \bmod m \right)$ \Comment{If $d$ is not divisible by $m$ add remainder to last block}
      \Else
        \State $w_j\gets w$
      \EndIf
      \State $\mathrm{col}\gets \textproc{ColHash}(j, i, r) \bmod w_j$
      \State $\sigma\gets\textproc{SignHash}(j, i, r)$
      \State $z\left[(j-1)w + \mathrm{col}\right] \gets z\left[(j-1)w + \mathrm{col}\right] + \sigma$
    \EndFor
  \EndFor
\EndFor
\State \Return $z / \sqrt{m}$
\end{algorithmic}
\end{algorithm}

\clearpage
\subsection{\texttt{fpsketch} version \texttt{0.1.0}}

Algorithm~\ref{alg:fpsketch-v010} shows the specific instantiation from
\texttt{fpsketch} version \texttt{0.1.0}.
It uses splitmix64 as both the column and sign hash functions,
with different pseudo-random block keys derived from a single input seed
with SHAKE-256.
All arithmetic is done modulo $2^{64}$.
Feature identifiers are mixed so that consecutive integer ids get spread uniformly.
These are then mixed with the block keys to make column and sign hashes independent across blocks.

The default settings are $m=4$ and $s=0$.

\begin{algorithm}[H]
\caption{
  \texttt{fpsketch} encoding.
  \textproc{Mix} is the splitmix64 hash
  and $\gamma = \texttt{0x9E3779B97F4A7C15}$ is a fixed increment constant
  from the splitmix64 algorithm.
  $\oplus$ is the bitwise XOR operator.
  Differences between this and Algorithm~\ref{alg:fpsketch-abstract}
  are highlighted in {\color{blue}blue}.
}
\label{alg:fpsketch-v010}
\begin{algorithmic}[1]
\Require sparse counts $\{(i, n_i)\}$, output size $d$, blocks $m$ (default 4)
\Require {\color{blue}seed $s$}
\State $z \gets \mathbf{0} \in \mathbb{R}^d$
\State $w \gets \lfloor d/m \rfloor$ \Comment{Standard block width}
\State {\color{blue}$(k^{\mathrm{col}}_1, k^{\mathrm{sgn}}_1, \dots, k^{\mathrm{col}}_m, k^{\mathrm{sgn}}_m) \gets \textproc{Shake256}(s)$ \Comment{$2m$ 64-bit keys}}
\For{each $(i, n_i)$ with $n_i > 0$} \Comment{Iterate over features}
  \For{$r = 0, \dots, n_i - 1$} \Comment{one iteration per unary rung}
    \State {\color{blue}$\kappa \gets \textproc{Mix}(i) + r\gamma$ \Comment{key of the $(r{+}1)$-th copy of $i$}}
    \For{$j = 1, \dots, m$}
      \If{$j=m$}
        \State $w_j\gets w + \left(d \bmod m \right)$ \Comment{If $d$ is not divisible by $m$ add remainder to last block}
      \Else
        \State $w_j\gets w$
      \EndIf
      \State $\mathrm{col}\gets {\color{blue} \textproc{Mix}(\kappa \oplus k^{\mathrm{col}}_j)} \bmod w_j$
      \State $\sigma\gets {\color{blue}+1\text{ if the first bit of }\textproc{Mix}(\kappa \oplus k^{\mathrm{sgn}}_j)\text{ is 1, else }-1}$
      \State $z\left[(j-1)w + \mathrm{col}\right] \gets z\left[(j-1)w + \mathrm{col}\right] + \sigma$
    \EndFor
  \EndFor
\EndFor
\State \Return $z / \sqrt{m}$
\end{algorithmic}
\end{algorithm}

\subsection{Computational complexity of \texttt{fpsketch}}
\label{sec:fpsketch-complexity}

Let $\|\mathbf{x}\|_1=\sum_i n_i$ denote the total count of fingerprint $\mathbf{x}$,
which is also the number of non-zero entries of its unary encoding $u(\mathbf{x})$.
In Algorithms~\ref{alg:fpsketch-abstract} and~\ref{alg:fpsketch-v010}
the body of the innermost loop runs exactly $m\|\mathbf{x}\|_1$ times
(once per block for every unary rung),
and each iteration costs $O(1)$: two hash evaluations, a modulo, and one addition.
Initializing $z$ and the final rescaling by $1/\sqrt{m}$ each touch all $d$ entries of $z$, costing $O(d)$.
Deriving the block keys (Algorithm~\ref{alg:fpsketch-v010}) costs $O(m)$,
does not depend on $\mathbf{x}$, and can be shared across all fingerprints.
Encoding a single fingerprint therefore takes
\begin{equation*}
  O\left(d + m\|\mathbf{x}\|_1\right)
\end{equation*}
time, and encoding $n$ fingerprints takes $O\left(nd + m\sum_{k=1}^n\|\mathbf{x}_k\|_1\right)$.
The $O(d)$ term is unavoidable since the output is a dense $d$-dimensional vector.
For comparison, folding a count fingerprint takes $O(d + \mathrm{nnz}(\mathbf{x}))$ time,
so \texttt{fpsketch} does a factor of $m\|\mathbf{x}\|_1/\mathrm{nnz}(\mathbf{x})$ more hashing work
(i.e.\@ $m$ times the average count of the non-zero features).

The CountSketch matrix $A$ is never materialized: its entries are recomputed from the hash functions on demand.
The memory required is therefore just $O(d)$ for the output plus $O(m)$ for the block keys,
independent of both the input dimension $D$ and the number of fingerprints.

Finally, computing the full $n\times n$ matrix of $\Tdot$ similarities from the encoded fingerprints
$Z\in\mathbb{R}^{n\times d}$ requires one matrix multiplication $ZZ^\top$, costing $O(n^2 d)$ time and $O(n^2)$ memory,
which is the same as for any other $d$-dimensional dense fingerprint.
For large $n$ this step dominates the encoding cost.

\subsection{Differentiability of \texttt{fpsketch}}
\label{sec:differentiability}

\texttt{fpsketch} has two parts:
\begin{enumerate}
  \item [(a)] \textbf{Unary encoding:}
        This is \emph{not} differentiable. Its input is a vector of integer counts
        and $u$ is not linear with respect to its inputs
        (e.g.\@ $u(2) = (1, 1)$ but $u(1) + u(1) = (2, 0)$).
  \item [(b)] \textbf{CountSketch:}
        CountSketch is a fixed linear map $\mathbf{x}\mapsto A\mathbf{x}$,
        where the non-zero entries of $A$ are determined by hash functions.
        CountSketch is therefore fully differentiable with respect to its input $\mathbf{x}$.
\end{enumerate}

This means \texttt{fpsketch} can be differentiated with respect to any parameters
introduced \emph{after} th unary encoding.
Specifically, if 
$g(\cdot\,; \theta)$ maps the unary encoding to another (sparse) vector indexed by rungs,
and is differentiable in $\theta$, then
\begin{equation*}
  \mathbf{z}_\theta(\mathbf{x}) = A\, g\big(u(\mathbf{x}); \theta\big)
\end{equation*}
is differentiable in $\theta$, and so is $\Tdot(\mathbf{z}_\theta(\mathbf{x}), \mathbf{z}_\theta(\mathbf{y}))$
(wherever its denominator is non-zero).
Because CountSketch preserves dot products in expectation, this estimates 
\begin{equation*}
  \Tdot\big(g(u(\mathbf{x}); \theta), g(u(\mathbf{y}); \theta)\big)
  \ .
\end{equation*}
For general $g$ this need not be a min-max Tanimoto similarity of anything,
but for the following simple choices it is.

\subsubsection{Per-feature weights}

Give each feature $i$ a weight $w_i \ge 0$, and let $g$ multiply every rung of feature $i$ by $\sqrt{w_i}$.
(In Algorithm~\ref{alg:fpsketch-abstract}, this means adding $\sigma \sqrt{w_i}$ instead of $\sigma$.)
Two fingerprints share $\min(x_i, y_i)$ rungs of feature $i$,
which each now contribute $w_i$ to the dot product, so
\begin{equation*}
  g(u(\mathbf{x})) \cdot g(u(\mathbf{y})) = \sum_i w_i \min(x_i, y_i),
  \qquad
  \|g(u(\mathbf{x}))\|^2 = \sum_i w_i x_i,
\end{equation*}
and $\Tdot$ of these vectors is exactly the \emph{weighted} min-max Tanimoto similarity
\begin{equation*}
  T_w(\mathbf{x}, \mathbf{y}) = \frac{\sum_i w_i \min(x_i, y_i)}{\sum_i w_i \max(x_i, y_i)} = T(w \odot \mathbf{x}, w \odot \mathbf{y}) .
\end{equation*}
\texttt{fpsketch} thus gives an estimate of $T_w$ that is differentiable with respect to $w$.
The weights must be non-negative, since a shared rung always contributes the square of its entry to the dot product.

\begin{callout}{Lack of theoretical guarantees}
  The error analysis in Appendix~\ref{sec:fpsketch-theory} is not applicable to weighted fingerprints.
  We expect analogous results hold with weight-dependent constants,
  but this paper does not investigate this further.
\end{callout}

\subsubsection{Tied weights}

A special case of per-feature weights is to tie the weights of groups of features.
For example, if $\mathbf{x}$ concatenates $K$ fingerprint types with disjoint feature identifiers (as in the giant fingerprint from \S\ref{sec:experiments}),
and every feature of type $k$ gets weight $\alpha_k$, then
\begin{equation*}
  \mathbf{z}_\alpha(\mathbf{x}) = \sum_{k=1}^K \sqrt{\alpha_k}\; \varphi\big(\mathbf{x}^{(k)}\big),
\end{equation*}
where $\varphi(\mathbf{x}^{(k)})$ is the ordinary \texttt{fpsketch} of the $k$-th fingerprint type (with the same seed).
Each molecule then needs only $K$ precomputed sketches, and the weighted sketch is a cheap linear combination of them.
This relies on the feature identifiers being disjoint: if two types shared a feature,
the sum of their sketches would not be the sketch of their sum, because $u$ is not linear.

\clearpage
\section{Theoretical properties of \texttt{fpsketch}}
\label{sec:fpsketch-theory}

This appendix theoretically analyzes the error of Tanimoto similarities computed by \texttt{fpsketch}.

\begin{enumerate}
  \item \ref{sec:theory-notation} fixes notation used throughout this section.
  \item \ref{sec:theory-fpsketch} presents the main results for \texttt{fpsketch}.
  \item \ref{sec:theory-folding} states the corresponding results for folding.
  \item \ref{sec:theory-proofs} contains all proofs.
\end{enumerate}

The key findings are:

\begin{enumerate}
  \item[a)] Tanimoto similarity estimates computed with \texttt{fpsketch}
            have a bias of $O(1/d)$ and standard deviation of $O(1/\sqrt{d})$
            (Theorem~\ref{thm:fpsketch} and Corollary~\ref{cor:fpsketch-uniform}).
  \item[b)] Folding with min-max Tanimoto has a standard deviation of the same order,
            but a bias that is always positive and
            grows linearly with the number of substructures in the fingerprints (Proposition~\ref{prop:folding}).
\end{enumerate}

\begin{callout}{Heavy AI assistance in this section}
  The remainder of this Appendix section (\S\ref{sec:fpsketch-theory})
  was primarily written with AI and human-reviewed.
  The strongest argument for the validity of the results is the experiments in Appendix~\ref{sec:expt-appendix-theory}.
\end{callout}

\begin{aiwritten}

\subsection{Setting and notation}
\label{sec:theory-notation}

\paragraph{Fingerprints and summary statistics.}
Throughout, $\mathbf{x}, \mathbf{y} \in \mathbb{Z}_{\ge 0}^D$ are two fixed count fingerprints, not both zero
(binary fingerprints are the special case $\mathbf{x}, \mathbf{y} \in \{0,1\}^D$).
As in \S\ref{sec:fpsketch} and Appendix~\ref{app:unary-derivation}, the \emph{unary encoding} $u(\mathbf{x})$ is the binary vector indexed by
\emph{rungs} $r = (i, k)$, $i \in [D]$, $k \in \{1, 2, \ldots\}$, with $u(\mathbf{x})_{(i,k)} = 1$ if $k \le x_i$ and $0$ otherwise.
All results are stated in terms of the following quantities:
\begin{align*}
  a &= \textstyle\sum_i x_i = \|u(\mathbf{x})\|^2,
  &
  b &= \textstyle\sum_i y_i = \|u(\mathbf{y})\|^2,
  &
  c &= \textstyle\sum_i \min(x_i, y_i) = u(\mathbf{x}) \cdot u(\mathbf{y}),
  \\
  U &= \textstyle\sum_i \max(x_i, y_i) = a + b - c,
  &
  T &= c / U = T(\mathbf{x}, \mathbf{y}).
\end{align*}
$U$ is the number of rungs in the union of the supports of $u(\mathbf{x})$ and $u(\mathbf{y})$.
These $U$ rungs split into $c$ rungs that are shared, $a - c$ that belong only to $\mathbf{x}$,
and $b - c$ that belong only to $\mathbf{y}$. We write the corresponding fractions as
\begin{equation*}
  T = \frac{c}{U},
  \qquad
  \pi_x = \frac{a - c}{U},
  \qquad
  \pi_y = \frac{b - c}{U},
  \qquad
  T + \pi_x + \pi_y = 1 .
\end{equation*}
The error of \texttt{fpsketch} depends on the pair only through the quantity
\begin{equation}
  \omega
  = \frac{ab - c^2}{U^2}
  = T(1 - T) + \pi_x \pi_y ,
  \label{eq:omega}
\end{equation}
where the second equality follows from substituting $a = (T + \pi_x)U$ and $b = (T + \pi_y)U$.
For folding we also need the number of distinct substructures in the pair,
$D_{xy} = |\{i : x_i + y_i > 0\}|$, and the \emph{excess} counts
\begin{equation*}
  \alpha_i = \max(x_i - y_i, 0),
  \qquad
  \beta_i = \max(y_i - x_i, 0),
  \qquad
  I = \{ i : \alpha_i > 0 \},
  \qquad
  J = \{ j : \beta_j > 0 \}.
\end{equation*}
$I$ and $J$ are the substructures that occur more often in $\mathbf{x}$ and in $\mathbf{y}$ respectively;
they are disjoint, and $\sum_i \alpha_i = a - c$, $\sum_j \beta_j = b - c$. Define
\begin{equation}
  \theta_{ij} = \min(\alpha_i, \beta_j) \quad (i \in I,\ j \in J),
  \qquad
  \Gamma_1 = \sum_{i \in I} \sum_{j \in J} \theta_{ij},
  \qquad
  \Gamma_2 = \sum_{i \in I} \sum_{j \in J} \theta_{ij}^2 .
  \label{eq:gamma}
\end{equation}
For binary fingerprints $\theta_{ij} = 1$, so $\Gamma_1 = \Gamma_2 = |I|\,|J| = (a - c)(b - c)$.

\paragraph{\texttt{fpsketch}.}
\texttt{fpsketch} with output dimension $d$ and $m$ blocks (we assume $m$ divides $d$) uses
block width $w = d/m$, and for each block $j \in [m]$ a column hash $h_j$ from rungs to $[w]$ and a sign hash $\sigma_j$ from rungs to $\{\pm 1\}$.
Block $j$ is the CountSketch matrix $S_j \in \mathbb{R}^{w \times \infty}$ with entries $(S_j)_{l, r} = \sigma_j(r)\,\1[h_j(r) = l]$, and
\begin{equation*}
  \varphi(\mathbf{x}) = \tfrac{1}{\sqrt m}\big(S_1 u(\mathbf{x}),\, \ldots,\, S_m u(\mathbf{x})\big) \in \mathbb{R}^d ,
\end{equation*}
which is what Algorithm~\ref{alg:fpsketch-abstract} computes when $m$ divides $d$
(rung $(i, k)$ corresponds to iteration $r = k - 1$ there; $u(\mathbf{x})$ is never materialized).
The same hash functions are used for every molecule.
The similarity estimate is $\Tdot$ applied to the sketches. Writing
\begin{equation*}
  X = \varphi(\mathbf{x}) \cdot \varphi(\mathbf{y}),
  \qquad
  N_x = \|\varphi(\mathbf{x})\|^2,
  \qquad
  N_y = \|\varphi(\mathbf{y})\|^2,
  \qquad
  Y = N_x + N_y - X,
\end{equation*}
the estimate is $\That = X / Y = \Tdot(\varphi(\mathbf{x}), \varphi(\mathbf{y}))$.
Since $Y = \tfrac12\big(N_x + N_y + \|\varphi(\mathbf{x}) - \varphi(\mathbf{y})\|^2\big)$, $Y = 0$ only if both sketches are zero.
This can happen (e.g.\@ two rungs of $\mathbf{x}$ canceling in the same bin), so on this event we set $\That$ to an arbitrary
fixed value in $[-1/3, 1]$; none of our results depend on this choice.

\paragraph{Folding.}
Folding with output dimension $d$ uses a hash $g : [D] \to [d]$ and maps $\mathbf{x}$ to
$F\mathbf{x} \in \mathbb{Z}_{\ge 0}^d$ with $(F\mathbf{x})_l = \sum_{i : g(i) = l} x_i$.
We analyze the folded min-max similarity $\Tfold = T(F\mathbf{x}, F\mathbf{y})$
(the dot-product variant $\Tdot(F\mathbf{x}, F\mathbf{y})$ is discussed at the end of \S\ref{sec:theory-folding}).

\paragraph{Randomness.}
All expectations, variances and probabilities are over the random hash functions, with $\mathbf{x}$ and $\mathbf{y}$ fixed.
As is standard in the analysis of hashing-based sketches, we idealize the hash functions as fully random:

\begin{assumption}[ideal hashing]
  \label{ass:ideal-hashing}
  For \texttt{fpsketch}, the values $h_j(r)$ and $\sigma_j(r)$ over all rungs $r$ and blocks $j$ are mutually independent,
  with $h_j(r)$ uniform on $[w]$ and $\sigma_j(r)$ uniform on $\{\pm 1\}$.
  For folding, the values $g(i)$ are independent and uniform on $[d]$.
\end{assumption}

In practice the hashes are deterministic functions of a seed (\S\ref{sec:fpsketch-appendix}),
so ``random'' should be read as ``over the choice of seed''.
The results describe a single pair $(\mathbf{x}, \mathbf{y})$; since every molecule is sketched with the same hash functions,
the errors of different pairs are \emph{not} independent of each other.

\subsection{Results for \texttt{fpsketch}}
\label{sec:theory-fpsketch}

The first result is exact: the sketched dot products are unbiased, and their covariances do not depend on the number of blocks $m$.

\begin{proposition}[moments of sketched dot products]
  \label{prop:moments}
  Under Assumption~\ref{ass:ideal-hashing}, for any $m$ dividing $d$,
  $\E[X] = c$, $\E[N_x] = a$, $\E[N_y] = b$, and
  \begin{align*}
    d \Var[X] &= ab + c^2 - 2c,
    &
    d \Var[N_x] &= 2a^2 - 2a,
    &
    d \Var[N_y] &= 2b^2 - 2b,
    \\
    d \Cov[N_x, N_y] &= 2c^2 - 2c,
    &
    d \Cov[X, N_x] &= 2ac - 2c,
    &
    d \Cov[X, N_y] &= 2bc - 2c.
  \end{align*}
\end{proposition}

The Tanimoto estimate $\That$ is a ratio of these dot products, so it is not exactly unbiased.
Its bias and variance are given to leading order by the following theorem.

\begin{theorem}[bias and variance of \texttt{fpsketch}]
  \label{thm:fpsketch}
  Under Assumption~\ref{ass:ideal-hashing}, $\That \in [-1/3, 1]$ always, and $\That = 1$ whenever $\mathbf{x} = \mathbf{y}$ and $\varphi(\mathbf{x}) \neq 0$.
  Furthermore, there is a constant $C_m$ depending only on $m$ such that
  \begin{align}
    \Big| \E[\That] - T - \frac{(1 - 3T)\,\omega}{d} \Big|
    &\le C_m \Big( \frac{1}{d^{3/2}} + \frac{1}{U d} \Big),
    \label{eq:fps-bias}
    \\
    \Big| \Var[\That] - \frac{(1 - T)(1 + 3T)\,\omega}{d} \Big|
    &\le C_m \Big( \frac{1}{d^{3/2}} + \frac{1}{U d} \Big),
    \label{eq:fps-var}
  \end{align}
  where $\omega = (ab - c^2)/U^2$ is defined in \eqref{eq:omega}.
\end{theorem}

In words: the leading terms are of order $1/d$, and the remainders in \eqref{eq:fps-bias}--\eqref{eq:fps-var}
are smaller than $1/d$ by a factor $O(1/\sqrt d + 1/U)$
(this does not mean the remainder is small relative to the leading term itself, which vanishes at $T = 1/3$
for the bias and as $\omega \to 0$ for both), so for large $d$ and large fingerprints,
\begin{equation*}
  \E[\That] \approx T + \frac{(1 - 3T)\,\omega}{d},
  \qquad
  \mathrm{SD}[\That] \approx \sqrt{\frac{(1 - T)(1 + 3T)\,\omega}{d}} .
\end{equation*}
Because $\omega$ is bounded, these leading terms admit bounds that hold for \emph{every} pair of fingerprints:

\begin{corollary}[uniform bounds]
  \label{cor:fpsketch-uniform}
  For every pair, $\omega \le (1 - T)(1 + 3T)/4$, with equality if and only if $a = b$. Consequently the leading terms in
  Theorem~\ref{thm:fpsketch} satisfy
  \begin{gather*}
    \frac{|1 - 3T|\,\omega}{d}
    \;\le\; \frac{(1 - T)\,|1 - 9T^2|}{4d}
    \;\le\; \frac{0.257}{d},
    \\
    \sqrt{\frac{(1 - T)(1 + 3T)\,\omega}{d}}
    \;\le\; \frac{(1 - T)(1 + 3T)}{2\sqrt d}
    \;\le\; \frac{2}{3\sqrt d},
  \end{gather*}
  and the leading bias is at most $|1 - 3T|/(2\sqrt d) \le 1/(2\sqrt d)$ times the leading standard deviation.
  The leading bias is positive for $T < 1/3$, zero at $T = 1/3$ and negative for $T > 1/3$.
\end{corollary}

\paragraph{Remarks.}
\begin{itemize}
  \item \emph{Size independence.}
        The leading terms depend on the pair only through the fractions $(T, \pi_x, \pi_y)$ (Equation~\ref{eq:omega}).
        They are unchanged if every count in both fingerprints is multiplied by the same constant, or if the fingerprints are enlarged while keeping these fractions fixed,
        and the remainder terms in Theorem~\ref{thm:fpsketch} only get smaller as $U$ grows.
        This is the precise sense in which the accuracy of \texttt{fpsketch} does not degrade for larger fingerprints.
        For example, for a typical pair of unrelated molecules ($T \approx 0.1$, $a \approx b$), the standard deviation is
        $\approx (0.9)(1.3)/(2\sqrt d) = 0.585/\sqrt d$ regardless of the fingerprint used.
  \item \emph{Why there is a bias at all.}
        The bias arises only from the nonlinearity of the ratio $X/Y$; it is $-\Cov[X - TY, Y]/U^2$ to leading order (\S\ref{sec:theory-proofs}).
        It is negligible compared to the standard deviation, so we do not attempt to correct it.
  \item \emph{The role of the blocks.}
        By Proposition~\ref{prop:moments}, the number of blocks $m$ has no effect on second moments, and therefore no effect on the leading terms of Theorem~\ref{thm:fpsketch}.
        It does affect the $O(1/(Ud))$ remainder, which comes from rare collisions between individual rungs. For example, for two disjoint one-hot
        fingerprints ($a = b = 1$, $c = 0$, $U = 2$), a direct calculation (\S\ref{sec:theory-proofs}) gives
        $\E[\That] - T = \frac{m^2}{(4m^2 - 1)\,d} + O(d^{-2})$,
        i.e.\@ $1/(3d)$ for $m = 1$ and $0.254/d$ for $m = 4$, compared to the leading term $\omega/d = 1/(4d)$.
        More generally, the blocks affect only higher-order properties of the error, such as how heavy its tails are,
        and not its bias or variance to leading order.
\end{itemize}

\subsection{Results for folding}
\label{sec:theory-folding}

The same questions can be asked of folding with min-max Tanimoto. Its behavior is qualitatively different:
its error has a deterministic sign, and its bias grows with the size of the fingerprints.

\begin{proposition}[folding with min-max Tanimoto]
  \label{prop:folding}
  Let
  \begin{equation*}
    G = \sum_{l=1}^d \min\Big( \sum_{i : g(i) = l} \alpha_i,\ \sum_{i : g(i) = l} \beta_i \Big)
  \end{equation*}
  be the excess counts of $\mathbf{x}$ and $\mathbf{y}$ that folding matches up by putting them in the same bin. Then:
  \begin{enumerate}
    \item[(a)] For every hash function $g$,
          \begin{equation*}
            \Tfold - T = \frac{(1 + T)\, G}{U - G} \;\ge\; 0,
            \qquad
            0 \le G \le U/2 .
          \end{equation*}
          In particular folding never underestimates min-max Tanimoto similarity.
    \item[(b)] Under Assumption~\ref{ass:ideal-hashing}, for every $d$,
          \begin{equation*}
            \Big(1 - \frac{D_{xy}}{d}\Big) \frac{(1 + T)\,\Gamma_1}{U d}
            \;\le\;
            \E[\Tfold] - T
            \;\le\;
            \frac{(1 + T)\,\Gamma_1}{U d}
            + (1 + T) \Big( \frac{(1 - T)^2}{2d} + \frac{2\Gamma_1^2}{U^2 d^2} \Big).
          \end{equation*}
    \item[(c)] Under Assumption~\ref{ass:ideal-hashing}, let $t_{ij} = (1 + T)\,\theta_{ij} / (U - \theta_{ij})$ for $i \in I$, $j \in J$. Then
          \begin{gather*}
            \Big| \E[\Tfold] - T - \frac{1}{d} \sum_{i \in I, j \in J} t_{ij} \Big| \le \frac{D_{xy}^4}{d^2},
            \\
            \Big| \Var[\Tfold] - \frac{1}{d} \sum_{i \in I, j \in J} t_{ij}^2 \Big| \le \frac{2 D_{xy}^4}{d^2} \quad (\text{if } d \ge D_{xy}^2).
          \end{gather*}
  \end{enumerate}
\end{proposition}

Since $t_{ij} = \frac{(1 + T) \theta_{ij}}{U} \big(1 + O(\theta_{ij}/U)\big)$ and $\theta_{ij}$ is at most the largest count difference
(usually a small integer), Proposition~\ref{prop:folding} says that, to leading order,
\begin{equation}
  \E[\Tfold] - T \approx \frac{(1 + T)\,\Gamma_1}{U d},
  \qquad
  \mathrm{SD}[\Tfold] \approx \frac{(1 + T)\sqrt{\Gamma_2}}{U \sqrt d} .
  \label{eq:folding-leading}
\end{equation}
The lower bound in (b) shows that the leading bias is accurate as soon as $D_{xy} \ll d$;
the conditions in (c) are cruder, and simply ensure that collisions between more than two substructures are rare.

\begin{corollary}[folding bias grows with fingerprint size]
  \label{cor:folding-size}
  To leading order, the bias of $\Tfold$ is at least $(1 + T)\,|I|\,|J| / (U d)$.
  For binary fingerprints,
  \begin{equation*}
    \E[\Tfold] - T \approx \frac{(1 + T)\,\pi_x \pi_y\, U}{d},
    \qquad
    \mathrm{SD}[\Tfold] \approx \frac{(1 + T)\sqrt{\pi_x \pi_y}}{\sqrt d}.
  \end{equation*}
\end{corollary}

\paragraph{Remarks.}
\begin{itemize}
  \item \emph{Comparison with \texttt{fpsketch}.}
        Both methods have a standard deviation of order $1/\sqrt d$ that depends only on the fractions $(T, \pi_x, \pi_y)$.
        The difference is the bias: for \texttt{fpsketch} it is $O(1/d)$ uniformly over all pairs (Corollary~\ref{cor:fpsketch-uniform}),
        while for folding it is proportional to $U/d$, i.e.\@ to the number of substructures per molecule divided by $d$ (Corollary~\ref{cor:folding-size}).
        This explains why folding is accurate for small fingerprints at large $d$, but inaccurate for rich fingerprints or small $d$.
  \item \emph{When is folding more accurate?}
        Folding's standard deviation is slightly \emph{smaller} than that of \texttt{fpsketch}.
        For example, for binary fingerprints with $a = b$ (so $\pi_x = \pi_y = (1 - T)/2$),
        the two are $(1 - T)(1 + T)/(2\sqrt d)$ and $(1 - T)(1 + 3T)/(2\sqrt d)$ respectively.
        Comparing mean squared errors using the leading terms, folding is more accurate for this pair exactly when
        \begin{equation*}
          d > \frac{(1 + T)^2 (1 - T)^2}{16\, T (1 + 2T)}\, U^2 ,
        \end{equation*}
        e.g.\@ $d > 0.51\, U^2$ at $T = 0.1$. The crossover dimension grows quadratically with fingerprint size.
        Since this ignores the higher-order terms, it should be read as a scaling law rather than a precise threshold.
  \item \emph{Folding with $\Tdot$.}
        For the dot-product formula on folded counts, a direct calculation gives
        $\E[F\mathbf{x} \cdot F\mathbf{y}] = \mathbf{x} \cdot \mathbf{y} + (ab - \mathbf{x} \cdot \mathbf{y})/d$ and
        $\E\|F\mathbf{x}\|^2 = \|\mathbf{x}\|^2 + (a^2 - \|\mathbf{x}\|^2)/d$.
        Therefore $\Tdot(F\mathbf{x}, F\mathbf{y})$ converges to $\Tdot(\mathbf{x}, \mathbf{y})$ as $d \to \infty$, which differs from $T(\mathbf{x}, \mathbf{y})$
        for count fingerprints by an amount that does not shrink with $d$.
        At finite $d$ it also has a collision inflation that, as for $\Tfold$, grows with the number of substructures.
\end{itemize}


\subsection{Proofs}
\label{sec:theory-proofs}

\subsubsection{Moments of the sketched dot products}

For rungs $r \neq r'$ define the collision variable
\begin{equation*}
  \xi_{r r'} = \frac{1}{m} \sum_{j=1}^m \sigma_j(r)\, \sigma_j(r')\, \1\big[h_j(r) = h_j(r')\big] .
\end{equation*}
For any vectors $\mathbf{p}, \mathbf{q}$ indexed by rungs (with finite support),
$\varphi(\mathbf{p}) \cdot \varphi(\mathbf{q}) = \frac1m \sum_j (S_j \mathbf{p}) \cdot (S_j \mathbf{q})
= \sum_{r, r'} p_r q_{r'} \frac1m \sum_j \sigma_j(r) \sigma_j(r') \1[h_j(r) = h_j(r')]$.
The terms with $r = r'$ sum to $\mathbf{p} \cdot \mathbf{q}$, so
\begin{equation}
  \varphi(\mathbf{p}) \cdot \varphi(\mathbf{q}) = \mathbf{p} \cdot \mathbf{q} + \sum_{r \neq r'} p_r q_{r'}\, \xi_{r r'} .
  \label{eq:dot-decomposition}
\end{equation}

\begin{lemma}
  \label{lem:countsketch-cov}
  Under Assumption~\ref{ass:ideal-hashing}, $\E[\xi_{rr'}] = 0$, and for $r \neq r'$, $t \neq t'$,
  $\E[\xi_{rr'} \xi_{tt'}] = 1/d$ if $\{r, r'\} = \{t, t'\}$ and $0$ otherwise.
  Consequently $\E[\varphi(\mathbf{p}) \cdot \varphi(\mathbf{q})] = \mathbf{p} \cdot \mathbf{q}$ and
  \begin{equation*}
    \Cov\big[ \varphi(\mathbf{p}) \cdot \varphi(\mathbf{q}),\ \varphi(\mathbf{v}) \cdot \varphi(\mathbf{z}) \big]
    = \frac{1}{d} \sum_{r \neq r'} p_r q_{r'} \big( v_r z_{r'} + v_{r'} z_r \big) .
  \end{equation*}
\end{lemma}

\begin{proof}
  $\E[\xi_{rr'}] = 0$ because $\sigma_j(r)$ is independent of everything else in the term and has mean zero.
  For the second moment, expand
  $\xi_{rr'}\xi_{tt'} = m^{-2} \sum_{j, j'} \sigma_j(r) \sigma_j(r') \sigma_{j'}(t) \sigma_{j'}(t') \1[h_j(r) = h_j(r')]\,\1[h_{j'}(t) = h_{j'}(t')]$.
  If $j \neq j'$, the factor $\sigma_j(r)$ appears exactly once, so the term has mean zero.
  If $j = j'$ and $\{r, r'\} \neq \{t, t'\}$, some rung appears exactly once among $r, r', t, t'$ (since $r \neq r'$ and $t \neq t'$), so again the mean is zero.
  If $j = j'$ and $\{r, r'\} = \{t, t'\}$, the signs square to one and the term has mean $\Pr[h_j(r) = h_j(r')] = 1/w = m/d$.
  Summing over the $m$ blocks gives $m^{-2} \cdot m \cdot m/d = 1/d$.
  The statements about $\varphi(\mathbf{p}) \cdot \varphi(\mathbf{q})$ follow by substituting into \eqref{eq:dot-decomposition}:
  the only surviving terms in the covariance are those with $(t, t') = (r, r')$ or $(t, t') = (r', r)$.
\end{proof}

\begin{proof}[Proof of Proposition~\ref{prop:moments}]
  Apply Lemma~\ref{lem:countsketch-cov} with $\mathbf{p}, \mathbf{q}, \mathbf{v}, \mathbf{z} \in \{u(\mathbf{x}), u(\mathbf{y})\}$.
  Write $\mathbf{p} = u(\mathbf{x})$ and $\mathbf{q} = u(\mathbf{y})$; both are binary, so $p_r^2 = p_r$, and
  $\sum_{r \neq r'} p_r q_{r'} = ab - c$, $\sum_{r \neq r'} p_r p_{r'} = a^2 - a$ and
  $\sum_{r \neq r'} (p_r q_r)(p_{r'} q_{r'}) = c^2 - c$. Then
  \begin{align*}
    d \Var[X] &= \textstyle\sum_{r \neq r'} p_r q_{r'} (p_r q_{r'} + p_{r'} q_r)
               = (ab - c) + (c^2 - c),
    \\
    d \Var[N_x] &= \textstyle\sum_{r \neq r'} p_r p_{r'} \cdot 2 p_r p_{r'} = 2(a^2 - a),
    \\
    d \Cov[N_x, N_y] &= \textstyle\sum_{r \neq r'} p_r p_{r'} \cdot 2 q_r q_{r'} = 2(c^2 - c),
    \\
    d \Cov[X, N_x] &= \textstyle\sum_{r \neq r'} p_r q_{r'} \cdot 2 p_r p_{r'} = 2 \sum_{r \neq r'} p_r (p_{r'} q_{r'}) = 2(ac - c),
  \end{align*}
  and the expressions for $N_y$ follow by symmetry.
\end{proof}

\subsubsection{Bias and variance of \texttt{fpsketch}}

Define the centered variables
\begin{equation*}
  e = Y - U,
  \qquad
  Z = X - T Y .
\end{equation*}
Since $\E[X] = c$ and $\E[Y] = a + b - c = U$, we have $\E[e] = \E[Z] = 0$ (using $c - TU = 0$), and $\That - T = Z / Y$ whenever $Y > 0$.

\begin{lemma}[second moments of $Z$ and $e$]
  \label{lem:z-moments}
  With $Q = ab - c^2 = \omega U^2$,
  \begin{gather*}
    d \Var[X] = Q + 2c^2 - 2c,
    \qquad
    d \Cov[X, Y] = 2cU - Q - 2c,
    \qquad
    d \Var[Y] = 2U^2 - 3Q - 2U,
    \\
    d \Cov[Z, e] = -(1 - 3T)\, Q,
    \qquad
    d \Var[Z] = (1 - T)(1 + 3T)\, Q - 2T(1 - T)\, U .
  \end{gather*}
\end{lemma}

\begin{proof}
  The first identity is Proposition~\ref{prop:moments} rewritten. For the second,
  $d\Cov[X, Y] = d\Cov[X, N_x] + d\Cov[X, N_y] - d\Var[X] = 2c(a + b) - ab - c^2 - 2c$,
  and substituting $a + b = U + c$ gives $2cU + c^2 - ab - 2c = 2cU - Q - 2c$. For the third,
  \begin{align*}
    d \Var[Y]
    &= d\Var[N_x] + d\Var[N_y] + d\Var[X] \\
    &\quad + 2d\Cov[N_x, N_y] - 2d\Cov[X, N_x] - 2d\Cov[X, N_y] \\
    &= 2(a^2 + b^2) + ab + 5c^2 - 4c(a + b) - 2(a + b - c) .
  \end{align*}
  Using $a + b = U + c$ and $a^2 + b^2 = (a + b)^2 - 2ab$, the quadratic part is
  $2(U + c)^2 - 3ab + 5c^2 - 4c(U + c) = 2U^2 + 3c^2 - 3ab = 2U^2 - 3Q$, and the linear part is $-2U$.
  Since $\Cov[Z, e] = \Cov[X, Y] - T \Var[Y]$, and $TU = c$,
  \begin{equation*}
    d\Cov[Z, e] = 2cU - Q - 2c - T(2U^2 - 3Q - 2U) = -Q + 3TQ .
  \end{equation*}
  Finally $\Var[Z] = \Var[X] - 2T \Cov[X, Y] + T^2 \Var[Y]$, and using $c = TU$,
  \begin{align*}
    d \Var[Z]
    &= Q + 2T^2U^2 - 2TU - 2T(2TU^2 - Q - 2TU) + T^2(2U^2 - 3Q - 2U) \\
    &= (1 + 2T - 3T^2)\, Q + (2 - 4 + 2) T^2 U^2 + (-2T + 4T^2 - 2T^2)\, U \\
    &= (1 - T)(1 + 3T)\, Q - 2T(1 - T)\, U .
  \end{align*}
\end{proof}

To control the remainder terms we need bounds on third and fourth moments.
Let $\mathcal{R}$ be the set of the $U$ rungs in the union of the supports of $u(\mathbf{x})$ and $u(\mathbf{y})$.
Call a random variable a \emph{centered form} if it can be written as
$\sum_{r \neq r' \in \mathcal{R}} B_{rr'}\, \xi_{rr'}$ with coefficients $|B_{rr'}| \le 4$.
By \eqref{eq:dot-decomposition}, $X - c$, $N_x - a$, $N_y - b$, $e$ and $Z = (X - c) - T e$ are all centered forms:
their coefficients are $p_r q_{r'}$, $p_r p_{r'}$, $q_r q_{r'}$, $p_r p_{r'} + q_r q_{r'} - p_r q_{r'}$ and $p_r q_{r'} - T(p_r p_{r'} + q_r q_{r'} - p_r q_{r'})$
(each is at most $2$ in absolute value).

\begin{lemma}[higher moments of centered forms]
  \label{lem:higher-moments}
  Under Assumption~\ref{ass:ideal-hashing}, there is a constant $C_m$ depending only on $m$ such that for any centered forms $E_1, \ldots, E_4$,
  \begin{equation*}
    \E[E_1^2] \le C_m \frac{U^2}{d},
    \qquad
    \big|\E[E_1 E_2 E_3]\big| \le C_m \frac{U^3}{d^2},
    \qquad
    \big|\E[E_1 E_2 E_3 E_4]\big| \le C_m \Big( \frac{U^4}{d^2} + \frac{U^2}{d} \Big).
  \end{equation*}
\end{lemma}

\begin{proof}
  Expanding the product of $n \in \{2, 3, 4\}$ centered forms (and each $\xi$ into its $m$ blocks) gives a sum of
  at most $(U^2 m)^n$ terms, each of the form
  $m^{-n} \prod_{t=1}^n B^{(t)} \sigma_{j_t}(r_t)\sigma_{j_t}(r'_t)\1[h_{j_t}(r_t) = h_{j_t}(r'_t)]$.
  Associate each term with the multigraph $H$ on $\mathcal{R}$ with edges $\{r_t, r'_t\}$, each labeled with its block $j_t$, and let $H_j$ be the subgraph of edges labeled $j$.
  By independence, the expectation of the sign factors is $1$ if every vertex has even degree in every $H_j$, and $0$ otherwise.
  The expectation of the indicator factors is $\prod_j w^{-\rho(H_j)}$, where $\rho(H_j)$ is the number of non-isolated vertices of $H_j$ minus its number of connected components
  (all vertices of a connected component must share a bin). Since $\rho$ is subadditive, $\sum_j \rho(H_j) \ge \rho(H)$, so each term is at most $C d^{-\rho(H)}$ with $C$ depending only on $m$.
  If every $H_j$ has only even degrees, then so does $H$. The even multigraphs with $n$ edges are:
  for $n = 2$, a doubled edge ($2$ vertices, $\rho = 1$);
  for $n = 3$, a triangle ($3$ vertices, $\rho = 2$);
  for $n = 4$, a quadrupled edge ($2$ vertices, $\rho = 1$), two doubled edges sharing a vertex ($3$ vertices, $\rho = 2$),
  two disjoint doubled edges ($4$ vertices, $\rho = 2$), or a $4$-cycle ($4$ vertices, $\rho = 3$).
  There are at most $U^v$ choices of the vertices for a graph with $v$ vertices, and the number of block labelings is at most $m^n$.
  Summing, the moments are bounded by a constant times $U^2/d$, $U^3/d^2$ and $U^2/d + U^3/d^2 + U^4/d^2 + U^4/d^3 \le 4(U^2/d + U^4/d^2)$ respectively.
\end{proof}

\begin{proof}[Proof of Theorem~\ref{thm:fpsketch}]
  \emph{Range.} Let $n = N_x + N_y$. By Cauchy--Schwarz and the AM--GM inequality, $|X| \le \sqrt{N_x N_y} \le n/2$.
  If $Y > 0$, then $\That = X/(n - X)$, which is increasing in $X$ on $[-n/2, n/2]$, with values $-1/3$ and $1$ at the endpoints.
  So $\That \in [-1/3, 1]$, and since $T \in [0, 1]$, $|\That - T| \le 4/3$.
  If $\mathbf{x} = \mathbf{y}$ then $X = N_x = N_y$, so $\That = 1$ whenever $N_x > 0$.

  \emph{Expansion.} For $Y > 0$, the identity $\frac{1}{Y} = \frac{1}{U} - \frac{e}{U^2} + \frac{e^2}{U^3} - \frac{e^3}{U^3 Y}$ gives
  \begin{equation}
    \That - T = \frac{Z}{Y} = \frac{Z}{U} - \frac{Z e}{U^2} + \frac{Z e^2}{U^3} + R_3,
    \qquad
    R_3 = -(\That - T) \frac{e^3}{U^3},
    \label{eq:expansion3}
  \end{equation}
  and similarly, stopping one term earlier,
  \begin{equation}
    \That - T = \frac{Z}{U} - \frac{Z e}{U^2} + R_2,
    \qquad
    R_2 = (\That - T) \frac{e^2}{U^2}.
    \label{eq:expansion2}
  \end{equation}
  If $Y = 0$, both sketches are zero, so $X = Z = 0$ and $e = -U$; then \eqref{eq:expansion3} and \eqref{eq:expansion2} hold with $R_3 = R_2 = \That - T$.
  In both cases $|R_3| \le \frac43 |e|^3/U^3$ and $|R_2| \le \frac43 e^2/U^2$.
  Below, $C$ denotes a constant depending only on $m$ whose value may change from line to line.
  By Lemma~\ref{lem:higher-moments} (applied to the centered forms $Z$ and $e$),
  \begin{equation*}
    \frac{\E[e^2]}{U^2} \le \frac{C}{d},
    \qquad
    \frac{\E[e^4]}{U^4},\ \frac{\E[Z^4]}{U^4} \le C\Big(\frac{1}{d^2} + \frac{1}{d U^2}\Big),
    \qquad
    \frac{|\E[Z e^2]|}{U^3},\ \frac{|\E[Z^2 e]|}{U^3} \le \frac{C}{d^2}.
  \end{equation*}

  \emph{Bias.} Taking expectations in \eqref{eq:expansion3} and using $\E[Z] = 0$ and Lemma~\ref{lem:z-moments},
  \begin{equation*}
    \E[\That] - T = -\frac{\Cov[Z, e]}{U^2} + \frac{\E[Z e^2]}{U^3} + \E[R_3]
    = \frac{(1 - 3T)\,\omega}{d} + \frac{\E[Z e^2]}{U^3} + \E[R_3] .
  \end{equation*}
  The middle term is at most $C/d^2$. For the last, by Cauchy--Schwarz,
  \begin{equation*}
    |\E[R_3]| \le \frac{4}{3} \frac{\E|e|^3}{U^3}
    \le \frac{4}{3} \sqrt{\frac{\E[e^2]}{U^2} \cdot \frac{\E[e^4]}{U^4}}
    \le C \sqrt{\frac{1}{d^3} + \frac{1}{d^2 U^2}}
    \le C \Big( \frac{1}{d^{3/2}} + \frac{1}{U d} \Big),
  \end{equation*}
  which proves \eqref{eq:fps-bias}. In particular $|\E[\That] - T| \le C/d$.

  \emph{Variance.} Squaring \eqref{eq:expansion2} and taking expectations,
  \begin{equation*}
    \E[(\That - T)^2]
    = \frac{\E[Z^2]}{U^2} - \frac{2\E[Z^2 e]}{U^3} + \frac{\E[Z^2 e^2]}{U^4}
      + 2\E\Big[\Big(\frac{Z}{U} - \frac{Z e}{U^2}\Big) R_2\Big] + \E[R_2^2] .
  \end{equation*}
  By Lemma~\ref{lem:z-moments}, the first term is $\frac{(1 - T)(1 + 3T)\omega}{d} - \frac{2T(1 - T)}{U d}$.
  The remaining terms are bounded using Lemma~\ref{lem:higher-moments}, $|R_2| \le \frac43 e^2/U^2$ and the Cauchy--Schwarz and H\"older inequalities:
  \begin{align*}
    \frac{|\E[Z^2 e]|}{U^3} &\le \frac{C}{d^2}, \\
    \frac{\E[Z^2 e^2]}{U^4} &\le \frac{\sqrt{\E[Z^4]\, \E[e^4]}}{U^4} \le C\Big(\frac{1}{d^2} + \frac{1}{d U^2}\Big), \\
    \frac{\E|Z R_2|}{U} &\le \frac43 \frac{\sqrt{\E[Z^2]\, \E[e^4]}}{U^3} \le C\Big(\frac{1}{d^{3/2}} + \frac{1}{d U}\Big), \\
    \frac{\E|Z e R_2|}{U^2} &\le \frac43 \frac{\E[Z^4]^{1/4}\, \E[e^4]^{3/4}}{U^4} \le C\Big(\frac{1}{d^2} + \frac{1}{d U^2}\Big),
  \end{align*}
  and $\E[R_2^2] \le \frac{16}{9}\E[e^4]/U^4 \le C(d^{-2} + d^{-1}U^{-2})$.
  Finally $\Var[\That] = \E[(\That - T)^2] - (\E[\That] - T)^2$ and $(\E[\That] - T)^2 \le C/d^2$.
  Collecting terms (using $d, U \ge 1$) proves \eqref{eq:fps-var}.
\end{proof}

\begin{proof}[Proof of Corollary~\ref{cor:fpsketch-uniform}]
  Since $\pi_x + \pi_y = 1 - T$, the AM--GM inequality gives $\pi_x \pi_y \le (1 - T)^2/4$, with equality if and only if $\pi_x = \pi_y$, i.e.\@ $a = b$.
  By \eqref{eq:omega}, $\omega \le T(1 - T) + (1 - T)^2/4 = (1 - T)(1 + 3T)/4$.
  Multiplying by $|1 - 3T|/d$ gives the first bound, with $(1 - 3T)(1 + 3T) = 1 - 9T^2$.
  The function $f(T) = (1 - T)|1 - 9T^2|$ is decreasing on $[0, 1/3]$ (where $f(0) = 1$), and on $[1/3, 1]$ it is maximized where
  $f'(T) = -27T^2 + 18T + 1 = 0$, i.e.\@ at $T^* = (9 + \sqrt{108})/27 \approx 0.718$, with $f(T^*) \approx 1.026$; hence $f/4 \le 0.257$.
  Similarly, $\sqrt{(1 - T)(1 + 3T)\omega/d} \le (1 - T)(1 + 3T)/(2\sqrt d)$, and $(1 - T)(1 + 3T) = 1 + 2T - 3T^2$ is maximized at $T = 1/3$ with value $4/3$.
  For the ratio,
  \begin{equation*}
    \frac{|1 - 3T|\,\omega / d}{\sqrt{(1 - T)(1 + 3T)\,\omega / d}}
    = \frac{|1 - 3T|}{\sqrt d} \sqrt{\frac{\omega}{(1 - T)(1 + 3T)}}
    \le \frac{|1 - 3T|}{2\sqrt d} .
  \end{equation*}
  The sign of the leading bias is the sign of $1 - 3T$, since $\omega \ge 0$.
\end{proof}

\begin{proof}[Calculation for disjoint one-hot fingerprints (Remark in \S\ref{sec:theory-fpsketch})]
  Let $\mathbf{x}$ and $\mathbf{y}$ each consist of a single distinct rung, so $T = 0$. In block $j$ the two rungs collide with probability $m/d$,
  and collisions in two or more blocks have probability $O(d^{-2})$. If they collide in exactly one block, $N_x = N_y = 1$ and $X = \pm 1/m$ with equal probability,
  so $\That \in \{\frac{1}{2m - 1}, -\frac{1}{2m + 1}\}$, with mean $\frac{1}{4m^2 - 1}$. If they do not collide, $\That = 0$.
  Hence $\E[\That] = m \cdot \frac{m}{d} \cdot \frac{1}{4m^2 - 1} + O(d^{-2})$.
\end{proof}

\subsubsection{Folding}

\begin{proof}[Proof of Proposition~\ref{prop:folding}]
  \emph{(a)} Write $x_i = \mu_i + \alpha_i$ and $y_i = \mu_i + \beta_i$ with $\mu_i = \min(x_i, y_i)$; for each $i$ at most one of $\alpha_i, \beta_i$ is non-zero.
  For a bin $l$ with preimage $P_l = g^{-1}(l)$,
  \begin{equation*}
    \min\big((F\mathbf{x})_l, (F\mathbf{y})_l\big) = \sum_{i \in P_l} \mu_i + \min\Big(\sum_{i \in P_l} \alpha_i,\ \sum_{i \in P_l} \beta_i\Big).
  \end{equation*}
  Summing over bins, $\sum_l \min((F\mathbf{x})_l, (F\mathbf{y})_l) = c + G$. Since $\min + \max$ equals the sum, and folding preserves the total counts $a$ and $b$,
  $\sum_l \max((F\mathbf{x})_l, (F\mathbf{y})_l) = a + b - c - G = U - G$. Therefore
  \begin{equation*}
    \Tfold - T = \frac{c + G}{U - G} - \frac{c}{U} = \frac{G (U + c)}{U (U - G)} = \frac{(1 + T)\, G}{U - G} .
  \end{equation*}
  Clearly $G \ge 0$. Also $U - G = \sum_l \max((F\mathbf{x})_l, (F\mathbf{y})_l) \ge \max(a, b) \ge (a + b)/2 \ge U/2$.

  \emph{(b)} Let $\delta_{ij} = \1[g(i) = g(j)]$ and $G_1 = \sum_{i \in I, j \in J} \theta_{ij} \delta_{ij}$. Under Assumption~\ref{ass:ideal-hashing}, $\E[G_1] = \Gamma_1/d$,
  and the $\delta_{ij}$ for distinct pairs are pairwise independent, so $\Var[G_1] = (1/d)(1 - 1/d)\Gamma_2$.
  We claim $0 \le G_1 - G$, with equality unless some bin contains three or more substructures from the support. Indeed, for a bin with preimage $P$,
  write $A_P = \sum_{i \in P} \alpha_i$ and $B_P = \sum_{j \in P} \beta_j$. Using that $\min(\cdot, \beta)$ is subadditive,
  \begin{equation*}
    \sum_{i \in P \cap I} \sum_{j \in P \cap J} \min(\alpha_i, \beta_j)
    \;\ge\; \sum_{j \in P \cap J} \min(A_P, \beta_j)
    \;\ge\; \min(A_P, B_P),
  \end{equation*}
  so each bin's contribution to $G$ is at most its contribution to $G_1$; and if the bin contains at most two substructures from the support, the two are equal.
  Hence $G_1 - G \le \sum_{i \in I, j \in J} \theta_{ij} \delta_{ij} \1[\exists\, k \neq i, j \text{ in the support with } g(k) = g(i)]$, and by a union bound
  $\E[G_1 - G] \le \Gamma_1 D_{xy} / d^2$. Thus $(1 - D_{xy}/d)\,\Gamma_1/d \le \E[G] \le \Gamma_1/d$.
  By (a), $\Tfold - T \ge (1 + T)G/U$, which gives the lower bound. For the upper bound, (a) gives
  \begin{equation*}
    \Tfold - T = \frac{(1 + T)G}{U} + \frac{(1 + T) G^2}{U(U - G)} \le \frac{(1 + T)G}{U} + \frac{2(1 + T) G^2}{U^2}.
  \end{equation*}
  Since $0 \le G \le G_1$, $\E[G^2] \le \E[G_1^2] \le \Gamma_2/d + \Gamma_1^2/d^2$, and $\Gamma_2 \le \sum_{i \in I, j \in J}\alpha_i \beta_j = (a - c)(b - c) \le (1 - T)^2 U^2 / 4$
  (using $\min(\alpha, \beta)^2 \le \alpha\beta$ and AM--GM with $(a - c) + (b - c) = (1 - T)U$). Taking expectations gives the upper bound.

  \emph{(c)} Let $\Delta = \Tfold - T \in [0, 1]$. Partition the outcomes of $g$ into: $\mathcal{E}_0$, no two substructures in the support share a bin;
  $\mathcal{E}_{ij}$, exactly one pair $\{i, j\}$ shares a bin and all others are alone; and $\mathcal{E}_{\ge 2}$, at least two pairs share a bin.
  On $\mathcal{E}_0$, $G = 0$ and $\Delta = 0$. On $\mathcal{E}_{ij}$, $G = \theta_{ij}$ if one of $i, j$ is in $I$ and the other in $J$, and $G = 0$ otherwise;
  so by (a), $\Delta = t_{ij}$ (taking $t_{ij} = 0$ for the other pairs).
  By pairwise independence of the $\delta$'s, $\Pr[\mathcal{E}_{\ge 2}] \le \binom{\binom{D_{xy}}{2}}{2} d^{-2} \le D_{xy}^4/(8d^2)$ and
  $1/d - \binom{D_{xy}}{2}/d^2 \le \Pr[\mathcal{E}_{ij}] \le 1/d$. Hence for $n \in \{1, 2\}$,
  \begin{equation*}
    \Big| \E[\Delta^n] - \frac1d \sum_{i \in I, j \in J} t_{ij}^n \Big|
    \le \binom{D_{xy}}{2}^2 \frac{1}{d^2} + \frac{D_{xy}^4}{8 d^2} \le \frac{D_{xy}^4}{2 d^2},
  \end{equation*}
  using $0 \le t_{ij} \le 1$. This gives the bias statement. For the variance, $\Var[\Delta] = \E[\Delta^2] - \E[\Delta]^2$,
  and $\E[\Delta] \le \binom{D_{xy}}{2}/d + D_{xy}^4/(2d^2) \le D_{xy}^2/d$ when $d \ge D_{xy}^2$, so $\E[\Delta]^2 \le D_{xy}^4/d^2$.
\end{proof}

\begin{proof}[Proof of Corollary~\ref{cor:folding-size}]
  Each $\theta_{ij}$ is a minimum of two positive integers, so $\theta_{ij} \ge 1$ and $\Gamma_1 \ge |I|\,|J|$; substitute into \eqref{eq:folding-leading}.
  For binary fingerprints $\theta_{ij} = 1$, so $\Gamma_1 = \Gamma_2 = |I|\,|J| = (a - c)(b - c) = \pi_x \pi_y U^2$.
\end{proof}

\begin{proof}[Calculations for the remarks on folding]
  For the comparison with \texttt{fpsketch} at $a = b$: by Corollary~\ref{cor:folding-size} with $\pi_x = \pi_y = (1 - T)/2$, folding has leading bias
  $B U / d$ with $B = (1 + T)(1 - T)^2/4$ and variance $\sigma_f^2 / d$ with $\sigma_f^2 = (1 + T)^2 (1 - T)^2/4$,
  while by Corollary~\ref{cor:fpsketch-uniform} \texttt{fpsketch} has variance $\sigma_s^2/d$ with $\sigma_s^2 = (1 - T)^2(1 + 3T)^2/4$ and negligible bias.
  Folding has the smaller mean squared error when $B^2 U^2/d^2 + \sigma_f^2/d < \sigma_s^2/d$, i.e.\@
  $d > B^2 U^2 / (\sigma_s^2 - \sigma_f^2)$, and $\sigma_s^2 - \sigma_f^2 = (1 - T)^2 T (1 + 2T)$.
  For folding with $\Tdot$: $F\mathbf{x} \cdot F\mathbf{y} = \sum_{i, j} x_i y_j \1[g(i) = g(j)]$, whose expectation is
  $\mathbf{x} \cdot \mathbf{y} + \frac1d \sum_{i \neq j} x_i y_j = \mathbf{x} \cdot \mathbf{y} + (ab - \mathbf{x} \cdot \mathbf{y})/d$; the norm is the case $\mathbf{y} = \mathbf{x}$.
\end{proof}

\end{aiwritten}

\clearpage
\section{Related work}
\label{sec:related-work-appendix}

\subsection{Broader literature review}

\paragraph{CountSketch and other sketching algorithms.}
\texttt{fpsketch} is based on CountSketch \citep{charikar2002finding,weinberger2009featurehashing}.
CountSketch itself lives on a spectrum of approximate dot-product preserving transforms of the form
$\mathbf{x}\mapsto A\mathbf{x}$, $A\in\mathbb{R}^{d\times D}$.
These transforms generally trade off accuracy\footnote{
  Most of these transforms have a similar variance (i.e.\@ similar RMSE):
  what varies is the probability of larger errors (i.e.\@ higher order moments of the error distribution).
  That is what we mean by ``accuracy'' in this paragraph.
}
and computation time via the sparsity of the
transform matrix $A$.
CountSketch, which has one non-zero element per column, is faster but among the least accurate.
Concatenating several CountSketches is a common way to get higher accuracy
with only a modest decrease in sparsity;
this has been studied under the category of sparse Johnson--Lindenstrauss constructions \citep{kane2014sparser}.
Hence \texttt{fpsketch} concatenates $m$ independent CountSketches, defaulting to $m=4$.

\paragraph{Algorithms related to folding.}
Most works use folding with no kind of correction.
\citet{swamidass2007mathematical} propose a post-hoc correction for the Tanimoto similarity
between folded binary fingerprints (see \S\ref{sec:rw:sb}).
The popular library \texttt{rdkit} \citep{landrum_rdkit}
offers a ``count simulation'' option in its fingerprints,
which return binary fingerprints whose entries indicate whether the count
for each feature has surpassed a given threshold (e.g.\@ 1, 2, 4, 8).
This is a compromise between a full unary encoding and a fully binary fingerprint,
but greatly increases the dimension $d$ required to represent $k$ unique substructures,
and does not fully capture min-max Tanimoto similarity
(for example, a molecule with 6 and 7 counts of a substructure will be represented identically).

\paragraph{Data-dependent compression.}
The idea of data-dependent compression is to use knowledge of what kinds of inputs
will be compressed to compress them more accurately.
Sort \& Slice (\S\ref{sec:rw:sortslice}) and SCISSORS (\S\ref{sec:rw:scissors})
are two examples.
The disadvantages of data-dependent approaches are that they require training data
to fit, and their performance is worse on inputs dissimilar to the training inputs.
\texttt{fpsketch} was therefore designed as a data-\emph{independent} compression
technique. It requires no training and will perform similarly on all fingerprints
(at least using ideal random hashing).

\paragraph{MinHash.}
MinHash, pioneered by \citet{broder1997resemblance} and extended to non-binary vectors
by \citet{ioffe2010improved}, is a family of data-independent hashing techniques
for estimating min-max Tanimoto similarity. They produce \emph{integer}
hashes which must be compared by equality,
and are therefore less GPU-friendly and inherently not differentiable
(more in \S\ref{sec:rw:minhash}).
Although one-hot encoding schemes like that of \citet{li2015-0bit}
exist which turn these integers into vectors,
they require an impractically high encoding dimension.
The Tanimoto random features from \citet{tripp2023tanimoto}
provide a denser encoding at the cost of higher variance (\S\ref{sec:rw:trf}).

\subsection{Comparison criteria}
\label{sec:related-work-appendix:criteria}

Here we explain the criteria from Table~\ref{tab:methods}.

\begin{itemize}
  \item \textbf{Counts:} \yes{} if applicable to count fingerprints, otherwise \no{}.
  \item \textbf{GPU:} Is computing the $n\times n$ similarity matrix efficient on GPU?
        We define \yes{} if it only involves matrix multiplications or element-wise
        transformations of $n\times n$ matrices, \emph{excluding} an initial encoding
        step.\footnote{
          We exclude the encoding step since fingerprints are initially defined on CPU,
          which typically requires the encoding to also be done on CPU.
        }
        Computations requiring other operations are marked \no{}.

        Of course, we recognize that efficiency is a continuous quantity and that our
        criteria are (to an extent) arbitrary. However, Figure~\ref{fig:timing}
        shows that the methods marked \no{} in this category do tend to be slower.
    \item \textbf{Consistent:}
        As $d\to\infty$ will the similarity estimates converge to the true Tanimoto
        similarity for any pair of fingerprints?
    \item \textbf{Low bias:}
        For moderate to high $d$, is the bias $\left|\mathbb{E}[\hat{T}] - T \right|$
        small?
        Again, this is a continuous quantity.
        We mark \no{} if the mean signed error exceeds $0.01$ at $d=1024$
        in any of the settings of Section~\ref{sec:expt-accuracy}.
        In practice the methods fall into two clearly separated groups:
        those marked \yes{} have biases of at most $0.003$ at $d=1024$,
        while those marked \no{} have biases of at least \res{acc-giant-binary-sortslicetmm-1024-bias} in at least one setting.
    \item \textbf{uniform acc. (accuracy):}
        \yes{} if, at fixed $d$, the error (bias and variance) has a bound that holds
        for every pair of fingerprints, regardless of their size or composition.
        \no{} for any method whose error can grow with the composition of the input fingerprints
        (e.g.\@ error grows as the fingerprints become larger or denser).
    \item \textbf{no fit:}
        \no{} if the method requires fitting to a training dataset.
        \yes{} for any method that does not require fitting before use.
    \item \textbf{differentiable:}
        \yes{} if the similarity estimate has a useful gradient with respect to non-negative per-feature weights
        applied to the input fingerprints (Appendix~\ref{sec:differentiability}),
        otherwise \no{}.
        By ``useful'' we mean that the gradient exists almost everywhere and is not zero almost everywhere
        (a piecewise-constant function is differentiable almost everywhere, but its gradient is useless for optimization).
        This is \emph{not} differentiability with respect to the fingerprint itself.
    \item \textbf{PD:}
        \yes{} if every matrix of pairwise similarity estimates output by the method
        is guaranteed to be positive semi-definite,
        i.e.\@ the estimated similarity is a valid (positive definite) kernel,
        otherwise \no{}.
\end{itemize}

Here are some claims that will be referenced repeatedly in the next section.
Throughout, ``positive definite'' (PD) is meant in the sense of kernels:
a similarity function is PD if every matrix of its pairwise values is positive semi-definite.

\begin{claim}
  \label{claim:t-tdot-are-pd}
  $T$ (Equation~\ref{eq:tanimoto-minmax}) is PD on non-negative vectors,
  and $\Tdot$ (Equation~\ref{eq:tanimoto-dot}) is PD on non-zero real vectors.
  Consequently, for any map $\psi$ (e.g.\@ folding),
  $(\mathbf{x}, \mathbf{y}) \mapsto T(\psi(\mathbf{x}), \psi(\mathbf{y}))$ is PD if $\psi$ outputs non-negative vectors,
  and $(\mathbf{x}, \mathbf{y}) \mapsto \Tdot(\psi(\mathbf{x}), \psi(\mathbf{y}))$ is PD if $\psi$ outputs non-zero vectors,
  because their similarity matrices are similarity matrices of $T$ (resp.\@ $\Tdot$) on the vectors $\psi(\mathbf{x}_1), \ldots, \psi(\mathbf{x}_n)$.

  \emph{Justification.}
  For $T$: consistent weighted sampling \citep{ioffe2010improved} provides a random function $s$
  such that $\Pr[s(\mathbf{x}) = s(\mathbf{y})] = T(\mathbf{x}, \mathbf{y})$ for all non-negative $\mathbf{x}, \mathbf{y}$
  (\S\ref{sec:rw:minhash}).
  For any fixed $s$, the similarity $\1[s(\mathbf{x}) = s(\mathbf{y})]$ is PD,
  since it is the dot product of one-hot encodings of $s(\mathbf{x})$ and $s(\mathbf{y})$.
  $T$ is an expectation of PD similarities, and is therefore PD.
  For $\Tdot$, see \citet[Theorem~4.1]{tripp2023tanimoto}.
\end{claim}

\begin{claim}
  \label{claim:t-not-gpu-efficient}
  For count vectors, an $n\times n$ matrix of $T$ values (Equation~\ref{eq:tanimoto-minmax})
  cannot be computed from matrix multiplications of the vectors,
  so it is \emph{not} efficient on GPU under our criterion.

  \emph{Justification.}
  The denominator is not the problem: since $\min(a, b) + \max(a, b) = a + b$,
  \begin{equation*}
    \textstyle\sum_i \max(x_i, y_i) = \|\mathbf{x}\|_1 + \|\mathbf{y}\|_1 - \sum_i \min(x_i, y_i)\ ,
  \end{equation*}
  which is an element-wise operation once the numerators are known.
  However, the matrix of numerators $\sum_i \min(x_i, y_i)$ is a ``matrix product''
  with multiplication replaced by $\min$
  (i.e.\@ a product over the $(\min, +)$ semiring instead of the usual $(\times, +)$ one).
  Standard dense linear algebra routines, and the tensor cores of modern GPUs, support only $(\times, +)$.
  A direct implementation in a standard array library (e.g.\@ broadcasting in \texttt{torch})
  materializes an $n \times n \times d$ intermediate tensor.
  Specialized kernels may exist, but they are not available in standard autodiff frameworks and cannot use tensor cores.
  For binary vectors, $\min(x_i, y_i) = x_i y_i$, so $T = \Tdot$ and this claim does not apply.%
  \footnote{
    For integer counts, the numerators \emph{can} be computed with a matrix multiplication after unary-encoding every vector,
    at the cost of increasing the dimension from $d$ to $\sum_i \max_k x_{k,i}$.
    This is the observation behind \texttt{fpsketch} (\S\ref{sec:fpsketch}),
    which additionally compresses the unary encoding back down to dimension $d$.
  }
\end{claim}

\begin{claim}
  \label{claim:tdot-is-efficient}
  $\Tdot$ (Equation~\ref{eq:tanimoto-dot}) \emph{is} efficient on GPU.

  \emph{Justification.}
  Stack the $n$ vectors as the rows of $Z \in \mathbb{R}^{n \times d}$
  and compute $G = Z Z^\top$ with one matrix multiplication.
  The numerators $\mathbf{z}_i \cdot \mathbf{z}_j$ are the entries $G_{ij}$,
  the squared norms $\|\mathbf{z}_i\|^2$ are its diagonal entries $G_{ii}$,
  and $\Tdot(\mathbf{z}_i, \mathbf{z}_j) = G_{ij} / (G_{ii} + G_{jj} - G_{ij})$
  is an element-wise (broadcast) operation on $n \times n$ matrices
  (see the code in \S\ref{sec:fpsketch}).
\end{claim}


\subsection{Detailed comparisons between \texttt{fpsketch} and similar methods}
\label{sec:related-work:detailed-method-comparison}

Here we directly compare \texttt{fpsketch} with different methods,
and explain the entries in Table~\ref{tab:methods}.

\subsubsection{Folding}
\label{sec:rw:folding}

Folding (\S\ref{sec:background}) hashes each substructure to one of $d$ bins and sums the counts in each bin.
It is essentially CountSketch without the random sign,
so colliding entries always add and never cancel.
The folded vectors can be compared with either $T$ or $\Tdot$,
giving the first two rows of Table~\ref{tab:methods}.
Regardless of the Tanimoto formula used, folding has:

\begin{itemize}
  \item \textbf{Counts:} \yes{}

  \emph{Explanation}: count fingerprints can be folded
  (each bin holds the total count of the substructures hashed to it).

  \item \textbf{Low bias:} \no{}

  \emph{Explanation}: because collisions only ever add, folding inflates similarity.
  For folding + $T$, Proposition~\ref{prop:folding}(a) shows that $\Tfold \ge T$ for \emph{every} hash function,
  and the leading-order bias is $(1 + T)\,\Gamma_1 / (U d)$ (Equation~\ref{eq:folding-leading}).
  Folding + $\Tdot$ has a similar collision inflation (remarks at the end of \S\ref{sec:theory-folding}).
  Empirically, at $d = 128$ folding has a mean error of $+\res{acc-ecfp4-binary-foldtmm-128-bias}$ on binary ECFP4 and $+\res{acc-ecfp4-count-foldtmm-128-bias}$ on count ECFP4 (with $T$),
  compared with at most \res{acc-ecfp4-count-fpsketch-maxabsbias} in magnitude for \texttt{fpsketch} at any $d$
  (Figures~\ref{fig:accuracy-count} and~\ref{fig:accuracy-binary}).

  \item \textbf{Uniform acc.:} \no{}

  \emph{Explanation}: the bias is proportional to $U / d$, i.e.\@ it grows linearly
  with the number of substructures in the fingerprints (Corollary~\ref{cor:folding-size}).

  \item \textbf{No fit:} \yes{}

  \emph{Explanation}: depends only on the hash function, which is fixed in advance.

  \item \textbf{Differentiable:} \yes{}

  \emph{Explanation}: folding is a linear map $F$,
  so weighting the features before folding gives $F(\mathbf{w} \odot \mathbf{x})$, which is linear in $\mathbf{w}$.
  $\Tdot$ of these vectors is therefore differentiable in $\mathbf{w}$,
  and so is $T$ almost everywhere (its $\min$ and $\max$ are non-differentiable only at ties).

  \item \textbf{PD:} \yes{}

  \emph{Explanation}: Claim~\ref{claim:t-tdot-are-pd}, with $\psi = F$
  (folded fingerprints are non-negative).
\end{itemize}

For folding + $T$, we have:
\begin{itemize}
  \item \textbf{GPU:} \no{}

  \emph{Explanation}: see Claim~\ref{claim:t-not-gpu-efficient}.

  \item \textbf{Consistent:} \yes{}

  \emph{Explanation}: under Assumption~\ref{ass:ideal-hashing},
  the probability that any two of the $D_{xy}$ distinct substructures of $\mathbf{x}$ and $\mathbf{y}$ share a bin
  is at most $\binom{D_{xy}}{2} / d$, which goes to 0 as $d \to \infty$.
  Without collisions, folding just relabels the non-zero coordinates, which leaves $T$ unchanged.
  Hence $\Tfold \to T$ in probability
  (Proposition~\ref{prop:folding}(c) gives the rate).
\end{itemize}

For folding + $\Tdot$, we have:
\begin{itemize}
  \item \textbf{GPU:} \yes{}

  \emph{Explanation}: see Claim~\ref{claim:tdot-is-efficient}.

  \item \textbf{Consistent:} \no{}

  \emph{Explanation}: by the same argument, $\Tdot(F\mathbf{x}, F\mathbf{y}) \to \Tdot(\mathbf{x}, \mathbf{y})$ as $d \to \infty$.
  For count fingerprints, however, $\Tdot(\mathbf{x}, \mathbf{y}) \neq T(\mathbf{x}, \mathbf{y})$ in general,
  and the difference does not depend on $d$ (remarks at the end of \S\ref{sec:theory-folding}).
  (For binary fingerprints $T = \Tdot$, so folding + $\Tdot$ is consistent.)
\end{itemize}

\paragraph{Comparison with \texttt{fpsketch}.}
Folding forces a choice between GPU efficiency (with $\Tdot$) and consistency (with $T$).
\texttt{fpsketch} gets both: the unary encoding makes $\Tdot$ equal to $T$ exactly,
and the random signs make collisions cancel on average instead of accumulating,
so its bias is $O(1/d)$ for every pair instead of $O(U/d)$.
Folding has two advantages: cheaper encoding (\S\ref{sec:fpsketch-complexity}),
and a slightly smaller variance, which makes folding + $T$ more accurate than \texttt{fpsketch}
for small fingerprints at large $d$ (remarks at the end of \S\ref{sec:theory-folding}).

\subsubsection{Sort \& Slice}
\label{sec:rw:sortslice}

Sort \& Slice \citep{dablander2024sort} counts how many molecules in a reference set contain each substructure,
keeps the $d$ most frequent substructures, and discards all others.
A fingerprint is mapped to the counts of these $d$ substructures.
As with folding, the resulting vectors can be compared with either $T$ or $\Tdot$.
Regardless of the Tanimoto formula used, Sort \& Slice has:

\begin{itemize}
  \item \textbf{Counts:} \yes{}

  \emph{Explanation}: the kept substructures retain their counts.

  \item \textbf{Low bias:} \no{}

  \emph{Explanation}: Sort \& Slice is not guaranteed to err in one direction,
  but in practice it inflates similarity, by about as much as folding on ECFP4 and somewhat less on the giant fingerprint.
  Discarding substructure $i$ from both fingerprints changes $T$ from $c / U$ to $(c - m_i) / (U - M_i)$,
  where $m_i = \min(x_i, y_i)$ and $M_i = \max(x_i, y_i)$.
  This \emph{increases} $T$ exactly when $m_i / M_i < T$,
  and in particular whenever only one of the two molecules contains substructure $i$ ($m_i = 0$).
  The discarded substructures are the rare ones,
  which are usually present in at most one of the two molecules.
  Empirically, at $d = 128$ Sort \& Slice has a mean error of $+\res{acc-ecfp4-binary-sortslicetmm-128-bias}$ (binary ECFP4), $+\res{acc-ecfp4-count-sortslicetmm-128-bias}$ (count ECFP4, with $T$)
  and $+\res{acc-giant-count-sortslicetmm-128-bias}$ (giant count fingerprint, with $T$).

  \item \textbf{Uniform acc.:} \no{}

  \emph{Explanation}: the error depends on how many of a molecule's substructures fall outside the $d$ kept ones,
  so it depends on the composition of the fingerprint relative to the reference set.
  Molecules that are unlike the reference set and large fingerprints (e.g.\@ the giant fingerprint) are affected most.
  In the extreme case, all of a molecule's substructures may be discarded.

  \item \textbf{No fit:} \no{}

  \emph{Explanation}: requires a reference set to choose the $d$ substructures.

  \item \textbf{Differentiable:} \yes{}

  \emph{Explanation}: Sort \& Slice is a coordinate projection, which is a linear map;
  see the corresponding explanation for folding (\S\ref{sec:rw:folding}).

  \item \textbf{PD:} \yes{}

  \emph{Explanation}: Claim~\ref{claim:t-tdot-are-pd}, with $\psi$ the Sort \& Slice projection.
\end{itemize}

For Sort \& Slice + $T$, we have:
\begin{itemize}
  \item \textbf{GPU:} \no{}

  \emph{Explanation}: see Claim~\ref{claim:t-not-gpu-efficient}.

  \item \textbf{Consistent:} \no{}

  \emph{Explanation}: even as $d \to \infty$, Sort \& Slice can keep only substructures that occur in the reference set.
  Any substructure of $\mathbf{x}$ or $\mathbf{y}$ that is absent from the reference set is discarded for every $d$,
  so for such pairs the estimate does not converge to $T$.
  (It is exact if $d$ is at least the number of distinct substructures in the reference set
  and every substructure of $\mathbf{x}$ and $\mathbf{y}$ occurs in it.)
\end{itemize}

For Sort \& Slice + $\Tdot$, we have:
\begin{itemize}
  \item \textbf{GPU:} \yes{}

  \emph{Explanation}: see Claim~\ref{claim:tdot-is-efficient}.

  \item \textbf{Consistent:} \no{}

  \emph{Explanation}: for the reason above, and also because even in the best case
  the estimate equals $\Tdot$ rather than $T$
  (see the corresponding explanation for folding + $\Tdot$).
\end{itemize}

\paragraph{Comparison with \texttt{fpsketch}.}
Sort \& Slice has no collisions,
and each of its output dimensions is a single substructure,
which makes its features more interpretable than those of \texttt{fpsketch}.
It was also designed to improve downstream prediction rather than to preserve similarity \citep{dablander2024sort}.
As a similarity estimator, however, it has the same trade-off between $T$ and $\Tdot$ as folding,
needs a reference set,
and permanently discards information about rare substructures.

\subsubsection{SCISSORS}
\label{sec:rw:scissors}

SCISSORS \citep{haque2010scissors} is not in Table~\ref{tab:methods},
since it is a general technique for approximating any similarity measure
rather than a fingerprint compression method.
It converts Tanimoto similarities to inner products,
eigendecomposes the inner-product matrix of a small ``basis set'' of $b$ molecules,
and embeds every other molecule by least squares from its exact similarities to the basis molecules,
so that $\Tdot$ of the embeddings approximates the original similarity.
This is essentially landmark multidimensional scaling.
If it were added to Table~\ref{tab:methods}, its entries would be:

\begin{itemize}
  \item \textbf{Counts:} \yes{}

  \emph{Explanation}: SCISSORS needs only a similarity function, so it can approximate $T$ on count fingerprints.

  \item \textbf{GPU:} \yes{}

  \emph{Explanation}: the estimates are $\Tdot$ of the embeddings (Claim~\ref{claim:tdot-is-efficient}).
  (Computing the embeddings themselves is excluded from this criterion.)

  \item \textbf{Consistent:} \no{}

  \emph{Explanation}: the embedding dimension $d$ is at most $b$,
  and the embedding of a molecule outside the basis set is a least-squares fit whose residual is generally non-zero.
  Increasing $d$ with the basis set held fixed therefore does not drive the error to zero for every pair.

  \item \textbf{Low bias:} not evaluated.

  \item \textbf{Uniform acc.:} \no{}

  \emph{Explanation}: the error is a low-rank truncation error,
  which depends on how well the basis set covers each molecule.

  \item \textbf{No fit:} \no{}

  \emph{Explanation}: requires choosing a basis set and eigendecomposing its similarity matrix.

  \item \textbf{Differentiable:} \yes{} (in principle)

  \emph{Explanation}: the embeddings are computed from exact $T$ values (differentiable almost everywhere in the weights)
  by an eigendecomposition and a least-squares solve, both of which are differentiable
  (the former when its eigenvalues are distinct).
  However, every change in the weights requires recomputing the eigendecomposition.

  \item \textbf{PD:} \yes{}

  \emph{Explanation}: Claim~\ref{claim:t-tdot-are-pd}, with $\psi$ the embedding.
\end{itemize}

\paragraph{Comparison with \texttt{fpsketch}.}
SCISSORS was designed mainly to accelerate expensive similarity measures,
where replacing quadratically many similarity evaluations with linearly many is most valuable.
For fingerprint Tanimoto, each evaluation is cheap,
and encoding a molecule with SCISSORS costs $b$ exact similarity evaluations,
compared with $O(d + m\|\mathbf{x}\|_1)$ for \texttt{fpsketch}.
SCISSORS also requires a well-chosen basis set,
and its error depends on the data,
whereas the error of \texttt{fpsketch} is a random error with a known, data-independent bound.

\subsubsection{Swamidass--Baldi correction}
\label{sec:rw:sb}

\citet{swamidass2007mathematical} correct the Tanimoto similarity between folded \emph{binary} fingerprints.
If $A_*$ on-bits are folded uniformly at random into $d$ bins,
the expected number of occupied bins is approximately $d(1 - e^{-A_*/d})$.
Inverting this gives an estimate of the number of on-bits before folding,
$\hat{A}_* = -d \log(1 - A/d)$, from the observed number $A$ of on-bits after folding.
Applying this to each fingerprint and to their bitwise OR
(folding commutes with taking the union, so the OR is the folded union)
estimates the sizes of both unfolded fingerprints and of their union.
The size of the intersection follows by inclusion--exclusion (clipped at 0),
and the corrected similarity is the ratio of the estimated intersection to the estimated union.
This method has:

\begin{itemize}
  \item \textbf{Counts:} \no{}

  \emph{Explanation}: the correction models the number of \emph{occupied} bins,
  which has no analogue for folded counts.

  \item \textbf{GPU:} \yes{}

  \emph{Explanation}: for binary vectors the intersection sizes are the entries of a matrix multiplication of the folded fingerprints,
  as in Claim~\ref{claim:tdot-is-efficient}.
  The union sizes and the corrections are then element-wise operations on $n \times n$ matrices.

  \item \textbf{Consistent:} \yes{}

  \emph{Explanation}: as $d \to \infty$ the probability of any collision goes to 0 (as for folding),
  so $A \to A_*$ in probability, and $-d \log(1 - A_*/d) = A_* + O(A_*^2 / d) \to A_*$.
  The same holds for the second fingerprint and for the union, so the corrected similarity converges to $T$.

  \item \textbf{Low bias:} \yes{}

  \emph{Explanation}: empirically, at $d = 128$ on binary ECFP4 its mean error is \res{acc-ecfp4-binary-sb-128-bias}
  (compared with \res{acc-ecfp4-binary-foldtmm-128-bias} for folding),
  and its RMSE (\res{acc-ecfp4-binary-sb-128-rmse}) matches that of \texttt{fpsketch} (\res{acc-ecfp4-binary-fpsketch-128-rmse});
  see Appendix~\ref{sec:expt-appendix-accuracy}.
  On the binary giant fingerprint at small $d$, however, it breaks down (see below).

  \item \textbf{Uniform acc.:} \no{}

  \begin{aiwritten}
  \emph{Explanation}: let $\lambda = A_*/d$ be the number of on-bits per bin.
  The number of occupied bins has variance approximately $d\,(e^{-\lambda} - (1 + \lambda) e^{-2\lambda})$,
  so by the delta method $\hat{A}_*$ has a bias of approximately $\frac{1}{2}(e^\lambda - 1 - \lambda)$
  and a standard deviation of approximately $\sqrt{d\,(e^\lambda - 1 - \lambda)}$.
  Relative to $A_* = \lambda d$, both grow with $\lambda$ (exponentially for large $\lambda$).
  Hence, at fixed $d$, the correction becomes less accurate as fingerprints get larger,
  and it is undefined once every bin is occupied ($A = d$).
  \end{aiwritten}

  \item \textbf{No fit:} \yes{}

  \emph{Explanation}: the correction is analytic.

  \item \textbf{Differentiable:} \no{}

  \emph{Explanation}: the input must be a binary vector,
  so per-feature weights are not defined.

  \item \textbf{PD:} \no{}

  \emph{Explanation}: the corrected similarity is not the similarity of any actual sets,
  so the argument of Claim~\ref{claim:t-tdot-are-pd} does not apply,
  and counterexamples exist.
  There is no $2 \times 2$ counterexample:
  every corrected value lies in $[-1, 1]$ without clipping (and in $[0, 1]$ with it),
  the diagonal is 1, and every such $2 \times 2$ matrix is PSD.
  Without clipping, 5 folded fingerprints in 100 bins whose empty bins pairwise overlap in exactly one bin
  have all off-diagonal similarities equal to $-0.301$ and a minimum eigenvalue of $-0.204$.
  With clipping (as in \citet{swamidass2007mathematical}),
  the 6 fingerprints \texttt{10101010}, \texttt{10011100}, \texttt{10101011}, \texttt{10011101}, \texttt{10011110}, \texttt{10011111}
  ($d = 8$) give a minimum eigenvalue of $-0.012$.
  On ZINC molecules ($n = \res{n-eval}$), the (clipped) corrected similarity matrices
  have negative eigenvalues for $d \le \res{eig-ecfp4-sb-maxnegd}$ on binary ECFP4
  and for $d \le \res{eig-giant-sb-maxnegd}$ on the binary giant fingerprint (Appendix~\ref{sec:expt-appendix-sb}).
\end{itemize}

\paragraph{Comparison with \texttt{fpsketch}.}
On binary fingerprints the S--B correction is about as accurate as \texttt{fpsketch} at similar cost.
However, it applies only to binary fingerprints,
its accuracy degrades as fingerprints fill up the $d$ bins,
it cannot be differentiated with respect to feature weights,
and it does not give a valid kernel.
\texttt{fpsketch} has none of these limitations.

\subsubsection{Weighted MinHash}
\label{sec:rw:minhash}

MinHash \citep{broder1997resemblance} estimates the Jaccard similarity of two sets
by the probability that they have the same minimum under a random hash function.
Consistent weighted sampling \citep{ioffe2010improved} (also called weighted MinHash)
extends this to $T$ on non-negative real vectors:
each sample $s_k(\mathbf{x})$ is an integer-valued pair (feature index, level)
such that $\Pr[s_k(\mathbf{x}) = s_k(\mathbf{y})] = T(\mathbf{x}, \mathbf{y})$.
With $d$ independent samples, $T$ is estimated by the fraction of samples that agree,
$\hat{T} = \frac{1}{d}\sum_{k=1}^d \1[s_k(\mathbf{x}) = s_k(\mathbf{y})]$.
This has:

\begin{itemize}
  \item \textbf{Counts:} \yes{}

  \emph{Explanation}: weighted MinHash accepts any non-negative vector.

  \item \textbf{GPU:} \no{}

  \emph{Explanation}: computing all $n \times n$ estimates requires counting the equal entries
  of every pair of rows of an $n \times d$ integer matrix.
  As in Claim~\ref{claim:t-not-gpu-efficient}, this replaces the $(\times, +)$ of a matrix multiplication with $(=, +)$.
  It could be made into a matrix multiplication by one-hot encoding each sample,
  but this multiplies the dimension by the number of possible sample values;
  even after reducing each sample to a few bits \citep{li2015-0bit},
  the required dimension is impractically high.
  TRF (\S\ref{sec:rw:trf}) is a cheaper way to turn the samples into vectors.

  \item \textbf{Consistent:} \yes{}

  \emph{Explanation}: $\hat{T}$ is unbiased with variance $T(1 - T)/d \to 0$,
  so it converges to $T$ in probability.

  \item \textbf{Low bias:} \yes{}

  \emph{Explanation}: $\hat{T}$ is unbiased.
  Empirically, its mean error is indistinguishable from zero (below $0.003$ in magnitude at every $K$ and in every setting).

  \item \textbf{Uniform acc.:} \yes{}

  \emph{Explanation}: the variance $T(1 - T)/d$ depends only on $T$,
  not on the size of the fingerprints or the magnitude of their counts.

  \item \textbf{No fit:} \yes{}

  \emph{Explanation}: the random variables used for sampling are independent of the data.

  \item \textbf{Differentiable:} \no{}

  \emph{Explanation}: weighted MinHash can \emph{evaluate} the weighted similarity $T(\mathbf{w} \odot \mathbf{x}, \mathbf{w} \odot \mathbf{y})$,
  but each sample $s_k(\mathbf{w} \odot \mathbf{x})$ is an $\operatorname{argmin}$ over features together with a rounded value \citep{ioffe2010improved},
  so it is piecewise constant in $\mathbf{w}$, and its gradient is zero almost everywhere.

  \item \textbf{PD:} \yes{}

  \emph{Explanation}: each term $\1[s_k(\mathbf{x}) = s_k(\mathbf{y})]$ is PD
  (as in the justification of Claim~\ref{claim:t-tdot-are-pd}),
  and an average of PD similarities is PD.
\end{itemize}

\paragraph{Comparison with \texttt{fpsketch}.}
Weighted MinHash is more accurate than \texttt{fpsketch} at equal $d$:
its RMSE is about half that of \texttt{fpsketch} in our experiments
(e.g.\@ \res{acc-ecfp4-binary-minhash-128-rmse} vs.\@ \res{acc-ecfp4-binary-fpsketch-128-rmse} at $d = 128$ on binary ECFP4;
Figures~\ref{fig:accuracy-count} and~\ref{fig:accuracy-binary}).
However, its similarity matrices are not computed with matrix multiplications,
its outputs are not differentiable with respect to feature weights,
and encoding with ICWS costs $O(d \cdot \mathrm{nnz}(\mathbf{x}))$,
compared with $O(d + m\|\mathbf{x}\|_1)$ for \texttt{fpsketch}.
Straightforward implementations pre-draw tables of random variables of size $O(dD)$,
but the randomness can be generated on the fly by hashing feature indices (as \texttt{fpsketch} does),
so we do not regard memory as an intrinsic disadvantage.
Our implementation does this to avoid excessive memory usage.

\subsubsection{Tanimoto Random Features}
\label{sec:rw:trf}

Tanimoto Random Features (TRF) \citep{tripp2023tanimoto} turn weighted MinHash samples into vectors.
Each sample is mapped through a fixed random function $\xi_k$ with values in $\{\pm 1\}$,
giving the feature vector $\mathbf{z}(\mathbf{x}) = \frac{1}{\sqrt d}\big(\xi_1(s_1(\mathbf{x})), \ldots, \xi_d(s_d(\mathbf{x}))\big)$.
In $\mathbf{z}(\mathbf{x}) \cdot \mathbf{z}(\mathbf{y})$, each matching sample contributes exactly $1/d$,
and each non-matching sample contributes $\pm 1/d$ with equal probability.
The dot product is therefore an unbiased estimate of $T$ with variance $(1 - T^2)/d$.
TRF has:

\begin{itemize}
  \item \textbf{Counts:} \yes{}

  \emph{Explanation}: inherited from weighted MinHash.

  \item \textbf{GPU:} \yes{}

  \emph{Explanation}: the estimates are plain dot products $Z Z^\top$, computed with a single matrix multiplication
  (even simpler than Claim~\ref{claim:tdot-is-efficient}).
  Computing the features themselves is part of the encoding step, which is excluded from this criterion.

  \item \textbf{Consistent:} \yes{}

  \emph{Explanation}: unbiased with variance $(1 - T^2)/d \to 0$.%
  \footnote{
    The reference code of \citet{tripp2023tanimoto} hashes each sample into 4096 bins before applying $\xi_k$,
    which adds a small bias of $(1 - T)/4096$ that does not vanish as $d \to \infty$.
    Our implementation instead hashes each sample directly to a sign, so it has no such bias.
  }

  \item \textbf{Low bias:} \yes{}

  \emph{Explanation}: unbiased (as above).

  \item \textbf{Uniform acc.:} \yes{}

  \emph{Explanation}: the variance $(1 - T^2)/d$ depends only on $T$.

  \item \textbf{No fit:} \yes{}

  \emph{Explanation}: inherited from weighted MinHash.

  \item \textbf{Differentiable:} \no{}

  \emph{Explanation}: the features are a fixed function of the weighted MinHash samples,
  so they are also piecewise constant in the feature weights.

  \item \textbf{PD:} \yes{}

  \emph{Explanation}: every matrix $Z Z^\top$ is positive semi-definite.
\end{itemize}

\paragraph{Comparison with \texttt{fpsketch}.}
Both TRF and \texttt{fpsketch} produce $d$-dimensional vectors whose similarity is computed with a matrix multiplication,
and both have errors that do not depend on fingerprint size.
However, a non-matching sample still contributes a random $\pm 1$ term to TRF's estimate,
so TRF has the larger variance:
$(1 - T^2)/d$, compared with at most $(1 - T)^2(1 + 3T)^2/(4d)$ to leading order for \texttt{fpsketch} (Corollary~\ref{cor:fpsketch-uniform}).
The ratio of the second to the first is at most $0.53$ for every $T \in [0, 1]$.
At $T = 0.1$ (plugging into the two variances) this predicts that TRF's RMSE is $1.7\times$ that of \texttt{fpsketch},
matching our measurements (e.g.\@ \res{acc-ecfp4-binary-trf-128-rmse} vs.\@ \res{acc-ecfp4-binary-fpsketch-128-rmse} at $d = 128$ on binary ECFP4,
a ratio of \res{acc-ecfp4-binary-trf-128-over-fpsketch}).
TRF's encoding also inherits the $O(d \cdot \mathrm{nnz}(\mathbf{x}))$ cost of weighted MinHash,
and its features are not differentiable with respect to feature weights.
One genuine advantage of TRF is that its kernel is a plain linear kernel in the features,
which allows weight-space GP inference in $O(nd^2)$ time.
\texttt{fpsketch}'s kernel is $\Tdot$ of the features, which is not linear,
so it still requires an $n \times n$ kernel matrix or other approximate inference approaches.

\subsubsection{\texttt{fpsketch}}
\label{sec:rw:fpsketch}

For completeness, the entries for \texttt{fpsketch} in Table~\ref{tab:methods} are justified as follows:

\begin{itemize}
  \item \textbf{Counts:} \yes{} \emph{Explanation}: via the unary encoding (\S\ref{sec:fpsketch}).
  \item \textbf{GPU:} \yes{} \emph{Explanation}: estimates are $\Tdot$ of the sketches (Claim~\ref{claim:tdot-is-efficient}).
  \item \textbf{Consistent:} \yes{} \emph{Explanation}: the bias is $O(1/d)$ and the variance is $O(1/d)$ (Theorem~\ref{thm:fpsketch}),
        so the mean squared error goes to 0, and the estimate converges to $T$ in probability.
  \item \textbf{Low bias:} \yes{} \emph{Explanation}: the leading bias is at most $0.26/d$ (Corollary~\ref{cor:fpsketch-uniform});
        empirically, its mean error is at most $0.003$ in magnitude at $d = 128$ in all four of our settings.
  \item \textbf{Uniform acc.:} \yes{} \emph{Explanation}: the bounds of Corollary~\ref{cor:fpsketch-uniform} hold for every pair of fingerprints.
  \item \textbf{No fit:} \yes{} \emph{Explanation}: depends only on the hash functions.
  \item \textbf{Differentiable:} \yes{} \emph{Explanation}: CountSketch is linear, so per-feature weights applied after the unary encoding
        give estimates that are differentiable in the weights (Appendix~\ref{sec:differentiability}).
  \item \textbf{PD:} \yes{} \emph{Explanation}: Claim~\ref{claim:t-tdot-are-pd}, with $\psi = \varphi$.
        This requires $\Tdot$ to be PD on vectors with negative entries, since sketches have negative entries.
\end{itemize}

\clearpage
\section{Experimental details and additional results}
\label{sec:experiments-appendix}

\subsection{Implementation notes}
\label{sec:expt-appendix-implementation}

Code for the experiments in this paper is available here:

\begin{center}
 \url{https://github.com/AustinT/fpsketch-workshop-paper-2026}
\end{center}

We assume sufficiently interested readers can look at the code directly to answer questions.
This section will focus on \emph{explaining} non-trivial design decisions.

\paragraph{Reproducibility}
All raw experiment results are included alongside the code as CSV files,
along with information to rebuild the python environment and re-run the code.
Every figure, table and number in \S\ref{sec:experiments} and this appendix is generated from these CSV files
(by \texttt{make\_figures.py} and \texttt{make\_numbers.py}).
The hardware and software versions used are given in Table~\ref{tab:hardware}.

\begin{table}[htb]
  \centering
  \caption{Hardware and software used for all experiments (recorded automatically by the experiment scripts).}
  \label{tab:hardware}
  \footnotesize
  \begin{tabular}{ll}
\toprule
platform & \texttt{macOS-26.7.3-arm64-arm-64bit} \\
machine & \texttt{arm64} \\
cpu & \texttt{Apple M1 Pro} \\
cpu count & \texttt{8} \\
python & \texttt{3.12.13} \\
numpy & \texttt{2.5.2} \\
scipy & \texttt{1.18.1} \\
torch & \texttt{2.15.0} \\
numba & \texttt{0.68.1} \\
torch threads & \texttt{6} \\
rdkit & \texttt{2026.03.5} \\
fpsketch & \texttt{0.1.0} \\
mps available & \texttt{True} \\
ram gb & \texttt{16} \\
model & \texttt{MacBookPro18,3} \\
\bottomrule
\end{tabular}

\end{table}

\paragraph{Baselines}
Official published code for many baselines exists.
However, much of this code was not optimized for speed.
For a more honest comparison, we made a good-faith reimplementation of the baseline methods
focusing on speed and consistent design decisions between each method. Some notable changes include:
\begin{itemize}
  \item For ICWS \citep{ioffe2010improved}, random numbers are generated dynamically
        with hash functions instead of pre-drawing $O(dD)$ random numbers
        (which would require an unrealistic amount of memory).
        This also allowed us to skip the dimensionality reduction to $d=4096$
        done internally in the code of \citet{tripp2023tanimoto}.
  \item For integer counts, a MinHash over the unary encoding estimates the same quantity as ICWS
        (a sample is a match with probability $T$), and we found it to be faster.
        We report both, labeled ``MinHash'' and ``ICWS''.
        ICWS could also be applied to non-integer inputs.
  \item TRF is computed from the MinHash samples (one random sign per sample),
        so its encoding cost is that of MinHash.
  \item MinHash and ICWS samples are stored as full 64-bit values,
        and similarities are computed by comparing them in row blocks with \texttt{torch} (no $b$-bit truncation).
  \item For folding + $T$ and Sort \& Slice + $T$, the similarity matrix is computed with whichever is faster
        of a row-blocked element-wise minimum and a matrix multiplication of the unary-encoded compressed counts.
  \item Exact $T$ is computed as the sparse matrix product of the explicit unary encodings
        (\texttt{scipy}, single-threaded, in row blocks).
\end{itemize}

\paragraph{Protocol}
The following choices are shared by all experiments unless stated otherwise.
\begin{itemize}
  \item \textbf{Data.} One random split of ZINC250k (fixed seed) into
        \res{n-eval} molecules used for evaluation,
        \res{n-fit} molecules used only to fit Sort \& Slice,
        and \res{n-extra} molecules used as queries in the retrieval experiment.
        Since accuracy metrics average over pairs, their expected value does not depend on the number of molecules.
  \item \textbf{Fingerprints.} ECFP4 and the giant fingerprint (Appendix~\ref{sec:expt-appendix-data}),
        each as counts and as binary.
  \item \textbf{Dimensions.} $d \in \{128, 256, \ldots, 8192\}$.
        For MinHash, ICWS and TRF, $d$ is the number of samples $K$.
        The $K$ samples of MinHash are independent, so a single signature with $K = 8192$
        gives the signatures for all smaller $K$ as its first $K$ columns;
        we use this for accuracy, but encode each $K$ separately for timing.
  \item \textbf{Seeds.} \res{seeds-acc} hash seeds for accuracy, \res{seeds-downstream} for downstream tasks.
        Every metric is computed per seed and then averaged;
        figures show the mean over seeds as a line and the range over seeds as a band.
        Errors are never pooled across seeds, because each seed has its own offset (Appendix~\ref{sec:expt-appendix-seeds}).
        Sort \& Slice has no seed.
  \item \textbf{Metrics.} For each fingerprint, method, $d$ and seed, one script computes the mean signed error, RMSE,
        error percentiles, the relative spectral norm error,
        and (for binary fingerprints) the smallest eigenvalue of the similarity matrix,
        and writes one row of a CSV file.
  \item \textbf{Timing.} Seed 0 only, since run time does not depend on the seed.
        Each time is the minimum over up to 3 repeats (a single run if it takes more than 3\,s),
        with device synchronization for GPU timings.
        Steps shared by all methods (RDKit fingerprint generation, conversion to sparse arrays) are excluded.
        Encoding runs on CPU; similarities on CPU (all cores) and, where available, the GPU.
\end{itemize}

\FloatBarrier
\subsection{Dataset and fingerprints}
\label{sec:expt-appendix-data}

\begin{figure}[htb]
  \centering
  \includegraphics[width=\linewidth]{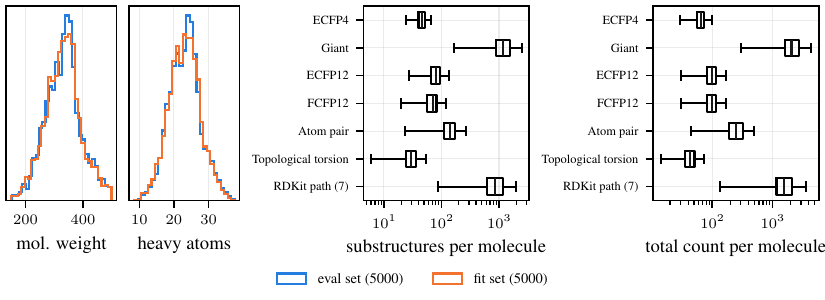}
  \caption{Left: molecular weight and number of heavy atoms in the evaluation and fitting sets.
  Right: substructures per molecule (non-zero entries) and total count per molecule for ECFP4, the giant fingerprint,
  and each component of the giant fingerprint (boxes: quartiles; whiskers: 1.5 IQR).}
  \label{fig:dataset}
\end{figure}

\begin{figure}[htb]
  \centering
  \includegraphics[width=0.8\linewidth]{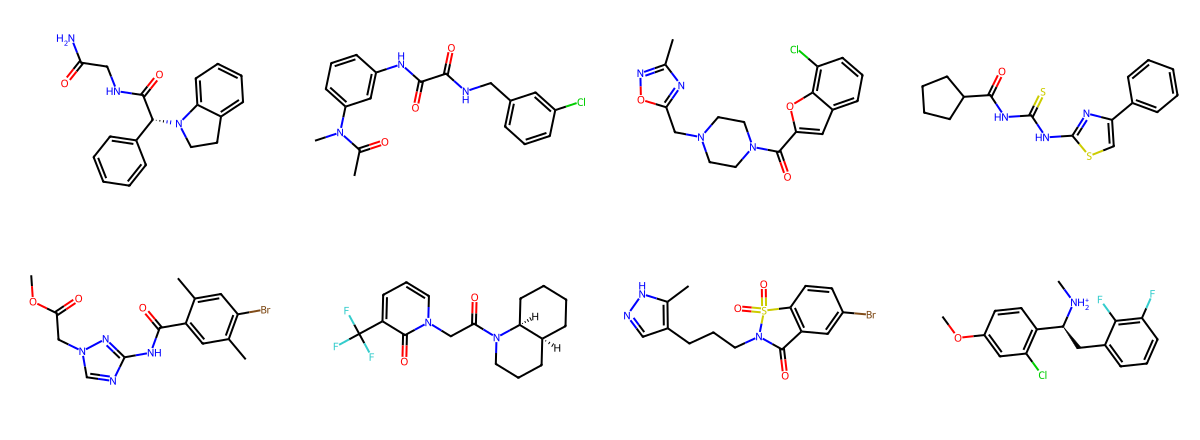}
  \caption{Example molecules from the evaluation set.}
  \label{fig:dataset-examples}
\end{figure}

Figure~\ref{fig:dataset} shows that the evaluation and fitting sets have the same distribution of molecular weight and size,
and the number of substructures and total count per molecule for every fingerprint.
Table~\ref{tab:dataset} summarizes each fingerprint, and Figure~\ref{fig:dataset-examples} shows example molecules.

The giant fingerprint concatenates the ECFP12, FCFP12 (radius 6), atom-pair, topological-torsion
and RDKit path fingerprints (maximum path length 7), all count fingerprints from RDKit.
Substructure identifiers are hashed together with the identity of the fingerprint they come from,
so that identifiers from different fingerprints never coincide.
It has \res{data-nnz-ratio} times as many substructures per molecule as ECFP4 (median),
and \res{data-path-mass-share} of its total count comes from the RDKit path fingerprint.
We used radius 6 because the number of distinct Morgan substructures almost stops growing at that radius
(Table~\ref{tab:dataset-radius}).
We did not include chiral ECFP12 since it is almost a duplicate of ECFP12
(160 new feature-presence patterns over 1000 molecules, compared with 16\,788 for the RDKit path fingerprint).

\begin{table}[htb]
  \centering
  \caption{Fingerprint statistics over the \res{n-eval} evaluation molecules.
  ``nnz'': number of distinct substructures in a molecule. ``Total count'': sum of the counts.}
  \label{tab:dataset}
  \footnotesize
  \begin{tabular}{lrrrr}
\toprule
fingerprint & median nnz & median total count & max count & unique substructures \\
\midrule
ECFP4 & 46 & 66 & 16 & 25\,699 \\
Giant & 1\,178 & 2\,080 & 262 & 703\,387 \\
\quad ECFP12 & 81 & 101 & 16 & 165\,294 \\
\quad FCFP12 & 71 & 101 & 26 & 128\,207 \\
\quad Atom pair & 142 & 253 & 25 & 4\,868 \\
\quad Topological torsion & 30 & 43 & 18 & 3\,607 \\
\quad RDKit path (7) & 846 & 1\,580 & 262 & 401\,411 \\
\bottomrule
\end{tabular}

\end{table}

\begin{table}[htb]
  \centering
  \caption{Morgan (ECFP) count fingerprints of the evaluation molecules by radius:
  median substructures per molecule and distinct substructures over all molecules.}
  \label{tab:dataset-radius}
  \footnotesize
  \begin{tabular}{rrr}
\toprule
radius & median nnz & unique substructures \\
\midrule
1 & 28 & 2\,695 \\
2 & 46 & 25\,699 \\
3 & 61 & 72\,743 \\
4 & 70 & 115\,199 \\
5 & 77 & 146\,107 \\
6 & 81 & 165\,294 \\
7 & 83 & 174\,768 \\
8 & 83 & 178\,028 \\
\bottomrule
\end{tabular}

\end{table}

\FloatBarrier
\subsection{Additional accuracy results}
\label{sec:expt-appendix-accuracy}

Here we follow up from \S\ref{sec:expt-accuracy} and provide additional results.

\begin{figure}[htb]
  \centering
  \includegraphics[width=\linewidth]{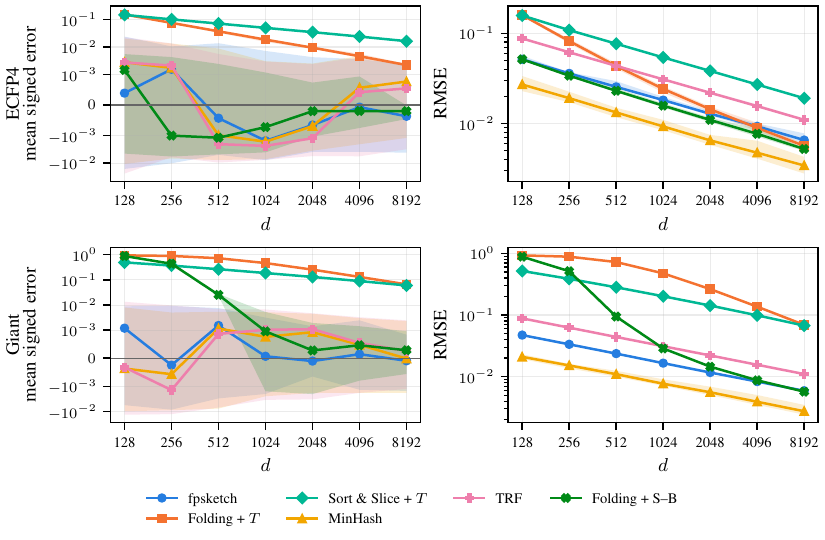}
  \caption{As Figure~\ref{fig:accuracy-count}, for binary fingerprints. ``Folding + S--B'': the S--B correction.}
  \label{fig:accuracy-binary}
\end{figure}

\paragraph{Binary fingerprints}
Figure~\ref{fig:accuracy-binary} repeats Figure~\ref{fig:accuracy-count} for binary fingerprints,
including the S--B correction \citep{swamidass2007mathematical} applied to folded fingerprints.
Folding + $T$ and folding + $\Tdot$ are identical for binary fingerprints, so only one is shown.
The results are similar to those for counts:
\texttt{fpsketch}'s RMSE at $d = 1024$ is \res{acc-ecfp4-binary-fpsketch-1024-rmse} (ECFP4) and \res{acc-giant-binary-fpsketch-1024-rmse} (giant).
The S--B correction is about as accurate as \texttt{fpsketch} on binary ECFP4
(RMSE \res{acc-ecfp4-binary-sb-1024-rmse} at $d = 1024$).
On the binary giant fingerprint, however, molecules have more substructures than there are bins for small $d$,
so almost every bin is occupied and the correction breaks down
(RMSE \res{acc-giant-binary-sb-128-rmse} at $d = 128$ and \res{acc-giant-binary-sb-1024-rmse} at $d = 1024$),
as predicted in \S\ref{sec:rw:sb}.

\begin{figure}[htb]
  \centering
  \includegraphics[width=\linewidth]{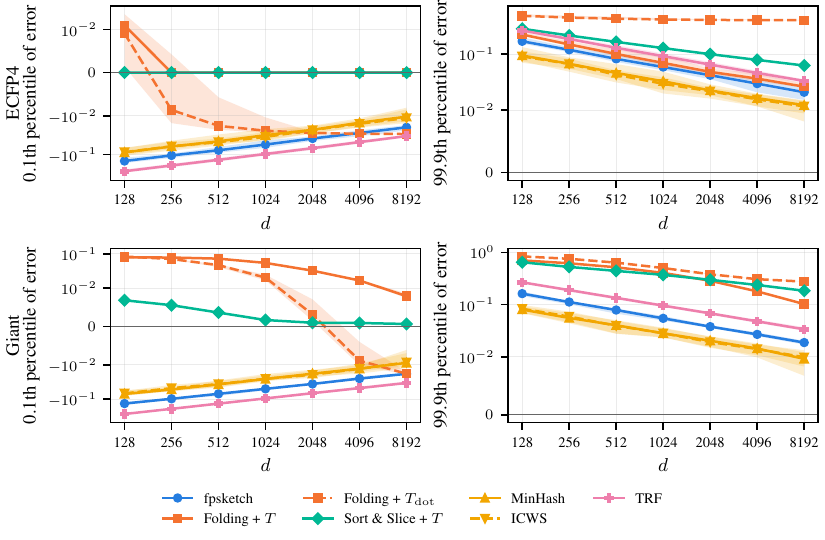}
  \caption{0.1th (left) and 99.9th (right) percentiles of the error over all pairs, count fingerprints (symmetric log scale).}
  \label{fig:tails}
\end{figure}

\paragraph{Error tails}
Figure~\ref{fig:tails} shows the 0.1th and 99.9th percentiles of the error over all pairs.
\texttt{fpsketch}'s errors are symmetric and shrink with $d$
(\res{acc-giant-count-fpsketch-1024-q001} and \res{acc-giant-count-fpsketch-1024-q999} on the giant fingerprint at $d = 1024$).
Folding's errors are one-sided: on the giant fingerprint, even the 0.1th percentile is positive at most $d$
(\res{acc-giant-count-foldtmm-1024-q001} at $d = 1024$), i.e.\@ almost every pair is overestimated.

\begin{figure}[htb]
  \centering
  \includegraphics[width=\linewidth]{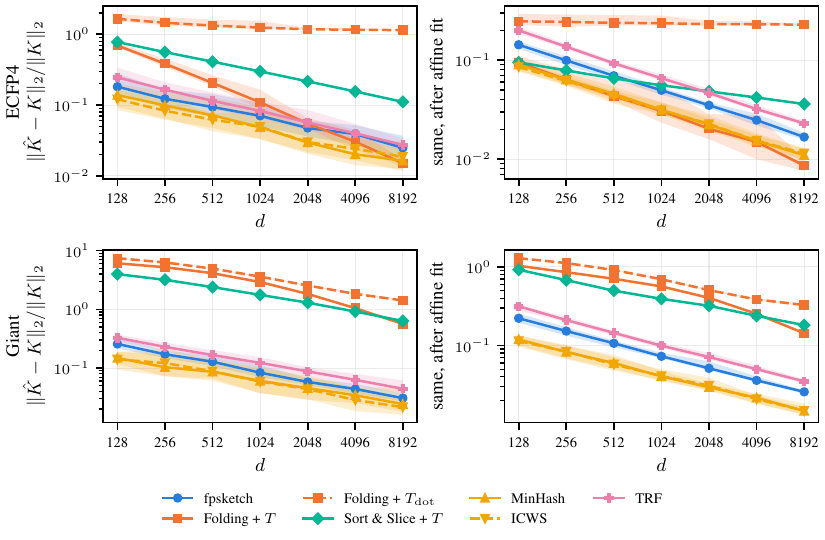}
  \caption{Relative spectral norm error of the similarity matrix, count fingerprints:
  as computed (left) and after removing the best affine fit $\alpha + \beta T$ (right).}
  \label{fig:spectral}
\end{figure}

\paragraph{Matrix-level error}
Figure~\ref{fig:spectral} shows the spectral norm of the error of the whole similarity matrix,
relative to the spectral norm of the exact matrix.
A constant offset of every entry contributes about $n$ times the offset to the spectral norm,
so this metric is dominated by the inflation of folding and Sort \& Slice.
Since methods like GPs can absorb a constant offset and scaling,
the right column shows the same metric after subtracting the best affine fit $\alpha + \beta T$.
On the giant fingerprint, \texttt{fpsketch}'s relative error at $d = 1024$ is
\res{acc-giant-count-fpsketch-1024-spec} (\res{acc-giant-count-fpsketch-1024-specaff} after the affine fit),
compared with \res{acc-giant-count-foldtmm-1024-spec} (\res{acc-giant-count-foldtmm-1024-specaff}) for folding + $T$.

\FloatBarrier
\subsection{Timing}
\label{sec:expt-appendix-timing}

\begin{figure}[htb]
  \centering
  \includegraphics[width=\linewidth]{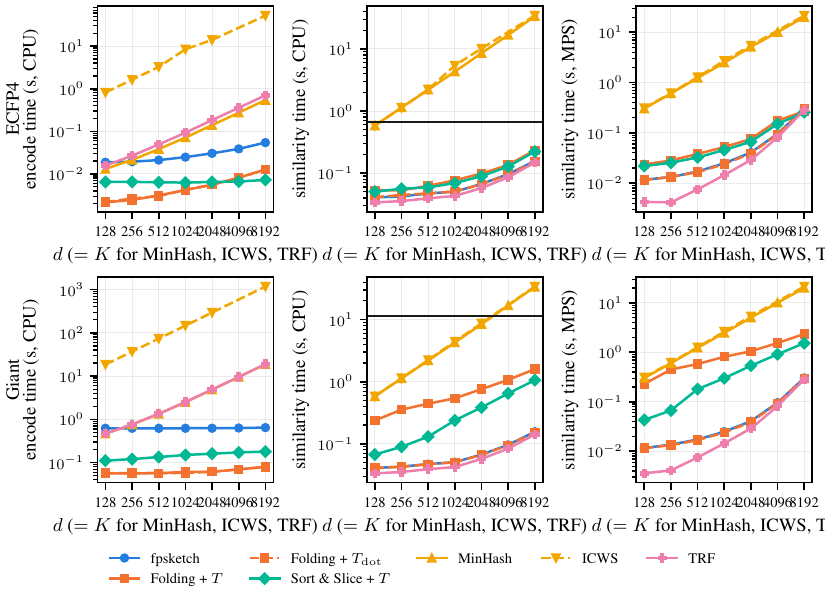}
  \caption{Encoding time (left) and similarity time on each device (right) for the \res{n-eval} molecules,
  count fingerprints, seed 0. Black: exact $T$ (CPU, single-threaded).
  For MinHash, ICWS and TRF the $x$-axis is the number of samples $K$. ICWS was timed only up to $K = 2048$ and at $K = 8192$.}
  \label{fig:timing}
\end{figure}

\begin{figure}[htb]
  \centering
  \includegraphics[width=0.6\linewidth]{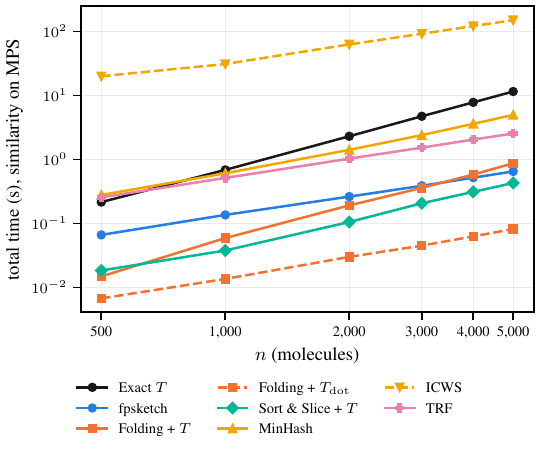}
  \caption{Total time (encoding plus similarity) against the number of molecules $n$, giant count fingerprint, $d = 1024$.}
  \label{fig:scaling}
\end{figure}

Figure~\ref{fig:timing} shows the encoding time and the similarity time of every method
on all \res{n-eval} molecules, and Figure~\ref{fig:scaling} shows how the total time grows with the number of molecules $n$.
\begin{itemize}
  \item \textbf{Encoding.} \texttt{fpsketch}'s encoding time hardly depends on $d$
        (\res{time-giant-count-fpsketch-128-enc}\,s at $d = 128$ and \res{time-giant-count-fpsketch-8192-enc}\,s at $d = 8192$ on the giant fingerprint),
        because its $O(m\|\mathbf{x}\|_1)$ term dominates (Appendix~\ref{sec:fpsketch-complexity}).
        It is slower than folding (\res{time-giant-count-foldtmm-1024-enc}\,s), which touches each substructure once rather than once per count and per sketch.
        MinHash, ICWS and TRF encode in $O(d\,\mathrm{nnz})$ or $O(d\|\mathbf{x}\|_1)$ time,
        so their encoding time grows linearly with $d$
        (MinHash: \res{time-giant-count-minhash-128-enc}\,s at $d = 128$ and \res{time-giant-count-minhash-8192-enc}\,s at $d = 8192$).
  \item \textbf{Similarity.} Methods whose similarity is a matrix multiplication
        (\texttt{fpsketch}, folding + $\Tdot$ and TRF) are the fastest:
        \res{time-giant-count-fpsketch-1024-sim}\,s for \texttt{fpsketch} at $d = 1024$ on the giant fingerprint.
        Folding + $T$ and Sort \& Slice + $T$ need element-wise minima, or a matrix multiplication of unary-encoded vectors
        whose length grows with the counts
        (\res{time-giant-count-foldtmm-1024-sim}\,s for folding).
        MinHash and ICWS need element-wise equality comparisons (\res{time-giant-count-minhash-1024-sim}\,s for MinHash).
        This is consistent with the ``GPU-friendly'' column of Table~\ref{tab:methods}.
  \item \textbf{Exact $T$} takes \res{time-ecfp4-count-exact}\,s on ECFP4 and \res{time-giant-count-exact}\,s on the giant fingerprint.
        Like the similarity step of every method, its cost grows quadratically with $n$, but with a much larger constant.
        Encoding grows only linearly with $n$,
        so the speed-up of \texttt{fpsketch} over exact $T$ grows with $n$
        (from \res{scale-500-exact-over-fpsketch} times at $n = \res{scale-n-min}$ to \res{scale-5000-exact-over-fpsketch} times at $n = \res{scale-n-max}$, $d = 1024$).
        ICWS is slower than exact $T$ at every $n$ we tested, because of its encoding cost.
        MinHash and TRF are slower than exact $T$ only at $n = \res{scale-n-min}$
        (\res{scale-500-minhash-total}\,s and \res{scale-500-trf-total}\,s, against \res{scale-500-exact-total}\,s).
        At $n = \res{scale-n-max}$ they take \res{scale-5000-minhash-total}\,s and \res{scale-5000-trf-total}\,s,
        against \res{scale-5000-exact-total}\,s for exact $T$ and \res{scale-5000-fpsketch-total}\,s for \texttt{fpsketch}.
\end{itemize}
The similarity implementation chosen for each method and device is recorded with the results (\texttt{tables/timing\_impl.csv}).

\FloatBarrier
\subsection{Seed sensitivity}
\label{sec:expt-appendix-seeds}

\begin{figure}[htb]
  \centering
  \includegraphics[width=\linewidth]{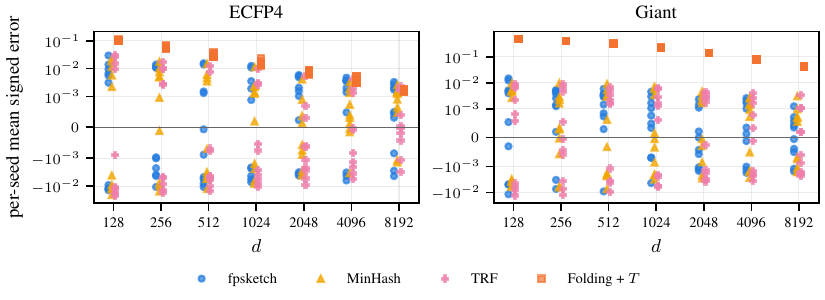}
  \caption{Mean signed error over all pairs, for each seed separately (one marker per seed), count fingerprints.}
  \label{fig:seed-offset}
\end{figure}

For a fixed seed, the errors of \texttt{fpsketch} are correlated across \emph{all} pairs,
so the error of each pair is the sum of an offset shared by all pairs and a pair-specific term.
Figure~\ref{fig:seed-offset} shows the mean signed error over all pairs separately for each seed:
it varies between seeds by far more than the bias.
Over \res{seeds-offset} seeds on count ECFP4, its SD is \res{off-ecfp4-all-fpsketch-128-sd} at $d = 128$
and \res{off-ecfp4-all-fpsketch-1024-sd} at $d = 1024$;
for comparison, the SD of a single pair's error is \res{off-ecfp4-all-fpsketch-128-pairsd} and \res{off-ecfp4-all-fpsketch-1024-pairsd}.
MinHash has an offset of similar size (\res{off-ecfp4-all-minhash-128-sd} at $d = 128$).

\begin{figure}[htb]
  \centering
  \includegraphics[width=\linewidth]{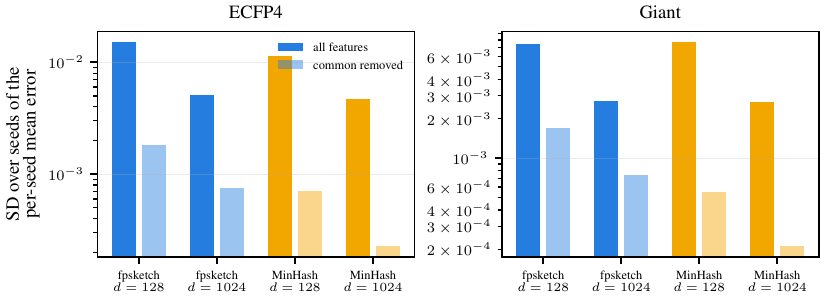}
  \caption{SD over seeds of the mean signed error (the per-seed offset), count fingerprints,
  with all substructures (dark) and with the substructures present in more than 20\% of molecules removed (light).}
  \label{fig:offset-ablation}
\end{figure}

The offset is caused by substructures present in most molecules.
When two common unary features collide in a sketch,
the estimates of almost every pair shift in the same direction
(for MinHash: a sample whose minimum is a common feature matches for almost every pair).
To test this, we removed the substructures present in more than 20\% of the evaluation molecules
(\res{off-ecfp4-ncommon} substructures for ECFP4 and \res{off-giant-ncommon} for the giant fingerprint),
recomputed exact $T$ on the reduced fingerprints, and repeated the measurement
(Figure~\ref{fig:offset-ablation}; \res{seeds-offset} seeds for \texttt{fpsketch}, \res{seeds-offset-minhash} for MinHash).
For \texttt{fpsketch} at $d = 128$, this reduces the SD of the offset \res{off-ecfp4-fpsketch-128-reduction}-fold on ECFP4
and \res{off-giant-fpsketch-128-reduction}-fold on the giant fingerprint
(MinHash: \res{off-ecfp4-minhash-128-reduction}- and \res{off-giant-minhash-128-reduction}-fold),
while the SD of individual pairs barely changes
(\res{off-ecfp4-all-fpsketch-128-pairsd} to \res{off-ecfp4-common-fpsketch-128-pairsd} on ECFP4).

In practice, all molecules must be encoded with the same seed anyway.
A shared offset is largely absorbed by models such as GPs (through the constant mean and kernel amplitude),
but it does matter when similarities are compared with an absolute threshold,
and comparisons between methods based on a single seed can be misleading.
Averaging the similarities from several seeds behaves like a larger $d$.

\FloatBarrier
\subsection{Effect of $m$}
\label{sec:expt-appendix-m}

\begin{figure}[htb]
  \centering
  \includegraphics[width=\linewidth]{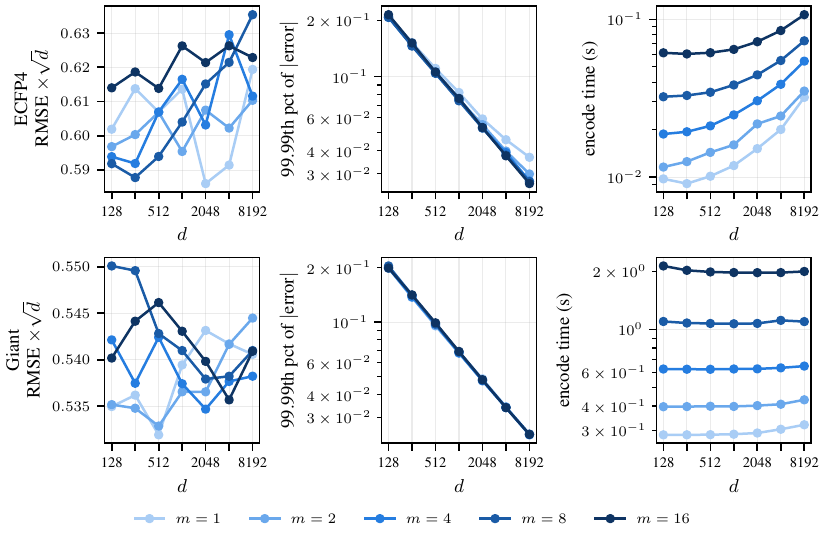}
  \caption{Effect of the number of sketches $m$ (count fingerprints):
  RMSE $\times \sqrt d$ (left), 99.99th percentile of the absolute error (middle) and encoding time (right).}
  \label{fig:effect-of-m}
\end{figure}

\texttt{fpsketch} concatenates $m$ independent CountSketches of dimension $d/m$ (Appendix~\ref{sec:fpsketch-appendix});
the library default is $m = \res{m-default}$.
Proposition~\ref{prop:moments} shows that $m$ does not change the second moments of the sketched dot products,
but it does change higher-order terms, which control the tails of the error.
Figure~\ref{fig:effect-of-m} confirms this.
The RMSE does not depend on $m$, up to seed-to-seed noise.
The extreme tail of the error (99.99th percentile of its absolute value) is slightly heavier for $m = 1$ than for larger $m$ at large $d$ on ECFP4
(\res{m-ecfp4-1-8192-q9999abs} for $m = 1$ and \res{m-ecfp4-4-8192-q9999abs} for $m = 4$ at $d = 8192$),
and does not depend on $m$ for the giant fingerprint.
Encoding time grows linearly with $m$
(\res{time-giant-count-fpsketchm1-1024-enc}\,s for $m = 1$ and \res{time-giant-count-fpsketchm16-1024-enc}\,s for $m = 16$
on the giant fingerprint at $d = 1024$).

\FloatBarrier
\subsection{Comparison with theory}
\label{sec:expt-appendix-theory}

This section tests the predictions of Appendix~\ref{sec:fpsketch-theory}.

\begin{figure}[htb]
  \centering
  \includegraphics[width=\linewidth]{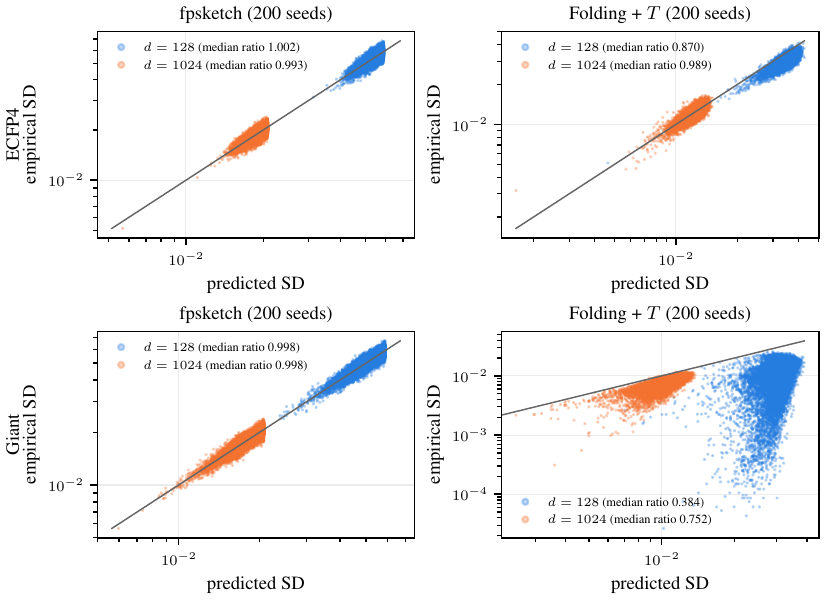}
  \caption{Empirical vs.\@ predicted SD of the estimate for each pair of real molecules (one point per pair),
  for \texttt{fpsketch} (left) and folding + $T$ (right). Grey line: $y = x$.}
  \label{fig:theory-sd}
\end{figure}

\paragraph{Standard deviation for each pair}
We sampled \res{theory-pairs} pairs of evaluation molecules
(half uniformly at random, half stratified by $T$ so that similar pairs are also represented),
and estimated their similarities with \res{seeds-theory} seeds.
Figure~\ref{fig:theory-sd} compares the empirical SD of each pair's estimate over seeds
with the SD predicted by Theorem~\ref{thm:fpsketch}.
The prediction is accurate for \texttt{fpsketch}:
the median ratio of empirical to predicted SD is
\res{thy-ecfp4-all-fpsketch-128-sdratio} and \res{thy-ecfp4-all-fpsketch-1024-sdratio} on ECFP4 ($d = 128$ and $1024$),
and \res{thy-giant-all-fpsketch-128-sdratio} and \res{thy-giant-all-fpsketch-1024-sdratio} on the giant fingerprint.
For folding + $T$, the leading-order prediction of Proposition~\ref{prop:folding} is accurate on ECFP4 at $d = 1024$
(\res{thy-ecfp4-all-foldtmm-1024-sdratio}),
but overestimates the SD on the giant fingerprint (\res{thy-giant-all-foldtmm-128-sdratio} at $d = 128$),
where collisions are so frequent that the leading-order approximation no longer holds.

\begin{figure}[htb]
  \centering
  \includegraphics[width=\linewidth]{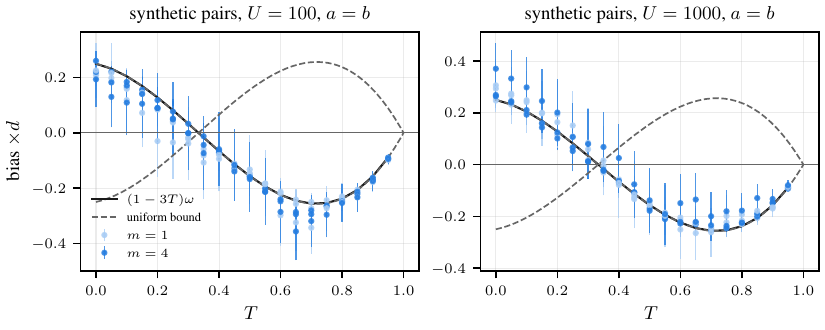}
  \caption{Bias $\times\, d$ of \texttt{fpsketch} on synthetic pairs with $a = b$
  ($d \in \{64, 128, 512\}$, $m \in \{1, 4\}$; error bars: two standard errors).
  Black: the leading-order bias $(1 - 3T)\omega$ of Theorem~\ref{thm:fpsketch}.
  Dashed: the bound of Corollary~\ref{cor:fpsketch-uniform}.}
  \label{fig:theory-bias-synthetic}
\end{figure}

\begin{figure}[htb]
  \centering
  \includegraphics[width=\linewidth]{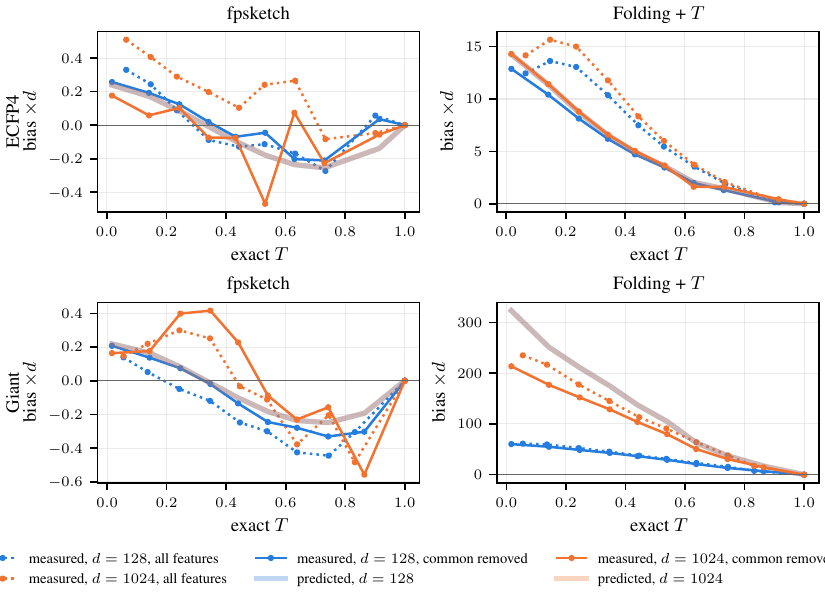}
  \caption{Bias $\times\, d$ on real pairs, binned by exact $T$:
  measured (dotted: all substructures; solid: common substructures removed) and predicted (wide pale lines).
  For folding, the predicted bias $\times\, d$ does not depend on $d$, so the two predicted lines coincide.}
  \label{fig:theory-bias-real}
\end{figure}

\paragraph{Bias}
The bias of \texttt{fpsketch} is much smaller than both the error of a single pair and the per-seed offset,
so it is hard to measure on real data.
We therefore first use synthetic pairs of fingerprints with
$U \in \{100, 1000\}$, $a = b$ and $T$ on a grid from 0 to 1,
with \res{thy-syn-reps} independent replicates for each setting, each with disjoint substructure identifiers.
Figure~\ref{fig:theory-bias-synthetic} shows that the measured bias follows the leading-order prediction $(1 - 3T)\omega/d$ of Theorem~\ref{thm:fpsketch}:
\res{thy-syn-frac-within-2se} of the measured biases are within two standard errors of it,
and the ratio of empirical to predicted SD is between \res{thy-syn-sdratio-min} and \res{thy-syn-sdratio-max}.
For real pairs (Figure~\ref{fig:theory-bias-real}), we bin pairs by $T$ and compare the mean measured bias with the mean predicted bias.
To reduce the per-seed offset, we also use fingerprints with the common substructures removed (Appendix~\ref{sec:expt-appendix-seeds}).
For \texttt{fpsketch} with common substructures removed, \res{seeds-theory} seeds resolve the
predicted bias at $d = 128$, and the measured bias closely follows the prediction, including its
change of sign near $T = 1/3$.
At $d = 1024$ the predicted bias is comparable to the remaining noise, so the measurement cannot resolve it.
For folding + $T$, the measured bias matches the prediction $(1 + T)\Gamma_1/(Ud)$ of Proposition~\ref{prop:folding} on ECFP4,
but is smaller than predicted on the giant fingerprint, again because collisions are too frequent for the leading-order approximation.

\begin{figure}[htb]
  \centering
  \includegraphics[width=\linewidth]{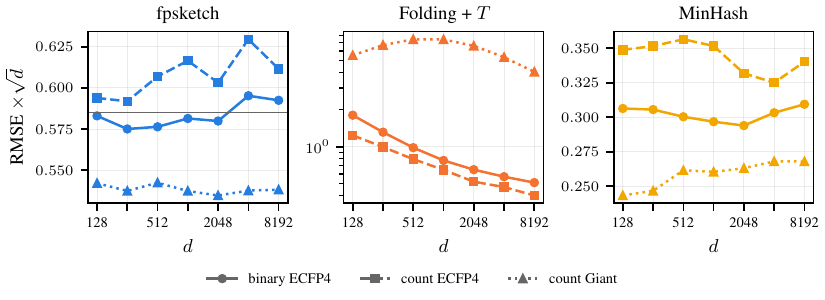}
  \caption{RMSE $\times \sqrt d$ for three fingerprints. Grey line (left): $0.585$.}
  \label{fig:size-independence}
\end{figure}

\paragraph{Size independence}
Theorem~\ref{thm:fpsketch} implies that the RMSE of \texttt{fpsketch} is about $0.585/\sqrt d$ for any fingerprint
(see the remarks after Corollary~\ref{cor:fpsketch-uniform}).
Figure~\ref{fig:size-independence} confirms this:
over all fingerprints and $d$, \texttt{fpsketch}'s RMSE $\times \sqrt d$ is between \res{acc-fpsketch-rmsesqrtd-min} and \res{acc-fpsketch-rmsesqrtd-max}.
For folding + $T$ it is not constant in $d$, and it is much larger for the giant fingerprint.

\FloatBarrier
\subsection{Using \texttt{fpsketch} for downstream tasks}
\label{sec:expt-appendix-downstream}

\texttt{fpsketch} is a way to compute $T$ quickly, not a new kernel.
We therefore report the difference in performance relative to the exact $T$ kernel.
All tasks use both ECFP4 and the giant count fingerprint,
$d \in \{128, 512, 2048\}$ and \res{seeds-downstream} seeds,
and the train/test splits of the TDC ADMET benchmark group.

\begin{itemize}
  \item \textbf{GP regression} on \res{ds-n-regression} tasks (\res{ds-regression-tasks};
        skewed targets are log-transformed).
        The kernel is $a K + s I$ with a constant mean, where $K$ is the (estimated) similarity matrix,
        and $a$, $s$ and the mean are fitted by maximizing the marginal likelihood.
        Metric: Spearman correlation on the test set.
  \item \textbf{SVM classification} on \res{ds-n-classification} tasks (\res{ds-classification-tasks})
        with a precomputed kernel.
        $C \in \{\res{ds-svm-c}\}$ is chosen once per task by 3-fold cross-validation with the exact kernel,
        and then used for every kernel. Metric: test AUROC.
  \item \textbf{Random forest regression} (\res{ds-rf-trees} trees) on the vectors themselves:
        \texttt{fpsketch} vectors, folded counts and Sort \& Slice counts.
  \item \textbf{Retrieval}: \res{ret-n-queries} query molecules (the extra molecules of Appendix~\ref{sec:expt-appendix-implementation})
        against the \res{n-eval} evaluation molecules.
        Metric: recall@10, the fraction of the estimated top 10 whose exact similarity is at least that of the exact 10th nearest neighbor.
\end{itemize}

\begin{figure}[htb]
  \centering
  \includegraphics[width=\linewidth]{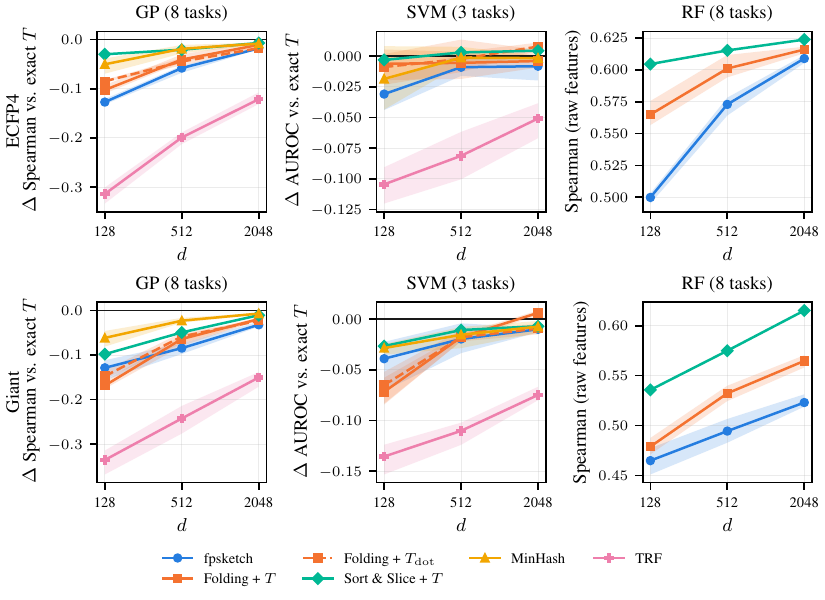}
  \caption{Downstream tasks.
  Left: change in test Spearman correlation of GP regression relative to the exact $T$ kernel.
  Middle: change in test AUROC of SVM classification relative to the exact $T$ kernel.
  Right: test Spearman correlation of random forests on the vectors themselves.
  Mean over tasks; bands: range over seeds.}
  \label{fig:downstream}
\end{figure}

Figure~\ref{fig:downstream} shows the results.
With the exact $T$ kernel, the mean test Spearman correlation over regression tasks is \res{ds-ecfp4-gp-exact} (ECFP4) and \res{ds-giant-gp-exact} (giant),
and the mean AUROC over classification tasks is \res{ds-ecfp4-svm-exact} and \res{ds-giant-svm-exact}.
All approximations lose some performance, which shrinks as $d$ grows.
For \texttt{fpsketch} on ECFP4, the mean change in Spearman correlation is \res{ds-ecfp4-gp-fpsketch-128-delta} at $d = 128$
and \res{ds-ecfp4-gp-fpsketch-2048-delta} at $d = 2048$
(giant: \res{ds-giant-gp-fpsketch-128-delta} and \res{ds-giant-gp-fpsketch-2048-delta}).
This is not better than the other approximations:
MinHash (\res{ds-ecfp4-gp-minhash-128-delta} at $d = 128$ on ECFP4) and Sort \& Slice (\res{ds-ecfp4-gp-sortslicetmm-128-delta}) lose less,
and so does folding on ECFP4 (\res{ds-ecfp4-gp-foldtmm-128-delta}), although it loses more on the giant fingerprint
(\res{ds-giant-gp-foldtmm-128-delta}).
TRF loses the most (\res{ds-ecfp4-gp-trf-128-delta}).
The SVM results are similar.

As raw features for a random forest, \texttt{fpsketch} vectors are worse than folded or Sort \& Slice counts
(mean test Spearman at $d = 512$ on ECFP4: \res{rf-ecfp4-fpsketch-512} vs.\@ \res{rf-ecfp4-foldcounts-512} and \res{rf-ecfp4-sortslicecounts-512}).
This is expected: \texttt{fpsketch} vectors are designed for dot products, and a single entry mixes many substructures with random signs.

\begin{figure}[htb]
  \centering
  \includegraphics[width=\linewidth]{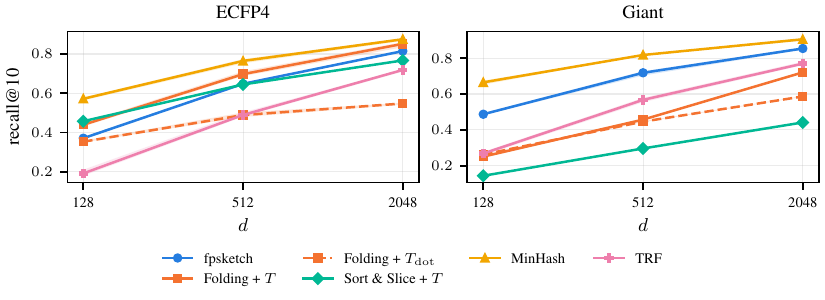}
  \caption{Similarity search: recall@10 of \res{ret-n-queries} queries against the \res{n-eval} evaluation molecules, count fingerprints.}
  \label{fig:retrieval}
\end{figure}

In retrieval (Figure~\ref{fig:retrieval}), MinHash has the highest recall@10
(\res{ret-giant-minhash-512-recall10} at $d = 512$ on the giant fingerprint, vs.\@ \res{ret-giant-fpsketch-512-recall10} for \texttt{fpsketch}).
\texttt{fpsketch} has a higher recall than folding on the giant fingerprint (\res{ret-giant-foldtmm-512-recall10}), but not on ECFP4
(\res{ret-ecfp4-fpsketch-512-recall10} vs.\@ \res{ret-ecfp4-foldtmm-512-recall10}).
Retrieval depends only on the ranking of each query's similarities, which is unaffected by an offset shared by all candidates,
so folding's inflation hurts it less than it hurts the RMSE.

\FloatBarrier
\subsection{The Swamidass and Baldi correction is not PD}
\label{sec:expt-appendix-sb}

\begin{figure}[htb]
  \centering
  \includegraphics[width=\linewidth]{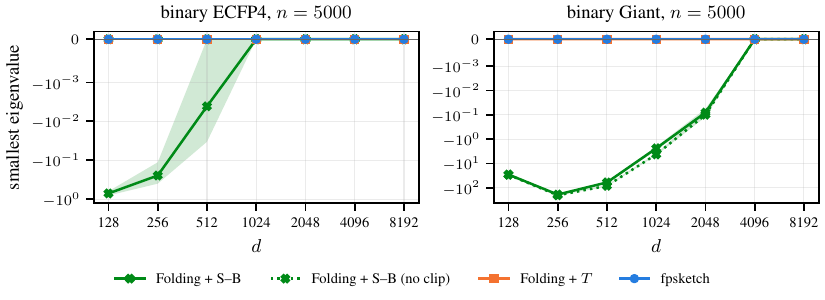}
  \caption{Smallest eigenvalue of the similarity matrix of the \res{n-eval} evaluation molecules, binary fingerprints
  (symmetric log scale; values within round-off of zero appear as 0).}
  \label{fig:min-eig}
\end{figure}

\S\ref{sec:rw:sb} gives small explicit counterexamples:
\res{sbex-clipped-n} binary vectors with $d = \res{sbex-clipped-bits}$ whose clipped S--B similarity matrix has smallest eigenvalue \res{sbex-clipped-eig},
and \res{sbex-unclipped-n} vectors with $d = \res{sbex-unclipped-bits}$ for the unclipped correction (smallest eigenvalue \res{sbex-unclipped-eig}).
Figure~\ref{fig:min-eig} shows that this also happens on real data:
the smallest eigenvalue of the S--B similarity matrix of the \res{n-eval} evaluation molecules is negative
for $d \le \res{eig-ecfp4-sb-maxnegd}$ on binary ECFP4 (\res{eig-ecfp4-sb-128} at $d = 128$)
and for $d \le \res{eig-giant-sb-maxnegd}$ on the binary giant fingerprint (as low as \res{eig-giant-sb-min}).
The matrices from folding + $T$ and \texttt{fpsketch} are positive semi-definite up to round-off, as guaranteed by Claim~\ref{claim:t-tdot-are-pd}.

\FloatBarrier
\clearpage
\section{Additional explanatory material}
\label{sec:appendix-faq}

\subsection{Illustration of standard fingerprint compression algorithms}

\begin{figure}[htb]
  \centering
  \begin{minipage}[t]{0.19\linewidth}
    \centering
    \includegraphics[width=\linewidth]{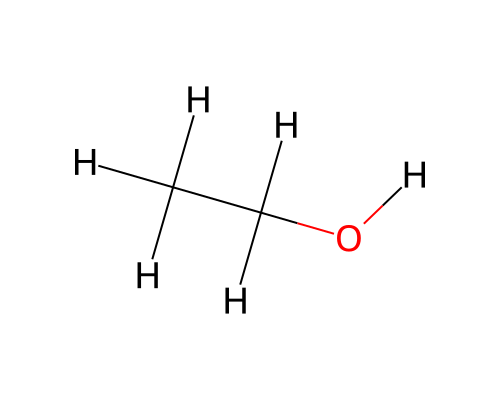}\\[2pt]
    \footnotesize molecule 1: ethanol
  \end{minipage}
  \hfill
  \begin{minipage}[t]{0.19\linewidth}
    \centering
    \includegraphics[width=\linewidth]{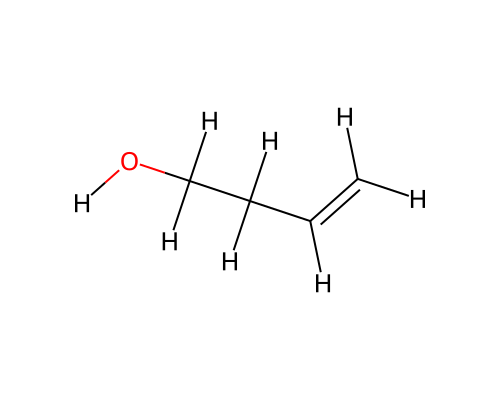}\\[2pt]
    \footnotesize molecule 2: 3-buten-1-ol
  \end{minipage}
  \hfill
  \begin{minipage}[t]{0.56\linewidth}
    \centering
    \footnotesize
    \begin{tabular}{lcc}
      \toprule
      substructure & mol 1 & mol 2 \\
      \midrule
      CH$_3$-  & 1 & 0 \\
      -CH$_2$- & 1 & 1 \\
      -OH      & 1 & 1 \\
      H$_2$C=  & 0 & 1 \\
      =CH-     & 0 & 1 \\
      \bottomrule
    \end{tabular}\\[2pt]
    full fingerprint ($D=5$): $T = 2/5 = 0.40$
  \end{minipage}

  \vspace{8pt}

  \begin{minipage}[t]{0.48\linewidth}
    \centering
    \footnotesize
    \textbf{folding ($d=4$)}\\[2pt]
    \begin{tabular}{lcc}
      \toprule
      output dim & mol 1 & mol 2 \\
      \midrule
      1: \{CH$_3$-, H$_2$C=\} & 1 & 1 \\
      2: \{-CH$_2$-\}         & 1 & 1 \\
      3: \{-OH\}              & 1 & 1 \\
      4: \{=CH-\}             & 0 & 1 \\
      \bottomrule
    \end{tabular}\\[2pt]
    dim 1 is a \textbf{collision}: CH$_3$- (mol 1 only) and H$_2$C= (mol 2 only)\\
    land in the same bin\\[2pt]
    $T = 3/4 = 0.75$
  \end{minipage}
  \hfill
  \begin{minipage}[t]{0.48\linewidth}
    \centering
    \footnotesize
    \textbf{Sort \& Slice ($d=4$)}\\[2pt]
    \begin{tabular}{lcc}
      \toprule
      substructure & mol 1 & mol 2 \\
      \midrule
      CH$_3$-  & 1 & 0 \\
      -CH$_2$- & 1 & 1 \\
      -OH      & 1 & 1 \\
      H$_2$C=  & 0 & 1 \\
      \bottomrule
    \end{tabular}\\[2pt]
    =CH- is \textbf{dropped} (one of three substructures\\
    tied for least common in the reference set)\\[2pt]
    $T = 2/4 = 0.50$
  \end{minipage}
  \caption{A toy example of folding and Sort \& Slice. Molecules are represented by their radius-0
  substructures (heavy atom, hydrogen count, and neighbor multiplicity), giving $D=5$ distinct substructures
  across the two molecules and an exact Tanimoto similarity of $0.40$. Reducing to $d=4$ inflates this to
  $0.75$ under folding, where an arbitrary hash collision merges two chemically unrelated substructures, and
  to $0.50$ under Sort \& Slice (using the two molecules themselves as the reference set),
  where a least common substructure is simply dropped.}
  \label{fig:toy-example}
\end{figure}

Figure~\ref{fig:toy-example} illustrates folding and Sort \& Slice
using simple fingerprints on two small molecules.

\subsection{Unary encoding recovers min-max Tanimoto exactly}
\label{app:unary-derivation}

Instead of representing a substructure's count $x_i$ as a single integer, we represent it as a string
of $x_i$ ones followed by zeros: a binary vector $u(x_i) \in \{0,1\}^L$ with $u(x_i)_k = 1$ if $k \le x_i$
and $0$ otherwise, where $L$ is the largest count in the dataset (no counts are capped;
\texttt{fpsketch} never materializes $u(\mathbf{x})$, so $L$ is only needed for this exposition). Concatenating
this code across all $D$ substructures turns a count fingerprint $\mathbf{x} \in \mathbb{Z}_{\ge 0}^D$ into a
longer \emph{binary} fingerprint $u(\mathbf{x}) \in \{0,1\}^{LD}$.

\begin{figure}[h]
  \centering
  \begin{minipage}[t]{0.19\linewidth}
    \centering
    \includegraphics[width=\linewidth]{experiments/figures/toy_mol1.png}\\[2pt]
    \footnotesize molecule 1: ethanol
  \end{minipage}
  \hfill
  \begin{minipage}[t]{0.19\linewidth}
    \centering
    \includegraphics[width=\linewidth]{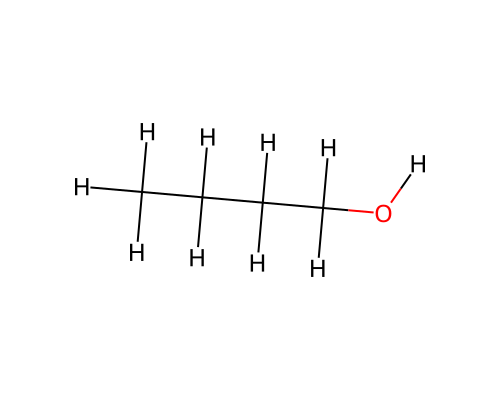}\\[2pt]
    \footnotesize molecule 3: 1-butanol
  \end{minipage}
  \hfill
  \begin{minipage}[t]{0.56\linewidth}
    \centering
    \footnotesize
    \begin{tabular}{lcc}
      \toprule
      substructure & mol 1 & mol 3 \\
      \midrule
      CH$_3$-  & 1 & 1 \\
      -CH$_2$- & 1 & 3 \\
      -OH      & 1 & 1 \\
      H$_2$C=  & 0 & 0 \\
      =CH-     & 0 & 0 \\
      \bottomrule
    \end{tabular}\\[2pt]
    counts: $T = 3/5 = 0.60$, but naive $\Tdot = 5/9 \approx 0.56$
  \end{minipage}

  \vspace{8pt}

  \begin{minipage}[t]{0.48\linewidth}
    \centering
    \footnotesize
    \textbf{unary encoding}\\[2pt]
    \begin{tabular}{lcc}
      \toprule
      unary rung & mol 1 & mol 3 \\
      \midrule
      CH$_3$-                               & 1 & 1 \\
      -CH$_2$- (1\textsuperscript{st} copy) & 1 & 1 \\
      -CH$_2$- (2\textsuperscript{nd} copy) & 0 & 1 \\
      -CH$_2$- (3\textsuperscript{rd} copy) & 0 & 1 \\
      -OH                                    & 1 & 1 \\
      H$_2$C=                               & 0 & 0 \\
      =CH-                                  & 0 & 0 \\
      \bottomrule
    \end{tabular}\\[2pt]
    mol 3's three -CH$_2$- groups become three\\
    binary ``rungs'', switched on cumulatively\\[2pt]
    $\Tdot = 3/5 = 0.60 = T$ on the original counts
  \end{minipage}
  \hfill
  \begin{minipage}[t]{0.48\linewidth}
    \centering
    \footnotesize
    \textbf{\texttt{fpsketch} ($d=4$)}\\[2pt]
    \begin{tabular}{lcc}
      \toprule
      output dim & mol 1 & mol 3 \\
      \midrule
      1: \{$+$CH$_3$-, $-$CH$_2$- (3\textsuperscript{rd})\} & $1$ & $0$ \\
      2: \{$-$CH$_2$- (1\textsuperscript{st})\}             & $-1$ & $-1$ \\
      3: \{$+$CH$_2$- (2\textsuperscript{nd})\}             & $0$ & $1$ \\
      4: \{$+$OH\}                                          & $1$ & $1$ \\
      \bottomrule
    \end{tabular}\\[2pt]
    each rung is hashed to a bin with a random sign;\\
    dim 1 is a \textbf{collision} that \emph{cancels} for mol 3\\[2pt]
    $\Tdot = 2/(3 + 3 - 2) = 0.50$
  \end{minipage}
  \caption{Unary encoding turns a repeated substructure (mol 3's three -CH$_2$- groups) into a
  sequence of binary ``rungs'' switched on cumulatively with the count. Dot-product Tanimoto on the
  resulting binary vector exactly recovers min-max Tanimoto on the original counts
  (Equation~\ref{eq:unary-bridge}), whereas naively applying dot-product Tanimoto to the raw counts
  gives a different (here, smaller) value.
  \texttt{fpsketch} compresses the rungs with CountSketch (here a single sketch, $m = 1$, with $d = 4$),
  and $\Tdot$ of the sketches estimates $T$.
  Collisions add or cancel with equal probability, so the sketched dot products are correct on average;
  in this tiny example the estimate is $0.50$ instead of $0.60$,
  but at realistic $d$ the error is small (\S\ref{sec:expt-accuracy}).}
  \label{fig:unary-example}
\end{figure}

This helps because each $u(x_i)$ is a prefix of ones, so two unary codes agree on exactly
$\min(x_i, y_i)$ positions: $u(x_i) \cdot u(y_i) = \min(x_i, y_i)$. And because $u(x_i), u(y_i)$ are binary,
$\|u(x_i)\|^2 + \|u(y_i)\|^2 - u(x_i) \cdot u(y_i) = x_i + y_i - \min(x_i,y_i) = \max(x_i,y_i)$.
Summing over substructures, $\Tdot$ computed on the unary-encoded vectors is \emph{exactly}
$T$ computed on the original counts:
\begin{equation}
  \Tdot(u(\mathbf{x}), u(\mathbf{y}))
  = \frac{u(\mathbf{x}) \cdot u(\mathbf{y})}{\|u(\mathbf{x})\|^2 + \|u(\mathbf{y})\|^2 - u(\mathbf{x}) \cdot u(\mathbf{y})}
  = \frac{\sum_i \min(x_i,y_i)}{\sum_i \max(x_i,y_i)} = T(\mathbf{x},\mathbf{y}).
  \label{eq:unary-bridge}
\end{equation}
\texttt{fpsketch} then compresses $u(\mathbf{x})$ with CountSketch:
each rung is hashed to one of $d$ bins and added with a random sign.
Figure~\ref{fig:unary-example} works through both steps on a toy example.

\FloatBarrier  

\subsection{Answers to possible reader questions}

\begin{aiwritten}
\subsubsection{Motivation and novelty}

\paragraph{Why use min-max Tanimoto similarity at all?}
We do not claim that min-max Tanimoto is the best similarity or kernel for count fingerprints.
Rather, it is the similarity that many practitioners in cheminformatics already \emph{want}
to use (sometimes simply out of habit), but its GPU-unfriendly form
forces compromises such as folding, or using $\Tdot$ in place of $T$.
\texttt{fpsketch} removes this obstacle, which we hope will make it easier to use and
study Tanimoto kernel methods, and ultimately to find out which kernels actually perform best.

\paragraph{If unary encoding already turns $T$ into a dot product, why sketch at all?}
Unary encoding alone does give an exact matrix-multiplication formula for $T$
(footnote to Claim~\ref{claim:t-not-gpu-efficient}),
and this is how we compute exact $T$ in our experiments (Appendix~\ref{sec:expt-appendix-implementation}).
However, the unary encodings are sparse vectors in a space with one dimension per (substructure, copy) pair,
which for large fingerprints means millions of dimensions.
Sparse--sparse matrix products are far less efficient on GPUs than dense ones
(irregular memory access, and no use of tensor cores),
and the encodings have a variable number of non-zeros, which makes them awkward to store and batch.
The CountSketch step compresses them into fixed-size dense vectors,
for which the similarity matrix is a single dense matrix multiplication.
We did not benchmark sparse GPU implementations of the exact computation.

\paragraph{What is new here? Aren't unary encoding and CountSketch both well known?}
Yes, both ingredients are well known.
Expanding a multiset into a set by giving each copy of an element its own identity
is a standard way to apply set-based methods such as MinHash to multisets,
and CountSketch is a standard dot-product-preserving sketch \citep{charikar2002finding,weinberger2009featurehashing}.
Our contribution is the observation that combining them makes $\Tdot$ of the sketches
a consistent, low-bias estimator of \emph{min-max} Tanimoto similarity,
together with an analysis of its error (Appendix~\ref{sec:fpsketch-theory}),
an empirical comparison with existing methods,
and an efficient, publicly available implementation.

\paragraph{For binary fingerprints, is \texttt{fpsketch} just CountSketch?}
Yes. For binary fingerprints the unary encoding is the identity,
so \texttt{fpsketch} reduces to $m$ concatenated CountSketches followed by $\Tdot$.
All results in Appendix~\ref{sec:fpsketch-theory} still apply,
with $a$, $b$ and $c$ being the numbers of on-bits and shared on-bits.

\paragraph{Can \texttt{fpsketch} estimate other similarity coefficients?}
Yes, in the following sense.
The three dot products $X$, $N_x$ and $N_y$ (notation of \S\ref{sec:theory-notation})
are unbiased estimates of $c = \sum_i \min(x_i, y_i)$, $a = \sum_i x_i$ and $b = \sum_i y_i$.
Any similarity coefficient that is a function of $a$, $b$ and $c$ can therefore be estimated by plugging in these estimates,
for example the Dice coefficient $2c/(a + b) \approx 2X/(N_x + N_y)$
or the Tversky index $c/(c + \alpha(a - c) + \beta(b - c))$.
Note that these are the count generalizations based on $\min$ (i.e.\@ the binary coefficient applied to the unary encoding),
which are not always the same as other count generalizations in the literature.
Our theoretical results and the PD guarantee do not automatically carry over to these other coefficients.

\subsubsection{Practical usage}

\paragraph{How should I choose $d$?}
By Corollary~\ref{cor:fpsketch-uniform}, the standard deviation of a single estimated similarity is
at most about $0.67/\sqrt{d}$, and about $0.585/\sqrt{d}$ for a typical pair of unrelated molecules,
regardless of the fingerprint.
For example, $d = 256$, $1024$ and $4096$ give a worst-case standard deviation of about $0.042$, $0.021$ and $0.010$.
Since encoding time hardly depends on $d$ (Appendix~\ref{sec:expt-appendix-timing}),
the main cost of a larger $d$ is the $O(n^2 d)$ matrix multiplication and the $O(nd)$ storage.
We suggest choosing the smallest $d$ whose standard deviation is acceptable for the application.

\paragraph{Why can the estimated similarities be negative, and should I clip them?}
Sketched dot products can be negative, so $\That$ takes values in $[-1/3, 1]$ (Theorem~\ref{thm:fpsketch}),
and negative values do occur for pairs with small $T$.
For kernel methods we recommend \emph{not} clipping:
element-wise clipping does not preserve positive semi-definiteness,
and it would add a positive bias to the estimates of dissimilar pairs.
For applications that only rank or threshold similarities (e.g.\@ retrieval), clipping at 0 is harmless.

\paragraph{Do all molecules need to be encoded with the same settings? Are the sketches reproducible?}
All fingerprints that will be compared must be encoded with the same seed, $d$ and $m$:
sketches computed with different settings are not comparable.
For a fixed setting, the encoding is a deterministic function of the input
computed with 64-bit integer hashing (Algorithm~\ref{alg:fpsketch-v010}),
so it gives identical results on every platform,
and sketches can be cached and reused.
Our intention is to keep the encoding stable and fixed across package versions,
and changes will be clearly communicated.
Note that the sketches also depend on the substructure identifiers,
so they can change if the software that generates the fingerprints (e.g.\@ RDKit) changes its identifiers.

\paragraph{What happens if a sketch is all zeros?}
A sketch is zero if the fingerprint is empty,
or (rarely, and only for very small fingerprints) if its rungs cancel out in every block.
In that case $\Tdot$ is $0/0$.
The code in \S\ref{sec:fpsketch} avoids this by adding a small $\epsilon$ to every dot product.
This is exactly $\Tdot$ applied to the sketches augmented with one extra coordinate equal to $\sqrt{\epsilon}$,
so the resulting matrix is still positive semi-definite (Claim~\ref{claim:t-tdot-are-pd}).
With this change, a zero sketch has similarity $1$ with itself and approximately $0$ with every other molecule,
and all other similarities change by only $O(\epsilon / U)$.

\paragraph{Can I use non-integer counts or weighted fingerprints?}
Not directly, since the unary encoding requires integer counts.
There are two workarounds.
First, per-feature (or per-fingerprint-type) weights can be applied after the unary encoding,
which gives an estimate of the weighted similarity $T_w$ (Appendix~\ref{sec:differentiability}).
Second, real-valued inputs can be scaled by a constant $q$ and rounded to integers.
Since $T$ is invariant to scaling both inputs, this approximates $T$ of the original vectors,
with a rounding error that shrinks as $q$ grows, but an encoding cost that grows linearly with $q$.
Weighted MinHash methods such as ICWS (\S\ref{sec:rw:minhash}) handle real-valued inputs natively.

\paragraph{What about fingerprints with very large counts?}
The accuracy of \texttt{fpsketch} does not depend on the size of the counts:
the leading-order error depends only on the fractions $(T, \pi_x, \pi_y)$, which are unchanged by scaling all counts
(remarks after Corollary~\ref{cor:fpsketch-uniform}).
However, encoding takes $O(d + m\|\mathbf{x}\|_1)$ time (Appendix~\ref{sec:fpsketch-complexity}),
so very large counts make encoding slower.
If this is a problem, counts can be capped at a maximum value before encoding.
This reduces the encoding cost, but changes the quantity being estimated to $T$ of the capped fingerprints.

\paragraph{Can sketches be stored and multiplied in low precision?}
Probably, although we have not tested this.
Before the final rescaling by $1/\sqrt{m}$, every entry of a sketch is an integer:
a sum of $\pm 1$ terms whose magnitude is typically much smaller than the total count, because of the random signs.
Since $\Tdot$ is invariant to multiplying every vector by the same constant, the rescaling can be omitted,
and the sketches can be stored exactly as 8- or 16-bit integers in most cases.
Multiplying them in reduced precision (e.g.\@ \texttt{float16} or \texttt{bfloat16} with \texttt{float32} accumulation)
should introduce errors that are small compared with the sketching error, but we have not verified this.

\paragraph{Can encoding be done on a GPU?}
In principle yes: each rung is hashed independently and added to the output with a scatter-add,
which parallelizes well.
However, we do not implement this.
Fingerprints are usually generated on CPU (e.g.\@ with RDKit), and for large $n$ the cost is dominated by
the $O(n^2 d)$ similarity computation rather than encoding (Appendix~\ref{sec:expt-appendix-timing}).

\paragraph{Does \texttt{fpsketch} work for other fingerprints, or for non-molecular data?}
Yes. \texttt{fpsketch} only requires a sparse mapping from integer feature identifiers to non-negative integer counts,
and makes no assumption about what the features represent.
It can therefore be applied to any count fingerprint (not only those from RDKit),
and to non-molecular data such as bag-of-words or $k$-mer counts.
The error bounds of Appendix~\ref{sec:fpsketch-theory} do not depend on the data.

\subsubsection{Results and extensions}

\paragraph{Why does \texttt{fpsketch} not give better downstream predictions than less accurate approximations?}
Appendix~\ref{sec:expt-appendix-downstream} shows that, despite having lower RMSE than folding and Sort \& Slice,
\texttt{fpsketch} kernels lose at least as much predictive performance relative to the exact kernel.
We have not investigated this carefully, but we speculate that it is because the \emph{structure}
of the error matters more than its size.
\begin{itemize}
  \item The errors of folding and Sort \& Slice are mostly systematic:
        they replace $T$ by a slightly different, deterministic similarity,
        whose inflation is approximately an affine function of $T$ (Figure~\ref{fig:spectral})
        and can be absorbed by the GP's mean and kernel amplitude.
        \texttt{fpsketch}'s errors are instead random and pair-specific,
        so they act like noise added to the kernel matrix, which cannot be absorbed in this way.
  \item Sort \& Slice in particular was designed to improve downstream prediction \citep{dablander2024sort},
        and discarding rare substructures may act as a useful form of regularization.
\end{itemize}
The downstream gap shrinks as $d$ increases, and since a larger $d$ is cheap for \texttt{fpsketch},
we recommend using a larger $d$ than for other methods.

\paragraph{Can \texttt{fpsketch} be combined with scalable GP methods?}
Yes. Methods based on inducing points need only kernel evaluations,
such as the $n \times M$ matrix between the data and $M$ inducing points,
which \texttt{fpsketch} computes with a single matrix multiplication.
Unlike TRF (\S\ref{sec:rw:trf}), however, the \texttt{fpsketch} kernel is not a linear kernel in its features,
so it does not directly allow $O(nd^2)$ weight-space inference.
One possibility would be to apply random features for $\Tdot$ on real-valued vectors \citep{tripp2023tanimoto}
to the \texttt{fpsketch} vectors, but we have not explored this.

\paragraph{Why is the default $m = 4$, if $m$ does not affect the RMSE?}
The number of blocks $m$ does not affect the bias or variance to leading order (Proposition~\ref{prop:moments}),
but concatenating several CountSketches is a standard way to lighten the tail of the error distribution
(sparse Johnson--Lindenstrauss constructions; Appendix~\ref{sec:related-work-appendix}).
Empirically, $m = 4$ slightly lightens the extreme tail of the error compared with $m = 1$ for small fingerprints at large $d$,
at the cost of encoding that is about 4 times slower (Appendix~\ref{sec:expt-appendix-m}).
We chose $m = 4$ as a conservative default; $m = 1$ is a reasonable choice if encoding time matters.

\end{aiwritten}

\clearpage
\section{AI usage in this paper}

AI assistance was used in various parts of writing this paper,
especially for writing code and with the theoretical claims.
Parts that are AI-written with minimal editing are denoted like so:

\begin{aiwritten}
  This is AI-written. 
\end{aiwritten}

All other sections were either written from scratch by the author or heavily edited.

\end{document}